\documentclass{article}

\usepackage[main, final]{neurips_2026}

\usepackage{amsmath}
\usepackage{amssymb}
\usepackage{amsfonts}

\usepackage{graphicx}
\usepackage{booktabs}
\usepackage{threeparttable}
\usepackage{float}
\usepackage{placeins}
\usepackage{adjustbox}
\usepackage{algorithm}
\usepackage{algpseudocode}

\usepackage{pgfplots}
\usetikzlibrary{arrows.meta, positioning, shapes.geometric}

\usepackage{url}
\usepackage{hyperref}

\usepackage{xcolor}

\title{Spiking neural network initialization for scale-invariant stabilization at any spike rate} %

\author{%
  Reinier Willem Vos\textsuperscript{1,*}\quad
  Aurora Micheli\textsuperscript{1}\quad
  Nergis Tomen\textsuperscript{1}\quad
  Christophe De~Wagter\textsuperscript{1} \\
  \textbf{Jan van~Gemert\textsuperscript{1}\quad
  Sander M. Boht\'e\textsuperscript{2,3}\quad
  Guido C.H.E. de~Croon\textsuperscript{1}} \\[1ex]%
  \textsuperscript{1}Delft University of Technology, Delft, The Netherlands \\
  \textsuperscript{2}CWI, Amsterdam, The Netherlands \\
  \textsuperscript{3}University of Amsterdam, Amsterdam, The Netherlands \\
  \textsuperscript{*}Corresponding author: \texttt{r.w.vos@tudelft.nl} \\
  Code: \url{https://github.com/tudelft/snn-init-lib}%
}

\begin{document}

\maketitle

\begin{abstract}
Parameter initialization shapes training dynamics, convergence, and performance in neural networks. In spiking neural networks (SNNs), analytical initialization is complicated by three additional mechanisms—binary spike outputs, temporal recurrence (leak), and reset-induced drops in membrane potential—which together suppress activity propagation known as spike-rate collapse: (1) over time, where recurrence and reset reduce individual neurons' firing rate, and (2) across depth, where deficits in upstream activity compromise downstream layers. Prior initialization methods address only subsets of these challenges. We derive closed-form weight and bias distributions that jointly account for temporal recurrence, refractory reset, and signal propagation across depth. Our Closed-Form Stable (CFS) method is data-agnostic: it requires only the architecture and neuron hyperparameters. Our derivation centers around a bias correction that holds each neuron at any target spike rate, jointly stationary across time and depth and scale-invariant in width. In controlled 30-layer simulations, it attains the target rate at neuron-specific level, unlike the alternatives tested. Beyond simulation, we evaluate empirical settings where the ideal task-specific spike rate is assumed unknown. To provide a principled default, we adopt the maximum-entropy rate of a Bernoulli neuron, $p = 0.5$, which counteracts dead ($p \approx 0$) and saturated ($p \approx 1$) neurons. Without per-paradigm tuning, this default ranks first across time-series classification, neuromorphic classification, and continuous-control reinforcement learning.

\end{abstract}

\section{Introduction}
\label{ch:Introduction}

Neuromorphic computing promises energy-efficient computation through sparse, event-driven processing. Central to this paradigm are \textit{spiking neural networks} (SNNs), which communicate through 1-bit spikes rather than the real-valued activations of \textit{artificial neural networks} (ANNs). Recent advances in surrogate gradient methods \citep{bellec_long_2018,zenke_superspike_2018,emre_neftci_surrogate_2019} have made gradient-based SNN training via \textit{backpropagation through time} (BPTT) routine in mainstream ANN/SNN frameworks~\citep{PytorchNEURIPS2019_9015,norse2021,j_eshraghian_training_2021,fang_spikingjelly_2023}.

While these advances have made gradient-based optimization accessible, the parameter initialization that sets its starting point remains underdeveloped for SNNs relative to ANNs~\citep{micheli_deep_2024}. For ANNs, initialization is a standardized practice: data-agnostic schemes~\citep{glorot_understanding_2010,he_delving_2015} are the default in major deep-learning libraries~\citep{PytorchNEURIPS2019_9015,abadi2016tensorflow}. These schemes derive weight and bias distributions in closed form from the architectural dimensions and activation function, targeting unit pre-activation variance for stable forward signal propagation. To this date, no equivalent standardization exists for SNNs.

This absence stems from the distinct dynamics of spiking neurons. The leaky-integrate-and-fire (LIF) neuron (\autoref{eq:meth_model_lifneuron}) couples three mechanisms absent in ANN units: binary spikes, leak-driven temporal recurrence, and a refractory reset on firing. Their interaction can suppress firing along two complementary axes, a failure mode termed \textit{spike-rate collapse}~\citep{perez-nieves_spiking_2023, micheli_deep_2024}: (1) through time, the recurrence--reset interaction decays the firing rate of an individual neuron; (2) through depth, an upstream activity deficit propagates downstream. Both axes converge on the same pathology: neurons driven to $p\!\approx\!0$ (dead) or $p\!\approx\!1$ (saturated) contribute minimally to the network's representational capacity. Avoiding these extremes requires an initialization aligned with the complete LIF dynamics, which no existing method provides.

In this work, we derive a closed-form, data-agnostic initialization that accounts for the complete LIF dynamics: spatial signal propagation, temporal recurrence, and reset. For LIF networks it attains any target spike rate with neuron-level precision and depends solely on the architecture and neuron hyperparameters. The same closed form extends to alternative neuron definitions, heterogeneous populations, and architectures, where it preserves this precision across neurons. \autoref{ch:Methdology} details the method, \autoref{sec:Results_SignalPropagation} verifies it in controlled simulation, \autoref{sec:Results_EmpiricalResults} validates it empirically, and \autoref{sec:Results_Discussion} discusses its implications.

\subsection{Related work}
\label{ch:RelatedWork}

For ANNs, the \textit{Xavier}~\citep{glorot_understanding_2010} and the \textit{Kaiming}~\citep{he_delving_2015} initializations derive closed-form weight scales from the architectural dimensions and the activation function to maintain unit pre-activation variance. These methods address spatial signal propagation in ANNs but do not readily extend to networks with binary activations, temporal dynamics or reset mechanisms.

For SNNs, several data-driven methods address SNN-specific dynamics but require empirical estimation of signal statistics. \cite{rossbroich_fluctuation-driven_2022} model spike generation as a discrete Poisson process and introduce target mean $\mu^*_u$ and target variance $\sigma^*_u$ for the membrane potential, a notation we also adopt. \cite{huebotter_spiking_2025} extend the analysis to various surrogate-gradient definitions. \cite{herranz-celotti_stabilizing_2024} center the membrane potential at the threshold to achieve 50\% initial spike rates, but require empirical layer input statistics. \cite{liu_training_2025} target a different data-driven setting: normalization-free SNNs with lateral inhibition, where the initialization is calibrated to measured spike rates and is tied to that architectural variant rather than to a standard LIF definition.

Among data-agnostic approaches, closed-form derivation is complicated by the interplay of spatial, temporal, and reset dynamics. \cite{friedemann_zenke_remarkable_2020} defer the question to training, arguing that surrogate-gradient learning is sufficiently robust that the uniform baseline of the Xavier initialization (originally derived for ANNs with sigmoid/tanh activations~\citep{glorot_understanding_2010}) suffices. \cite{lee_training_2016} instead couple the threshold to the weight scale, while \cite{bellec_long_2018} apply a conservative gain factor on top of the Xavier initialization. \cite{chang_ikun_2024} extend the Xavier methodology for SNNs with a surrogate-gradient correction, folding the second moment of the surrogate gradient into the weight scale to target stable backward gradient flow. None of these proposals, however, brings the LIF dynamics into the variance derivation itself.

More recent works attempt to incorporate the LIF neuron's dynamics explicitly. The derivation by \cite{micheli_deep_2024} accounts for binary activations in spatial propagation, yet neglects temporal dynamics such as recurrence and reset. \cite{perez-nieves_spiking_2023} show that the interaction of recurrence and reset leads to the temporal form of spike-rate collapse, a progressive silencing of neurons over time. Jointly addressing both mechanisms is thus qualitatively different from treating them in isolation. To mitigate this, \cite{perez-nieves_spiking_2023} and \cite{che_efficiently_2025} propose variance inflation strategies that maintain minimum activity levels. \cite{ding_accelerating_2021} instead introduce a non-zero bias to counteract decay, but do not directly stabilize spike rates. \autoref{tab:relatedwork_init} summarizes these methods along four axes: calibration from data-dependent statistics, spatial depth-wise propagation, temporal recurrence, and reset functionality; see \autoref{sec:App_A1_AltInit} for a per-method decomposition with assumptions and hyperparameters. As the table indicates, existing data-agnostic methods do not capture the coupled dynamics of recurrent SNNs with reset mechanisms across both spatial and temporal dimensions. We address this limitation by proposing and evaluating a closed-form, data-agnostic initialization that jointly accounts for spatial signal propagation, temporal stability, and reset dynamics within a unified framework.

\begin{table}[t]
\centering
\caption{\textbf{Categorization of SNN weight-initialization methods along four conceptual axes.} \textbf{Data-agnostic}: applicable without empirical calibration from data-dependent statistics. \textbf{Spatial}: accounts for binary activations across layers. \textbf{Recurrence}: accounts for membrane potential's temporal state dynamics. \textbf{Reset}: integrates discrete membrane drop upon spiking. Per-method justifications (including ${}^{*}$-flagged entries) are given in \autoref{sec:App_A1_AltInit}, with tildes ($\sim$) marking partial coverage. Methods above the rule are data-driven; below, data-agnostic, with ours last.}
\vspace{0.3em}
\label{tab:relatedwork_init}
\footnotesize
\setlength{\tabcolsep}{6pt}
\begin{tabular}{lcccc}
\toprule
\textbf{Method} & \textbf{Data-agnostic} & \textbf{Spatial} & \textbf{Recurrence} & \textbf{Reset} \\
\midrule
\cite{rossbroich_fluctuation-driven_2022}     & \textcolor{red}{\texttimes} & \textcolor{green!60!black}{\checkmark} & \textcolor{green!60!black}{\checkmark} & $\sim^{*}$ \\
\cite{herranz-celotti_stabilizing_2024}       & \textcolor{red}{\texttimes} & \textcolor{green!60!black}{\checkmark} & \textcolor{green!60!black}{\checkmark} & \textcolor{green!60!black}{\checkmark} \\
\cite{liu_training_2025}                      & \textcolor{red}{\texttimes} & \textcolor{green!60!black}{\checkmark} & \textcolor{red}{\texttimes} & \textcolor{red}{\texttimes} \\
\midrule
\cite{glorot_understanding_2010}              & \textcolor{green!60!black}{\checkmark} & \textcolor{red}{\texttimes} & \textcolor{red}{\texttimes} & \textcolor{red}{\texttimes} \\
\cite{he_delving_2015}                        & \textcolor{green!60!black}{\checkmark} & \textcolor{red}{\texttimes} & \textcolor{red}{\texttimes} & \textcolor{red}{\texttimes} \\
\cite{friedemann_zenke_remarkable_2020}       & \textcolor{green!60!black}{\checkmark} & \textcolor{green!60!black}{\checkmark} & \textcolor{red}{\texttimes} & \textcolor{red}{\texttimes} \\
\cite{lee_training_2016}                      & \textcolor{green!60!black}{\checkmark} & \textcolor{green!60!black}{\checkmark} & \textcolor{red}{\texttimes} & \textcolor{red}{\texttimes} \\
\cite{bellec_long_2018}                       & \textcolor{green!60!black}{\checkmark} & \textcolor{green!60!black}{\checkmark} & \textcolor{red}{\texttimes} & \textcolor{red}{\texttimes} \\
\cite{chang_ikun_2024}                        & \textcolor{green!60!black}{\checkmark} & \textcolor{green!60!black}{\checkmark} & \textcolor{red}{\texttimes} & \textcolor{red}{\texttimes} \\
\cite{micheli_deep_2024}                      & \textcolor{green!60!black}{\checkmark} & \textcolor{green!60!black}{\checkmark} & \textcolor{red}{\texttimes} & $\sim^{*}$ \\
\cite{perez-nieves_spiking_2023}              & \textcolor{green!60!black}{\checkmark} & \textcolor{green!60!black}{\checkmark} & \textcolor{green!60!black}{\checkmark} & \textcolor{red}{\texttimes} \\
\cite{che_efficiently_2025}                   & \textcolor{green!60!black}{\checkmark} & \textcolor{green!60!black}{\checkmark} & \textcolor{red}{\texttimes} & \textcolor{red}{\texttimes} \\
\cite{ding_accelerating_2021}                 & \textcolor{green!60!black}{\checkmark} & \textcolor{green!60!black}{\checkmark} & $\sim^{*}$ & $\sim^{*}$ \\
\textbf{Ours} (\autoref{eq:meth_IniMeth_COMPLETE})              & \textcolor{green!60!black}{\pmb{\checkmark}} & \textcolor{green!60!black}{\pmb{\checkmark}} & \textcolor{green!60!black}{\pmb{\checkmark}} & \textcolor{green!60!black}{\pmb{\checkmark}} \\
\bottomrule
\end{tabular}%

\vspace{-0.4cm}
\end{table}

\paragraph{Contributions.} (1)~\textbf{Analytical initialization.} We derive a closed-form, data-agnostic initialization for LIF neurons. It enforces a target spike rate for every neuron that is jointly stationary across time and depth and scale-invariant with respect to width. It accounts for spatial, temporal, and reset dynamics together, which prior data-agnostic approaches address only in part.\\
(2)~\textbf{Simulation verification.} We verify the theory in controlled simulations of a $30$-layer network. The initialization attains any target spike rate per neuron in every layer, a precision no tested alternative reaches. The same closed form extends to integrate-and-fire and binary neurons, hard and soft resets, heterogeneous neuronal populations, and residual, recurrent, and convolutional architectures.\\
(3)~\textbf{Empirical validation.} We test whether our approach generalizes without per-paradigm tuning or prior knowledge of a task’s ideal spike rate, by adopting the maximum-entropy firing rate of a Bernoulli neuron ($p = 50\%$) as a principled default that keeps neurons away from silence and saturation. We demonstrate its practical versatility: our approach ranks first in every paradigm across UEA multivariate time-series classification, neuromorphic classification, and continuous-control reinforcement learning, outperforming alternative methods and target rates.

\section{Methodology}
\label{ch:Methdology}

\subsection{Model definition}
\label{sec:Methodology_ModelDefinition}

We focus on the \textit{leaky-integrate-and-fire} (LIF) neuron with internal recurrence and hard reset, a widely adopted model in neuromorphic computing:
\begin{equation}
    \begin{aligned}
     U_t^l& = I^l_t +\left[\left(\beta^l U^l_{t-1} + (1-\beta^l)U^l_{\infty}\right)\left(1-S_{t-1}^l\right)+U_{\text{reset}}^l S_{t-1}^l\right] \\
    U_t^l& = I^l_t + \tilde{U}^l_{t-1}, \quad S^l_t = H(U^l_t;\theta^l), \quad I^l_t = \mathbf{W}_{X}^l X_t^l + \mathbf{b}_{X}^l
    \end{aligned}
    \label{eq:meth_model_lifneuron}
\end{equation}
Here, $U^l_t$ denotes the membrane potential of layer $l$ at time $t$ and $\beta^l$ its leak factor. The resting potential $U^l_{\infty}$ is zero unless otherwise defined, and $U^l_{\text{reset}}$ denotes the reset potential. The upstream weights $\mathbf{W}^l_X$ and bias $\mathbf{b}_X^l$ map the layer input $X^l_t$ to the weighted input current $I^l_t$. The \textit{membrane recurrence} $\tilde{U}^l_{t-1}$ contracts the bracketed expression. Backpropagation in SNNs replaces the gradient of the non-differentiable Heaviside step $H$ by that of a smooth surrogate $\hat{H}$~\citep{emre_neftci_surrogate_2019, zenke_superspike_2018}, for which we adopt the \textit{fastsigmoid-$k_{25}$} surrogate with slope $k = 25$:
\begin{equation}
    s = H(u;\theta) \quad \& \quad
    \frac{\partial \hat{H}(u;\theta)}{\partial u} =
    \mathrm{SG}(u;\theta, k) =
    \frac{1}{(1 + k |u - \theta|)^2}\bigg|_{k=25}
    \label{eq:meth_heavisideStep}
\end{equation}

\subsection{Initialization objectives}
\label{sec:Methodology_Preliminaries}

We specify three interrelated objectives at the neuron level and show that they propagate upward through the system hierarchy to the layer and network levels (\autoref{sec:Results_SignalPropagation}).\\
(A)~\textbf{Signal stability} requires a membrane-potential distribution stationary across time and depth, which deep SNNs lack by default. This enforces distributional stationarity, but not the moments.\\
(B)~\textbf{Neuron utilization} targets the maximum-entropy Bernoulli rate $p_m = 50\%$ of each neuron $m$ to prevent dead ($p_m \approx 0\%$) and saturated ($p_m \approx 100\%$) neurons. For a symmetric density, this places the membrane-potential mean $\mu_u$ at the firing threshold $\theta$.\\
(C)~\textbf{Gradient flow} maximizes the expected surrogate gradient $\mathbb{E}[\mathrm{SG}(u;\theta)]$ as its proxy, which scales the gradients backpropagated through the spiking nonlinearity. Mirroring the unit pre-activation variance of ANN initializations, we target $\sigma^2_u = 1$. For a Gaussian membrane potential with this variance, the expectation is maximized at $\mu_u = \theta$, so (B) and (C) are met simultaneously. Formally:
\begin{equation}
    \begin{aligned}
        (A)&: U^l_{t-1} \overset{d}{=} U^l_t, \quad U^{l-1}_t \overset{d}{=} U^l_t\\
        (B)&: \mu^*_u = \theta, \quad H(u_m;\theta) = s_m \overset{\text{i.i.d.}}{\sim} \mathrm{Ber}(p_m = 50\%) \;\Rightarrow\; \lVert S \rVert_1 \sim \mathrm{Bin}(D_{\text{out}}, 50\%)\\
        (C)&: \sigma^{*2}_u = 1 \;\Rightarrow\; \operatorname{argmax}_{\mu_u} \mathbb{E}_{u \sim \mathcal{N}(\mu_u, \sigma^{*2}_u)}[\mathrm{SG}(u;\theta)] = \theta
    \end{aligned}
    \label{eq:meth_IniObjec}
\end{equation}
where the stars mark $\mu^*_u$ and $\sigma^{*2}_u$ as the \textit{target} moments. The implication in (B) assumes that the $D_{\text{out}}$ neurons of a layer are i.i.d.\ with a shared target rate $p_m$. Then $s_m \sim \mathrm{Ber}(p_m)$ gives the binary spike vector $S \sim \mathrm{Ber}(p_m)^{\otimes D_{\text{out}}}$, whose $L_1$ norm or spike count $\lVert S \rVert_1 = \sum_m s_m$ is Binomial.

\subsection{Initialization methodology}
\label{sec:Methodology_InitializationMethodology}

We realize objectives (A)--(C) as a \textit{self-consistent fixed-point closure}. We seek the weight distribution under which the target $U^l_t \sim \mathcal{N}(\theta^l, 1)$ of objectives (B)--(C) is a fixed point of the LIF dynamics in \autoref{eq:meth_model_lifneuron}. Such a fixed point realizes objective (A) by preventing spike-rate collapse along the temporal axis ($U^l_{t-1} \overset{d}{=} U^l_t$) and the spatial axis ($U^{l-1} \overset{d}{=} U^l$ with $p^{l-1} = p^l$). We denote this map $\Psi: (\mu_{U^l}, \sigma_{U^l}^2, p^{l-1}) \mapsto (\mu_{\mathbf{W}_X}, \sigma_{\mathbf{W}_X}^2)$. Its closed form rests on the assumptions under which $\Psi$ is well-defined, the truncated-Gaussian moments of the membrane recurrence and the resulting weight statistics. Full derivations are in \autoref{sec:App_Methodology}.

\paragraph{Distributional assumptions.} For an intermediate layer $l$ with binary input $X^l_t = S^{l-1}_t$, the map $\Psi$ rests on six assumptions. (A1) $U^l_t$ is approximately Gaussian. (A2) Its distribution is stationary in $t$. (A3) $\mathrm{Cov}(I^l_t, U^l_{t-1}) \approx 0$ at initialization. (A4) The entries of $I^l_t$ are approximately uncorrelated across output neurons. (A5) The entries of $S^{l-1}_t$ are approximately i.i.d.\ $\mathrm{Ber}(p^{l-1})$ and independent over time. (A6) The hyperparameters $\{\theta^l, \beta^l, U^l_{\text{reset}}\}$ are known and deterministic at initialization. The central limit theorem (CLT) supports A1--A2 in two steps. Given a Gaussian $\mathbf{W}_X$ and an i.i.d.\ Bernoulli $X^l_t$, a finite-dimensional CLT makes $I^l_t = \mathbf{W}_X X^l_t$ approximately Gaussian. The recursive accumulation of these Gaussian innovations under the LIF dynamics then \textit{Gaussianizes} $U^l_t$ across time (caveats and empirical validation in \autoref{subsec:App_B_methodology_GaussianDistributionNote}). A5 is stricter than assuming a multivariate Bernoulli input, which permits unequal rates and correlations across neurons. Under A1--A2 the temporal independence of A3 and the cross-neuron independence of A4 sustain A5. Orthogonal weight initialization further reinforces A4, as mutually orthogonal rows keep the input currents of distinct neurons nearly uncorrelated. The assumptions thus reduce to a Gaussian weight matrix and an i.i.d.\ Bernoulli input with a Binomial spike count, which together determine the input~current:
\begin{equation}
    \begin{aligned}
    \mathbf{W}^l_{X} &\in \mathbb{R}^{(D_{\text{out}},D_{\text{in}})} &&\sim \mathcal{N}\!\left(\mu_{\mathbf{W}_{X}},\; \mathbf{I}_{(D_{\text{out}} \times D_{\text{in}})} \cdot \sigma_{\mathbf{W}_{X}}\right)\\
    X^l_t = S^{l-1}_t &\in \mathbb{B}^{(D_{\text{in}},1)} &&\sim \mathrm{Ber}(p^{l-1}=50\%)^{\otimes D_{\text{in}}} \;\Rightarrow\; \lVert X^l_t \rVert_1 \sim \mathrm{Bin}(D_{\text{in}}, p^{l-1})\\
    I^l_t = \mathbf{W}^l_{X} X^l_t &\in \mathbb{R}^{(D_{\text{out}},1)} &&\sim \mathcal{N}\!\left(D_{\text{in}}\, p^{l-1}\, \mu_{\mathbf{W}_X},\; \sqrt{D_{\text{in}}\, p^{l-1}(1-p^{l-1})\big(\sigma^2_{\mathbf{W}_X} + \mu^2_{\mathbf{W}_X}\big)}\right)
    \end{aligned}
    \label{eq:meth_IniDIStributionAssumptions}
\end{equation}
Here, $\mathbb{B}$ denotes the binary space and $p^{l-1}$ the spike rate of the preceding layer. The weight mean and standard deviation are $\mu_{\mathbf{W}_X}$ and $\sigma_{\mathbf{W}_X}$, $\mathbf{I}$ is the identity matrix and the bias is the zero vector $\mathbf{b}_{X}^l = \mathbf{0} \in \mathbb{R}^{D_{\text{out}}}$. The third line is the CLT result $I^l_t \sim \mathcal{N}(\mu_{I^l}, \sigma_{I^l})$. It recovers \cite{micheli_deep_2024}\footnote{Evaluated throughout in its per-neuron form (\autoref{sec:App_A1_AltInit}).\label{fn:res_MicheliCorrected}} as the special case $\mu_{I^l}=0$ and $\sigma_{I^l}=1$. The weights realize their moments through an orthogonal base $\mathbf{W}^l_{X,\perp}$, which we scale to $\sigma_{\mathbf{W}_X}$ and shift by $\mu_{\mathbf{W}_X}$. For $D_{\text{out}} > D_{\text{in}}$ this base is rank-deficient and its rows have squared norm $D_{\text{in}}/D_{\text{out}}$ on average, which the aspect-ratio correction $\sqrt{D_{\text{out}}/D_{\text{in}}}$ offsets. Standardizing each row instead offsets this deficit exactly (\autoref{subsec:App_B_Methodology_Overview}). In closing, we emphasize that given $p^{l-1}$ and the hyperparameters of A6, the weight moments alone determine $\mu_{I^l}$ and $\sigma_{I^l}$.

\paragraph{Closure map.} The map $\Psi$ propagates the input current through the LIF dynamics to the stationary membrane potential. The LIF update is a regime-switching nonlinearity, so its exact stationary moments are not available in closed form. Under (A1)--(A6) they nonetheless admit an accurate closed-form approximation, as the per-neuron simulations of \autoref{sec:Results_SignalPropagation} confirm. Four analytical steps construct this approximation (\autoref{subsec:App_B_FixedPoint_Machinery}). First, the membrane recurrence $\tilde{U}^l_{t-1}$ decomposes into two mutually exclusive spike-induced clauses. Second, each clause is a \textit{masked} rather than a truncated random variable. The law of total variance relates its moments to those of the corresponding truncated variable. Third, under (A1) these are truncated-Gaussian moments with a closed form in the inverse Mills ratio $r = \phi(\alpha)/\Phi(\alpha)$ of the standard-normal PDF $\phi$ and CDF $\Phi$ at $\alpha = (\theta^l - \mu_{U^l})/\sigma_{U^l}$. Fourth, the deterministic reset (A6) reduces the reset clause to a scaled Bernoulli variable. Collectively, these definitions render the moments of the mutually exclusive spike clauses explicit and yield the moments of the overall dynamics algebraically.

For any admissible target $(\mu_{U^l}, \sigma_{U^l}^2)$ and hyperparameters $\{\theta^l, \beta^l, U^l_{\text{reset}}\}$, the inner step $f^*: (\mu_{U^l}, \sigma_{U^l}^2) \mapsto (\mu_{\tilde{U}^l_{t-1}}, \sigma^2_{\tilde{U}^l_{t-1}})$ derived in \autoref{subsec:App_B_Methodology_Synthesis} returns
\begin{equation}
    \begin{aligned}
        \mu_{\tilde{U}^l_{t-1}} &= \beta^l(1-p^l)(\mu_{U^l} - r\sigma_{U^l}) + p^l\, U^l_{\text{reset}}\\
        \sigma^2_{\tilde{U}^l_{t-1}} &= (\beta^l)^2\!\left((1-p^l)\sigma_{U^l}^2(1-\alpha r - r^2) + (1-p^l)p^l(\mu_{U^l} - r\sigma_{U^l})^2\right)\\
        & \quad + (U^l_{\text{reset}})^2\, p^l(1-p^l) - 2\beta^l\, U^l_{\text{reset}}\, p^l(1-p^l)(\mu_{U^l} - r\sigma_{U^l}).
    \end{aligned}
    \label{eq:meth_IniMeth_step4_WmomentsMGFandUreset}
\end{equation}
Since $U^l_t = I^l_t + \tilde{U}^l_{t-1}$ with uncorrelated terms under (A3), the input current must supply
\begin{equation}
    \mu_{I^l} = \mu_{U^l} - \mu_{\tilde{U}^l_{t-1}}, \qquad
    \sigma^2_{I^l} = \sigma^2_{U^l} - \sigma^2_{\tilde{U}^l_{t-1}}.
    \label{eq:meth_IniMeth_RequiredCurrent}
\end{equation}
Equations~\ref{eq:meth_IniMeth_step4_WmomentsMGFandUreset} and~\ref{eq:meth_IniMeth_RequiredCurrent} thus invert this propagation for any admissible target and hyperparameters.

\paragraph{Complete initialization scheme.} Equating the input-current moments of \autoref{eq:meth_IniDIStributionAssumptions} with the required moments of \autoref{eq:meth_IniMeth_RequiredCurrent} determines the free weight moments and completes $\Psi$. We evaluate $\Psi$ at the targets $\mu_{U^l} = \theta^l$ and $\sigma^2_{U^l} = 1$ of objectives (B)--(C). This gives $\alpha = 0$ and $r|_{\alpha=0} = 2/\sqrt{2\pi}$ in \autoref{eq:meth_IniMeth_step4_WmomentsMGFandUreset}. Solving for the weight moments yields the closed form
\begin{equation}
    \mu_{\mathbf{W}_X} = \frac{\theta^l - \mu_{\tilde{U}^l_{t-1}}}{p^{l-1}\, D_{\text{in}}}, \qquad
    \sigma^2_{\mathbf{W}_X} = \frac{1-\sigma^2_{\tilde{U}^l_{t-1}}}{D_{\text{in}}\, p^{l-1}(1-p^{l-1})} - \mu^2_{\mathbf{W}_X}.
    \label{eq:meth_IniMeth_Wmoments}
\end{equation}
The non-zero $\mu_{\mathbf{W}_X}$ realizes the bias correction. It offsets the temporal decay and the reset-induced drop captured by $\mu_{\tilde{U}^l_{t-1}}$ to keep $\mathbb{E}[U^l_t]$ at $\theta^l$. The orthogonal construction assembles the weights:
\begin{equation}
    \mathbf{W}^{l}_{X} = \left(\mathbf{W}^{l}_{X,\perp} \cdot \sqrt{D_{\text{in}}}\right) \cdot \left(\mathbf{1}_{D_{\text{out}} > D_{\text{in}}} \sqrt{D_{\text{out}}/D_{\text{in}}} + \mathbf{1}_{D_{\text{out}} \leq D_{\text{in}}}\right) \cdot \sigma_{\mathbf{W}_{X}} + \mu_{\mathbf{W}_{X}}, \quad \mathbf{b}_{X}^l = \mathbf{0}
    \label{eq:meth_IniMeth_COMPLETE}
\end{equation}
The fixed-point closure is now explicit. \autoref{eq:meth_IniMeth_step4_WmomentsMGFandUreset} evaluates the recurrence moments under the target distribution of $U^l_{t-1}$. \autoref{eq:meth_IniMeth_COMPLETE} constructs $\mathbf{W}^l_X$ such that $U^l_t$ inherits this distribution. This realizes the stationarity $U^l_{t-1} \overset{d}{=} U^l_t$ of (A2) and closes the temporal half. Each layer then fires at the target rate $p^l = p^{l-1}$. Under (A3)--(A4) its spikes are i.i.d.\ Bernoulli with a Binomial spike count, the input that (A5) assumes for the next layer. This realizes $U^{l-1} \overset{d}{=} U^l$ and closes the spatial half. The consistency proposition in \autoref{subsec:App_B_FixedPoint_Proposition} supports that this closure is well-posed under (A1)--(A6). We call this scheme Closed-Form Stable (CFS). It is data-agnostic and requires only the architecture $(D_{\text{in}}, D_{\text{out}})$, the neuron hyperparameters $\{\theta^l, \beta^l, U^l_{\text{reset}}\}$ and the target spike rate $p^l$. Besides the default $p^l=50\%$ of objective~(B), any rate $p^l \in (0,1)$ follows from the analogous general-rate form in \autoref{sec:App_B_Ext_TargetRate}.

\section{Experiments}
\label{ch:Results}

\subsection{Signal propagation analysis in simulation}
\label{sec:Results_SignalPropagation}

\paragraph{Experimental setup.} We verify the closed form of \autoref{sec:Methodology_InitializationMethodology} under controlled input statistics, first across depth against the data-agnostic and data-driven baselines of \autoref{ch:RelatedWork} (details in \autoref{sec:App_A1_AltInit}) and then across neuron models, populations and architectures. The base network stacks $30$ layers of $100$ LIF neurons with $\theta = 1$ and $\beta = 0.9$, each initialized for a target rate $p = 15$--$85\%$ ($p = 50\%$ under Objective B, \autoref{eq:meth_IniObjec}). A binary encoder feeds it i.i.d.\ Bernoulli($p$) spikes, so the first layer receives exactly the input of assumption (A5) (full setup in \autoref{subsec:App_Results_Simulation}):
\begin{equation}
    X^{1}_t = S^{\mathrm{enc}}_t \in \mathbb{B}^{(D^{\mathrm{enc}}_{\text{in}},1)} \sim \mathrm{Ber}(p)^{\otimes D^{\mathrm{enc}}_{\text{in}}} \;\Rightarrow\; \lVert X^{1}_t \rVert_1 \sim \mathrm{Bin}(D^{\mathrm{enc}}_{\text{in}}, p).
\end{equation}
Metrics are computed per neuron $m$ over its $|\mathcal{B}||\mathcal{T}|$ observations, samples $b \in \mathcal{B}$ and time steps $t \in \mathcal{T}$ after a warm-up, and then averaged over the $M = D_{\text{out}}$ neurons of layer $l$:
\begin{equation}
    \bar{p}^{l} = \tfrac{1}{M|\mathcal{B}||\mathcal{T}|}\textstyle\sum_{m,b,t} S^{l}_{t,b,m}, \qquad \bar{\sigma}^{2}_{U^{l}} = \tfrac{1}{M}\textstyle\sum_{m}\tfrac{1}{|\mathcal{B}||\mathcal{T}|}\sum_{b,t}\big(U^{l}_{t,b,m}-\hat{\mu}_{U^{l}_{m}}\big)^{2},
    \label{eq:meth_EmpStatMethdology}
\end{equation}
with $\hat{\mu}_{U^{l}_{m}}$ the mean potential of neuron $m$. Pooling all observations around the layer mean $\hat{\mu}_{U^{l}}$ adds the spread of the neurons' means, so that $\tfrac{1}{M|\mathcal{B}||\mathcal{T}|}\sum_{m,b,t}(U^{l}_{t,b,m}-\hat{\mu}_{U^{l}})^{2} \geq \bar{\sigma}^{2}_{U^{l}}$. Hence, we separate this spread from neuron-level precision to verify the latter in isolation.

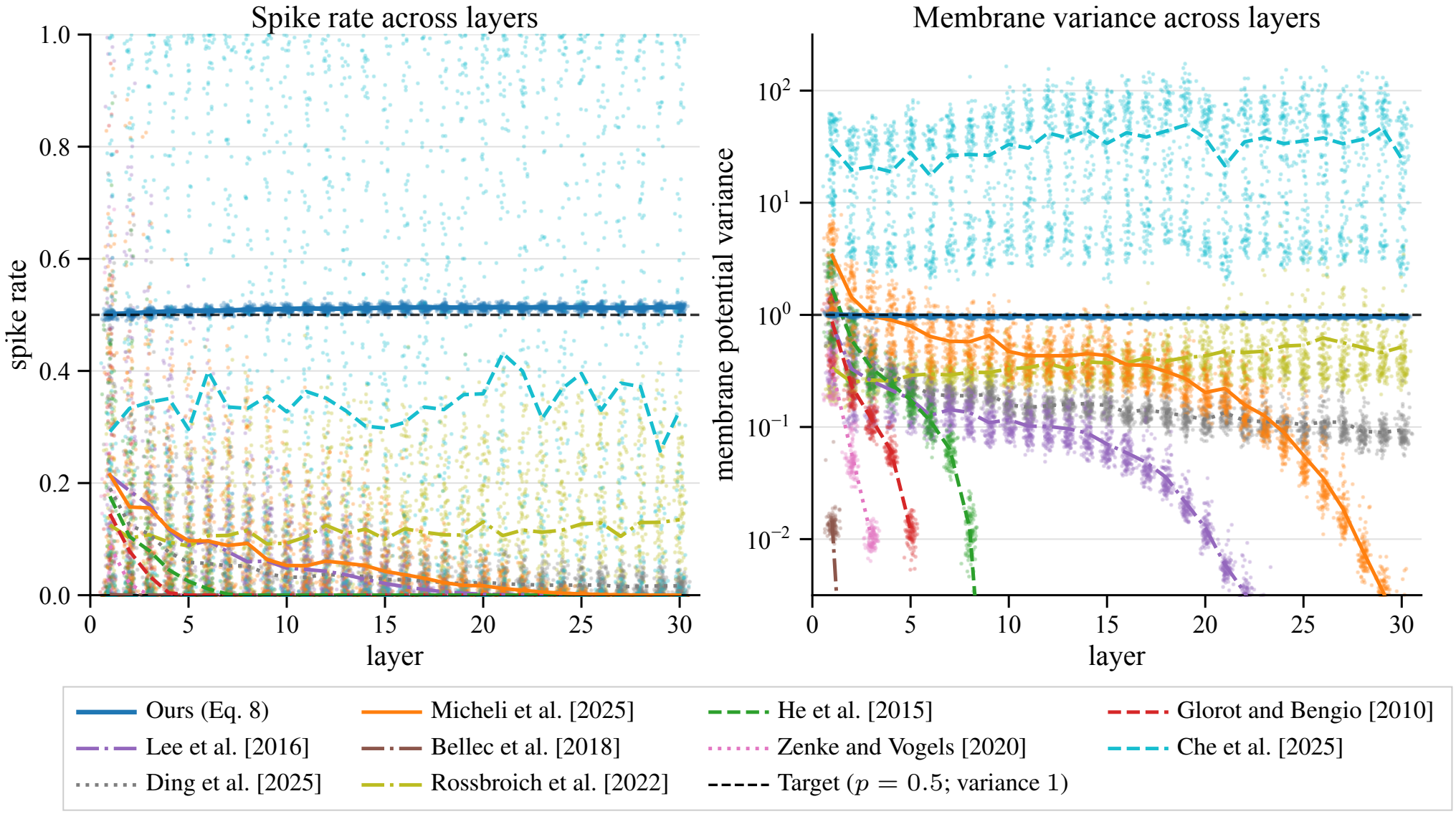
\begin{figure}[!p]
    \centering
    \includegraphics[width=0.94\linewidth]{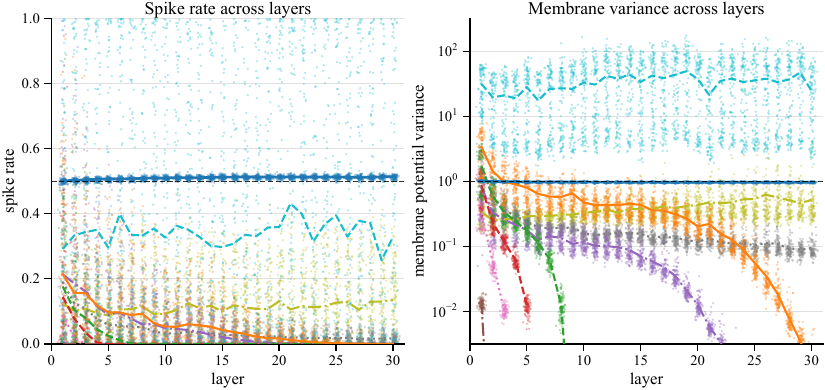}\\[2pt]
    \resizebox{\linewidth}{!}{{

\definecolor{cOurs}{HTML}{1F77B4}       %
\definecolor{cMicheli}{HTML}{FF7F0E}    %
\definecolor{cHe}{HTML}{2CA02C}         %
\definecolor{cGlorot}{HTML}{D62728}     %
\definecolor{cLee}{HTML}{9467BD}        %
\definecolor{cBellec}{HTML}{8C564B}     %
\definecolor{cZenke}{HTML}{E377C2}      %
\definecolor{cChe}{HTML}{17BECF}        %
\definecolor{cDing}{HTML}{7F7F7F}       %
\definecolor{cRoss}{HTML}{BCBD22}       %
\definecolor{cTarget}{HTML}{000000}     %

\begin{tikzpicture}
    \begin{axis}[
        hide axis,
        scale only axis, width=1pt, height=1pt,
        xmin=0, xmax=1, ymin=0, ymax=1,
        legend style={
            draw=black!20,                 %
            at={(0.5,0.5)}, anchor=center, %
            legend columns=4,              %
            legend cell align=left,
            row sep=0pt,
            /tikz/every even column/.append style={column sep=0.3cm},
            font=\scriptsize
        }
    ]

    \addplot [color=cOurs, line width=1.3pt] coordinates {(0,0)};
    \addlegendentry{Ours (Eq.~\ref{eq:meth_IniMeth_COMPLETE})}

    \addplot [color=cMicheli, line width=1pt] coordinates {(0,0)};
    \addlegendentry{\cite{micheli_deep_2024}}

    \addplot [color=cHe, line width=1pt, dash pattern=on 3.7pt off 1.6pt] coordinates {(0,0)};
    \addlegendentry{\cite{he_delving_2015}}

    \addplot [color=cGlorot, line width=1pt, dash pattern=on 3.7pt off 1.6pt] coordinates {(0,0)};
    \addlegendentry{\cite{glorot_understanding_2010}}

    \addplot [color=cLee, line width=1pt, dash pattern=on 6.4pt off 1.6pt on 1pt off 1.6pt] coordinates {(0,0)};
    \addlegendentry{\cite{lee_training_2016}}

    \addplot [color=cBellec, line width=1pt, dash pattern=on 6.4pt off 1.6pt on 1pt off 1.6pt] coordinates {(0,0)};
    \addlegendentry{\cite{bellec_long_2018}}

    \addplot [color=cZenke, line width=1pt, dash pattern=on 1pt off 1.65pt] coordinates {(0,0)};
    \addlegendentry{\cite{friedemann_zenke_remarkable_2020}}

    \addplot [color=cChe, line width=1pt, dash pattern=on 3.7pt off 1.6pt] coordinates {(0,0)};
    \addlegendentry{\cite{che_efficiently_2025}}

    \addplot [color=cDing, line width=1pt, dash pattern=on 1pt off 1.65pt] coordinates {(0,0)};
    \addlegendentry{\cite{ding_accelerating_2021}}

    \addplot [color=cRoss, line width=1pt, dash pattern=on 6.4pt off 1.6pt on 1pt off 1.6pt] coordinates {(0,0)};
    \addlegendentry{\cite{rossbroich_fluctuation-driven_2022}}

    \addplot [color=cTarget, line width=0.7pt, dash pattern=on 2.59pt off 1.12pt] coordinates {(0,0)};
    \addlegendentry{Target ($p = 0.5$; variance $1$)}

    \end{axis}
\end{tikzpicture}

}}
    \caption{\textbf{Signal propagation across deep networks.} Spike rate (left) and membrane variance (right, log axis clipped to $[10^{-2.5}, 10^{2.5}]$) across $30$ layers, one seed: dots are neurons, colored lines layer means, black dashed lines the targets ($50\%$, unit variance); lines end where layers fall silent or reach the lower bound. Only our method (blue) holds both targets for every neuron across depth.}
    \label{fig:res_NeuronLevel_SpikeRate&UVarATt1}
\end{figure}

\begin{table}[!p]
    \centering
    \caption{\textbf{Target statistics across depth, initialization methods and scope.} Mean over $10$ seeds at initialization. Each cell gives the spike rate $\bar{p}^{l}$ in \% (target $p$) and, in parentheses, the membrane-potential variance $\bar{\sigma}^{2}_{U^{l}}$ (target $1$), each as mean $\pm$ standard deviation across the neurons of layer~$l$. \textbf{(a)}~Initialization methods on the base network at layers $1$, $5$ and $30$. Bold marks the least deviation from target per column and layer. Five methods are not shown individually, as they fall silent by layer~$30$ at every $p$ (at most $0.1\%$). Their block gives the highest rate. All methods, layers and rates: \autoref{subsubsec:App_C2_SimReferenceRates}. \textbf{(b)}~Our initialization at the deepest layer, with one aspect of the base case generalized at a time. Each block header names the appendix sections with the derivation and extended results.}
    \label{tab:res_SimAlternatives}\label{tab:res_SimScope}
    \footnotesize
    \setlength{\tabcolsep}{1.5pt}
    \medmuskip=0mu
    \renewcommand{\arraystretch}{0.87}
    \begin{adjustbox}{max width=\linewidth}
    \begin{tabular}{@{}lccccc@{}}
    \toprule
     & $p = 15\%$ & $p = 35\%$ & $p = 50\%$ & $p = 65\%$ & $p = 85\%$ \\
    \midrule
    \multicolumn{6}{@{}l}{\textbf{(a)} Initialization methods across depth, base case (feed-forward network of hard-reset LIF neurons)} \\
    \addlinespace[2pt]
    \multicolumn{6}{@{}l}{\textit{\cite{micheli_deep_2024}}} \\
    Layer $1$ & $12.7 \pm 12.7$ ($3.07 \pm 1.43$) & $17.9 \pm 20.5$ ($3.13 \pm 1.73$) & $22.0 \pm 26.0$ ($3.15 \pm 1.86$) & $26.7 \pm 31.6$ ($3.19 \pm 1.99$) & $35.1 \pm 39.9$ ($3.32 \pm 2.29$) \\
    Layer $5$ & $16.5 \pm 20.3$ ($3.18 \pm 2.15$) & $11.1 \pm 14.6$ ($\mathbf{1.00} \pm 0.52$) & $11.1 \pm 14.8$ ($0.82 \pm 0.39$) & $13.4 \pm 17.8$ ($0.96 \pm 0.47$) & $21.9 \pm 28.0$ ($2.17 \pm 1.34$) \\
    Layer $30$ & $20.4 \pm 24.4$ ($2.72 \pm 1.82$) & $2.5 \pm 2.9$ ($0.33 \pm 0.21$) & $0.3 \pm 0.4$ ($0.06 \pm 0.03$) & $3.0 \pm 3.5$ ($0.37 \pm 0.22$) & $20.4 \pm 24.4$ ($2.72 \pm 1.80$) \\
    \addlinespace[2pt]
    \multicolumn{6}{@{}l}{\textit{\cite{che_efficiently_2025}}} \\
    Layer $1$ & $18.4 \pm 17.8$ ($15.5 \pm 7.1$) & $25.1 \pm 27.3$ ($28.3 \pm 15.5$) & $28.9 \pm 32.1$ ($31.6 \pm 18.4$) & $32.5 \pm 36.3$ ($29.1 \pm 17.8$) & $37.5 \pm 41.7$ ($17.2 \pm 11.4$) \\
    Layer $5$ & $31.9 \pm 35.7$ ($32.3 \pm 25.9$) & $33.1 \pm 37.3$ ($26.1 \pm 21.2$) & $33.7 \pm 38.0$ ($22.9 \pm 18.7$) & $34.3 \pm 38.5$ ($20.0 \pm 16.3$) & $35.2 \pm 39.3$ ($16.0 \pm 13.0$) \\
    Layer $30$ & $35.0 \pm 38.0$ ($25.7 \pm 22.9$) & $\mathbf{35.0} \pm 38.0$ ($25.6 \pm 22.9$) & $35.0 \pm 38.0$ ($25.7 \pm 23.0$) & $35.0 \pm 38.0$ ($25.8 \pm 23.0$) & $35.0 \pm 38.0$ ($25.9 \pm 23.3$) \\
    \addlinespace[2pt]
    \multicolumn{6}{@{}l}{\textit{\cite{ding_accelerating_2021}}} \\
    Layer $1$ & $9.0 \pm 8.8$ ($0.79 \pm 0.34$) & $15.5 \pm 17.5$ ($1.41 \pm 0.77$) & $19.6 \pm 23.1$ ($1.57 \pm 0.91$) & $23.6 \pm 28.3$ ($1.45 \pm 0.88$) & $29.0 \pm 35.1$ ($0.87 \pm 0.55$) \\
    Layer $5$ & $4.8 \pm 5.6$ ($0.22 \pm 0.05$) & $6.2 \pm 7.6$ ($0.24 \pm 0.06$) & $6.8 \pm 8.6$ ($0.25 \pm 0.06$) & $7.4 \pm 9.4$ ($0.25 \pm 0.06$) & $8.1 \pm 10.5$ ($0.25 \pm 0.05$) \\
    Layer $30$ & $1.9 \pm 1.7$ ($0.11 \pm 0.04$) & $1.9 \pm 1.7$ ($0.11 \pm 0.03$) & $2.0 \pm 1.8$ ($0.12 \pm 0.04$) & $2.0 \pm 1.8$ ($0.12 \pm 0.04$) & $2.0 \pm 1.8$ ($0.12 \pm 0.04$) \\
    \addlinespace[2pt]
    \multicolumn{6}{@{}l}{\textit{\cite{rossbroich_fluctuation-driven_2022}}} \\
    Layer $1$ & $5.4 \pm 6.3$ ($0.57 \pm 0.22$) & $10.0 \pm 11.4$ ($0.41 \pm 0.18$) & $12.9 \pm 14.4$ ($0.32 \pm 0.14$) & $15.8 \pm 17.2$ ($0.24 \pm 0.09$) & $20.2 \pm 20.8$ ($0.13 \pm 0.02$) \\
    Layer $5$ & $4.1 \pm 5.3$ ($0.48 \pm 0.20$) & $7.6 \pm 8.6$ ($0.32 \pm 0.08$) & $9.8 \pm 10.3$ ($0.28 \pm 0.05$) & $12.0 \pm 11.7$ ($0.25 \pm 0.05$) & $16.0 \pm 13.6$ ($0.24 \pm 0.05$) \\
    Layer $30$ & $3.6 \pm 4.0$ ($0.80 \pm 0.77$) & $9.6 \pm 9.3$ ($0.68 \pm 0.75$) & $13.3 \pm 11.7$ ($0.61 \pm 0.65$) & $16.6 \pm 13.1$ ($0.55 \pm 0.52$) & $21.3 \pm 14.1$ ($0.53 \pm 0.39$) \\
    \addlinespace[2pt]
    \multicolumn{6}{@{}l}{\textit{\cite{he_delving_2015}, \cite{glorot_understanding_2010}, \cite{friedemann_zenke_remarkable_2020}, \cite{bellec_long_2018}, \cite{lee_training_2016}}} \\
    Layer $1$ & $\leq 9.4$ & $\leq 16.5$ & $\leq 20.7$ & $\leq 24.6$ & $\leq 29.8$ \\
    Layer $5$ & $\leq 6.2$ & $\leq 9.2$ & $\leq 10.5$ & $\leq 11.4$ & $\leq 12.5$ \\
    Layer $30$ & $\leq 0.0$ & $\leq 0.0$ & $\leq 0.0$ & $\leq 0.0$ & $\leq 0.1$ \\
    \addlinespace[2pt]
    \multicolumn{6}{@{}l}{\textit{Ours}} \\
    Layer $1$ & $\mathbf{15.3} \pm 0.4$ ($\mathbf{1.06} \pm 0.03$) & $\mathbf{35.4} \pm 0.5$ ($\mathbf{1.02} \pm 0.02$) & $\mathbf{50.2} \pm 0.5$ ($\mathbf{1.01} \pm 0.02$) & $\mathbf{65.1} \pm 0.4$ ($\mathbf{1.00} \pm 0.02$) & $\mathbf{85.1} \pm 0.3$ ($\mathbf{1.00} \pm 0.01$) \\
    Layer $5$ & $\mathbf{15.2} \pm 0.4$ ($\mathbf{0.96} \pm 0.03$) & $\mathbf{36.1} \pm 0.5$ ($0.99 \pm 0.02$) & $\mathbf{50.7} \pm 0.5$ ($\mathbf{0.98} \pm 0.02$) & $\mathbf{65.3} \pm 0.5$ ($\mathbf{0.99} \pm 0.02$) & $\mathbf{85.9} \pm 0.4$ ($\mathbf{0.94} \pm 0.02$) \\
    Layer $30$ & $\mathbf{14.4} \pm 0.4$ ($\mathbf{0.91} \pm 0.03$) & $36.6 \pm 0.5$ ($\mathbf{0.98} \pm 0.02$) & $\mathbf{51.3} \pm 0.5$ ($\mathbf{0.97} \pm 0.02$) & $\mathbf{66.4} \pm 0.4$ ($\mathbf{0.98} \pm 0.02$) & $\mathbf{83.8} \pm 0.4$ ($\mathbf{1.03} \pm 0.02$) \\
    \midrule
    \multicolumn{6}{@{}l}{\textbf{(b)} Our initialization beyond the base case, deepest layer} \\
    \multicolumn{6}{@{}l}{\textit{Neuron model} --- derived in \autoref{sec:App_B_Ext_LIFModels} and \autoref{sec:App_B_Ext_SoftReset}; extended results in \autoref{subsubsec:App_C2_SimExtLIFModels}} \\
    Integrate-and-fire, $\beta = 1$ & $19.7 \pm 0.4$ ($0.98 \pm 0.03$) & $37.9 \pm 0.5$ ($0.99 \pm 0.03$) & $51.8 \pm 0.5$ ($0.96 \pm 0.02$) & $66.1 \pm 0.4$ ($0.98 \pm 0.02$) & $82.3 \pm 0.4$ ($1.12 \pm 0.03$) \\
    Binary unit, $\beta = 0$ & $10.8 \pm 0.4$ ($0.72 \pm 0.02$) & $33.6 \pm 0.5$ ($0.97 \pm 0.02$) & $49.9 \pm 0.5$ ($1.00 \pm 0.02$) & $75.7 \pm 0.4$ ($0.82 \pm 0.01$) & $91.3 \pm 0.3$ ($0.59 \pm 0.02$) \\
    Soft reset, $\beta = 0.9$ & $11.9 \pm 0.3$ ($0.77 \pm 0.02$) & $34.3 \pm 0.4$ ($0.93 \pm 0.02$) & $49.9 \pm 0.4$ ($0.96 \pm 0.02$) & $65.7 \pm 0.4$ ($0.94 \pm 0.02$) & $95.8 \pm 0.2$ ($0.39 \pm 0.01$) \\
    \addlinespace[2pt]
    \multicolumn{6}{@{}l}{\textit{Population} --- derived in \autoref{sec:App_B_Ext_Heterogeneous}; extended results in \autoref{subsubsec:App_C2_SimExtHeterogeneous}} \\
    Heterogeneous $\theta$, $\beta$ &$11.6 \pm 0.7$ ($0.79 \pm 0.05$) & $34.9 \pm 0.6$ ($0.99 \pm 0.03$) & $50.4 \pm 0.6$ ($0.99 \pm 0.02$) & $68.9 \pm 0.6$ ($0.94 \pm 0.03$) & $88.3 \pm 0.8$ ($0.77 \pm 0.04$) \\
    \addlinespace[2pt]
    \multicolumn{6}{@{}l}{\textit{Architecture} --- derived in \autoref{sec:App_B_Ext_ResidualRecurrent} and \autoref{sec:App_B_Ext_Convolution}; extended results in \autoref{subsubsec:App_C2_SimExtResidualRecurrent} and \autoref{subsubsec:App_C2_SimExtConvolutional}} \\
    Residual connection & $14.5 \pm 0.4$ ($0.92 \pm 0.06$) & $36.7 \pm 0.7$ ($0.98 \pm 0.06$) & $51.4 \pm 0.9$ ($0.97 \pm 0.05$) & $66.4 \pm 0.9$ ($0.98 \pm 0.05$) & $83.9 \pm 0.6$ ($1.02 \pm 0.05$) \\
    Recurrent connection & $15.2 \pm 0.4$ ($0.95 \pm 0.05$) & $36.7 \pm 0.5$ ($0.98 \pm 0.04$) & $51.3 \pm 0.5$ ($0.97 \pm 0.02$) & $65.9 \pm 0.5$ ($0.98 \pm 0.02$) & $87.7 \pm 0.3$ ($0.80 \pm 0.02$) \\
    CNN & $15.2 \pm 0.4$ ($0.99 \pm 0.04$) & $35.4 \pm 0.5$ ($1.00 \pm 0.04$) & $50.2 \pm 0.7$ ($0.98 \pm 0.03$) & $65.0 \pm 0.7$ ($0.99 \pm 0.03$) & $85.0 \pm 0.5$ ($1.00 \pm 0.02$) \\
    \bottomrule
\end{tabular}%

    \end{adjustbox}
\end{table}

\paragraph{Layer-level and neuron-level statistics.} \autoref{fig:res_NeuronLevel_SpikeRate&UVarATt1} traces one seed through all $30$ layers at $p = 50\%$, and \autoref{tab:res_SimAlternatives}(a) reports layers $1$, $5$ and $30$ at $p = 15$--$85\%$, including $p = 15\%$, the default operating point of \cite{micheli_deep_2024}\textsuperscript{\ref{fn:res_MicheliCorrected}}; extended results are in \autoref{subsubsec:App_C2_SimReferenceRates}. Both representations show individual neuron statistics alongside the layer-wise mean, as dots in \autoref{fig:res_NeuronLevel_SpikeRate&UVarATt1} and as the spread in \autoref{tab:res_SimAlternatives}. These results demonstrate how severe neuron-specific deviations, including dead ($\bar{p}^{l}_{m} = 0$) and saturated ($\bar{p}^{l}_{m} = 1$) neurons, can be concealed by layer-wise statistics. Across the rate grid, no alternative holds the target with depth. Five fall silent by layer~$30$ at every rate. \cite{ding_accelerating_2021} and \cite{che_efficiently_2025} settle near $2\%$ and $35\%$ regardless of the target, the latter by splitting its neurons between silence and saturation at a membrane variance far above target. \cite{rossbroich_fluctuation-driven_2022} stays active at about a quarter of the target. At the $p = 15\%$ operating point these findings are in line with the comparison by \cite{micheli_deep_2024}. Their own initialization stays active at this rate but drifts above target, to $20.4\%$ at layer~$30$ with a spread across neurons exceeding its mean. At our default $p = 50\%$ it falls to $0.3\%$. Our initialization, the closed form of \autoref{eq:meth_IniMeth_COMPLETE} evaluated at the respective target rate, holds both targets per neuron at every reported layer and rate: within $1.6$ percentage points (pp) of the target rate, with a spread across neurons of at most $0.5$~pp, the resolution of the estimator, and a membrane variance of $0.91$--$1.06$. Crucially, uniform target fulfillment and orthogonal weights respectively keep neurons approximately identically distributed and nearly uncorrelated, so that the spikes of each layer remain approximately i.i.d.\ Bernoulli with a Binomial spike count, the input that \autoref{eq:meth_IniDIStributionAssumptions} assumes for the next layer. The per-neuron targets holding through all $30$ layers are consistent with this strict assumption being met layer after layer: no neuron falls silent or saturates, and representational collapse is avoided.

\paragraph{Scope of the closed form.} \autoref{tab:res_SimAlternatives}(b) applies the same closed form beyond the feed-forward network of hard-reset LIF neurons, one element at a time to: integrate-and-fire neurons, memoryless binary units and the soft reset; heterogeneous neuron populations ($\theta^{l}_{j}$, $\beta^{l}_{j}$); and residual ($S^{l-2}_{t}$) and recurrent ($S^{l}_{t-1}$) connections and convolutional layers (respective derivations and extended results in \autoref{sec:App_Methodology} and \autoref{subsec:App_C2_SimulationExtended}). Across $p = 15$--$85\%$, every case keeps the spread across neurons of the deepest layer within $0.9$~pp, so the per-neuron agreement of the base case carries over to each. At $p = 50\%$, every case also holds the target rate within $1.8$~pp and the membrane variance at $0.96$--$1.00$; away from $p = 50\%$, the mean drifts with depth from an on-target first layer, most for the binary unit ($75.7\%$ at $p = 65\%$) and the soft reset ($95.8\%$ at $p = 85\%$). The initialization also tolerates violations of the i.i.d.\ Bernoulli input assumption. In a sensitivity analysis, every layer is initialized for an input rate of $50\%$ while the encoder violates this assumption in one of three ways: (i)~the encoder delivers $25\%$ or $75\%$ instead, yet the deepest layer still settles at $51.2\%$ and $51.3\%$; (ii)~the input neurons fire at individual rates instead of a common one and agree with $50\%$ only in their mean, yet even with a standard deviation of $25$~pp the deepest layer again settles at $51.3\%$; and (iii)~the input neurons keep the $50\%$ rate but fire in correlation instead of independently, yet even a strong pairwise spike correlation of $0.5$ shifts the deepest layer by only $3.4$~pp to $46.6\%$. Complete results underscoring the robustness displayed in this sensitivity analysis are given in \autoref{subsubsec:App_C2_SimInputAssumption}.

\subsection{Empirical benchmark task performance}
\label{sec:Results_EmpiricalResults}

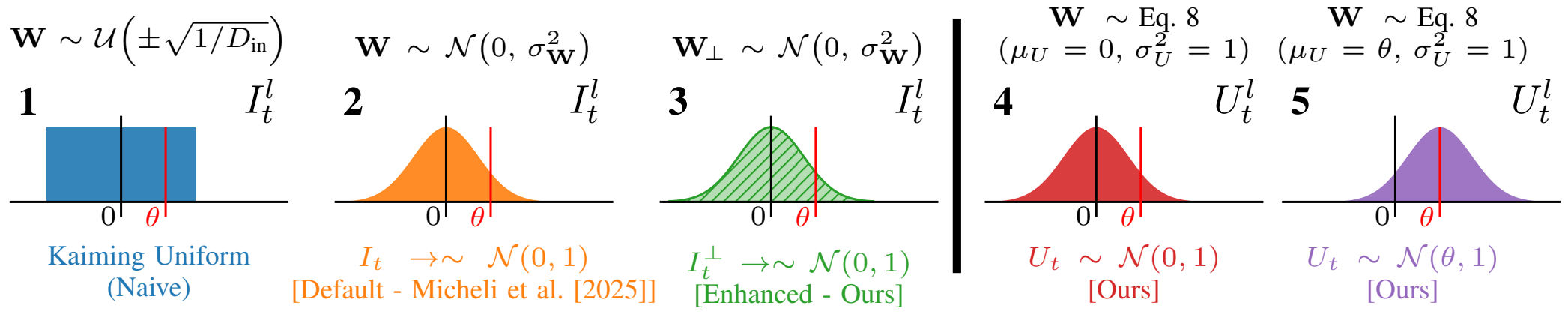
\begin{figure}[!htbp]
    \vspace{-0.17cm}
    \centering
    \usetikzlibrary{patterns}
{
\definecolor{c_blue}{RGB}{31, 119, 180}
\definecolor{c_orange}{RGB}{255, 127, 14}
\definecolor{c_green}{RGB}{44, 160, 44}
\definecolor{c_red}{RGB}{214, 39, 40}
\definecolor{c_purple}{RGB}{148, 103, 189}

\begin{tikzpicture}[
    x=0.82cm, y=0.66cm,
    axis/.style={line width=0.57pt, black, -},
    redline/.style={red, line width=0.57pt},
    separator/.style={line width=2.1pt, black},
    font=\scriptsize,
    every node/.style={inner sep=1pt}
]

    \def\h{1.0}            %
    \def\axh{1.15}         %
    \def\redx{0.48}        %
    \def\redxFive{1.2}     %
    \def\yaxisFive{0.72}   %
    \def\labely{-0.34cm}   %
    \def\mathrowy{1.16cm}  %

    \def\sigSmall{0.15}
    \def\sigLarge{0.35}

    \begin{scope}[shift={(0,0)}]
        \node[align=center, anchor=south, text width=2.7cm, yshift=\mathrowy] at (0.3, 0) {
            $\mathbf{W} \sim \mathcal{U}\!\left(\pm\sqrt{1/D_{\text{in}}}\right)$
        };

        \node at (-1.0, 1.35) {\normalsize\bfseries 1};

        \fill[c_blue!90] (-0.8, 0) rectangle (0.8, \h);

        \draw[axis] (-1.2, 0) -- (1.8, 0);
        \draw[axis] (0, -0.2) -- (0, \axh);

        \node[anchor=north east] at (0, 0) {$0$};

        \draw[redline] (\redx, -0.2) -- (\redx, \h);

        \node[red, anchor=north east] at (\redx, 0) {$\theta$};

        \node at (1.5, 1.35) {\normalsize $I_t^l$};

        \node[align=center, anchor=north, text width=2.5cm, yshift=\labely, text=c_blue] at (0.3, 0) {
            Kaiming Uniform\\(Naive)
        };
    \end{scope}

    \begin{scope}[shift={(3.5,0)}]
        \node[align=center, anchor=south, text width=2.7cm, yshift=\mathrowy] at (0.3, 0) {
            $\mathbf{W} \sim \mathcal{N}\!\left(0,\,\sigma^{2}_{\mathbf{W}}\right)$
        };

        \node at (-1.0, 1.35) {\normalsize\bfseries 2};

        \fill[c_orange!90, domain=-1.1:1.1, samples=60]
            plot (\x, {\h * exp(-(\x)^2 / (2 * \sigLarge^2))})
            -- (1.1,0) -- (-1.1,0) -- cycle;

        \draw[axis] (-1.2, 0) -- (1.8, 0);
        \draw[axis] (0, -0.2) -- (0, \axh);

        \node[anchor=north east] at (0, 0) {$0$};
        \draw[redline] (\redx, -0.2) -- (\redx, \h);
        \node[red, anchor=north east] at (\redx, 0) {$\theta$};

        \node at (1.5, 1.35) {\normalsize $I_t^l$};

        \node[align=center, anchor=north, text width=3.6cm, yshift=\labely, text=c_orange] at (0.3, 0) {
            $I_t \to \sim \mathcal{N}(0, 1)$ \\ {[}Default - \cite{micheli_deep_2024}{]}
        };
    \end{scope}

    \begin{scope}[shift={(7.0,0)}]
        \node[align=center, anchor=south, text width=2.7cm, yshift=\mathrowy] at (0.3, 0) {
            $\mathbf{W}_{\!\perp} \sim \mathcal{N}\!\left(0,\,\sigma^{2}_{\mathbf{W}}\right)$
        };

        \node at (-1.0, 1.35) {\normalsize\bfseries 3};

        \fill[c_green!35, domain=-1.1:1.1, samples=60]
            plot (\x, {\h * exp(-(\x)^2 / (2 * \sigLarge^2))})
            -- (1.1,0) -- (-1.1,0) -- cycle;
        \fill[pattern=north east lines, pattern color=c_green, domain=-1.1:1.1, samples=60]
            plot (\x, {\h * exp(-(\x)^2 / (2 * \sigLarge^2))})
            -- (1.1,0) -- (-1.1,0) -- cycle;
        \draw[c_green, line width=0.57pt, domain=-1.1:1.1, samples=60]
            plot (\x, {\h * exp(-(\x)^2 / (2 * \sigLarge^2))})
            -- (1.1,0) -- (-1.1,0) -- cycle;

        \draw[axis] (-1.2, 0) -- (1.8, 0);
        \draw[axis] (0, -0.2) -- (0, \axh);

        \node[anchor=north east] at (0, 0) {$0$};
        \draw[redline] (\redx, -0.2) -- (\redx, \h);
        \node[red, anchor=north east] at (\redx, 0) {$\theta$};

        \node at (1.5, 1.35) {\normalsize $I_t^l$};

        \node[align=center, anchor=north, text width=2.5cm, yshift=\labely, text=c_green] at (0.3, 0) {
            $I_t^{\perp} \to \sim \mathcal{N}(0, 1)$ \\ {[}Enhanced - Ours{]}
        };
    \end{scope}

    \draw[separator] (9.0, -0.95) -- (9.0, 2.45);

    \begin{scope}[shift={(10.5,0)}]
        \node[align=center, anchor=south, text width=2.45cm, yshift=\mathrowy] at (0.3, 0) {
            $\mathbf{W} \sim$ Eq.~\ref{eq:meth_IniMeth_COMPLETE}\\ $(\mu_{U}=0,\,\sigma^{2}_{U}=1)$
        };

        \node at (-1.0, 1.35) {\normalsize\bfseries 4};

        \fill[c_red!90, domain=-1.1:1.1, samples=60]
            plot (\x, {\h * exp(-(\x)^2 / (2 * \sigLarge^2))})
            -- (1.1,0) -- (-1.1,0) -- cycle;

        \draw[axis] (-1.2, 0) -- (1.8, 0);
        \draw[axis] (0, -0.2) -- (0, \axh);

        \node[anchor=north east] at (0, 0) {$0$};
        \draw[redline] (\redx, -0.2) -- (\redx, \h);
        \node[red, anchor=north east] at (\redx, 0) {$\theta$};

        \node at (1.5, 1.35) {\normalsize $U_t^l$};

        \node[align=center, anchor=north, text width=2.45cm, yshift=\labely, text=c_red] at (0.3, 0) {
            $U_t \sim \mathcal{N}(0, 1)$ \\ {[}Ours{]}
        };
    \end{scope}

    \begin{scope}[shift={(13.0,0)}]
        \node[align=center, anchor=south, text width=2.45cm, yshift=\mathrowy] at (0.8, 0) {
            $\mathbf{W} \sim$ Eq.~\ref{eq:meth_IniMeth_COMPLETE}\\ $(\mu_{U}=\theta,\,\sigma^{2}_{U}=1)$
        };

        \node at (-0.3, 1.35) {\normalsize\bfseries 5};

        \fill[c_purple!90, domain=0.1:2.3, samples=60]
            plot (\x, {\h * exp(-(\x - \redxFive)^2 / (2 * \sigLarge^2))})
            -- (2.3,0) -- (0.1,0) -- cycle;

        \draw[axis] (-0.5, 0) -- (2.5, 0);
        \draw[axis] (\yaxisFive, -0.2) -- (\yaxisFive, \axh);

        \node[anchor=north east] at (\yaxisFive, 0) {$0$};
        \draw[redline] (\redxFive, -0.2) -- (\redxFive, \h);
        \node[red, anchor=north east] at (\redxFive, 0) {$\theta$};

        \node at (2.2, 1.35) {\normalsize $U_t^l$};

        \node[align=center, anchor=north, text width=2.45cm, yshift=\labely, text=c_purple] at (0.8, 0) {
            $U_t \sim \mathcal{N}(\theta, 1)$ \\ {[}Ours{]}
        };
    \end{scope}

\end{tikzpicture}%
}%
%
    \caption{\textbf{Schematic of the five initialization configurations.} Each panel shows a pictogram of the distribution set by one of the initialization configurations of the empirical evaluation (\autoref{sec:Results_EmpiricalResults}), relative to the origin $0$ and the threshold $\theta$ (red). Configurations (1)--(3) shape the input current $I^{l}_{t}$: (1) the \textit{naive} Kaiming baseline, (2) the \textit{default} method of \cite{micheli_deep_2024}, and (3) its \textit{enhanced} variant with orthogonal weights $\mathbf{W}_{\perp}$; (4)--(5) shape the membrane potential $U^{l}_{t}$ through \autoref{eq:meth_IniMeth_COMPLETE}. The vertical divider is introduced to emphasize that distributions imposed on $I^{l}_{t}$ do not in general translate into equivalent properties for $U^{l}_{t}$, as verified in simulation (\autoref{subsubsec:App_C2_SimEmpiricalConfigs}).}
    \label{fig:res_legendentries}
    \vspace{-0.18cm}
\end{figure}

\paragraph{Experimental setup.} Of the alternatives in \autoref{sec:Results_SignalPropagation}, we carry forward \cite{micheli_deep_2024}: it is the closed form this work extends, and its collapse with depth is limited at its default operating point of about $15\%$ (\autoref{tab:res_SimAlternatives}). Around it, a five-configuration progression (\autoref{fig:res_legendentries}) isolates the design choices between this established method and ours: (1)~the \textit{naive} Kaiming baseline (the standard initialization for ANNs in PyTorch~\citep{PytorchNEURIPS2019_9015}); (2)~the \textit{default} input-current-focused method of \cite{micheli_deep_2024} ($I_t \sim \mathcal{N}$); (3)~an \textit{enhanced} variant of (2) with orthogonal weights; and (4)--(5)~our initialization with zero mean ($U_t \sim \mathcal{N}(0,1)$) and threshold-aligned ($U_t \sim \mathcal{N}(\theta,1)$). Configurations (1)--(3) shape only the input-current statistics, whereas (4)--(5) shape the membrane potential directly through \autoref{eq:meth_IniMeth_COMPLETE}, (4) at the operating point $p \approx 15\%$ of (2)--(3) and (5) at the maximum-entropy rate $p = 50\%$. We evaluate the progression on $14$ tasks from three learning paradigms: eight UEA multivariate time-series classification datasets~\citep{bagnall2018uea}; three neuromorphic classification datasets (SHD~\citep{cramer2020heidelbergSHD}, DVS Gesture~\citep{amir2017lowDVS} and ECG~\citep{laguna1997databaseECG}); and three continuous-control reinforcement-learning (RL) environments trained with PPO~\citep{schulmanProximalPolicyOptimization2017} (Inverted Pendulum, Inverted Double Pendulum and Hopper from Brax~\citep{brax2021githubBRAX}). Every network stacks LIF layers of width $\in\!\{32,64,128\}$ and depth $\in\!\{2,3,4,5\}$ with a fixed threshold $\theta = 1$, a per-neuron learnable leak initialized to $\beta^{l} = 0.9$, zero-initialized biases, and a single batch-normalization module before the first LIF layer. Each of the $840$ cells $\{\text{task}, \text{configuration}, \text{width}, \text{depth}\}$ is trained with $20$ seeds; performance is the test accuracy for classification and, for RL, the evaluation reward normalized by a per-environment ceiling, each averaged over the last $10\%$ of evaluation points (full setup in \autoref{subsec:App_Results_Empirical}). Their signal propagation across $\{\text{width}, \text{depth}\}$ cells is verified in simulation (\autoref{subsubsec:App_C2_SimEmpiricalConfigs}).

\begin{table}[!p]
    \centering
    \caption{\textbf{Cross-paradigm task performance.} Each task row presents the performance metric per configuration averaged over the $12$ (width, depth) cells and $20$ seeds: test accuracy for UEA and neuromorphic tasks and normalized reward for RL. After $\pm$ follows the seed standard deviation averaged over the cells, and in parentheses the mean rank within the cells (lower is better). Bold marks the best mean per row. The summary rows average the cell ranks over a paradigm as well as across the three paradigms; brackets give $95\%$ bootstrap confidence intervals over the $20$ seeds. The last three rows count the cells in which configuration (5) ranks above / below each alternative and test its lead in score and in rank for significance with a paired permutation (sign-flip) test over the $14$ tasks (one-sided $p$-value; method: \autoref{subsec:App_Results_Empirical}).}
    \label{tab:res_EmpiricalMain}
    \vspace{0.3em}
    {\scriptsize\setlength{\tabcolsep}{3pt}\begin{tabular}{@{}l l rrrrr@{}}
\toprule
 & Task / Environment & naive & $I_t$ default & $I_t^{\perp}$ enhanced & $U_t \!\sim\! \mathcal{N}(0,1)$ & $U_t \!\sim\! \mathcal{N}(\theta,1)$ \\
\midrule
\multicolumn{7}{@{}l}{\textit{UEA multivariate time series \,---\, test set accuracy mean$\,\pm\,$std (\%) \,/\, mean cell rank}} \\
& BasicMotions & 78.96$\pm$12.08 (4.58) & 94.09$\pm$8.94 (2.17) & 93.88$\pm$8.66 (2.50) & 90.96$\pm$10.04 (3.33) & \textbf{95.57}$\pm$9.04 (2.08) \\
& Cricket & 75.32$\pm$6.95 (4.50) & 90.76$\pm$4.70 (2.92) & 91.60$\pm$4.87 (2.75) & 90.70$\pm$4.19 (3.42) & \textbf{94.40}$\pm$2.90 (1.42) \\
& Epilepsy & 92.04$\pm$3.13 (1.92) & 89.74$\pm$6.44 (3.25) & 89.58$\pm$6.29 (3.50) & 87.62$\pm$4.57 (4.75) & \textbf{93.00}$\pm$3.37 (1.58) \\
& RacketSports & 60.17$\pm$2.80 (4.75) & 72.67$\pm$3.99 (1.92) & \textbf{73.25}$\pm$3.58 (1.50) & 66.63$\pm$2.41 (4.08) & 69.85$\pm$2.97 (2.75) \\
& NATOPS & 63.36$\pm$4.93 (4.92) & 72.67$\pm$4.86 (2.75) & 72.73$\pm$5.11 (2.92) & 72.29$\pm$3.26 (3.25) & \textbf{75.51}$\pm$2.78 (1.17) \\
& UWaveGestureLibrary & 70.59$\pm$5.28 (2.33) & 71.40$\pm$4.26 (2.50) & \textbf{72.31}$\pm$3.65 (1.92) & 66.63$\pm$3.86 (4.25) & 67.36$\pm$3.20 (4.00) \\
& ArticularyWordRecognition & 74.26$\pm$4.79 (3.83) & 86.15$\pm$3.12 (4.08) & 87.63$\pm$2.62 (2.92) & 89.43$\pm$2.06 (2.58) & \textbf{90.56}$\pm$1.83 (1.58) \\
& LSST & 20.74$\pm$1.76 (2.75) & 19.68$\pm$2.24 (3.58) & 20.08$\pm$2.79 (3.00) & 19.30$\pm$2.71 (3.67) & \textbf{28.51}$\pm$2.33 (2.00) \\
\addlinespace[1pt]
\multicolumn{2}{@{}r}{\emph{paradigm mean rank $\downarrow$}} & 3.70 [3.58, 3.76] & 2.90 [2.79, 3.06] & 2.62 [2.49, 2.76] & 3.67 [3.51, 3.74] & \textbf{2.07} [2.02, 2.19] \\
\midrule
\multicolumn{7}{@{}l}{\textit{Neuromorphic classification \,---\, test set accuracy mean$\,\pm\,$std (\%) \,/\, mean cell rank}} \\
& SHD & 61.11$\pm$2.79 (4.75) & 67.21$\pm$2.07 (2.42) & 67.28$\pm$1.91 (2.58) & 65.10$\pm$1.95 (4.08) & \textbf{71.32}$\pm$1.82 (1.17) \\
& DVS & 57.72$\pm$3.24 (5.00) & 66.44$\pm$2.01 (3.00) & 66.93$\pm$1.76 (2.25) & 64.28$\pm$1.23 (3.75) & \textbf{70.65}$\pm$1.60 (1.00) \\
& ECG & 76.42$\pm$0.78 (3.58) & \textbf{77.56}$\pm$0.50 (1.67) & 77.47$\pm$0.53 (2.33) & 75.39$\pm$0.47 (4.83) & 77.38$\pm$0.49 (2.58) \\
\addlinespace[1pt]
\multicolumn{2}{@{}r}{\emph{paradigm mean rank $\downarrow$}} & 4.44 [4.33, 4.50] & 2.36 [2.19, 2.53] & 2.39 [2.22, 2.56] & 4.22 [4.11, 4.28] & \textbf{1.58} [1.50, 1.72] \\
\midrule
\multicolumn{7}{@{}l}{\textit{Reinforcement learning \,---\, normalized reward of deterministic policy across 512 episodes mean$\,\pm\,$std (\%) \,/\, mean cell rank}} \\
& Inverted Pendulum & 56.97$\pm$9.77 (4.50) & 69.16$\pm$8.13 (3.42) & 69.78$\pm$8.22 (2.92) & 69.40$\pm$3.73 (2.08) & \textbf{86.42}$\pm$7.81 (2.08) \\
& Inverted Double Pendulum & 33.00$\pm$9.84 (3.92) & 39.47$\pm$5.67 (2.75) & 39.19$\pm$4.57 (3.33) & 41.32$\pm$2.74 (2.92) & \textbf{66.92}$\pm$9.08 (2.08) \\
& Hopper & 55.41$\pm$17.49 (3.00) & 53.08$\pm$12.42 (3.33) & 54.37$\pm$13.04 (2.83) & 52.50$\pm$13.60 (4.08) & \textbf{61.56}$\pm$14.30 (1.75) \\
\addlinespace[1pt]
\multicolumn{2}{@{}r}{\emph{paradigm mean rank $\downarrow$}} & 3.81 [3.56, 4.00] & 3.17 [2.97, 3.50] & 3.03 [2.78, 3.28] & 3.03 [2.75, 3.19] & \textbf{1.97} [1.75, 2.19] \\
\midrule
\multicolumn{2}{@{}r}{\textbf{overall mean rank $\downarrow$}} & 3.98 [3.88, 4.05] & 2.81 [2.73, 2.95] & 2.68 [2.57, 2.79] & 3.64 [3.52, 3.69] & \textbf{1.88} [1.81, 1.98] \\
\multicolumn{2}{@{}r}{\emph{cells won / lost by (5)}} & 135/33 & 122/46 & 114/54 & 142/26 & -- \\
\multicolumn{2}{@{}r}{\emph{significance $p$ vs.\ (5): score}} & $2.4 \times 10^{-4}$ & 0.003 & 0.005 & $6.1 \times 10^{-5}$ & -- \\
\multicolumn{2}{@{}r}{\emph{significance $p$ vs.\ (5): rank}} & $3.1 \times 10^{-4}$ & 0.009 & 0.008 & $1.2 \times 10^{-4}$ & -- \\
\bottomrule
\end{tabular}
}
\end{table}

\begin{figure}[!p]
    \centering
    \includegraphics[width=\linewidth]{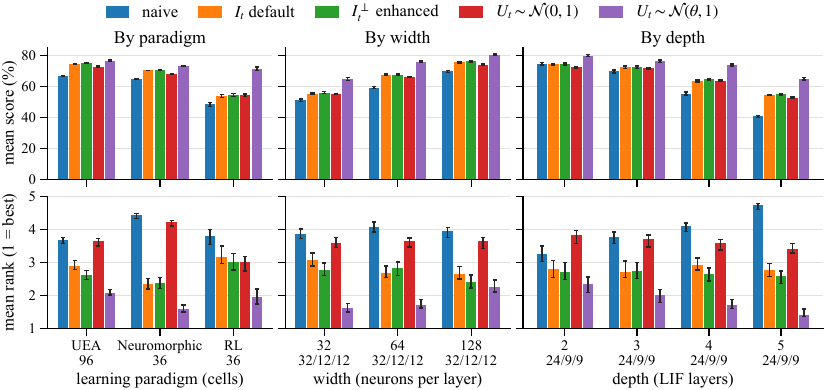}
    \caption{\textbf{Mean score (top) and mean cell rank (bottom) of the configurations by paradigm, width and depth.} Scores and ranks are those of \autoref{tab:res_EmpiricalMain} ($1$ = best rank). By paradigm, each bar averages the cells of the paradigm. By width and by depth, it averages the cells of that width or depth within each paradigm, with the paradigms weighted equally. Below each group are the cell counts as UEA/neuromorphic/RL. Error bars are $95\%$ bootstrap confidence intervals over the $20$ seeds. Rank intervals are asymmetric near ranks $1$ and $5$, because seed noise can only move a rank toward the middle.}
    \label{fig:res_EmpiricalCombined}
\end{figure}

\paragraph{Cross-paradigm performance.} \autoref{tab:res_EmpiricalMain} reports average absolute performance and ranking across the 12 ($3\times4$) SNN architectures per task. Configuration~(5) ranks first in every paradigm (\autoref{tab:res_EmpiricalMain}, \autoref{fig:res_EmpiricalCombined}): paradigm-mean ranks $2.07/1.58/1.97$ on UEA / neuromorphic / RL ($1.88$ overall, vs.\ $2.68$ for the next-best configuration). Configuration~(5) ranks above each alternative in $68$--$85\%$ of the cells, and its lead over each is significant in a paired permutation test (one-sided $p \leq 0.009$, \autoref{tab:res_EmpiricalMain}). Per row, it holds the best mean cell rank on $11$ of $14$ task rows, with RacketSports, UWaveGestureLibrary and ECG as the three exceptions. Configuration~(4) applies the same closed form at the $\approx15\%$ operating point assumed by (2)--(3). It ranks behind both on UEA and neuromorphic ($3.67$ and $4.22$ against $2.62$--$2.90$ and $2.36$--$2.39$) and ahead of (2) and level with (3) on RL ($3.03$ against $3.17$ and $3.03$). \autoref{sec:Results_Discussion} revisits the divergence of (4) at the shared operating point. %

\paragraph{Depth and width scaling.} \autoref{fig:res_EmpiricalCombined} disaggregates the results by width and depth. Every configuration gains with width and loses from depth $2$ to $5$ (top). From width $32$ to $128$ the mean score of configuration~(5) rises from $64.9\%$ to $80.7\%$, that of the alternatives from $51.3$--$56.1\%$ to $69.8$--$76.4\%$. From depth $2$ to $5$ it falls from $80.0\%$ to $65.1\%$ for configuration~(5) and from $72.4$--$74.7\%$ to $40.7$--$55.1\%$ for the alternatives. Configuration~(5) ranks first at every width and depth (bottom). Its lead narrows with width, from a mean rank of $1.64$ to $2.26$, and widens with depth, to $1.42$ at depth $5$. It thus limits the depth-induced drop but does not eliminate it; we return to this in \autoref{sec:Results_Discussion}. Per-paradigm results are in \autoref{subsec:App_C2_EmpiricalExtended}.

\subsection{Discussion}
\label{sec:Results_Discussion}

The proposed closed-form, data-agnostic initialization holds the intended signal-propagation statistics in simulation and is validated empirically across three learning paradigms. Configurations~(4) and (5) apply Closed-Form Stable (CFS) at two operating points and thereby isolate the effect of the operating point on training. At unit variance the threshold-centered target of (5) yields both the maximum-entropy rate and the maximal expected surrogate gradient (\autoref{eq:meth_IniObjec}) at initialization. Configurations~(2)--(3) reach the operating point of (4) only as a layer mean with about three times its membrane variance (\autoref{tab:res_SimAlternatives}, \autoref{subsubsec:App_C2_SimEmpiricalConfigs}), yet outrank it overall. We hypothesize that this larger membrane variance strengthens the backward signal at this rate. Performance falls from depth $2$ to $5$ for every configuration (\autoref{fig:res_EmpiricalCombined}, top). This includes (4) and (5), whose forward statistics stay on target at every depth $\in\!\{2,3,4,5\}$ in simulation (\autoref{subsubsec:App_C2_SimEmpiricalConfigs}). Collectively, the properties at initialization and empirical observations point beyond the forward pass to gradient propagation backward through deep recurrent stacks. Initialization for SNNs thus separates into a forward problem that the present method addresses in closed form and a backward problem of gradient flow through the same recurrent stack, which the fixed forward statistics allow to be posed in isolation as a well-defined open question.

\paragraph{Limitations.} (i)~Task-based training is evaluated on feed-forward networks and one convolutional network (\autoref{subsubsec:App_C2_EmpConvDVSGesture}); the remaining extensions are verified at initialization, and neuron models outside the LIF family and more complex architectures such as attention-based ones are not derived. (ii)~The closed form does not account for task-specific dynamics, such as the temporal correlation of real inputs (A5) and an optimal initial rate beyond the two operating points. (iii)~The closed form sets the initial state only; training trajectories, the spike rates of trained networks, the surrogate-gradient choice and the effect of the membrane variance on gradient flow are not examined.

\FloatBarrier
\paragraph{Significance.} To our knowledge, CFS is the first analytical, data-agnostic initialization for deep SNNs that jointly handles spatial, temporal, and reset dynamics in closed-form. Its precision stems from joint stationarity across time and depth, which no alternative tested attains. This stationarity is a prerequisite for any controlled initialization. It enables the method to initialize at any target spike rate with neuron-level precision (\autoref{tab:res_SimScope}). This control makes the operating point an experimental variable. Configurations~(4) and (5) use the method to compare competing operating points, a comparison that initializations lacking stationarity or meeting a rate only as a layer mean cannot isolate. Within the scope of our benchmarks, this comparison favors the maximum-entropy rate of configuration~(5) as a principled default when no informed spike-rate prior is available. Fundamentally, the method constrains the moments of the input current each neuron receives rather than the operator that produces it. Consequently, it encapsulates a range of SNN configurations in a single closed form, without data or tuning. It spans the neuron's memory — from integrate-and-fire through LIF to memoryless binary neurons — and, orthogonally, the reset rule, hard or soft. It is equally agnostic to the population, from homogeneous to heterogeneous units with per-neuron thresholds and leak factors, and to the architecture: feed-forward, residual, recurrent, and convolutional. This coverage allows direct use in mainstream SNN frameworks~\citep{j_eshraghian_training_2021,norse2021,fang_spikingjelly_2023}, contributing toward standardized initialization practices in SNN optimization.

\section{Conclusion}
\label{ch:Conclusion}

We present a closed-form, data-agnostic initialization for spiking neural networks that jointly handles spatial signal propagation, temporal recurrence, and reset, which prior data-agnostic methods address only in part. Our Closed-Form Stable (CFS) method sets a spike rate for each neuron that is jointly stationary across time and depth and scale-invariant in width. In simulation it holds any target spike rate for every neuron through 30 layers, where alternative initializations fall silent or stay off target. Empirically, at the maximum-entropy default and without per-paradigm tuning, this initialization ranks first in time-series classification, neuromorphic classification, and continuous-control reinforcement learning. While results indicate that initialization alone does not improve performance with increasing network depth, it solves the forward signal-propagation problem in closed form, leaving gradient propagation through deep recurrent stacks as a well-defined open question. Overall, the proposed method's precise control of initial network dynamics across neuron models and architectures contributes to the standardization of initialization practices in SNN optimization.

\clearpage
\begin{ack}
\paragraph{Funding.} This project was financed by the Dutch Research Council (NWO) under grant number 20663 of the VICI personal grant programme.

\paragraph{Competing interests.} The authors declare that they have no financial relationships with any entities that could potentially be perceived to influence the work reported in this paper.

\end{ack}

{\small
\bibliographystyle{unsrtnat}
\bibliography{references}
}

\newpage
\appendix

\section{Appendix - literature}
\label{sec:App_Literature}

\subsection{Alternative initialization methods}
\label{sec:App_A1_AltInit}

For each prior-art initialization scheme cited in \autoref{ch:RelatedWork} we give the canonical equation that defines it together with a per-axis statement consistent with \autoref{tab:relatedwork_init}. Methods follow the table order---data-driven first, then data-agnostic---and the four axes (data-agnostic, spatial, recurrence, reset) are addressed in the same order within every entry. Axes outside this set are not discussed. Each entry closes by stating whether the simulation study includes the scheme, and the reason if it does not.

\paragraph{Notation.}
We adopt the methodology's notation throughout: $D_{\mathrm{in}}$ and $D_{\mathrm{out}}$ for the layer fan-in and fan-out, $\theta$ for the firing threshold, $\beta \in (0,1)$ for the per-step membrane leak factor, $p$ for the per-step Bernoulli spike rate, $u$ for a realized membrane-potential value with mean $\mu_U$ and standard deviation $\sigma_U$, and $\mathrm{SG}(u;\theta)$ for the surrogate gradient. Method-specific symbols are introduced inline on first use; \autoref{tab:App_A1_AltInit_SymbolMap} at the end of this section records the mapping from every appendix symbol to the symbol used in the original source. Note that unless otherwise described in this appendix, the mean of (Gaussian) distributions as well as explicit bias parameters are set to zero.

\paragraph{\cite{rossbroich_fluctuation-driven_2022}.}
The fluctuation-driven scheme targets a membrane-potential mean $\mu_U$ and standard deviation $\sigma_U$. It derives the weight moments for the membrane without spiking, for $D_{\mathrm{in}}$ inputs at a rate $\nu$:
\begin{equation}
  \bar{w} \;=\; \frac{\mu_U}{D_{\mathrm{in}}\,\nu\,\bar{\varepsilon}},
  \qquad
  \mathrm{Var}[w] \;=\; \frac{\sigma_U^{2}}{D_{\mathrm{in}}\,\nu\,\hat{\varepsilon}} - \bar{w}^{2},
\end{equation}
where $\bar{\varepsilon}$ and $\hat{\varepsilon}$ are the integrals of the postsynaptic-potential kernel and of its square. For our neuron, $\bar{\varepsilon} = 1/(1-\beta)$ and $\hat{\varepsilon} = 1/(1-\beta^{2})$. The rate $\nu$ is measured in a forward pass on the input data, which makes the method \textit{not data-agnostic} (data-dependent). It addresses \textit{spatial} propagation through the weight moments and \textit{temporal recurrence} through this kernel of the membrane potential, whose integrals contain the leak $\beta$. The source recommends $\sigma_U = 1$ and uses $\mu_U = 0$ in its experiments. To evaluate the scheme at our target rates we use $\sigma_U = 1$ and $\mu_U = \theta - \Phi^{-1}(1-p)\,\sigma_U$. The \textit{reset} is addressed only partially ($\sim^{*}$): the derivation rests on a no-spiking assumption. On the other hand, the data-dependent rate measurement does account for reset dynamics in the network, yet this measurement carries the resets of earlier layers only. We include this scheme in the simulation study (\autoref{tab:res_SimAlternatives}, \autoref{tab:App_C2_Ref_Alternatives}).

\paragraph{\cite{herranz-celotti_stabilizing_2024}.}
The recurrent weight is given a non-zero mean that drives the membrane potential toward the threshold, with the variance closing the fluctuation balance. With the upstream spike $S^{l-1}_t$ identified as the source's post-activation variable (so its second moment reduces to $p^{l-1}$ under the binary assumption),
\begin{equation}
  \bar{w}_{\mathrm{rec}} \;=\; \frac{(2-\beta)\,\theta}{D_{\mathrm{rec}} - 1},
  \qquad
  \mathrm{Var}[w_{\mathrm{rec}}] \;=\; \frac{2\,p^{l-1}\,D_{\mathrm{in}}}{D_{\mathrm{rec}} - 1}\,\mathrm{Var}[w_{\mathrm{in}}] \;-\; \tfrac{1}{2}\,\bar{w}_{\mathrm{rec}}^{2},
\end{equation}
where $D_{\mathrm{rec}}$ is the dimension of the recurrent layer (i.e., the fan-in/out of the recurrent weight matrix) and $w_{\mathrm{in}}$ is the upstream weight matrix initialized separately. The closed form requires recurrent connections, since the upstream input statistics ($p^{l-1}$ and $\mathrm{Var}[w_{\mathrm{in}}]$) are treated as data-driven inputs to the equation and the recurrent weights are then derived to balance the fluctuation, making the method \textit{not data-agnostic}. It addresses \textit{spatial} propagation via the variance closure and \textit{temporal recurrence} via the leak factor $\beta$ and the recurrent mean. It addresses the \textit{reset} mechanism via the hard-reset term of its membrane recursion. We do not include this scheme in the simulation study, whose base network is feed-forward: its conditions are stated for recurrent weights.

\paragraph{\cite{liu_training_2025}.}
The initialization balances excitation against inhibition in normalization-free SNNs with lateral inhibition. Its exponential weight rate and inhibitory gain follow from spike statistics estimated once on the first training batch, which makes the method \textit{not data-agnostic}. It addresses \textit{spatial} propagation by modeling the inputs of a layer as i.i.d.\ Bernoulli spikes. \textit{Temporal recurrence} and \textit{reset} do not enter the derivation. We do not include this scheme in the simulation study: it requires separate excitatory and inhibitory populations, which the base network does not have.

\paragraph{\cite{glorot_understanding_2010}.}
Xavier initialization sets the weight variance from the layer fan-in and fan-out so as to preserve unit pre-activation variance for sigmoid or tanh activations, in either a Gaussian or a uniform form:
\begin{equation}
  w \sim \mathcal{N}\!\left(0,\,\tfrac{2}{D_{\mathrm{in}} + D_{\mathrm{out}}}\right),
  \qquad
  w \sim \mathcal{U}\!\left(-\sqrt{\tfrac{6}{D_{\mathrm{in}}+D_{\mathrm{out}}}},\;\sqrt{\tfrac{6}{D_{\mathrm{in}}+D_{\mathrm{out}}}}\right).
\end{equation}
The scheme is \textit{data-agnostic}. It does not address \textit{spatial} propagation in the spiking sense---the derivation assumes continuous activations---nor \textit{temporal recurrence}, nor \textit{reset}; the LIF dynamics enter neither the variance derivation nor the assumed activation statistics. We include the source's uniform form in the simulation study (\autoref{tab:res_SimAlternatives}, \autoref{tab:App_C2_Ref_Alternatives}).

\paragraph{\cite{he_delving_2015}.}
Kaiming initialization rescales Xavier for half-rectified activations, in either a Gaussian or a uniform form:
\begin{equation}
  w \sim \mathcal{N}\!\left(0,\,\tfrac{2}{D_{\mathrm{in}}}\right),
  \qquad
  w \sim \mathcal{U}\!\left(-\sqrt{\tfrac{6}{D_{\mathrm{in}}}},\;\sqrt{\tfrac{6}{D_{\mathrm{in}}}}\right).
  \label{eq:App_A1_AltInit_Kaiming}
\end{equation}
Similar to the Xavier initialization, this scheme is \textit{data-agnostic}. It does not model \textit{spatial} binary-spike propagation, \textit{temporal recurrence}, or \textit{reset}. It is designed for a rectifier nonlinearity that sets negative inputs to zero and passes positive inputs unchanged; this zeroing below a threshold fixed at zero is the closest it comes to the dynamics of LIF neurons. We include the source's Gaussian form in the simulation study (\autoref{tab:res_SimAlternatives}, \autoref{tab:App_C2_Ref_Alternatives}).

The default weight initialization of linear and convolutional layers in PyTorch~\citep{PytorchNEURIPS2019_9015} is a special parameterization of the uniform form in \autoref{eq:App_A1_AltInit_Kaiming}. The scheme is generalized to a leaky rectifier with negative slope $a$, for which the uniform bound carries the gain $\sqrt{2/(1+a^{2})}$. PyTorch fixes $a = \sqrt{5}$, i.e., a gain of $1/\sqrt{3}$, to obtain this default uniform form:
\begin{equation}
  w \sim \mathcal{U}\!\left(-\sqrt{\tfrac{6}{(1+a^{2})\,D_{\mathrm{in}}}},\;\sqrt{\tfrac{6}{(1+a^{2})\,D_{\mathrm{in}}}}\right)
  \;\overset{a=\sqrt{5}}{=}\;
  \mathcal{U}\!\left(-\tfrac{1}{\sqrt{D_{\mathrm{in}}}},\;\tfrac{1}{\sqrt{D_{\mathrm{in}}}}\right).
  \label{eq:App_A1_AltInit_PyTorchDefault}
\end{equation}
Setting $a = 0$ recovers the uniform form in \autoref{eq:App_A1_AltInit_Kaiming}. We refer to \autoref{eq:App_A1_AltInit_PyTorchDefault} with $a = \sqrt{5}$ as the \textit{naive} initialization because the PyTorch backend applies it whenever no initialization procedure is specified by the practitioner. Its variance, $\mathrm{Var}[w] = 1/(3\,D_{\mathrm{in}})$, is one sixth of that of the uniform form in \autoref{eq:App_A1_AltInit_Kaiming}, and it is the form used for configuration~(1) in \autoref{sec:Results_EmpiricalResults}.

\paragraph{\cite{friedemann_zenke_remarkable_2020}.}
The weights are drawn from a uniform distribution scaled by the fan-in,
\begin{equation}
  w \sim \mathcal{U}\!\left(-\tfrac{1}{\sqrt{D_{\mathrm{in}}}},\;\tfrac{1}{\sqrt{D_{\mathrm{in}}}}\right),
\end{equation}
which coincides with the \textit{naive} PyTorch default of \autoref{eq:App_A1_AltInit_PyTorchDefault}. The paper's contribution is the empirical observation that a SNN with surrogate-gradient training is robust across surrogate shapes; it does not derive this choice and leaves optimal initialization as an open question. The scheme is \textit{data-agnostic} and engages with SNN-specific \textit{spatial} propagation through that empirical assessment. \textit{Temporal recurrence} and \textit{reset} are not modeled. We include this scheme in the simulation study (\autoref{tab:res_SimAlternatives}, \autoref{tab:App_C2_Ref_Alternatives}).

\paragraph{\cite{lee_training_2016}.}
The scheme couples the per-layer threshold to the per-layer weight scale through a single hyperparameter $c_\theta > 1$:
\begin{equation}
  \mathrm{Var}[w] \;=\; \frac{1}{D_{\mathrm{in}}},
  \qquad \theta \;=\; c_\theta\sqrt{\frac{3}{D_{\mathrm{in}}}}.
\end{equation}
The method is \textit{data-agnostic}; the threshold--scale coupling makes the per-layer scale explicitly threshold-aware, which is the engagement with \textit{spatial} propagation. \textit{Temporal recurrence} and \textit{reset} are not modeled. We set $c_\theta = 3$, the lower end of the range used by \cite{lee_training_2016}. They note that layers with fewer units require smaller values. Our layer width of $100$ equals the smallest fully connected hidden layer in their experiments. This gives $\theta = 0.52$ for this method. We include this scheme in the simulation study (\autoref{tab:res_SimAlternatives}, \autoref{tab:App_C2_Ref_Alternatives}).

\paragraph{\cite{bellec_long_2018}.}
The LSNN scheme samples weights with a conservative gain factor $g$ (typically $g \in [0.1, 0.2]$):
\begin{equation}
  \mathrm{Var}[w] \;=\; \frac{g^{2}}{D_{\mathrm{in}}}.
\end{equation}
The scheme is \textit{data-agnostic}; the conservative gain regulates the per-layer activation magnitude in the spiking forward pass, the engagement with \textit{spatial} propagation. \textit{Temporal recurrence} and \textit{reset} do not appear in the variance. We include this scheme in the simulation study with $g = 0.1$ (\autoref{tab:res_SimAlternatives}, \autoref{tab:App_C2_Ref_Alternatives}).

\paragraph{\cite{chang_ikun_2024}.}
The IKUN scheme folds the second moment of the surrogate gradient into the variance:
\begin{equation}
  \mathrm{Var}[w] \;=\; \frac{c_{\mathrm{SG}}}{(D_{\mathrm{in}} + D_{\mathrm{out}})\,\sigma_X^{2}\,\mathbb{E}\!\left[\mathrm{SG}(u;\theta)^{2}\right]},
\end{equation}
where $c_{\mathrm{SG}}$ is a hyperparameter and $\sigma_X$ is the input standard deviation. It is \textit{data-agnostic}: the source assumes a standard normal input. The surrogate-gradient correction adapts the ANN-style variance balance to the spiking forward pass, the engagement with \textit{spatial} propagation. \textit{Temporal recurrence} and \textit{reset} do not appear in the variance. We do not include this scheme in the simulation study. Its weight variance depends on a hyperparameter and on the second moment of the surrogate gradient, for which the available version of the paper states neither values nor closed forms. We could not locate a publicly available reference implementation, so we could not ensure a faithful re-implementation.

\paragraph{\cite{micheli_deep_2024}.}
Adapting the Kaiming derivation to binary spikes, the scheme maintains unit membrane-potential variance through depth. It rests on two assumptions. First, the membrane potential is assumed standard normal. Each neuron then spikes with probability $p = \Phi^{c}(\theta) = 1 - \Phi(\theta)$. Second, the binary inputs are treated as i.i.d.\ Bernoulli($p$). Their count then follows Binomial($D_{\mathrm{in}}, p$). This is only the special case of a multivariate Bernoulli distribution in which neurons are independent and identically distributed. The scheme does not enforce this condition. Under these assumptions, the canonical form sets the weight variance to:
\begin{equation}
  \mathrm{Var}[w] \;=\; \frac{1}{D_{\mathrm{in}}\,p}.
  \label{eq:App_A1_AltInit_Micheli}
\end{equation}
The method is \textit{data-agnostic} and addresses \textit{spatial} propagation by treating activations as binary. It does not model \textit{temporal recurrence}. It addresses the \textit{reset} mechanism only partially ($\sim^{*}$) because the derivation omits the reset operator. The cited work acknowledges this omission. Based on a limited empirical examination, it argues that the omission does not materially compromise the initialization under soft reset.

We refer to \autoref{eq:App_A1_AltInit_Micheli} as the pooled-variance form because it fixes the input variance pooled over both the weight draw and the inputs of a layer. Conditioning on the weights, the law of total variance decomposes this pooled variance into two components. For zero-mean weights, the first is the expected within-neuron variance $\mathbb{E}_{\mathbf{W}}[\mathrm{Var}(I_m \mid \mathbf{W})] = D_{\mathrm{in}}\,p(1-p)\,\mathrm{Var}[w] = 1-p$. The second is the between-neuron variance of the conditional means $\mathrm{Var}_{\mathbf{W}}(\mathbb{E}[I_m \mid \mathbf{W}]) = D_{\mathrm{in}}\,p^2\,\mathrm{Var}[w] = p$. The pooled-variance form thus normalizes the sum of both components, which leaves each neuron a variance of $1-p$. The per-neuron form $\mathrm{Var}[w] = 1/(D_{\mathrm{in}}\,p(1-p))$ instead normalizes the within-neuron component alone. Our objectives (\autoref{eq:meth_IniObjec}) are defined per neuron, as is the variance of our configurations (4)--(5) in \autoref{sec:Results_EmpiricalResults}. The per-neuron form therefore places the scheme on the same variance definition as our initialization. Comparisons with it then isolate the remaining design choices such as the mean target, the orthogonal construction and the treatment of recurrence and reset. We use the per-neuron form throughout this work, and both forms are compared in \autoref{subsubsec:App_C2_SimReferenceRates}. We include the per-neuron form in the simulation study (\autoref{tab:res_SimAlternatives}, \autoref{tab:App_C2_Ref_Alternatives}).

\paragraph{\cite{perez-nieves_spiking_2023}.}
To counter the progressive silencing of neurons over time, the variance is set to maintain a minimum sustained firing rate. After derivation it is determined by $D_{\mathrm{in}}$, $\theta$, the leak factor $\beta$, and an integral term $\mathcal{I}$ obtained once from the network structure via a root-finding step (no closed form independent of $\mathcal{I}$ is given). The method is \textit{data-agnostic}: $\mathcal{I}$ follows from the forward-pass structure rather than from data. It addresses \textit{spatial} propagation through the variance scale and \textit{temporal recurrence} through both $\beta$ and the explicit anti-collapse term. The \textit{reset} mechanism does not appear in the variance expression: although the spike-rate-collapse phenomenon they target arises from the joint interaction of recurrence and reset, the derivation captures only the time-domain consequence of that interaction without making the reset operator explicit. We do not include this scheme in the simulation study. Its weight scale follows from a numerical root-finding step on a continuous-time firing-rate expression, without a specification for discrete-time simulation. We could not locate a publicly available reference implementation, so we could not ensure a faithful re-implementation.

\paragraph{\cite{che_efficiently_2025}.}
ETTFS scales the weight variance with the number of simulation time steps $T$, in a uniform form:
\begin{equation}
  w \sim \mathcal{U}\!\left(-\sqrt{\tfrac{3T}{D_{\mathrm{in}}}},\;\sqrt{\tfrac{3T}{D_{\mathrm{in}}}}\right),
  \qquad \mathrm{Var}[w] \;=\; \frac{T}{D_{\mathrm{in}}}.
\end{equation}
The method is \textit{data-agnostic} and addresses \textit{spatial} propagation through the per-layer variance scale. Its derivation averages the input-current variance over the $T$ time steps of one spike per neuron, so $T$ enters through the spike count and not through the \textit{recurrent} membrane state. Because each neuron spikes only once, the \textit{reset} is absent from it. We include this scheme in the simulation study with $T = 40$ on the same LIF neurons as every other method (\autoref{tab:res_SimAlternatives}, \autoref{tab:App_C2_Ref_Alternatives}).

\paragraph{\cite{ding_accelerating_2021}.}
The scheme considers a neuron $u[t] = \beta v[t] + \lambda\, i[t]$ with $\lambda$ the scaling factor of the input current. It aligns the neuron's response curve with its slant asymptote, which gives a threshold- and leak-aware variance and a non-zero bias:
\begin{equation}
  \mathrm{Var}[w] \;=\; \frac{2\theta^{2}}{\lambda^{2}\,D_{\mathrm{in}}},
  \qquad
  b \;=\; \frac{\theta(1-\beta)}{2\lambda},
\end{equation}
where $\lambda$ scales the input current of the neuron. Our LIF neuron adds its input current unscaled, for which the authors suggest $\lambda = 1$. This gives $\mathrm{Var}[w] = 2\theta^{2}/D_{\mathrm{in}}$ and $b = \theta(1-\beta)/2$. The method is \textit{data-agnostic} and addresses \textit{spatial} propagation through the threshold-scaled variance. \textit{Temporal recurrence} and \textit{reset} are addressed only partially ($\sim^{*}$): the response curve includes the leak and the reset to zero, but only for a constant input. We include this scheme in the simulation study (\autoref{tab:res_SimAlternatives}, \autoref{tab:App_C2_Ref_Alternatives}).

\paragraph{Categorization and Symbol Mapping.} \autoref{tab:App_A1_AltInit_Categorization} reproduces the four-axis categorization of \autoref{tab:relatedwork_init}. The non-trivial cells are the wave--asterisks on the reset cells for \cite{rossbroich_fluctuation-driven_2022} and \cite{micheli_deep_2024}, and the wave--asterisks on the recurrence and reset cells for \cite{ding_accelerating_2021}. The unannotated checkmark/cross pattern for \cite{perez-nieves_spiking_2023} on recurrence and reset is also argumentatively related. The justification for each of these cases is given in the corresponding per-method paragraph above and is not duplicated here. Separately, \autoref{tab:App_A1_AltInit_SymbolMap} records the mapping between the symbols used in this appendix and those used in the original source material. This mapping covers every variable that appears in the per-method equations above even if symbols align between this work and the source.

\begin{table}[t]
\centering
\caption{\textbf{Per-method positioning of weight-initialization schemes along the four axes of \autoref{ch:RelatedWork}.} Cell values agree with \autoref{tab:relatedwork_init}. A wave ($\sim$) indicates partial coverage; an asterisk (${}^{*}$) flags a cell whose annotation is discussed in the per-method paragraph above. Methods above the rule are data-driven; methods below the rule are data-agnostic, with ours last.}
\label{tab:App_A1_AltInit_Categorization}
\setlength{\tabcolsep}{6pt}
\footnotesize

\end{table}

\begin{table}[http]
\centering
\caption{\textbf{Symbol-to-source mapping for the per-method equations of \autoref{sec:App_A1_AltInit}.} The first column names the variable; the second gives the symbol used in this appendix (and in the wider methodology); the third gives the symbol used in the original source. Where a row applies to a single method, the method is named in parentheses. The continuous-time quantity $\tau_{\mathrm{mem}}$ of the source has been re-expressed in our discrete-time notation, as noted in the right-hand column.}
\label{tab:App_A1_AltInit_SymbolMap}
\footnotesize
\setlength{\tabcolsep}{6pt}
\begin{tabular}{p{0.42\linewidth} c p{0.32\linewidth}}
\toprule
\textbf{Variable (in text)} & \textbf{This appendix} & \textbf{Source symbol} \\
\midrule
Layer fan-in                                              & $D_{\mathrm{in}}$  & \raggedright $n_{\mathrm{in}}$ / $\mathrm{fan}_{\mathrm{in}}$; $n_{l-1}$ \citep{herranz-celotti_stabilizing_2024} \tabularnewline
Layer fan-out                                             & $D_{\mathrm{out}}$ & \raggedright $n_{\mathrm{out}}$ / $\mathrm{fan}_{\mathrm{out}}$ \tabularnewline
Recurrent-layer dimension                                 & $D_{\mathrm{rec}}$ & \raggedright $n_l$ \citep{herranz-celotti_stabilizing_2024} \tabularnewline
Firing threshold                                          & $\theta$           & \raggedright $\theta$ \tabularnewline
Per-step membrane leak factor                             & $\beta$            & \raggedright $\alpha_{\mathrm{decay}}$ \citep{herranz-celotti_stabilizing_2024}; $k$ \citep{ding_accelerating_2021}; $\beta = e^{-\Delta t/\tau_{\mathrm{mem}}}$ \citep{rossbroich_fluctuation-driven_2022,perez-nieves_spiking_2023} \tabularnewline
Continuous-time membrane time constant                    & ---                & \raggedright $\tau_{\mathrm{mem}}$ (substituted via $\beta$) \tabularnewline
Input-current scaling factor                              & $\lambda$          & \raggedright $\lambda$ \citep{ding_accelerating_2021} \tabularnewline
Membrane-potential value                                  & $u$                & \raggedright $u$ \citep{chang_ikun_2024}; $y_t$ \citep{herranz-celotti_stabilizing_2024} \tabularnewline
Membrane-potential target standard deviation              & $\sigma_U$         & \raggedright $\sigma_u$ \citep{rossbroich_fluctuation-driven_2022} \tabularnewline
Per-step Bernoulli spike rate                             & $p$ (or $p^{l-1}$) & \raggedright moments of $z_t$ \citep{herranz-celotti_stabilizing_2024}; $\Phi^{c}(\theta)$ identified as $p$ under the standard-normal membrane assumption \citep{micheli_deep_2024} \tabularnewline
Upstream spike input                                      & $S^{l-1}_t$        & \raggedright $z_t$ \citep{herranz-celotti_stabilizing_2024} \tabularnewline
Surrogate gradient                                        & $\mathrm{SG}(u;\theta)$ & \raggedright $f'(u)$ \citep{chang_ikun_2024} \tabularnewline
Integrals of the postsynaptic-potential kernel and of its square & $\bar{\varepsilon}$, $\hat{\varepsilon}$ & \raggedright $\bar{\varepsilon}$, $\hat{\varepsilon}$ \citep{rossbroich_fluctuation-driven_2022} \tabularnewline
Input firing rate (measured in the simulation study)    & $\nu$              & \raggedright $\nu$ \citep{rossbroich_fluctuation-driven_2022} \tabularnewline
Membrane-potential target mean                            & $\mu_U$            & \raggedright $\mu_u$ \citep{rossbroich_fluctuation-driven_2022} \tabularnewline
Mean weight                                               & $\bar{w}$          & \raggedright $\mu_W$ \citep{rossbroich_fluctuation-driven_2022} \tabularnewline
Neuron state and input current                            & $u[t]$, $v[t]$, $i[t]$ & \raggedright $u[t]$, $v[t]$, $i[t]$ \citep{ding_accelerating_2021} \tabularnewline
Threshold-scaling hyperparameter                          & $c_\theta$         & \raggedright $\alpha$ \citep{lee_training_2016} \tabularnewline
Variance hyperparameter                                   & $c_{\mathrm{SG}}$  & \raggedright $\alpha$ \citep{chang_ikun_2024} \tabularnewline
Conservative gain                                         & $g$                & \raggedright $g$ \citep{bellec_long_2018} \tabularnewline
Number of simulation time steps                            & $T$                & \raggedright $T$ \citep{che_efficiently_2025} \tabularnewline
Standard-normal survival at threshold                     & $\Phi^{c}(\theta)$ & \raggedright $\Phi^{c}(\theta)$ \citep{micheli_deep_2024} \tabularnewline
Anti-collapse integral term                               & $\mathcal{I}$      & \raggedright $\mathcal{I}$ \citep{perez-nieves_spiking_2023} \tabularnewline
Input-current standard deviation                          & $\sigma_X$         & \raggedright $\sigma_X$ \citep{chang_ikun_2024} \tabularnewline
Mean recurrent weight                                     & $\bar{w}_{\mathrm{rec}}$ & \raggedright $\bar{w}_{\mathrm{rec}}$ \citep{herranz-celotti_stabilizing_2024} \tabularnewline
Bias term                                                 & $b$                & \raggedright $b$ \citep{ding_accelerating_2021} \tabularnewline
\bottomrule
\end{tabular}
\end{table}

\clearpage
\section{Appendix - methodology}
\label{sec:App_Methodology}
\begingroup
\allowdisplaybreaks
\raggedbottom

\FloatBarrier

This appendix derives the closed-form initialization of \autoref{sec:Methodology_InitializationMethodology} for any target spike rate $p^l \in (0,1)$. The closure $\Psi$ is formulated in two stages in \autoref{sec:App_B_Methodology_FixedPointClosure}. Its first stage is derived for hard-reset LIF neurons in \autoref{sec:App_B_Methodology_Derivation}, and the Gaussian assumption it rests on is validated in \autoref{subsec:App_B_methodology_GaussianDistributionNote}. A per-neuron contract then extends the closure in \autoref{sec:App_B_Ext_Overview}. This contract fixes the moments that the input current of each neuron must supply. Extensions A--C each change one ingredient of this contract: the neuron model (\autoref{sec:App_B_Ext_NeuronModel}), the population (\autoref{sec:App_B_Ext_Heterogeneous}) or the input current (\autoref{sec:App_B_Ext_InputCurrent}). One algorithm assembles the base case and every extension in \autoref{sec:App_B_Ext_GeneralInit}, and \autoref{tab:App_B_Ext_Composition} maps every configuration to its derivation and results.

\begin{table}[htbp]
    \centering
    \caption{\textbf{Map of the methodology appendix.} Every configuration holds at any target spike rate $p^l \in (0,1)$ (\autoref{sec:App_B_Ext_TargetRate}). Each row changes one ingredient of the closure relative to the configuration of the main text (first row); rows of different extensions compose (\autoref{sec:App_B_Ext_Overview}). Results: S forward propagation at initialization, without training; T task-based training.}
    \label{tab:App_B_Ext_Composition}
    \footnotesize
    \setlength{\tabcolsep}{4pt}
    \begin{tabular}{@{}p{0.26\linewidth}p{0.24\linewidth}p{0.19\linewidth}p{0.23\linewidth}@{}}
        \toprule
        \textbf{Configuration} & \textbf{What changes in $\Psi$} & \textbf{Methodology} & \textbf{Results} \\
        \midrule
        \raggedright Main text: hard-reset LIF, $\beta^l = 0.9$, homogeneous $\{\theta^l,\beta^l,U^l_{\text{reset}}\}$, dense feed-forward current, $p^l = 50\%$ & --- & \raggedright \autoref{sec:App_B_Methodology_FixedPointClosure}, \autoref{sec:App_B_Methodology_Derivation}, \autoref{subsec:App_B_methodology_GaussianDistributionNote} & \raggedright S: \autoref{subsubsec:App_C2_SimReferenceRates}; T: \autoref{tab:res_EmpiricalMain}, configurations (4) and (5) \tabularnewline
        \midrule
        \multicolumn{4}{@{}l}{\textit{Extension A: LIF neuron model} (\autoref{sec:App_B_Ext_NeuronModel})} \\
        \raggedright Integrate-and-fire neuron, $\beta^l = 1$ & \raggedright none: $f^*$ at $\beta^l = 1$ & \raggedright \autoref{sec:App_B_Ext_LIFModels} & \raggedright S: \autoref{subsubsec:App_C2_SimExtLIFModels} \tabularnewline
        \raggedright Memoryless binary unit, $\beta^l = 0$ & \raggedright none: $f^*$ vanishes & \raggedright \autoref{sec:App_B_Ext_LIFModels} & \raggedright S: \autoref{subsubsec:App_C2_SimExtLIFModels} \tabularnewline
        \raggedright Soft reset & \raggedright $f^*$ replaced by $f^*_{\text{soft}}$ & \raggedright \autoref{sec:App_B_Ext_SoftReset} & \raggedright S: \autoref{subsubsec:App_C2_SimExtLIFModels} \tabularnewline
        \midrule
        \multicolumn{4}{@{}l}{\textit{Extension B: population} (\autoref{sec:App_B_Ext_Heterogeneous})} \\
        \raggedright Heterogeneous $\{\theta^l_j,\beta^l_j,U^l_{\text{reset},j}\}$ & \raggedright $f^*$ and target mean per row; one rate per layer & \raggedright \autoref{sec:App_B_Ext_Heterogeneous} & \raggedright S: \autoref{subsubsec:App_C2_SimExtHeterogeneous} \tabularnewline
        \midrule
        \multicolumn{4}{@{}l}{\textit{Extension C: input current} (\autoref{sec:App_B_Ext_InputCurrent})} \\
        \raggedright Residual stream & \raggedright current budget split across streams & \raggedright \autoref{sec:App_B_Ext_ResidualRecurrent} & \raggedright S: \autoref{subsubsec:App_C2_SimExtResidualRecurrent} \tabularnewline
        \raggedright Recurrent stream & \raggedright budget split; source rate $p^l$; diagonal masked & \raggedright \autoref{sec:App_B_Ext_ResidualRecurrent} & \raggedright S: \autoref{subsubsec:App_C2_SimExtResidualRecurrent} \tabularnewline
        \raggedright Convolutional layer & \raggedright tensor view, one row per output channel; mean in the bias & \raggedright \autoref{sec:App_B_Ext_Convolution} & \raggedright S: \autoref{subsubsec:App_C2_SimExtConvolutional}; T: \autoref{subsubsec:App_C2_EmpConvDVSGesture} \tabularnewline
        \bottomrule
    \end{tabular}
\end{table}

\subsection{Fixed-point closure}
\label{sec:App_B_Methodology_FixedPointClosure}

The closure targets the LIF model of \autoref{eq:meth_model_lifneuron}, restated here for layer $l$:
\begin{equation}
    U^l_t = I^l_t + \left(\beta^l U^l_{t-1} + (1-\beta^l)U^l_{\infty}\right)\left(1-S^l_{t-1}\right) + U^l_{\text{reset}}\, S^l_{t-1}, \qquad I^l_t = \mathbf{W}^l_X X^l_t + \mathbf{b}^l_X.
    \label{eq:App_B_FixedPoint_LIF}
\end{equation}
Between spikes and for $\beta^l < 1$ it equals the conventional low-pass form of a leaky integrator with unit DC gain,
\begin{equation*}
    U^l_t = \beta^l U^l_{t-1} + (1-\beta^l)\left(\frac{I^l_t}{1-\beta^l} + U^l_{\infty}\right),
\end{equation*}
whose weights and bias are those of \autoref{eq:App_B_FixedPoint_LIF} divided by $1-\beta^l$. The closure therefore initializes both forms. The low-pass form loses its input at $\beta^l = 1$. \autoref{eq:App_B_FixedPoint_LIF} instead holds on the closed interval $\beta^l \in [0,1]$ and contains the integrate-and-fire neuron at $\beta^l = 1$ (\autoref{sec:App_B_Ext_LIFModels}).

For this model, this subsection states the closure map $\Psi$ of \autoref{sec:Methodology_InitializationMethodology} and the consistency proposition that supports its well-posedness. It closes with $\Psi$ at any target spike rate. The derivation of the first stage of $\Psi$ follows in \autoref{sec:App_B_Methodology_Derivation}.

\subsubsection{The closure map \texorpdfstring{$\Psi$}{Psi}}
\label{subsec:App_B_FixedPoint_ClosureMap}
\label{subsec:App_B_Methodology_Overview}%

For an intermediate layer $l$ with input dimension $D_{\text{in}}$, output dimension $D_{\text{out}}$, neuron hyperparameters $\{\theta^l, \beta^l, U^l_{\text{reset}}\}$, target moments $(\mu_{U^l}, \sigma_{U^l}^2)$ for the membrane potential, and previous-layer spike rate $p^{l-1}$, define the closure map
\begin{equation}
    \Psi:\; (\mu_{U^l}, \sigma_{U^l}^2,\, p^{l-1};\, D_{\text{in}}, D_{\text{out}}, \theta^l, \beta^l, U^l_{\text{reset}})
    \;\longmapsto\;
    (\mu_{\mathbf{W}_X},\, \sigma_{\mathbf{W}_X}^2).
    \label{eq:App_B_FixedPoint_PsiMap}
\end{equation}
$\Psi$ is the composition of two stages:
\begin{enumerate}
    \item[(i)] An inner moment map $f^*:(\mu_{U^l}, \sigma_{U^l}^2) \mapsto (\mu_{\tilde{U}^l_{t-1}}, \sigma^2_{\tilde{U}^l_{t-1}})$ that returns the moments of the membrane recurrence for the given reset value, derived in \autoref{subsec:App_B_Methodology_Synthesis} via right-truncated Gaussian theory.
    \item[(ii)] A closed-form weight-moment algorithm that equates the input-current moments of \autoref{eq:meth_IniDIStributionAssumptions} with the required moments of \autoref{eq:meth_IniMeth_RequiredCurrent} for an i.i.d.\ Bernoulli input of rate $p^{l-1}$ with a Binomial spike count.
\end{enumerate}

For a given target, stage~(i) depends only on the neuron model and its hyperparameters. Stage~(ii) depends only on the operator that forms the input current. The two stages meet in the per-neuron moments of that current (\autoref{eq:App_B_Ext_TargetCurrentMoments}). Each extension of this appendix changes one stage or evaluates $\Psi$ per neuron (\autoref{tab:App_B_Ext_Composition}).

\paragraph{Weight construction.} The orthogonal construction of \autoref{eq:meth_IniMeth_COMPLETE} turns the output of $\Psi$ into a weight matrix. We draw its orthogonal base $\mathbf{W}^{l}_{X,\perp}$ as the sign-corrected Q factor of the QR decomposition of a Gaussian matrix, as \texttt{init.\allowbreak orthogonal\_} of PyTorch~\citep{PytorchNEURIPS2019_9015} does. For $D_{\text{out}} \leq D_{\text{in}}$ its rows are orthonormal. For $D_{\text{out}} > D_{\text{in}}$ the base has rank $D_{\text{in}} < D_{\text{out}}$, and the squared norm of each row follows $\mathrm{Beta}\big(D_{\text{in}}/2, (D_{\text{out}}-D_{\text{in}})/2\big)$ with mean $D_{\text{in}}/D_{\text{out}}$. The indicator term of \autoref{eq:meth_IniMeth_COMPLETE} applies the aspect-ratio correction $\sqrt{D_{\text{out}}/D_{\text{in}}}$, which restores the unit row norm in expectation. \autoref{eq:meth_IniMeth_COMPLETE} states this aspect-ratio correction explicitly for analytical completeness. Our implementation instead standardizes each row to zero mean and unit norm before the scaling and the shift. This restores the norm exactly for every row and takes the place of the factor, since applying both would multiply the input variance by $D_{\text{out}}/D_{\text{in}}$.

\subsubsection{Consistency proposition}
\label{subsec:App_B_FixedPoint_Proposition}

\begin{quote}
\textit{Proposition (informal).} Under assumptions (A1)--(A6) of \autoref{sec:Methodology_InitializationMethodology}, applying $\Psi(\mu_{U^l}, \sigma_{U^l}^2, p^{l-1};\, \cdot)$ to the LIF dynamics of \autoref{eq:App_B_FixedPoint_LIF} yields a membrane potential at layer $l$ whose first two moments equal the target $(\mu_{U^l}, \sigma_{U^l}^2)$. This target sets the spike rate $p^l = 1 - \Phi(\alpha)$ at $\alpha = (\theta^l - \mu_{U^l})/\sigma_{U^l}$. With $p^{l-1} = p^l = p$ it is a fixed point of $\Psi$ along both the temporal axis (consecutive time steps share the same distribution) and the spatial axis (consecutive layers share the same Bernoulli rate). The default $(\mu_{U^l}, \sigma_{U^l}^2) = (\theta^l, 1)$ with $p = 50\%$ is its case $\alpha = 0$.
\end{quote}

The proposition is informal because the LIF update defines a regime-switching auto-regressive process. This process is not Gaussian at any finite $t$, so the fixed point holds in the moment-matching sense under (A1)--(A2). \autoref{fig:App_B_meth_KLconvergenceU2Gaussian} reports the remaining gap to the target distribution, and \autoref{subsec:App_B_FixedPoint_CLTGaussianization} justifies (A1).

Along the spatial axis the previous layer supplies the input that (A5) assumes. This input has three properties: a common rate, identical distribution and independence across neurons. It is therefore stricter than a general multivariate Bernoulli input, which permits unequal rates and correlations across neurons. These properties let each entry $s_m \sim \mathrm{Ber}(p^{l-1})$ give the input vector $S^{l-1}_t \sim \mathrm{Ber}(p^{l-1})^{\otimes D_{\text{in}}}$, whose $L_1$ norm or spike count $\lVert S^{l-1}_t \rVert_1 = \sum_m s_m$ is Binomial. For $D_{\text{out}} \leq D_{\text{in}}$ the mutually orthogonal rows of the base $\mathbf{W}^{l}_{X,\perp}$ of \autoref{eq:meth_IniMeth_COMPLETE} keep the input currents of distinct neurons nearly uncorrelated (A4). They do not make them independent, which the input $X^l_t$ shared by all neurons precludes. Departures from each property are tested in \autoref{subsubsec:App_C2_SimInputAssumption}.

\subsubsection{Any target spike rate}
\label{sec:App_B_Ext_TargetRate}

$\Psi$ holds for any target spike rate $p^l \in (0,1)$, of which the main text uses the default $p^l = 50\%$ of objective~(B). The rate enters $\Psi$ twice. The layer's own rate $p^l$ fixes the target mean, the inverse Mills ratio $r$ and the recurrence moments. The upstream rate $p^{l-1}$ fixes the Binomial factors of the weight moments. Layers may therefore use different rates. This case is not evaluated here. Under (A1)--(A2) a neuron whose membrane potential follows $\mathcal{N}(\mu_{U^l}, \sigma^2_{U^l})$ spikes with probability $p^l = 1 - \Phi(\alpha)$ at $\alpha = (\theta^l - \mu_{U^l})/\sigma_{U^l}$. Inverting this relation for a requested rate at a chosen scale $\sigma_{U^l}$ gives
\begin{equation}
    \alpha = \Phi^{-1}(1-p^l), \qquad \mu_{U^l} = \theta^l - \sigma_{U^l}\,\alpha, \qquad r = \frac{\phi(\alpha)}{\Phi(\alpha)},
    \label{eq:App_B_Ext_GeneralRateTarget}
\end{equation}
a target mean displaced from the threshold. With $p^{l-1} = p^l$ this target is a fixed point in the sense of the proposition (\autoref{subsec:App_B_FixedPoint_Proposition}). Equating the input-current moments of \autoref{eq:meth_IniDIStributionAssumptions} with the required moments of \autoref{eq:meth_IniMeth_RequiredCurrent} at this target gives the weight moments
\begin{equation}
    \mu_{\mathbf{W}_X} = \frac{\mu_{U^l} - \mu_{\tilde{U}^l_{t-1}}}{p^{l-1}\, D_{\text{in}}}, \qquad
    \sigma^2_{\mathbf{W}_X} = \frac{\sigma^2_{U^l} - \sigma^2_{\tilde{U}^l_{t-1}}}{D_{\text{in}}\, p^{l-1}\left(1-p^{l-1}\right)} - \mu^2_{\mathbf{W}_X},
    \label{eq:App_B_Ext_GeneralRateWeightMoments}
\end{equation}
Their numerators are the per-neuron target moments of the input current (\autoref{eq:App_B_Ext_TargetCurrentMoments}). At $\alpha = 0$ they reduce to \autoref{eq:meth_IniMeth_Wmoments}, and no other step of the derivation changes. The orthogonal construction of \autoref{eq:meth_IniMeth_COMPLETE} is unchanged. The closure is admissible whenever \autoref{eq:App_B_Ext_GeneralRateWeightMoments} returns $\sigma^2_{\mathbf{W}_X} > 0$, which requires at least $\sigma^2_{\tilde{U}^l_{t-1}} < \sigma^2_{U^l}$. Assumptions (A1)--(A2) are validated at $p^l = 50\%$ in \autoref{subsec:App_B_methodology_GaussianDistributionNote}. At other rates the evidence is the forward propagation of \autoref{subsubsec:App_C2_SimReferenceRates}.

The default $p = 50\%$ is the maximum-entropy Bernoulli rate of objective~(B). It assumes nothing about the data beyond the binary code. The empirical evaluation therefore fixes this rate once and in advance for every paradigm (\autoref{subsec:App_Results_Empirical}). Its configurations (4) and (5) are the closed form at the targets $U_t \sim \mathcal{N}(0,1)$ and $U_t \sim \mathcal{N}(\theta,1)$. For $\theta = 1$ these are $\alpha = 1$ and $\alpha = 0$, i.e., $p \approx 0.159$ and $p = 50\%$ (\autoref{tab:res_EmpiricalMain}). Two operating points do not locate an optimum, and we do not claim that $p = 50\%$ is optimal for every task. A task likely admits a better operating point. Its choice may involve a trade-off between task performance and inference energy cost~\citep{li2021towardsBIOPLAUSIBLE}. A practitioner with such knowledge substitutes that rate into \autoref{eq:App_B_Ext_GeneralRateTarget} and \autoref{eq:App_B_Ext_GeneralRateWeightMoments}. The closure then holds this rate per neuron in each layer. The rate set at initialization is also not the trained rate~\citep{herranz-celotti_stabilizing_2024} and activity regularization as an auxiliary loss can further shape spike rates during training~\citep{guo2022lossIMLOSS}. Energy consumption and the spike rates of trained networks are not measured in this work.

\subsection{Derivation of the recurrence moments}
\label{sec:App_B_Methodology_Derivation}
\label{subsec:App_B_FixedPoint_Machinery}%

This subsection derives the inner step $f^*$ of the closure $\Psi$ (\autoref{eq:App_B_FixedPoint_PsiMap}) for the hard-reset LIF neuron of \autoref{eq:meth_model_lifneuron}. It details the four analytical steps of \autoref{sec:Methodology_InitializationMethodology}. The membrane recurrence first decomposes into two mutually exclusive spike clauses (\autoref{subsec:App_B_Methodology_Interdependence}). The masked moments of the recursive clause then relate to truncated moments (\autoref{subsec:App_B_Methodology_MomentsRecursive}). The deterministic reset (A6) reduces the reset clause to a scaled Bernoulli variable (\autoref{subsec:App_B_Methodology_MomentsReset}). The coupling of the two clauses follows in \autoref{subsec:App_B_Methodology_Covariance}. Truncated-Gaussian moments under (A1)--(A2) then close the system (\autoref{subsec:App_B_Methodology_Synthesis}). The derivation holds for any target $(\mu_{U^l}, \sigma^2_{U^l})$ and hence for any target spike rate (\autoref{sec:App_B_Ext_TargetRate}). It assumes homogeneous hyperparameters within a layer, and \autoref{sec:App_B_Ext_Heterogeneous} lifts this restriction. The choice of the reset value is discussed in \autoref{subsec:App_B_methodology_ResetValue}.

\subsubsection{Inter-dependence structure and decomposed expectation and variance}
\label{subsec:App_B_Methodology_Interdependence}

The membrane recurrence $\tilde{U}^l_{t-1}$ depends on the previous spike state $S^l_{t-1}$ through two mutually exclusive clauses whose union covers the sample space:
\begin{equation*}
    \begin{aligned}
    \tilde{U}^l_{t-1} &&\propto \begin{cases}U^l_{t-1} & \text { if } \,\,(1-S^l_{t-1})=1 \\ U^l_{\text{reset}} & \text { if } \,\,S^l_{t-1}=1\end{cases} \\
     \text{with,} && \\
     &&\mathbb{P}(S^l_{t-1}) \cap \mathbb{P}((1-S^l_{t-1})) &&&= \emptyset \\
     &&\mathbb{P}(S^l_{t-1} = 0) \cup \mathbb{P}(S^l_{t-1} = 1) &&&= 1 \\
    \end{aligned}
\end{equation*}
The proportional symbol omits constants to emphasize the spike-induced switch between $U^l_{t-1}$ and $U^l_{\text{reset}}$. We treat these as the two recurrence components and assume that neither is correlated with the new input current $I^l_t$ at neuron-specific level in intermediate layers; the deterministic hard reset makes $\mathrm{Cov}(I^l_t, U^l_{\text{reset}}) = 0$ by construction. The two spike clauses are however not independent of each other. The full inter-dependence structure is
\begin{align}
        (I): \operatorname{Cov}(I^l_t, U^l_{t-1}) &\approx 0 \label{eq:App_B_independenceStructure} \\
        &\hspace{6em}\text{(past \& new information)} \notag \\
        (II): \operatorname{Cov}(I^l_t, U^l_{\text{reset}}) &= 0 \notag \\
        &\hspace{6em}\text{(deterministic reset)} \notag \\
        (III): \operatorname{Cov}(I^l_t, U^l_{\infty}) &= 0 \notag \\
        &\hspace{6em}\text{(deterministic steady-state)} \notag \\
        \text{which implies,} & \notag \\
        (IV)\,\, \operatorname{Cov}(I^l_t, \tilde{U}^l_{t-1}) &\approx 0 \notag \\
        &\hspace{6em}\text{(consequence of former)} \notag \\
        \text{and we note that,} & \notag \\
        (V): \operatorname{Cov}\big((1-S^l_{t-1})\cdot U^l_{t-1},\, S^l_{t-1} \cdot U^l_{\text{reset}}\big) &\neq 0 \notag \\
        &\hspace{6em}\text{(non-zero inter-clause dependence)} \notag
\end{align}
The neuron hyperparameters $\{\theta^l, \beta^l, U^l_{\infty}, U^l_{\text{reset}}\}$ are taken deterministic; we set $U^l_{\infty}=0$ throughout, by convention. The decomposed expectation of $U^l_t$ then follows by linearity:
\begin{align}
        \mathbb{E}[U^l_{t}] &=  \mathbb{E}[I^l_t] + \mathbb{E}[\tilde{U}^l_{t-1}] \label{eq:App_B_ExpectationDecomposed} \\
        &=  \mathbb{E}[I^l_t] + \mathbb{E}\left[\left(\beta^l U^l_{t-1} + (1-\beta^l)U^l_{\infty}\right)\left(1-S_{t-1}^l\right)+U^l_{\text{reset}} S_{t-1}^l\right] \notag \\
        &=  \mathbb{E}[I^l_t] + \mathbb{E}\left[\left(\beta^l U^l_{t-1} + (1-\beta^l)U^l_{\infty}\right)\left(1-S_{t-1}^l\right)\right]+\mathbb{E}\left[U^l_{\text{reset}} S_{t-1}^l\right] \notag \\
        &\hspace{6em}\text{(split clauses)} \notag \\
        &=  \mathbb{E}[I^l_t] + \mathbb{E}\left[\beta^l U^l_{t-1}\left(1-S_{t-1}^l\right)\right]+\mathbb{E}\left[U^l_{\text{reset}} S_{t-1}^l\right] \notag \\
        &\hspace{6em}\text{(deterministic $U^l_{\infty}= 0$)} \notag \\
        &=  \mathbb{E}[I^l_t] + \beta^l\mathbb{E}\left[U^l_{t-1}\left(1-S_{t-1}^l\right)\right]+U^l_{\text{reset}} \mathbb{E}\left[S_{t-1}^l\right] \notag \\
        &\hspace{6em}\text{(deterministic $\{\beta^l, U^l_{\text{reset}}\}$)} \notag \\
        &=  \mathbb{E}[I^l_t] + \beta^l\mathbb{E}\left[U^l_{t-1}\left(1-S_{t-1}^l\right)\right]+U^l_{\text{reset}} \mathbb{P}(S_{t-1}^l= 1) \notag \\
        &\hspace{6em}\text{($\mathbb{E}[S]=\mathbb{P}(S=1)\cdot 1$ for Bernoulli)} \notag \\
        &\text{The recursive membrane potential's expectation can now be defined as,} \notag \\
        & \quad \rightarrow \mathbb{E}[\tilde{U}^l_{t-1}] = \beta^l\mathbb{E}\left[U^l_{t-1}\left(1-S_{t-1}^l\right)\right]+U^l_{\text{reset}} \mathbb{P}(S_{t-1}^l= 1) \notag
\end{align}
where $\mathbb{E}[U^l_{t-1}(1-S_{t-1}^l)]$ is the masked expectation of the previous membrane potential, derived in \autoref{subsec:App_B_Methodology_MomentsRecursive}. The decomposed variance follows analogously:
\begin{align}
        \operatorname{Var}(U^l_{t}) &=  \operatorname{Var}(I^l_t) + \operatorname{Var}(\tilde{U}^l_{t-1}) \label{eq:App_B_VarianceDecomposed} \\
        &\hspace{6em}\text{(independence of input and recurrence)} \notag \\
        &=  \operatorname{Var}(I^l_t) + \operatorname{Var}\left(\left(\beta^l U^l_{t-1} + (1-\beta^l)U^l_{\infty}\right)\left(1-S_{t-1}^l\right)+U^l_{\text{reset}} S_{t-1}^l\right) \notag \\
        &=  \operatorname{Var}(I^l_t) + \operatorname{Var}\left(\left(\beta^l U^l_{t-1} + (1-\beta^l)U^l_{\infty}\right)\left(1-S_{t-1}^l\right)\right)+\operatorname{Var}\left(U^l_{\text{reset}} S_{t-1}^l\right) \notag \\
        &\quad + 2 \cdot \operatorname{Cov}\big((\beta^l U_{t-1}^l + (1-\beta^l)U_\infty^l)(1 - S_{t-1}^l)\, \, \, , \, \,U^l_{\text{reset}} S_{t-1}^l\big) \notag \\
        &\hspace{6em}\text{(expand variance of recurrence)} \notag \\
        &=  \operatorname{Var}(I^l_t) + \operatorname{Var}\left(\beta^l U^l_{t-1}\left(1-S_{t-1}^l\right)\right)+\operatorname{Var}\left(U^l_{\text{reset}} S_{t-1}^l\right) \notag \\
        &\quad + 2 \cdot \operatorname{Cov}\big(\beta^l U_{t-1}^l(1 - S_{t-1}^l)\, \, \, , \, \,U^l_{\text{reset}} S_{t-1}^l\big) \notag \\
        &\hspace{6em}\text{(deterministic $U^l_{\infty}= 0$)} \notag \\
        &=  \operatorname{Var}(I^l_t) + (\beta^l)^2\cdot\operatorname{Var}\left(U^l_{t-1}\left(1-S_{t-1}^l\right)\right)+(U^l_{\text{reset}})^2\cdot \operatorname{Var}\left(S_{t-1}^l\right) \notag \\
        &\quad + 2 \cdot \beta^l \cdot U^l_{\text{reset}}\cdot \operatorname{Cov}\big( U_{t-1}^l(1 - S_{t-1}^l)\, \, \, , \, \, S_{t-1}^l\big) \notag \\
        &\hspace{6em}\text{(deterministic $\{\beta^l, U^l_{\text{reset}}\}$)} \notag \\
        &\text{The recursive membrane potential's variance can now be defined as,} \notag \\
        & \quad \rightarrow \operatorname{Var}(\tilde{U}^l_{t-1}) = (\beta^l)^2\cdot\operatorname{Var}\left(U^l_{t-1}\left(1-S_{t-1}^l\right)\right)+(U^l_{\text{reset}})^2\cdot \operatorname{Var}\left(S_{t-1}^l\right) \notag \\
        & \quad \quad \quad \quad \quad \quad \quad + 2 \cdot \beta^l \cdot U^l_{\text{reset}}\cdot \operatorname{Cov}\big( U_{t-1}^l(1 - S_{t-1}^l)\, \, \, , \, \, S_{t-1}^l\big) \notag
\end{align}
The three terms capture the masked-recurrence variance, the Bernoulli-distributed reset variance, and the covariance between the mutually exclusive spike-induced clauses. The remaining subsections express each in closed form as a function of known parameters only.

\subsubsection{Moments of the recursive membrane potential clause}
\label{subsec:App_B_Methodology_MomentsRecursive}

The masked recurrence $(1-S^l_{t-1})U^l_{t-1}$ is non-zero only when no spike occurred at $t-1$:
\begin{equation*}
        U^l_{t-1}(1-S^l_{t-1}) = \begin{cases}U^l_{t-1} & \text { if } (1-S^l_{t-1})=1 \\ 0 & \text { if } (1-S^l_{t-1})=0\end{cases}
\end{equation*}

This is a \textit{masked} random variable: a continuous variable times a Bernoulli mask, with non-trivial probability mass at zero. It is not equivalent to a truncated variable, but the law of total probability links the two:
\begin{align}
        \mathbb{E}[U^l_{t-1}(1-S^l_{t-1})] &\neq \mathbb{E}[U^l_{t-1} \,|\, (1-S^l_{t-1}) = 1] \label{eq:App_B_ExceptationMaskedRecurrenceTerm} \\
        &\hspace{6em}\text{(masked $\neq$ truncated)} \notag \\
        \mathbb{E}[U^l_{t-1}(1-S^l_{t-1})] &= \mathbb{P}((1-S^l_{t-1}) = 1) \cdot \mathbb{E}[U^l_{t-1} (1-S^l_{t-1}) \,|\, (1-S^l_{t-1}) = 1] \notag \\
        &\quad + \mathbb{P}((1-S^l_{t-1}) = 0) \cdot \mathbb{E}[U^l_{t-1} (1-S^l_{t-1}) \,|\, (1-S^l_{t-1}) = 0] \notag \\
        &\hspace{6em}\text{(law of total probability)} \notag \\
        &= \mathbb{P}((1-S^l_{t-1}) = 1) \cdot \mathbb{E}[U^l_{t-1} \cdot 1  \,|\, (1-S^l_{t-1}) = 1] \notag \\
        &\quad + \mathbb{P}((1-S^l_{t-1}) = 0) \cdot \mathbb{E}[U^l_{t-1} \cdot 0 \,|\, (1-S^l_{t-1}) = 0] \notag \\
        &\hspace{6em}\text{(substitute $(1-S^l_{t-1})$ condition)} \notag \\
         &= \mathbb{P}((1-S^l_{t-1}) = 1) \cdot \mathbb{E}[U^l_{t-1} \,|\, (1-S^l_{t-1}) = 1] + 0 \notag \\
         &\hspace{6em}\text{(rewritten)} \notag \\
         &= \mathbb{P}((1-S^l_{t-1}) = 1) \cdot \mathbb{E}[U^l_{t-1} \,|\, U^l_{t-1}<\theta^l] \notag \\
         &\hspace{6em}\text{(masked relationship to truncated)} \notag
\end{align}
i.e., the marginal masked expectation equals the probability of no spike times the truncated expectation conditional on $U^l_{t-1} < \theta^l$.

The variance follows from the law of total variance (Eve's law), which decomposes the total into a within-group component (the average truncated variance under the mask) and a between-group component (the variance of the conditional means). Combined with the inter-dependence structure of \autoref{eq:App_B_independenceStructure}:
\begin{align}
        \operatorname{Var}(U^l_{t-1}(1-S^l_{t-1}))&=\mathbb{E}\left[\left(U^l_{t-1}(1-S^l_{t-1})\right)^2\right]-\left(\mathbb{E}[U^l_{t-1}(1-S^l_{t-1})]\right)^2 \label{eq:App_B_VarianceMaskedRecurrenceTerm} \\
        &\hspace{6em}\text{(variance definition)} \notag \\
        \operatorname{Var}(U^l_{t-1}(1-S^l_{t-1}))&=\mathbb{E}[\operatorname{Var}(U^l_{t-1}(1-S^l_{t-1}) \mid (1-S^l_{t-1}))] \notag \\
        &\quad +\operatorname{Var}(\mathbb{E}[U^l_{t-1}(1-S^l_{t-1}) \mid (1-S^l_{t-1})]) \notag \\
        &\hspace{6em}\text{(law of total variance)} \notag \\
        &=\mathbb{P}((1-S^l_{t-1}) = 1) \cdot  \operatorname{Var}(U^l_{t-1} \mid U^l_{t-1}<\theta^l) \notag \\
        &\quad + \mathbb{P}((1-S^l_{t-1}) = 1) \cdot \mathbb{P}((1-S^l_{t-1}) = 0) \cdot \left(\mathbb{E}[U^l_{t-1} \mid U^l_{t-1}<\theta^l]\right)^2 \notag \\
        &\hspace{6em}\text{(*masked relationship to truncated)} \notag \\
        \text{Whose} &\text{ terms were separated through the clauses of $S^l_{t-1}$,} \notag \\
        \text{(and} &\text{ simplified through substitution of conditionals)} \notag \\
        \operatorname{Var}&\left(U^l_{t-1}(1-S^l_{t-1}) \mid (1-S^l_{t-1})=1\right)=\operatorname{Var}(U^l_{t-1} \mid U^l_{t-1}<\theta^l), \notag \\
        \operatorname{Var}&\left(U^l_{t-1}(1-S^l_{t-1}) \mid (1-S^l_{t-1})=0\right)=0, \notag \\
        \mathbb{E}&[U^l_{t-1}(1-S^l_{t-1}) \mid (1-S^l_{t-1})=1]=\mathbb{E}[U^l_{t-1} \mid U^l_{t-1}<\theta^l], \notag \\
        \mathbb{E}&[U^l_{t-1}(1-S^l_{t-1}) \mid (1-S^l_{t-1})=0]=0, \notag
\end{align}
where the asterisk marks omitted intermediate steps. Those steps decompose the nested expectation and variance into the components below; the nested expectation reads
\begin{align*}
        \mathbb{E}[\operatorname{Var}(U^l_{t-1}(1-S^l_{t-1}) \mid (1-S^l_{t-1}))] &= \\
        &\quad \mathbb{P}((1-S^l_{t-1}) = 1) \cdot  \operatorname{Var}(U^l_{t-1} \mid U^l_{t-1}<\theta^l) \\
        &\quad + \mathbb{P}((1-S^l_{t-1}) = 0) \cdot \operatorname{Var}(U^l_{t-1} \mid U^l_{t-1} \geq\theta^l) \\
        &\hspace{6em}\text{(law of total probability)}\\
        &=\mathbb{P}((1-S^l_{t-1}) = 1) \cdot  \operatorname{Var}(U^l_{t-1} \mid U^l_{t-1}<\theta^l) \\
        &\quad + \mathbb{P}((1-S^l_{t-1}) = 0) \cdot 0 \\
        &\hspace{6em}\text{(substitution of known super-threshold} \\
        &\hspace{6em}\text{variance equal to zero)}\\
        &= \mathbb{P}((1-S^l_{t-1}) = 1) \cdot  \operatorname{Var}(U^l_{t-1} \mid U^l_{t-1}<\theta^l) \\
        &\hspace{6em}\text{(sub-result nested expectation)}
\end{align*}
using the law of total probability and the fact that $\operatorname{Var}(U^l_{t-1} \mid U^l_{t-1} \geq \theta^l) = 0$ in the supra-threshold regime under the hard-reset model. The nested variance follows analogously:
\begin{align*}
            \rlap{$\displaystyle \operatorname{Var}(\mathbb{E}[U^l_{t-1}(1-S^l_{t-1}) \mid (1-S^l_{t-1})]) =$} & \\
           &\quad \sum_{s \in\{0,1\}} \mathbb{P}\left(S^l_{t-1}=s\right) \cdot \big(\mathbb{E}[U^l_{t-1}(1-S^l_{t-1}) \mid S^l_{t-1}=s]  -\mathbb{E}[U^l_{t-1}(1-S^l_{t-1})]\big)^2 \\
           &\hspace{6em}\text{(law of total probability \& two-point law for variance)}\\
           & =\mathbb{P}((1-S^l_{t-1})=1)\cdot\left(\mathbb{E}\left[U^l_{t-1} \mid (1-S^l_{t-1})=1\right]-\mathbb{E}[U^l_{t-1}(1-S^l_{t-1})]\right)^2 \\
           &\hspace{6em}\text{(substitution of masked clause)} \\
           & \quad +\mathbb{P}((1-S^l_{t-1})=0)\cdot\left(0-\mathbb{E}[U^l_{t-1}(1-S^l_{t-1})]\right)^2 \\
           &\hspace{6em}\text{(use zero super-threshold expectation)}\\
           &\text{where we substitute the masked to truncated expectation relationship,}\\
           & =\mathbb{P}((1-S^l_{t-1})=1)\cdot\left(\mathbb{P}((1-S^l_{t-1})=0) \cdot \mathbb{E}\left[U^l_{t-1} \mid (1-S^l_{t-1})=1\right]\right)^2 \\
           &\hspace{6em}\text{(conditional - marginal = conj. conditional)}\\
           &\quad +\mathbb{P}((1-S^l_{t-1})=0)\cdot\left(\mathbb{P}((1-S^l_{t-1})=1) \cdot \mathbb{E}\left[U^l_{t-1} \mid (1-S^l_{t-1})=1\right]\right)^2 \\
           &\hspace{6em}\text{(masked to truncated relationship)} \\
            & =\mathbb{P}((1-S^l_{t-1})=1) \cdot  \mathbb{P}((1-S^l_{t-1})=0)^2\cdot\left(\mathbb{E}\left[U^l_{t-1} \mid (1-S^l_{t-1})=1\right]\right)^2\\
            &\quad +\mathbb{P}((1-S^l_{t-1})=0) \cdot  \mathbb{P}((1-S^l_{t-1})=1)^2\cdot\left(\mathbb{E}\left[U^l_{t-1} \mid (1-S^l_{t-1})=1\right]\right)^2 \\
            &\hspace{6em}\text{(extract probabilities from squared expressions)} \\
            & =\mathbb{P}((1-S^l_{t-1})=0) \cdot  \mathbb{P}((1-S^l_{t-1})=1)\cdot\left(\mathbb{E}\left[U^l_{t-1} \mid (1-S^l_{t-1})=1\right]\right)^2\\
            &\quad \cdot(\mathbb{P}((1-S^l_{t-1})=0)+\mathbb{P}((1-S^l_{t-1})=1)) \\
            &\hspace{6em}\text{(merge split terms into single term)}\\
            & =\mathbb{P}((1-S^l_{t-1})=0) \cdot  \mathbb{P}((1-S^l_{t-1})=1)\cdot\left(\mathbb{E}\left[U^l_{t-1} \mid (1-S^l_{t-1})=1\right]\right)^2 \cdot 1 \\
            &\hspace{6em}\text{(sum of spike clauses equals one i.e., the total probability space)}\\
            & =\mathbb{P}((1-S^l_{t-1})=0) \cdot  \mathbb{P}((1-S^l_{t-1})=1)\cdot\left(\mathbb{E}\left[U^l_{t-1} \mid (1-S^l_{t-1})=1\right]\right)^2 \\
            &\hspace{6em}\text{(sub-result nested variance)}
\end{align*}
using the marginal masked expectation from \autoref{eq:App_B_ExceptationMaskedRecurrenceTerm}.

\subsubsection{Moments of the membrane potential's reset clause}
\label{subsec:App_B_Methodology_MomentsReset}

The reset clause $S^l_{t-1}U^l_{\text{reset}}$ is non-zero only when a spike occurred at $t-1$:
\begin{equation*}
        U^l_{\text{reset}} \cdot S^l_{t-1} = \begin{cases} 0  & \text { if } S^l_{t-1}=0 \\ U^l_{\text{reset}} & \text { if } S^l_{t-1}=1\end{cases}
\end{equation*}

For deterministic $U^l_{\text{reset}}$, the clause expectation and variance are scaled Bernoulli moments conditioned on the threshold-crossing probability:
\begin{align*}
        \mathbb{E}[U^l_{\text{reset}} S^l_{t-1}] &= U^l_{\text{reset}}\cdot \mathbb{E}[S^l_{t-1}] \\
        &= U^l_{\text{reset}}\cdot \mathbb{P}(S^l_{t-1}=1)\\
        &= U^l_{\text{reset}}\cdot \mathbb{P}(U^l_{t-1} > \theta^l)\\
        \operatorname{Var}(U^l_{\text{reset}} S^l_{t-1}) &= (U^l_{\text{reset}})^2 \cdot \operatorname{Var}(S^l_{t-1}) \\
        &= (U^l_{\text{reset}})^2\cdot \left(\mathbb{P}(S^l_{t-1}=1)\cdot(1-\mathbb{P}(S^l_{t-1}=1))\right)\\
        &= (U^l_{\text{reset}})^2\cdot \left(\mathbb{P}(U^l_{t-1} \geq \theta^l)\cdot(1-\mathbb{P}(U^l_{t-1} \geq \theta^l))\right)
\end{align*}
These reduce to closed form once $\mathbb{P}(U^l_{t-1} \geq \theta^l)$ is supplied by truncated-Gaussian theory under (A1).

\subsubsection{Covariance of the spike-induced clauses}
\label{subsec:App_B_Methodology_Covariance}

The covariance term in \autoref{eq:App_B_VarianceDecomposed} expands by linearity of expectation:
\begin{align}
        \rlap{$\displaystyle \operatorname{Cov}\big(U^l_{t-1}(1-S^l_{t-1}),\, U^l_{\text{reset}}S^l_{t-1}\big) =$} & \label{eq:App_B_MaskedcovarianceToTruncated} \\
        &\quad \mathbb{E}\left[(U^l_{t-1}(1-S^l_{t-1}))\cdot(U^l_{\text{reset}}S^l_{t-1})\right] \notag \\
        &\quad - \mathbb{E}\left[(U^l_{t-1}(1-S^l_{t-1}))\right] \cdot \mathbb{E}\left[U^l_{\text{reset}}S^l_{t-1}\right] \notag \\
        &\hspace{6em}\text{(linearity of expectation)} \notag \\
        &= 0 - \mathbb{E}\left[(U^l_{t-1}(1-S^l_{t-1}))\right] \cdot \mathbb{E}\left[U^l_{\text{reset}}S^l_{t-1}\right] \notag \\
        &\hspace{6em}\text{(mutual exclusivity: $(1-s)\cdot s = 0$)} \notag \\
        &= - \mathbb{E}\left[(U^l_{t-1}(1-S^l_{t-1}))\right] \cdot U^l_{\text{reset}} \mathbb{E}\left[S^l_{t-1}\right] \notag \\
        &\hspace{6em}\text{(deterministic $U^l_{\text{reset}}$)} \notag \\
        &= - \mathbb{E}\left[(U^l_{t-1}(1-S^l_{t-1}))\right] \cdot U^l_{\text{reset}} \mathbb{P}\left(S^l_{t-1}=1\right) \notag \\
        &\hspace{6em}\text{(swap expectation with probability)} \notag \\
        &\text{Substituting the masked-to-truncated expectation relationship,} \notag \\
        &=  -\mathbb{P}((1-S^l_{t-1}) = 1) \cdot \mathbb{E}[U^l_{t-1} \,|\, U^l_{t-1}<\theta^l] \cdot U^l_{\text{reset}} \mathbb{P}\left(S^l_{t-1}=1\right) \notag \\
        &=  - U^l_{\text{reset}} \cdot \mathbb{P}\left(S^l_{t-1}=1\right) \cdot \mathbb{P}((1-S^l_{t-1}) = 1) \cdot \mathbb{E}[U^l_{t-1} \,|\, U^l_{t-1}<\theta^l] \notag \\
        &\hspace{6em}\text{(re-arrange)} \notag
\end{align}
which collects terms already obtained for the masked moments.

\subsubsection{Synthesis -- maintaining a steady-state distribution}
\label{subsec:App_B_Methodology_Synthesis}

The masked moments and covariance derived above reduce the moments of $\tilde{U}^l_{t-1}$ to combinations of three quantities,
\begin{equation}
    \left\{\mathbb{P}(S^l_{t-1}=1), \quad \mathbb{E}[U^l_{t-1} \,|\, U^l_{t-1}<\theta^l], \quad \operatorname{Var}(U^l_{t-1} \,|\, U^l_{t-1}<\theta^l)\right\}
    \label{eq:App_B_MomentsToBeFound}
\end{equation}
i.e., the masking probability and the truncated mean and variance of the previous membrane potential. The complementary mask probability follows from $\mathbb{P}(S^l_{t-1}=0) + \mathbb{P}(S^l_{t-1}=1) = 1$.

To close the moment system we invoke (A1) Gaussianity of $U^l_t$ and (A2) stationarity in $t$. The LIF dynamics in \autoref{eq:meth_model_lifneuron} are strictly non-Gaussian (a regime-switching mixture); (A1)--(A2) are justified theoretically and validated empirically in \autoref{subsec:App_B_methodology_GaussianDistributionNote}. Stationarity (A2) extends (A1) across time, giving $U^l_{t-1} \overset{d}{=} U^l_t$:
\begin{align}
        U^l_{t} &\sim \mathcal{N}\left(\mu_{U^l_{t}}\,,\, \sigma^2_{U^l_{t}}\right) \label{eq:App_B_UsteadyStateDis} \\
        &\hspace{6em}\text{(assumed Gaussian distribution)} \notag \\
        U^l_{t} &\sim \mathcal{N}\left(\mu_{U^l}\,,\, \sigma^2_{U^l}\right) \notag \\
        &\hspace{6em}\text{(assumed stationary/steady-state distribution)} \notag \\
        \text{this implies} &\text{ the same relationship for \textbf{any} time step, i.e., } \notag \\
        U^l_{t-1} &\sim \mathcal{N}\left(\mu_{U^l}\,,\, \sigma^2_{U^l}\right) \notag \\
        &\hspace{6em}\text{(extension of assumed Gaussian distribution across time)} \notag \\
        s.t. & \,\, U^l_{t-1} \overset{d}{=}U^l_{t}. \notag \\
        &\hspace{6em}\text{(equality of distributions between consecutive time steps)} \notag
\end{align}

Under \autoref{eq:App_B_UsteadyStateDis} the three quantities of \autoref{eq:App_B_MomentsToBeFound} have closed-form truncated-Gaussian expressions. (A2) is not asserted blindly: the construction below identifies the conditions on $I^l_t$ and $\tilde{U}^l_{t-1}$ that reinforce stationarity, rather than treating it as exogenously given.

For $U^l_{t} \sim \mathcal{N}(\mu_{U^l}, \sigma^2_{U^l})$, the right-truncated Gaussian moments at threshold $\theta^l$ are
\begin{align*}
    \mathbb{E}[U^l_{t-1} \,|\, (1-S^l_{t-1}) = 1] &= \left( \mu_{U^l} - r \sigma_{U^l}  \right) \\
    &\hspace{6em}\text{(right-truncated Gaussian expectation)}\\
     \operatorname{Var}(U^l_{t-1} \,|\, (1-S^l_{t-1}) = 1) &= \sigma_{U^l}^2 \left( 1 - \alpha r - r^2 \right) \\
    &\hspace{6em}\text{(right-truncated Gaussian variance)}\\
     \text{where, }\quad \quad\quad \quad\quad \quad& \\
    r & = \frac{\phi(\alpha)}{\Phi(\alpha)} \\
    &\hspace{6em}\text{(inverse \textit{Mills ratio} $r$, adjusted for $U^l_{t-1} < \theta^l$)}\\
    \alpha &= \frac{\theta^l - \mu_{U^l}}{\sigma_{U^l}} \\
    &\hspace{6em}\text{(normalized threshold)}\\
    \phi(\alpha) & = \frac{1}{\sqrt{2\pi}} e^{-\frac{1}{2}\alpha^2} \\
    &\hspace{6em}\text{(standard Gaussian PDF)}\\
    \quad \Phi(\alpha)&= \int_{-\infty}^{\alpha} \phi(t)\, dt \\
    &\hspace{6em}\text{(standard Gaussian CDF)}
\end{align*}
Substituting these into \autoref{eq:App_B_ExceptationMaskedRecurrenceTerm}, \autoref{eq:App_B_VarianceMaskedRecurrenceTerm}, and \autoref{eq:App_B_MaskedcovarianceToTruncated} yields
\begin{align*}
    \mathbb{P}(S^l_{t-1} = 1) &= \mathbb{P}(U^l_{t-1} > \theta^l) = p^{l}_{} = 1-\Phi\!\left( \frac{\theta^{l} - \mu_{U^l}}{\sigma_{U^l}} \right) \\
    &\hspace{6em}\text{(spike probability)}\\
    & \\
    \quad \mathbb{E}[U^l_{t-1}(1-S^l_{t-1})] &= \mathbb{P}((1-S^l_{t-1}) = 1) \cdot \mathbb{E}[U^l_{t-1} \,|\, U^l_{t-1}<\theta^{l}] \\
    &\hspace{6em}\text{(masked relationship to truncated)}\\
    &= (1-p^{l}_{})\left( \mu_{U^l} - r \sigma_{U^l}  \right) \\
    &\hspace{6em}\text{(masked expectation)}\\
    & \\
     \quad \mathrm{Var}(U^l_{t-1}(1-S^l_{t-1})) &=\mathbb{P}((1-S^l_{t-1}) = 1) \cdot  \operatorname{Var}(U^l_{t-1} \mid U^l_{t-1}<\theta^{l}) \\
        &\quad + \mathbb{P}((1-S^l_{t-1}) = 1) \cdot \mathbb{P}((1-S^l_{t-1}) = 0) \cdot \left(\mathbb{E}[U^l_{t-1} \mid U^l_{t-1}<\theta^{l}]\right)^2 \\
    &\hspace{6em}\text{(masked relationship to truncated)}\\
     &= (1-p^{l}_{})\,\sigma_{U^l}^2 \left( 1 - \alpha r - r^2 \right) + \left( 1 - p^{l}_{} \right) \, p^{l}_{} \, \left( \mu_{U^l} - r \sigma_{U^l}  \right)^2 \\
    &\hspace{6em}\text{(masked variance)}\\
     & \\
     \rlap{$\displaystyle \operatorname{Cov}\big(U^l_{t-1}(1-S^l_{t-1}),\, U^l_{\text{reset}}S^l_{t-1}\big) =$} & \\
     &\quad - U^l_{\text{reset}} \cdot \mathbb{P}\left(S^l_{t-1}=1\right) \cdot \mathbb{P}((1-S^l_{t-1}) = 1) \cdot \mathbb{E}[U^l_{t-1} \,|\, U^l_{t-1}<\theta^l] \\
    &\hspace{6em}\text{(masked relationship to truncated)}\\
     &= - U^l_{\text{reset}} \, p^{l}_{} \,  (1-p^{l}_{}) \, \left( \mu_{U^l} - r \sigma_{U^l}  \right) \\
    &\hspace{6em}\text{(masked covariance)}
\end{align*}
which closes the unknowns of \eqref{eq:App_B_MomentsToBeFound}.

Substituting the truncated expressions into \autoref{eq:App_B_ExpectationDecomposed} and \autoref{eq:App_B_VarianceDecomposed} yields the closed-form moments of $\tilde{U}^l_{t-1}$ in terms of any deterministic $U^l_{\text{reset}}$:
\begin{align*}
        \mathbb{E}[\tilde{U}^l_{t-1}] &=  \beta^l\mathbb{E}\left[U^l_{t-1}\left(1-S_{t-1}^l\right)\right]+U^l_{\text{reset}} \mathbb{P}(S_{t-1}^l= 1) \\
        &\hspace{6em}\text{(decomposed expectation)}\\
        &= \beta^l (1-p^{l}_{})\left( \mu_{U^l} - r \sigma_{U^l}  \right) + p^{l}_{} U^l_{\text{reset}} \\
        &\hspace{6em}\text{(substitute truncated moments)}\\
        &\\
        \rightarrow&  \quad \mu_{\tilde{U}^l_{t-1}} = \beta^l (1-p^{l}_{})\left( \mu_{U^l} - r \sigma_{U^l}  \right) + p^{l}_{} U^l_{\text{reset}} \\
        &\hspace{6em}\text{(final result; symbolic in $U^l_{\text{reset}}$)}\\
        &\\
        \operatorname{Var}(\tilde{U}^l_{t-1}) &=  (\beta^l)^2\cdot\operatorname{Var}\left(U^l_{t-1}\left(1-S_{t-1}^l\right)\right)\\
        &\quad +(U^l_{\text{reset}})^2\cdot \operatorname{Var}\left(S_{t-1}^l\right)\\
        &\quad + 2 \cdot \beta^l \cdot U^l_{\text{reset}}\cdot \operatorname{Cov}\big( U_{t-1}^l(1 - S_{t-1}^l)\, \, \, , \, \, S_{t-1}^l \big) \\
        &\hspace{6em}\text{(decomposed variance)} \\
         &= (\beta^l)^2\cdot \left((1-p^{l}_{})\,\sigma_{U^l}^2 \left( 1 - \alpha r - r^2 \right) + \left( 1 - p^{l}_{} \right) \, p^{l}_{} \, \left( \mu_{U^l} - r \sigma_{U^l}  \right)^2\right)\\
        &\quad +(U^l_{\text{reset}})^2\cdot p^{l}_{} \,  (1-p^{l}_{}) \, \\
        &\quad - 2 \cdot \beta^l \cdot \left(U^l_{\text{reset}} \, \, p^{l}_{} \,  (1-p^{l}_{}) \, \left( \mu_{U^l} - r \sigma_{U^l}  \right)\right)\\
        &\hspace{6em}\text{(substitute truncated moments)} \\
        &\\
        \rightarrow& \quad \sigma^2_{\tilde{U}^l_{t-1}} = (\beta^l)^2 \left((1 - p^{l}_{}) \sigma_{U^l}^2 (1 - \alpha r - r^2)         + (1 - p^{l}_{}) p^{l}_{} (\mu_{U^l} - r\sigma_{U^l})^2 \right)\\
        & \quad \quad \quad \quad        + (U^l_{\text{reset}})^2 \cdot p^{l}_{} (1-p^{l}_{})\\
        & \quad \quad \quad \quad        - 2 \beta^l \cdot U^l_{\text{reset}} \cdot p^{l}_{} (1-p^{l}_{}) (\mu_{U^l} - r\sigma_{U^l})\\
        &\hspace{6em}\text{(final result; symbolic in $U^l_{\text{reset}}$)}
\end{align*}

These results complete the inner step $f^*$ of $\Psi$ for any admissible $U^l_{\text{reset}}$ and give \autoref{eq:meth_IniMeth_step4_WmomentsMGFandUreset}. Other neuron models change this stage of $\Psi$ (\autoref{sec:App_B_Ext_NeuronModel}).

\subsubsection{Reset value}
\label{subsec:App_B_methodology_ResetValue}

The reset value $U^l_{\text{reset}}$ is a free hyperparameter (A6) throughout the methodology and its extensions. The closure holds for any deterministic reset that leaves a positive weight variance in \autoref{eq:App_B_Ext_GeneralRateWeightMoments} ($\sigma^2_{\tilde{U}^l_{t-1}} < \sigma^2_{U^l}$), because the weight moments absorb the recurrence moments it induces. The derivation therefore advises a value but does not fix one. Rearranged, the recurrence variance of \autoref{eq:meth_IniMeth_step4_WmomentsMGFandUreset} is quadratic in the reset,
\begin{equation}
    \sigma^2_{\tilde{U}^l_{t-1}} = (\beta^l)^2\left(1-p^l\right)\sigma^2_{U^l}\left(1-\alpha r-r^2\right) + p^l\left(1-p^l\right)\left(\beta^l\left(\mu_{U^l} - r\,\sigma_{U^l}\right) - U^l_{\text{reset}}\right)^2 .
    \label{eq:App_B_ResetVarianceQuadratic}
\end{equation}
Its second term vanishes for the conditional mean of the silent clause ($U^l_\infty = 0$),
\begin{equation}
    U^l_{\text{reset}} = \mathbb{E}\!\left[\beta^l U^l_{t-1} \,\middle|\, \left(1-S^l_{t-1}\right) = 1\right] = \beta^l\left(\mu_{U^l} - r\,\sigma_{U^l}\right),
    \label{eq:App_B_ResetSteadyState}
\end{equation}
the right-truncated mean of \autoref{subsec:App_B_Methodology_Synthesis} scaled by the leak. A spiking neuron is thus reset to the potential it would carry in expectation had it stayed silent. Both clauses of the recurrence then share the mean $\beta^l(\mu_{U^l} - r\,\sigma_{U^l})$, so a spike no longer shifts the expected recurrence. The recurrence variance reduces to the first term of \autoref{eq:App_B_ResetVarianceQuadratic}, the smallest over all deterministic resets. This reset thus leaves the largest variance budget to the input current, by the same criterion as the soft reset of \autoref{sec:App_B_Ext_SoftReset}.

We therefore advise this reset. Configurations~(4) and~(5) of the empirical evaluation (\autoref{sec:Results_EmpiricalResults}) and their simulation (\autoref{subsubsec:App_C2_SimEmpiricalConfigs}) use it, while configurations~(1)--(3) keep $U^l_{\text{reset}} = 0$. The other hard-reset simulations (\autoref{sec:Results_SignalPropagation} and \autoref{subsec:App_C2_SimulationExtended}) use the earlier value $\beta^l(1-p^l)(\mu_{U^l} - r\,\sigma_{U^l})$, the unconditional mean of the silent clause. On the base network the spike rate of the deepest layer agrees between the two values within the spread across neurons up to $p^l = 50\%$ and departs above it, most at $p^l = 85\%$. Where $\beta^l$ is learned, the reset keeps its initial value. It remains a design choice of this work. The derivation leaves $U^l_{\text{reset}}$ symbolic, and a designer may set any admissible value.

\subsection{Validity of the Gaussian assumption}
\label{subsec:App_B_methodology_GaussianDistributionNote}

Assumptions (A1) and (A2) carry the closure. The inverse Mills ratio of \autoref{subsec:App_B_Methodology_Synthesis} is exact only for a Gaussian $U^l_{t-1}$, and the substitution $U^l_{t-1} \overset{d}{=} U^l_t$ of \autoref{eq:App_B_UsteadyStateDis} is exact only under stationarity. The LIF update of \autoref{eq:meth_model_lifneuron} is a regime-switching auto-regressive process and is not Gaussian at any finite $t$. This subsection gives the theoretical reason why the gap to the moment-matched Gaussian is small and the empirical evidence that it is.

\subsubsection{Two-step CLT and Gaussianization}
\label{subsec:App_B_FixedPoint_CLTGaussianization}

\paragraph{Step 1 --- input current via finite-dimensional CLT.} Under the Gaussian weight matrix and i.i.d.\ Bernoulli input of \autoref{eq:meth_IniDIStributionAssumptions}, the input current $I^l_t = \mathbf{W}_X X^l_t$ is a sum of $D_{\text{in}}$ independent products of a Gaussian column and a Bernoulli mask. Lyapunov / Lindeberg conditions are satisfied at moderate $D_{\text{in}}$, yielding $I^l_t$ approximately Gaussian with the moments stated in \autoref{eq:meth_IniDIStributionAssumptions}.

\paragraph{Step 2 --- Gaussianization of the membrane potential.} Once $I^l_t$ is approximately Gaussian, the recursive update $U^l_t = I^l_t + \beta^l U^l_{t-1}(1-S^l_{t-1}) + U^l_{\text{reset}} S^l_{t-1}$ accumulates approximately-Gaussian innovations through a regime-switching nonlinearity. The argument is structurally similar to the recursive-Gaussianization observation in the diffusion-model literature, where recursive injection of Gaussian noise maintains an approximately Gaussian state at every step; we transfer the recursive-accumulation idea, not the algorithmic equivalence.

\paragraph{Exactness of the Gaussian assumption.} Neither step produces an \emph{exactly} Gaussian $U^l_t$ at any finite $t$: Step~1 is a finite-$D_{\text{in}}$ approximation, and Step~2 retains a non-Gaussian regime-switching component as long as the spike-clause mixture has any imbalance. The closure is therefore a moment-matching construction whose closed-form expressions are exact under (A1)--(A2) and whose empirical accuracy depends on the gap being small.

\subsubsection{Empirical validation}
\label{subsec:App_B_LIFdynamics_SpikeRateCollapse}%

Without the closure, the LIF dynamics drift toward a sub-threshold attractor and individual neurons fall silent. This temporal form of spike-rate collapse is also known as the silencing problem~\citep{perez-nieves_spiking_2023}. It arises from an asymmetry across the firing threshold. Below the threshold the membrane potential evolves linearly under recurrence and integration. Above it the spike-and-reset operation translates the state to $U^l_{\text{reset}}$ and removes the upper tail at every time step. Aggregated over realizations, the expected membrane potential and the spike rate decay until the dynamics settle at the attractor. The reset translates the process instead of clipping it, so the LIF update is a regime-switching rather than a truncated auto-regressive process. \autoref{fig:App_B_meth_SpikeRateCollapse_SingleNeuron2figures} shows this collapse for a single neuron under standard-Gaussian input. Existing initialization schemes that target the collapse typically inflate the variance to delay the decay rather than to remove it. For example, \cite{che_efficiently_2025} scale the weight variance with the number of simulation time steps. The closure instead solves for the conditions under which the collapse vanishes.

\begin{figure}[h]
    \centering
    \begin{minipage}[b]{0.48\columnwidth}
        \centering
        \includegraphics[height=0.3\textheight,keepaspectratio,width=\textwidth,trim=0 0 0 6,clip]{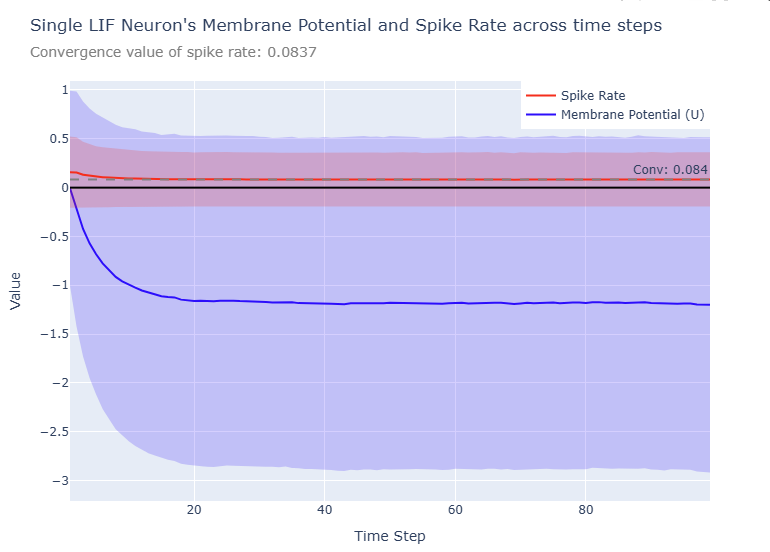}
        \label{fig:App_B_meth_SpikeRateCollapse_SingleNeuronToyExample}
    \end{minipage}\hfill
    \begin{minipage}[b]{0.48\columnwidth}
        \centering
        \includegraphics[height=0.3\textheight,keepaspectratio,width=\textwidth]{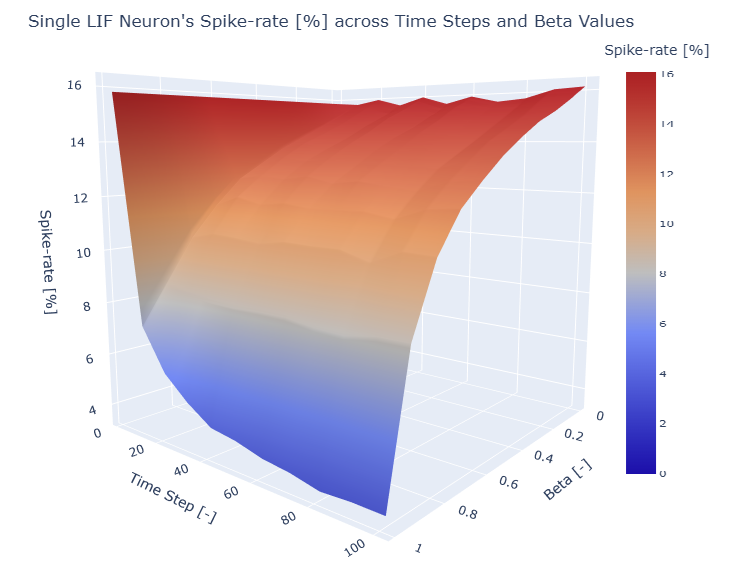}
        \label{fig:App_B_meth_SpikeRateCollapse_SingleNeuronAcrossBeta}
    \end{minipage}
    \caption{\textbf{Spike-rate collapse for LIF neurons.} Single LIF neuron with hyperparameters $\{\theta^l=1, U^l_{\text{reset}}=0, U^l_\infty=0\}$ subject to standard Gaussian innovations $I^l_t \sim \mathcal{N}(0,1)$, evaluated across 50{,}000 realizations. \textbf{(Left)} At $\beta^l=0.9$ the initial sample mean spike rate of $\approx 15\%$ decays to $8.4\%$; the membrane-potential trajectory drifts sub-threshold and stabilizes. \textbf{(Right)} The extent of collapse increases monotonically with the leakage factor $\beta^l$ as the persistence of the (already-decayed) previous state grows.}
    \label{fig:App_B_meth_SpikeRateCollapse_SingleNeuron2figures}
\end{figure}

\autoref{fig:App_B_meth_KLconvergenceU2Gaussian} reports the Kullback--Leibler divergence between the empirical distribution of $U^l_t$ and the target Gaussian $Z \sim \mathcal{N}(\theta^l, 1)$, evaluated across $50{,}000$ samples for two configurations of the input current.

\begin{figure}[t]
    \centering
    \includegraphics[width=\textwidth,trim=0 0 0 28,clip]{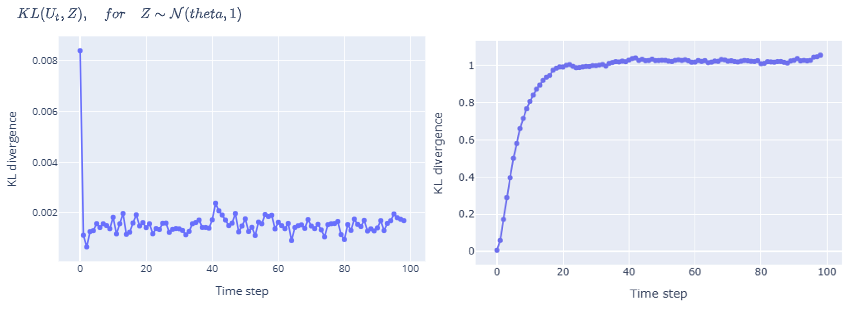}
    \caption{\textbf{Stationary Gaussian convergence of the membrane potential.} KL divergence between the empirical distribution of $U^l_t$ and the target Gaussian $Z \sim \mathcal{N}(\theta^l, 1)$, evaluated across 50{,}000 samples. \textbf{(Left)} Under the input-current moments $(\mu_{I^l}, \sigma_{I^l})$ implied by the closure $\Psi$, the divergence decays to a near-zero stationary value within a few time steps. \textbf{(Right)} Under naive standard-Gaussian inputs $I^l_t \sim \mathcal{N}(0, 1)$, the dynamics still settle but at a non-target distribution.}
    \label{fig:App_B_meth_KLconvergenceU2Gaussian}
\end{figure}

Both panels settle at finite KL plateaus but at different fixed points. Under the input-current moments of the closure (left), the membrane potential converges to the target $Z \sim \mathcal{N}(\theta^l, 1)$ within a few time steps. This validates (A1) and (A2) for the constructed scheme. Under naive standard-Gaussian inputs (right), it converges to a non-target distribution whose mean drifts below the threshold. This is the collapse of \autoref{fig:App_B_meth_SpikeRateCollapse_SingleNeuron2figures} in distributional form. The closure $\Psi$ thus selects the target fixed point over the collapsed one.

\FloatBarrier
\subsection{Extending the closure: the per-neuron contract}
\label{sec:App_B_Ext_Overview}

The two stages of $\Psi$ meet in the moments of the input current that each neuron receives. This subsection states these moments as a per-neuron contract between a neuron and its input current. The neuron side fixes the moments that the current must supply, and the current side delivers them. Extension A changes the neuron model and hence the required moments (\autoref{sec:App_B_Ext_NeuronModel}). Extension B evaluates the required moments per neuron (\autoref{sec:App_B_Ext_Heterogeneous}). Extension C changes the operator that delivers them (\autoref{sec:App_B_Ext_InputCurrent}).

\paragraph{What the closure constrains.} The required input-current moments of \autoref{eq:meth_IniMeth_RequiredCurrent} hold per neuron. Neuron $j$ of layer $l$ has its own hyperparameters $\theta^l_j$, $\beta^l_j$ and $U^l_{\text{reset},j}$. It receives the total current $I^l_{t,j}$ summed over all input streams and the bias. For $U^l_{t,j} \sim \mathcal{N}(\mu_{U^l_j}, \sigma^2_{U^l_j})$ the decomposition of \autoref{eq:App_B_ExpectationDecomposed} and \autoref{eq:App_B_VarianceDecomposed} under (A2) and (A3) requires the moments
\begin{align}
    \mu_{I^l_j} &= \mathbb{E}\big[I^l_{t,j}\big] = \mu_{U^l_j} - \mu_{\tilde{U}^l_{t-1,j}} \label{eq:App_B_Ext_TargetCurrentMoments} \\
    \sigma^2_{I^l_j} &= \operatorname{Var}\big(I^l_{t,j}\big) = \sigma^2_{U^l_j} - \sigma^2_{\tilde{U}^l_{t-1,j}} \notag
\end{align}
Here, $(\mu_{\tilde{U}^l_{t-1,j}}, \sigma^2_{\tilde{U}^l_{t-1,j}})$ are the recurrence moments of \autoref{eq:meth_IniMeth_step4_WmomentsMGFandUreset} on neuron $j$'s own hyperparameters. The moments are taken over time and input realizations for fixed weights. The condition therefore holds for every neuron separately. At a general target rate the target mean sits a fixed number of standard deviations below the neuron's own threshold (\autoref{eq:App_B_Ext_GeneralRateTarget}).

\autoref{eq:App_B_Ext_TargetCurrentMoments} references only the receiving neuron's hyperparameters and target moments. It references neither the operator that forms $I^l_{t,j}$ nor the inputs that this operator acts on. It thus states what the current of each neuron must be and not how it is produced. The neuron model fixes the right-hand sides, and the operator that forms the current realizes them (\autoref{sec:App_B_Ext_InputCurrent}).

\paragraph{What the operator delivers.} Dense and convolutional layers as well as residual and recurrent streams form the current with linear operators acting on Bernoulli inputs. A stream $s$ with fan-in $D_{\text{in},s}$ and source rate $p_s$ feeds neuron $j$ through row $j$ of its weights $\mathbf{W}^l_s$. Under (A5) applied to its source and conditional on the weights it contributes
\begin{align}
    \mathbb{E}\big[I^l_{s,t,j}\big] &= p_s \sum_{i} W^l_{s,ji} = D_{\text{in},s}\, p_s\, \mu_{\mathbf{W}_s,j} \label{eq:App_B_Ext_StreamMoments} \\
    \operatorname{Var}\big(I^l_{s,t,j}\big) &= p_s (1-p_s) \sum_{i} \big(W^l_{s,ji}\big)^2 = D_{\text{in},s}\, p_s (1-p_s)\, \big(\sigma^2_{\mathbf{W}_s,j} + \mu^2_{\mathbf{W}_s,j}\big) \notag
\end{align}
Here, $\mu_{\mathbf{W}_s,j}$ and $\sigma^2_{\mathbf{W}_s,j}$ are the mean and variance of row $j$ of $\mathbf{W}^l_s$ over its active entries. The streams and the bias sum to $I^l_{t,j}$, and each stream enters with its own source rate $p_s$ of any value. The variance assumes inputs that are uncorrelated within and across streams. Equating these delivered moments with the required moments of \autoref{eq:App_B_Ext_TargetCurrentMoments} gives the weight moments. For one dense stream the delivered moments are the third line of \autoref{eq:meth_IniDIStributionAssumptions}, and the equation gives \autoref{eq:App_B_Ext_GeneralRateWeightMoments}.

\paragraph{Composition.} Since Extensions A--C change distinct ingredients of the contract, they compose (\autoref{tab:App_B_Ext_Composition}). For instance, a heterogeneous soft-reset layer with a residual stream evaluates the soft-reset recurrence moments per row and splits each row's budget over two streams. Apart from sweeps of the target rate, such combinations are derived but not simulated. The algorithm of \autoref{sec:App_B_Ext_GeneralInit} assembles the base case and every extension.

\FloatBarrier
\subsection{Extension A: LIF neuron models}
\label{sec:App_B_Ext_NeuronModel}

Extension A changes the neuron side of the contract (\autoref{eq:App_B_Ext_TargetCurrentMoments}). The neuron model enters $\Psi$ only through the recurrence moments of stage~(i), evaluated at the $\alpha$ of the requested rate. The leak interval of the hard-reset LIF neuron contains two further members of practical interest, which are evaluations of the existing closed form (\autoref{sec:App_B_Ext_LIFModels}). The soft reset changes the membrane recurrence itself and replaces $f^*$ (\autoref{sec:App_B_Ext_SoftReset}).

\subsubsection{Leak factor: integrate-and-fire neuron and binary unit}
\label{sec:App_B_Ext_LIFModels}

\paragraph{The leak interval.} Grouping the terms of the recurrence variance of \autoref{subsec:App_B_Methodology_Synthesis} by the spike state $S^l_{t-1}$ (law of total variance) writes the recurrence moments as
\begin{align}
    \mu_{\tilde{U}^l_{t-1}} &= \beta^l (1-p^l)\left(\mu_{U^l} - r\,\sigma_{U^l}\right) + p^l\, U^l_{\text{reset}} \label{eq:App_B_Ext_LeakPolynomial} \\
    \sigma^2_{\tilde{U}^l_{t-1}} &= \underbrace{(\beta^l)^2 (1-p^l)\,\sigma^2_{U^l}\left(1 - \alpha r - r^2\right)}_{\text{within clauses}} + \underbrace{p^l (1-p^l)\left(\beta^l\left(\mu_{U^l} - r\,\sigma_{U^l}\right) - U^l_{\text{reset}}\right)^2}_{\text{between clauses}} \notag
\end{align}
For a given deterministic $U^l_{\text{reset}}$, $\mu_{\tilde{U}^l_{t-1}}$ is linear and $\sigma^2_{\tilde{U}^l_{t-1}}$ quadratic in $\beta^l$, and the weight moments of \autoref{eq:App_B_Ext_GeneralRateWeightMoments} are polynomial in both. The closure is therefore defined without singularity on the closed interval $\beta^l \in [0,1]$. Its two endpoints are evaluations of the existing closed form. This holds because the recurrence moments are one-step moments of the masked recurrence under the stationary target law of $U^l_{t-1}$. They are not the stationary solution of a linear recursion such as an AR(1) process. For a leaky integrator without reset driven by independent inputs, the stationary variance $\operatorname{Var}(I^l_t)/(1-(\beta^l)^2)$ diverges as $\beta^l \to 1$. Initialization factors built on the membrane kernel diverge in the same limit, such as the integrals $\bar{\varepsilon} = 1/(1-\beta^l)$ and $\hat{\varepsilon} = 1/(1-(\beta^l)^2)$ of \cite{rossbroich_fluctuation-driven_2022} (\autoref{sec:App_A1_AltInit}). The closure contains no such factor at either endpoint.

\paragraph{Integrate-and-fire neuron.} At $\beta^l = 1$ the term $(1-\beta^l)U^l_\infty$ vanishes and \autoref{eq:meth_model_lifneuron} becomes the IF neuron with hard reset,
\begin{equation}
    U^l_t = I^l_t + U^l_{t-1}\left(1 - S^l_{t-1}\right) + U^l_{\text{reset}}\, S^l_{t-1},
    \label{eq:App_B_Ext_IFNeuron}
\end{equation}
which integrates without loss between spikes. Its recurrence moments are \autoref{eq:App_B_Ext_LeakPolynomial} at $\beta^l = 1$, and the weight moments are \autoref{eq:App_B_Ext_GeneralRateWeightMoments} with these values; no step of the derivation changes.

\paragraph{Memoryless binary unit.} At $\beta^l = 0$ and $U^l_\infty = 0$ the recurrence contracts to $\tilde{U}^l_{t-1} = U^l_{\text{reset}}\, S^l_{t-1}$, a one-step offset gated by the previous spike, with $\mu_{\tilde{U}^l_{t-1}} = p^l\, U^l_{\text{reset}}$ and $\sigma^2_{\tilde{U}^l_{t-1}} = (U^l_{\text{reset}})^2\, p^l(1-p^l)$. The reset of \autoref{eq:App_B_ResetSteadyState} is zero at $\beta^l = 0$, since it scales with the leak. The offset thus vanishes and the neuron reduces to the memoryless binary unit $S^l_t = H(I^l_t; \theta^l)$. Then $\sigma^2_{\tilde{U}^l_{t-1}} = 0$, so the recurrence leaves the whole target variance to the input current, and \autoref{eq:App_B_Ext_GeneralRateWeightMoments} reduces to
\begin{equation}
    \mu_{\mathbf{W}_X} = \frac{\mu_{U^l}}{p^{l-1}\, D_{\text{in}}}, \qquad
    \sigma^2_{\mathbf{W}_X} = \frac{\sigma^2_{U^l}}{D_{\text{in}}\, p^{l-1}\left(1-p^{l-1}\right)} - \mu^2_{\mathbf{W}_X}.
    \label{eq:App_B_Ext_BinaryLimit}
\end{equation}
At the target $\mu_{U^l} = 0$, $\sigma^2_{U^l} = 1$, which spikes at $p^l = 1 - \Phi(\theta^l)$, the mean term vanishes and, with $p^{l-1} = p^l$, \autoref{eq:App_B_Ext_BinaryLimit} coincides with the per-neuron form of \cite{micheli_deep_2024} (\autoref{sec:App_A1_AltInit}). At any other target, for instance $\mu_{U^l} = \theta^l$ with $p^l = 50\%$, it adds the mean term that places the membrane mean at the target. The zero-leak, zero-reset corner of the closure therefore recovers \cite{micheli_deep_2024} and generalizes it to targets $\mu_{U^l} \neq 0$.

\FloatBarrier
\subsubsection{Soft reset}
\label{sec:App_B_Ext_SoftReset}

Under a soft reset, a spike does not replace the membrane potential: the state is retained, and the reset term $U^l_{\text{reset}}\,S^l_{t-1}$ is added to it,
\begin{align}
    U^l_t &= I^l_t + \beta^l U^l_{t-1} + (1-\beta^l)\,U^l_{\infty} + U^l_{\text{reset}}\, S^l_{t-1} \label{eq:App_B_Ext_SoftResetModel} \\
    U^l_t &= I^l_t + \tilde{U}^l_{t-1}, \quad S^l_t = H(U^l_t;\theta^l), \quad I^l_t = \mathbf{W}^l_X X^l_t + \mathbf{b}^l_X \notag
\end{align}
Relative to the hard-reset update of \autoref{eq:meth_model_lifneuron}, the only change is the missing mask $(1-S^l_{t-1})$ on the retained state. In the clause form of the hard reset, $\tilde{U}^l_{t-1} = \beta^l U^l_{t-1}(1-S^l_{t-1}) + (\beta^l U^l_{t-1} + U^l_{\text{reset}})\,S^l_{t-1}$: the post-spike state $\beta^l U^l_{t-1} + U^l_{\text{reset}}$ is random, whereas the hard-reset derivation relies on a deterministic post-spike state. The soft reset is therefore not an instance of the hard-reset closed form. We derive its moments with a subset of the same devices, starting from the decomposition of \autoref{subsec:App_B_Methodology_Interdependence} and the truncated-Gaussian moments of \autoref{subsec:App_B_Methodology_Synthesis}, under (A1)--(A3) and with (A6) applied to $\{\theta^l, \beta^l, U^l_{\text{reset}}\}$; we set $U^l_\infty = 0$ as in \autoref{sec:App_B_Methodology_Derivation}.

\paragraph{Inter-dependence structure.} The dependence structure corresponding to \autoref{eq:App_B_independenceStructure} is
\begin{align}
    (I): \operatorname{Cov}(I^l_t, U^l_{t-1}) &\approx 0 \label{eq:App_B_Ext_SoftResetIndependence} \\
    &\hspace{6em}\text{(past \& new information, (A3))} \notag \\
    (II): \operatorname{Cov}(I^l_t, S^l_{t-1}) &\approx 0 \notag \\
    &\hspace{6em}\text{($S^l_{t-1} = H(U^l_{t-1};\theta^l)$ is a function of $U^l_{t-1}$)} \notag \\
    (III): \operatorname{Cov}(I^l_t, U^l_{\text{reset}}) &= \operatorname{Cov}(I^l_t, U^l_{\infty}) = 0 \notag \\
    &\hspace{6em}\text{(deterministic reset term and resting potential)} \notag \\
    \text{which implies,} & \notag \\
    (IV)\,\, \operatorname{Cov}(I^l_t, \tilde{U}^l_{t-1}) &\approx 0 \notag \\
    &\hspace{6em}\text{(consequence of former)} \notag \\
    \text{and we note that,} & \notag \\
    (V): \operatorname{Cov}(U^l_{t-1}, S^l_{t-1}) &\neq 0 \notag \\
    &\hspace{6em}\text{(dependence of the state and its own spike)} \notag
\end{align}
Relation (II) holds when $I^l_t$ is independent of $U^l_{t-1}$ at initialization, the reading of (A3) under which relation (IV) of \autoref{eq:App_B_independenceStructure} holds as well. Relation (V) is the only non-trivial dependence; under the hard reset the covariance of the two masked clauses plays this role.

\paragraph{Decomposed expectation and variance.} The expectation of $U^l_t$ follows by linearity:
\begin{align}
    \mathbb{E}[U^l_t] &= \mathbb{E}[I^l_t] + \mathbb{E}[\tilde{U}^l_{t-1}] \label{eq:App_B_Ext_SoftResetExpectation} \\
    &= \mathbb{E}[I^l_t] + \mathbb{E}\left[\beta^l U^l_{t-1} + (1-\beta^l)U^l_{\infty} + U^l_{\text{reset}} S^l_{t-1}\right] \notag \\
    &= \mathbb{E}[I^l_t] + \beta^l\,\mathbb{E}[U^l_{t-1}] + (1-\beta^l)U^l_{\infty} + U^l_{\text{reset}}\,\mathbb{E}[S^l_{t-1}] \notag \\
    &\hspace{6em}\text{(linearity; deterministic $\{\beta^l, U^l_{\infty}, U^l_{\text{reset}}\}$)} \notag \\
    &= \mathbb{E}[I^l_t] + \beta^l\,\mathbb{E}[U^l_{t-1}] + U^l_{\text{reset}}\,\mathbb{P}(S^l_{t-1}=1) \notag \\
    &\hspace{6em}\text{($U^l_{\infty}=0$; $\mathbb{E}[S]=\mathbb{P}(S=1)\cdot 1$ for Bernoulli)} \notag \\
    &\text{The recursive membrane potential's expectation is therefore,} \notag \\
    &\quad \rightarrow \mathbb{E}[\tilde{U}^l_{t-1}] = \beta^l\,\mathbb{E}[U^l_{t-1}] + U^l_{\text{reset}}\,\mathbb{P}(S^l_{t-1}=1) \notag
\end{align}
No masked variable appears: because a spike does not delete the state, the first moment of the state enters untruncated, unlike the masked expectation of \autoref{eq:App_B_ExceptationMaskedRecurrenceTerm}. The variance follows analogously:
\begin{align}
    \operatorname{Var}(U^l_t) &= \operatorname{Var}(I^l_t) + \operatorname{Var}(\tilde{U}^l_{t-1}) \label{eq:App_B_Ext_SoftResetVariance} \\
    &\hspace{6em}\text{(independence of input and recurrence, (IV))} \notag \\
    &= \operatorname{Var}(I^l_t) + \operatorname{Var}\left(\beta^l U^l_{t-1} + U^l_{\text{reset}} S^l_{t-1}\right) \notag \\
    &\hspace{6em}\text{(deterministic $(1-\beta^l)U^l_{\infty}$)} \notag \\
    &= \operatorname{Var}(I^l_t) + (\beta^l)^2 \operatorname{Var}(U^l_{t-1}) + (U^l_{\text{reset}})^2 \operatorname{Var}(S^l_{t-1}) + 2\,\beta^l U^l_{\text{reset}} \operatorname{Cov}(U^l_{t-1}, S^l_{t-1}) \notag \\
    &\hspace{6em}\text{(expand variance; deterministic $\{\beta^l, U^l_{\text{reset}}\}$)} \notag \\
    &\text{The recursive membrane potential's variance is therefore,} \notag \\
    &\quad \rightarrow \operatorname{Var}(\tilde{U}^l_{t-1}) = (\beta^l)^2 \operatorname{Var}(U^l_{t-1}) + (U^l_{\text{reset}})^2\, \mathbb{P}(S^l_{t-1}=1)\left(1-\mathbb{P}(S^l_{t-1}=1)\right) \notag \\
    &\hspace{9em} + 2\,\beta^l U^l_{\text{reset}} \operatorname{Cov}(U^l_{t-1}, S^l_{t-1}) \notag
\end{align}
The three terms are the variance of the leaked state, the Bernoulli variance of the reset term, and the covariance between the state and its own spike indicator. Only the last is non-elementary.

\paragraph{Covariance of state and spike.} The covariance reduces to a truncated moment on the super-threshold clause:
\begin{align}
    \operatorname{Cov}(U^l_{t-1}, S^l_{t-1}) &= \mathbb{E}[U^l_{t-1} S^l_{t-1}] - \mathbb{E}[U^l_{t-1}]\,\mathbb{E}[S^l_{t-1}] \label{eq:App_B_Ext_SoftResetCovariance} \\
    &\hspace{6em}\text{(covariance definition)} \notag \\
    \mathbb{E}[U^l_{t-1} S^l_{t-1}] &= \mathbb{P}(S^l_{t-1}=1)\cdot \mathbb{E}[U^l_{t-1}\cdot 1 \mid S^l_{t-1}=1] \notag \\
    &\quad + \mathbb{P}(S^l_{t-1}=0)\cdot \mathbb{E}[U^l_{t-1}\cdot 0 \mid S^l_{t-1}=0] \notag \\
    &\hspace{6em}\text{(law of total probability)} \notag \\
    &= \mathbb{P}(S^l_{t-1}=1)\cdot \mathbb{E}[U^l_{t-1} \mid U^l_{t-1} \geq \theta^l] \notag \\
    &\hspace{6em}\text{(masked relationship to truncated, super-threshold clause)} \notag \\
    &= p^l\left(\mu_{U^l} + r^{+}\sigma_{U^l}\right), \qquad r^{+} = \frac{\phi(\alpha)}{1-\Phi(\alpha)} \notag \\
    &\hspace{6em}\text{(left-truncated Gaussian expectation under (A1)--(A2);} \notag \\
    &\hspace{6em}\text{inverse \textit{Mills ratio} $r^{+}$ for $U^l_{t-1} \geq \theta^l$)} \notag \\
    \rightarrow\quad \operatorname{Cov}(U^l_{t-1}, S^l_{t-1}) &= p^l\left(\mu_{U^l} + r^{+}\sigma_{U^l}\right) - \mu_{U^l}\, p^l = p^l\, r^{+}\sigma_{U^l} = \sigma_{U^l}\,\phi(\alpha) \notag \\
    &\hspace{6em}\text{(substitute $p^l = 1-\Phi(\alpha)$)} \notag
\end{align}
The masked-to-truncated step is the relation of \autoref{eq:App_B_ExceptationMaskedRecurrenceTerm}, applied to the clause $S^l_{t-1} = 1$. The truncation is therefore from below, and the relevant ratio is $r^{+} = \phi(\alpha)/(1-\Phi(\alpha))$ rather than the sub-threshold $r = \phi(\alpha)/\Phi(\alpha)$ of \autoref{subsec:App_B_Methodology_Synthesis}. The two are linked by $p^l r^{+} = (1-p^l)\,r = \phi(\alpha)$, so the final form of the covariance needs neither ratio.

\paragraph{Closed form.} Substituting \autoref{eq:App_B_Ext_SoftResetCovariance} into \autoref{eq:App_B_Ext_SoftResetExpectation} and \autoref{eq:App_B_Ext_SoftResetVariance}, with $U^l_{t-1} \sim \mathcal{N}(\mu_{U^l}, \sigma^2_{U^l})$ as in \autoref{eq:App_B_UsteadyStateDis}, gives the soft-reset moment function $f^{*}_{\text{soft}}$:
\begin{align}
    (\mu_{\tilde{U}^l_{t-1}}, \sigma^2_{\tilde{U}^l_{t-1}}) &= f^{*}_{\text{soft}}(\mu_{U^l}, \sigma^2_{U^l};\, \theta^l, \beta^l, U^l_{\text{reset}}) \label{eq:App_B_Ext_SoftResetMoments} \\
    &\hspace{6em}\text{(desired moments, subject to parameters $\{\theta^l, \beta^l, U^l_{\text{reset}}\}$)} \notag \\
    \alpha &= \frac{\theta^l - \mu_{U^l}}{\sigma_{U^l}} \;\rightarrow\; p^l = 1 - \Phi(\alpha) \notag \\
    \mu_{\tilde{U}^l_{t-1}} &= \beta^l \mu_{U^l} + p^l\, U^l_{\text{reset}} \notag \\
    \sigma^2_{\tilde{U}^l_{t-1}} &= (\beta^l)^2 \sigma^2_{U^l} + (U^l_{\text{reset}})^2\, p^l (1-p^l) + 2\,\beta^l U^l_{\text{reset}}\, \sigma_{U^l}\, \phi(\alpha) \notag
\end{align}
The weight moments are \autoref{eq:App_B_Ext_GeneralRateWeightMoments} with these recurrence moments,
\begin{equation}
    \mu_{\mathbf{W}_X} = \frac{(1-\beta^l)\,\mu_{U^l} - p^l\, U^l_{\text{reset}}}{p^{l-1}\, D_{\text{in}}}, \qquad
    \sigma^2_{\mathbf{W}_X} = \frac{\sigma^2_{U^l} - \sigma^2_{\tilde{U}^l_{t-1}}}{D_{\text{in}}\, p^{l-1}\left(1-p^{l-1}\right)} - \mu^2_{\mathbf{W}_X},
    \label{eq:App_B_Ext_SoftResetWeights}
\end{equation}
with the target mean of \autoref{eq:App_B_Ext_GeneralRateTarget} at a general rate and $\mu_{U^l} = \theta^l$ at the default; the weight construction of \autoref{eq:meth_IniMeth_COMPLETE} is unchanged. The weight variance is positive only if the recurrence leaves part of the target variance to the input current:
\begin{equation}
    \sigma^2_{\tilde{U}^l_{t-1}} < \sigma^2_{U^l}
    \quad\Longleftrightarrow\quad
    \sigma^2_{U^l}\left(1-(\beta^l)^2\right) - (U^l_{\text{reset}})^2\, p^l(1-p^l) - 2\,\beta^l U^l_{\text{reset}}\, \sigma_{U^l}\, \phi(\alpha) > 0,
    \label{eq:App_B_Ext_SoftResetAdmissibility}
\end{equation}
which is checked per neuron as in \autoref{alg:App_B_Ext_GeneralInit}. For a given $U^l_{\text{reset}}$, \autoref{eq:App_B_Ext_SoftResetMoments} is linear in $\beta^l$ in its mean and quadratic in its variance, so the soft-reset closure is, like the hard-reset one (\autoref{sec:App_B_Ext_LIFModels}), defined on the closed interval $\beta^l \in [0,1]$: at $\beta^l = 1$ it describes the soft-reset IF neuron, and at $\beta^l = 0$ the recurrence contracts to the one-step offset $U^l_{\text{reset}}\,S^l_{t-1}$.

\paragraph{Reset.} As for the hard reset (\autoref{subsec:App_B_methodology_ResetValue}), the closure holds for any $U^l_{\text{reset}}$ that leaves a positive weight variance in \autoref{eq:App_B_Ext_SoftResetWeights}, which requires \autoref{eq:App_B_Ext_SoftResetAdmissibility}, and the derivation advises a value rather than fixing one. The variance left to the input current, $\sigma^2_{U^l} - \sigma^2_{\tilde{U}^l_{t-1}}$, is largest when the recurrence variance of \autoref{eq:App_B_Ext_SoftResetMoments} is smallest. That variance is quadratic in $U^l_{\text{reset}}$; setting its derivative to zero gives the advised reset and the recurrence variance it leaves,
\begin{equation}
    U^{l,*}_{\text{reset}} = -\frac{\beta^l\,\sigma_{U^l}\,\phi(\alpha)}{p^l\left(1-p^l\right)}, \qquad
    \sigma^2_{\tilde{U}^l_{t-1}} = (\beta^l)^2\,\sigma^2_{U^l}\left(1 - \frac{\phi(\alpha)^2}{p^l\left(1-p^l\right)}\right).
    \label{eq:App_B_Ext_SoftResetUreset}
\end{equation}
Because $\phi(\alpha)^2 < p^l(1-p^l)$, this reset satisfies \autoref{eq:App_B_Ext_SoftResetAdmissibility} for every $\beta^l \in [0,1]$; for $\beta^l > 0$ it is negative, so a spike lowers the membrane potential. At the default target, $\alpha = 0$ and $p^l = 50\%$, it is $U^{l,*}_{\text{reset}} = -4\beta^l \sigma_{U^l} \phi(0) \approx -1.436$ for $\beta^l = 0.9$ and $\sigma_{U^l} = 1$. Every soft-reset simulation (\autoref{subsubsec:App_C2_SimExtLIFModels}) uses this reset. It differs from the conventional soft reset, which subtracts the threshold, $U^l_{\text{reset}} = -\theta^l$; which of the two to use is a design choice, depending on how precisely the targeted stationary distribution is to be met.

The hard reset is the more demanding case for the closure. Each spike deletes the accumulated state, and the two spike clauses have disjoint supports. The hard-reset moments therefore need the masked-to-truncated relation for both mean and variance and the covariance of the two masked clauses (\autoref{eq:App_B_MaskedcovarianceToTruncated}). The soft-reset moments need a single truncated moment inside one covariance.

\FloatBarrier
\subsection{Extension B: heterogeneous populations}
\label{sec:App_B_Ext_Heterogeneous}

Extension B evaluates the neuron side of the contract (\autoref{eq:App_B_Ext_TargetCurrentMoments}) per neuron. The derivation of \autoref{sec:App_B_Methodology_Derivation} conditions only on the hyperparameters of one neuron. This subsection writes the closure per neuron and states the one condition under which a layer of neurons with different thresholds and leak factors is initialized by the same closed form. That condition is a common rate of any value. Heterogeneous neuron hyperparameters have been reported to promote robust learning in SNNs~\citep{perez-nieves_neural_2021}. In the empirical evaluation of this work, $\beta^l$ is already a per-neuron learnable parameter initialized homogeneously at $0.9$ (\autoref{tab:App_Results_OptimSetup}).

\paragraph{Per-neuron form.} The neuron hyperparameters of layer $l$ are vectors $\theta^l, \beta^l, U^l_{\text{reset}} \in \mathbb{R}^{D_{\text{out}}}$ with entries $\theta^l_j$, $\beta^l_j$ and $U^l_{\text{reset},j}$ for output neuron $j$. The target moments may likewise be set per neuron, $U^l_{t,j} \sim \mathcal{N}(\mu_{U^l_j}, \sigma^2_{U^l_j})$. Neuron $j$ receives $I^l_{t,j} = [\mathbf{W}^l_X]_{j,:}\, X^l_t$, and its membrane recurrence involves no hyperparameter but its own. Its recurrence moments are \autoref{eq:App_B_Ext_LeakPolynomial} on its own hyperparameters with $U^l_\infty = 0$. They are evaluated at its normalized threshold $\alpha^l_j = (\theta^l_j - \mu_{U^l_j})/\sigma_{U^l_j}$, inverse Mills ratio $r^l_j = \phi(\alpha^l_j)/\Phi(\alpha^l_j)$ and stationary spike rate $p^l_j = 1 - \Phi(\alpha^l_j)$. Row $j$ takes the weight moments of \autoref{eq:App_B_Ext_GeneralRateWeightMoments} with the per-neuron target moments of \autoref{eq:App_B_Ext_TargetCurrentMoments} as numerators. A heterogeneous layer is therefore initialized by the same closed form applied row by row, and no step of the derivation is re-derived. \autoref{alg:App_B_Ext_GeneralInit} draws the orthogonal base once per layer and scales and shifts its rows one by one. Row-wise scaling preserves the mutual orthogonality of the rows. Heterogeneity thus leaves the construction that supports (A4) unchanged.

\paragraph{Realized hyperparameters.} Assumption (A6) requires $\{\theta^l, \beta^l, U^l_{\text{reset}}\}$ to be known and deterministic. When heterogeneity is generated by drawing $\theta^l_j$ and $\beta^l_j$ from distributions, the hyperparameters are drawn first and the initialization is computed conditional on the realized values. Given the draw, every entry is a known constant, (A6) holds, and the closure applies to each neuron without covariance terms induced by the hyperparameter distribution. Distributions may differ between layers and be redrawn for every layer: each layer's initialization reads only its own realized vectors and, under the condition below, the rate of the layer it receives from.

\paragraph{Shared-rate condition.} The closure of every neuron in layer $l$ consumes a single incoming rate $p^{l-1}$: (A5) requires the entries of $S^{l-1}_t$ to be approximately i.i.d.\ $\mathrm{Ber}(p^{l-1})$, which holds only if all neurons of layer $l-1$ fire at a common rate. Applied to layer $l$, which is the input of layer $l+1$, the per-neuron targets must realize one rate:
\begin{equation}
    p^l_j = p^l \;\;\forall j
    \quad\Longleftrightarrow\quad
    \alpha^l_j = \Phi^{-1}(1-p^l) \;\;\forall j
    \quad\Longleftrightarrow\quad
    \mu_{U^l_j} = \theta^l_j - \sigma_{U^l_j}\,\Phi^{-1}(1-p^l).
    \label{eq:App_B_Ext_SharedRate}
\end{equation}
A common rate thus requires a common normalized distance to threshold: every membrane mean sits the same number of standard deviations below its own threshold, not at the same fraction of it. A target $\mu_{U^l_j} = c\,\theta^l_j$ with one scalar $c$ realizes a common rate only at $p^l = 50\%$ ($c = 1$) or for identical thresholds; with $c$ chosen for $\theta^l_j = 1$ at $p^l = 0.15$ and $\sigma_{U^l_j} = 1$, neurons with $\theta^l_j = 0.5$ and $1.5$ would fire at $1 - \Phi\big(\theta^l_j\,\Phi^{-1}(0.85)\big)$, i.e., at $0.302$ and $0.060$. At $p^l = 50\%$, \autoref{eq:App_B_Ext_SharedRate} reduces to $\mu_{U^l_j} = \theta^l_j$, i.e., objective (B) of \autoref{eq:meth_IniObjec} per neuron. Under \autoref{eq:App_B_Ext_SharedRate}, $\alpha^l_j = \alpha^l$, $r^l_j = r^l$ and $p^l_j = p^l$ are layer constants, the denominators of \autoref{eq:App_B_Ext_GeneralRateWeightMoments} are common to all rows, and neurons differ only through $\theta^l_j$, $\beta^l_j$ and $U^l_{\text{reset},j}$. Heterogeneity is therefore admissible in the dynamics that lead to a spike and not in the stationary spike probability; the downstream layer, itself possibly heterogeneous, receives the single Bernoulli rate its own initialization assumes. The condition binds within a layer only: $\Psi$ takes $p^{l-1}$ and $p^l$ as separate arguments (\autoref{eq:App_B_FixedPoint_PsiMap}), so the common rate may differ between layers.

Admissibility is a per-row check that \autoref{alg:App_B_Ext_GeneralInit} performs before it draws the row. A real $\sigma_{\mathbf{W}_X,j}$ requires at least $\sigma^2_{\tilde{U}^l_{t-1,j}} < \sigma^2_{U^l_j}$. In \autoref{eq:App_B_Ext_LeakPolynomial} the within-clause term stays below $(1-p^l_j)\,\sigma^2_{U^l_j}$ for any $\beta^l_j \in [0,1]$, since $1 - \alpha r - r^2 \in (0,1)$ is the variance ratio of a right-truncated Gaussian. The between-clause term grows with the gap between $U^l_{\text{reset},j}$ and the mean of the leaked sub-threshold state.

\FloatBarrier
\subsection{Extension C: input current}
\label{sec:App_B_Ext_InputCurrent}

Extension C changes the current side of the contract. The operator that forms the input current enters the closure in two places. First, it maps its parameters to the delivered moments of \autoref{eq:App_B_Ext_StreamMoments}. Second, the operator decides whether the assumptions behind the closure hold for the current it produces: the number of active inputs $D_{\text{in},s}\,p_s$ sets the central-limit budget behind (A1) (\autoref{subsec:App_B_FixedPoint_CLTGaussianization}); a recurrent stream from the same layer can correlate $I^l_{t,j}$ with $U^l_{t-1,j}$, against (A3); weight sharing correlates the currents of neighboring output units, against (A4); and orthogonalizing each stream separately does not decorrelate the currents of different streams. The two operators evaluated in this work are treated in \autoref{sec:App_B_Ext_ResidualRecurrent} and \autoref{sec:App_B_Ext_Convolution}.

\subsubsection{Residual and recurrent connections}
\label{sec:App_B_Ext_ResidualRecurrent}

This subsection treats neurons whose input current is the sum of several streams: the feed-forward stream of \autoref{eq:meth_model_lifneuron}, a residual stream through space, and a recurrent stream through time. Residual connections can facilitate activity propagation in deep SNNs~\citep{hu_advancing_2025}; here they enter only through the input current they contribute. The recurrence moments and the target membrane moments are unchanged. The additional streams add clauses to the dependence structure of \autoref{eq:App_B_independenceStructure} and introduce one design choice, the allocation of the current budget across the streams.

\paragraph{Input streams.} For layer $l$ with $D_{\text{out}}$ neurons, the input current is the sum of three streams,
\begin{align}
    I^l_t &= I^l_{X,t} + I^l_{\text{res},t} + I^l_{\text{rec},t} + \mathbf{b}^l_X \label{eq:App_B_Ext_MultiStreamCurrent} \\
    I^l_{X,t} &= \mathbf{W}^l_X\, S^{l-1}_t, \qquad
    I^l_{\text{res},t} = \mathbf{W}^l_{\text{res}}\, S^{l-k}_t, \qquad
    I^l_{\text{rec},t} = \mathbf{W}^l_{\text{rec}}\, S^{l}_{t-h} \notag
\end{align}
namely the feed-forward stream from layer $l-1$, a residual stream from layer $l-k$ with $k \geq 2$, and a recurrent stream from the layer's own spikes $h \geq 1$ steps earlier. As in \autoref{alg:App_B_Ext_GeneralInit}, we index the streams by $s \in \mathcal{S} \subseteq \{X, \text{res}, \text{rec}\}$, with weights $\mathbf{W}^l_s \in \mathbb{R}^{D_{\text{out}} \times D_{\text{in},s}}$, source spike rate $p_s$ and fan-in $D_{\text{in},s}$: $(p_X, D_{\text{in},X}) = (p^{l-1}, D_{\text{in}})$; $p_{\text{res}} = p^{l-k}$, with $D_{\text{in},\text{res}}$ the width of layer $l-k$; and $p_{\text{rec}} = p^l$, with $D_{\text{in},\text{rec}} = D_{\text{out}} - 1$ afferents per row once the diagonal of $\mathbf{W}^l_{\text{rec}}$ is masked. The LIF update of \autoref{eq:meth_model_lifneuron} is unchanged, $U^l_t = I^l_t + \tilde{U}^l_{t-1}$, with $I^l_t$ now the total current; for $\mathbf{W}^l_{\text{res}} = \mathbf{W}^l_{\text{rec}} = \mathbf{0}$ it is the feed-forward current of the main text. The construction covers residual streams that enter the input current through a weight matrix. Shortcuts added to the membrane potential or to the output spikes change the quantity that is budgeted and are not treated here; parameter-free identity shortcuts are not evaluated.

\paragraph{Dependence assumptions.} Because the streams add, the decomposed moments of \autoref{eq:App_B_ExpectationDecomposed} and \autoref{eq:App_B_VarianceDecomposed} carry over to the total current if the dependence structure of \autoref{eq:App_B_independenceStructure}, with (I) and (IV) read for the feed-forward stream, is extended by
\begin{align}
    (\text{VI-res}): \operatorname{Cov}\big(I^l_{X,t},\, I^l_{\text{res},t}\big) &\approx 0 \label{eq:App_B_Ext_IndependenceStreams} \\
    &\hspace{6em}\text{(feed-forward and residual streams)} \notag \\
    (\text{VI-rec}): \operatorname{Cov}\big(I^l_{X,t},\, I^l_{\text{rec},t}\big) &\approx 0 \notag \\
    &\hspace{6em}\text{(feed-forward and recurrent streams)} \notag \\
    (\text{VI-cross}): \operatorname{Cov}\big(I^l_{\text{res},t},\, I^l_{\text{rec},t}\big) &\approx 0 \notag \\
    &\hspace{6em}\text{(residual and recurrent streams)} \notag \\
    (\text{VI-mem}): \operatorname{Cov}\big(I^l_{\text{res},t} + I^l_{\text{rec},t},\, \tilde{U}^l_{t-1}\big) &\approx 0 \notag \\
    &\hspace{6em}\text{(auxiliary streams and membrane recurrence)} \notag
\end{align}
which gives
\begin{equation}
    \mathbb{E}[U^l_t] = \sum_{s \in \mathcal{S}} \mathbb{E}\big[I^l_{s,t}\big] + \mathbf{b}^l_X + \mathbb{E}\big[\tilde{U}^l_{t-1}\big],
    \qquad
    \operatorname{Var}(U^l_t) = \sum_{s \in \mathcal{S}} \operatorname{Var}\big(I^l_{s,t}\big) + \operatorname{Var}\big(\tilde{U}^l_{t-1}\big),
    \label{eq:App_B_Ext_MomentsDecomposed}
\end{equation}
with $\operatorname{Var}(\tilde{U}^l_{t-1})$ expanded as in \autoref{eq:App_B_VarianceDecomposed}; (VI-mem) is the counterpart of (I) and (IV) for the auxiliary streams.

The clauses of (VI) are assumptions and not identities. Each stream receives its own independently drawn orthogonal base. Orthogonality approximates (A4) within a stream but does not decorrelate two streams. Their covariance vanishes when the sources are independent. For dependent sources it vanishes only in expectation over the weight draw, because the bases are independent and the auxiliary weights have zero mean. In a stack of layers the residual source $S^{l-k}_t$ drives $S^{l-1}_t$ through the intermediate layers. (VI-res) therefore holds only in this averaged sense, and the temporal correlation of the sources affects (VI-rec) and (VI-cross) in the same way. The residual stream correlates with $\tilde{U}^l_{t-1}$ only through temporal correlations of the spikes, which (I) already neglects for the feed-forward stream. The recurrent stream is different. Its diagonal entry $W^l_{\text{rec},jj}$ feeds the spike history of neuron $j$ back into its own current. For $h = 1$ this is the event $S^l_{t-1,j}$ that switches the reset clause of $\tilde{U}^l_{t-1,j}$, so this covariance is not small. We therefore mask the diagonal of $\mathbf{W}^l_{\text{rec}}$ at initialization. The remaining entries couple neuron $j$ to neurons $i \neq j$ whose membranes are approximately uncorrelated with its own under (A4).

\paragraph{Allocation of the current budget across streams.} With the stream moments of \autoref{eq:App_B_Ext_StreamMoments} and (VI), the per-neuron budget of \autoref{eq:App_B_Ext_TargetCurrentMoments} is met if
\begin{equation}
    \sum_{s \in \mathcal{S}} D_{\text{in},s}\, p_s\, \mu_{\mathbf{W}_s,j} = \mu_{I^l_j},
    \qquad
    \sum_{s \in \mathcal{S}} D_{\text{in},s}\, p_s (1-p_s)\, \big(\sigma^2_{\mathbf{W}_s,j} + \mu^2_{\mathbf{W}_s,j}\big) = \sigma^2_{I^l_j}.
    \label{eq:App_B_Ext_Budget}
\end{equation}
Two equations constrain six weight moments per neuron: the closure fixes the budget, not its allocation. As in \autoref{alg:App_B_Ext_GeneralInit}, we place the mean on the feed-forward stream and divide the variance by fractions $\omega_X + \omega_{\text{res}} + \omega_{\text{rec}} = 1$, $\omega_s \geq 0$:
\begin{align}
    \mu_{\mathbf{W}_X,j} &= \frac{\mu_{I^l_j}}{D_{\text{in}}\, p^{l-1}}, &
    \sigma^2_{\mathbf{W}_X,j} &= \frac{\omega_X\, \sigma^2_{I^l_j}}{D_{\text{in}}\, p^{l-1}(1-p^{l-1})} - \mu^2_{\mathbf{W}_X,j} \label{eq:App_B_Ext_Allocation} \\
    \mu_{\mathbf{W}_{\text{res}},j} &= 0, &
    \sigma^2_{\mathbf{W}_{\text{res}},j} &= \frac{\omega_{\text{res}}\, \sigma^2_{I^l_j}}{D_{\text{in},\text{res}}\, p^{l-k}(1-p^{l-k})} \notag \\
    \mu_{\mathbf{W}_{\text{rec}},j} &= 0, &
    \sigma^2_{\mathbf{W}_{\text{rec}},j} &= \frac{\omega_{\text{rec}}\, \sigma^2_{I^l_j}}{(D_{\text{out}}-1)\, p^{l}(1-p^{l})} \notag
\end{align}
For $\omega_X = 1$ both auxiliary matrices vanish and $(\mu_{\mathbf{W}_X,j}, \sigma^2_{\mathbf{W}_X,j})$ is \autoref{eq:meth_IniMeth_Wmoments}, which is written there for homogeneous hyperparameters, so that all rows coincide. A stream without a source, such as the residual stream of a layer with $l \leq k$, is removed and its fraction returned to the feed-forward stream; with heterogeneous hyperparameters the rows differ only through the per-neuron budget (\autoref{sec:App_B_Ext_Heterogeneous}). Each matrix is built from its own orthogonal base,
\begin{equation}
    \big[\mathbf{W}^l_s\big]_{j,:} = \sigma_{\mathbf{W}_s,j}\, \big[\mathbf{Z}^l_s\big]_{j,:} + \mu_{\mathbf{W}_s,j}, \qquad s \in \mathcal{S},
    \label{eq:App_B_Ext_Construction}
\end{equation}
where $\mathbf{Z}^l_s$ is the orthogonal base $\mathbf{W}^l_{s,\perp}$ scaled as in \autoref{eq:meth_IniMeth_COMPLETE} for a $D_{\text{out}} \times D_{\text{in},s}$ matrix; for $s = \text{rec}$ the diagonal is excluded, $Z^l_{\text{rec},jj} = 0$. A small diagonal perturbation, $W^l_{\text{rec},jj} = \sigma_{\mathbf{W}_{\text{rec}},j}\,\zeta_j$ with $|\zeta_j| \ll 1$, can be kept if self-connections are wanted at initialization; it adds $p^l(1-p^l)\,\sigma^2_{\mathbf{W}_{\text{rec}},j}\,\zeta_j^2$ to the variance outside the budget and re-introduces the covariance of (VI-mem) in proportion to $\zeta_j$.

Placing the mean on the feed-forward stream keeps the correction of $\mu_{\tilde{U}^l_{t-1}}$ on the one stream that every layer has. Adding or removing an auxiliary stream then changes only the allocation of the variance. A zero-mean stream contributes no mean current in expectation over the weight draw. A departure of $p^{l-k}$ or $p^l$ from its target therefore changes the variance of the corresponding stream through $p_s(1-p_s)$ but not the mean of the current. Other placements are possible. For instance, \cite{herranz-celotti_stabilizing_2024} give the recurrent weights a non-zero mean (\autoref{sec:App_A1_AltInit}). How to divide the variance across streams is unsettled in the SNN literature~\citep{rossbroich_fluctuation-driven_2022, huebotter_spiking_2025, herranz-celotti_stabilizing_2024}, and we assert no default. The closed-form budget makes the choice of $(\omega_X, \omega_{\text{res}}, \omega_{\text{rec}})$ a well-posed question at fixed target moments.

\paragraph{Recurrent streams.} The recurrent stream differs from the residual stream in two respects. Its source is the layer's own output, so its rate $p_{\text{rec}} = p^l$ is the target itself. A layer at its target thus keeps the recurrent stream consistent with the temporal axis of the fixed point (\autoref{subsec:App_B_FixedPoint_Proposition}). The stream also feeds back. A departure of the layer's rate from $p^l$ changes the variance of $I^l_{\text{rec},t}$ through $p^l(1-p^l)$ but not the mean of $I^l_t$, because $\mathbf{W}^l_{\text{rec}}$ has zero mean. With the spike state initialized at zero the stream carries no input during the first $h$ steps. This lowers the variance of $I^l_t$ by the fraction $\omega_{\text{rec}}$ over those steps and leaves its mean unchanged. The weight moments are those of \autoref{eq:App_B_Ext_Allocation} with $D_{\text{out}} - 1$ afferents per row after the diagonal is masked. The behavior over time is not analyzed, in particular for large $\omega_{\text{rec}}$ or $h > 1$.

\FloatBarrier
\subsubsection{Convolutional layers}
\label{sec:App_B_Ext_Convolution}

A convolutional layer changes the operator, not the neuron. This subsection states how the closed form is applied to a convolutional kernel and what weight sharing and the boundary of the feature map imply.

\paragraph{Kernel as a weight matrix.} A convolutional layer $l$ with $C_{\text{in}}$ input channels, $C_{\text{out}}$ output channels, square kernels of odd size $k \times k$ and stride one holds a kernel $\mathbf{K}^l \in \mathbb{R}^{C_{\text{out}} \times C_{\text{in}} \times k \times k}$ and a bias $\mathbf{b}^l_X \in \mathbb{R}^{C_{\text{out}}}$. Its LIF neurons are indexed by an output channel $c$ and a position $\mathbf{x} \in \Omega$ of the feature map, so the layer holds $C_{\text{out}}|\Omega|$ neurons. With $\mathcal{K}$ the set of the $k^2$ kernel offsets, the input current of neuron $(c, \mathbf{x})$ is
\begin{equation}
    I^l_{t,c,\mathbf{x}}
    = \sum_{c'=1}^{C_{\text{in}}} \sum_{\boldsymbol{\delta} \in \mathcal{K}} K^l_{c,c',\boldsymbol{\delta}}\, S^{l-1}_{t,c',\mathbf{x}+\boldsymbol{\delta}} + b^l_{X,c}
    = \big(\mathbf{W}^l_X\, \mathbf{s}^{l-1}_{t,\mathbf{x}}\big)_c + b^l_{X,c},
    \qquad
    \mathbf{W}^l_X \in \mathbb{R}^{C_{\text{out}} \times C_{\text{in}} k^2},
    \label{eq:App_B_Ext_ConvCurrent}
\end{equation}
where $\mathbf{W}^l_X$ is $\mathbf{K}^l$ reshaped to one row per output channel and $\mathbf{s}^{l-1}_{t,\mathbf{x}} \in \mathbb{B}^{C_{\text{in}} k^2}$ is the patch of presynaptic spikes around $\mathbf{x}$, unfolded in the same order. Every neuron therefore receives a scalar current formed by a matrix with $D_{\text{out}} = C_{\text{out}}$ rows and $D_{\text{in}} = C_{\text{in}} k^2$ columns; $D_{\text{in}}$ is the fan-in of \cite{he_delving_2015} and of the framework defaults~\citep{pytorchinit}. We apply \autoref{eq:meth_IniMeth_Wmoments} and the orthogonal construction of \autoref{eq:meth_IniMeth_COMPLETE} to $\mathbf{W}^l_X$ with the mean placed in the bias (see below) and reshape the result to $\mathbf{K}^l$; this is the tensor-view step of \autoref{alg:App_B_Ext_GeneralInit}. The frameworks also define a fan-out, $C_{\text{out}} k^2$, the number of neurons to which one presynaptic neuron projects. The fan-out sets the variance of the backward pass~\citep{he_delving_2015}; it is not the number of rows of $\mathbf{W}^l_X$ and does not enter the forward moments. The aspect-ratio correction of \autoref{eq:meth_IniMeth_COMPLETE} applies only when $C_{\text{out}} > C_{\text{in}} k^2$.

\paragraph{Kernel slices as parallel streams.} An equivalent reading treats the $C_{\text{in}}$ slices $\mathbf{K}^l_{c,c'} \in \mathbb{R}^{k \times k}$ of a row as parallel input streams of one scalar current (\autoref{sec:App_B_Ext_ResidualRecurrent}). Under (A5) the slices read disjoint presynaptic neurons, so their current means and variances add. A common variance for all entries of a row allocates the budget of \autoref{eq:App_B_Ext_TargetCurrentMoments} equally across slices and offsets. Any other allocation with the same totals meets the same per-neuron targets without re-deriving them. The best allocation that an initialization should encode along the spatial dimensions for convolutional architectures is active research \citep{pedersen2025covariant} and therefore a natural next step beyond this work. We use the equal allocation and assert no default.

\paragraph{Weight sharing.} All $|\Omega|$ neurons of channel $c$ read their patches through the same row $(\mathbf{W}^l_X)_{c,:}$ and the same bias $b^l_{X,c}$. The per-neuron requirement of \autoref{eq:App_B_Ext_TargetCurrentMoments} must therefore coincide for all neurons of a channel: one set $\{\theta^l_c, \beta^l_c, U^l_{\text{reset},c}\}$ and one target rate per channel. Heterogeneous hyperparameters (\autoref{sec:App_B_Ext_Heterogeneous}) are admissible across channels but not across positions. Orthogonal rows support (A4) across the channels at one position. Neurons at nearby positions read overlapping patches through shifted rows, so (A4) is questionable along the spatial dimensions.

\paragraph{Bias placement and padding.} We carry the mean correction in the explicit bias $b^l_{X,c} = \mu_{U^l} - \mu_{\tilde{U}^l_{t-1}}$, the term $p^{l-1} D_{\text{in}}\, \mu_{\mathbf{W}_X}$ that \autoref{eq:meth_IniMeth_Wmoments} places in the weight mean. The reason is the boundary of the feature map. Zero padding is the framework convention. A neuron at the border then sums only the subset $\mathcal{P}_{\mathbf{x}}$ of its row whose afferents lie inside the map, and we let $\kappa_{\mathbf{x}} = D_{\text{in}} - |\mathcal{P}_{\mathbf{x}}|$ be the number of excluded entries. A mean carried by the weights reaches the neuron only through these afferents, so it loses the fraction $\kappa_{\mathbf{x}}/D_{\text{in}}$ of the correction. For $3 \times 3$ kernels this is one third at edges and five ninths at corners. A bias bypasses the afferents and delivers the whole correction at every position. Inside the map and in a dense layer the two placements deliver the same mean.

We therefore standardize each row and scale it to the moments $\mu_{\mathbf{W}_X} = 0$ and $\sigma^2_{\mathbf{W}_X} = (\sigma^2_{U^l} - \sigma^2_{\tilde{U}^l_{t-1}})/(D_{\text{in}}\, p^{l-1}(1-p^{l-1}))$, which is \autoref{eq:App_B_Ext_GeneralRateWeightMoments} at zero weight mean. For a neuron whose patch lies inside the map, (A5) then gives $\mathbb{E}[I^l_{t,c,\mathbf{x}} \mid \mathbf{W}^l_X] = b^l_{X,c}$ and $\operatorname{Var}(I^l_{t,c,\mathbf{x}} \mid \mathbf{W}^l_X) = p^{l-1}(1-p^{l-1}) \sum_i (\mathbf{W}^l_X)^2_{c,i} = D_{\text{in}}\, p^{l-1}(1-p^{l-1})\, \sigma^2_{\mathbf{W}_X}$. A neuron at the border sums fewer afferents through the shared row, so its current has a random mean offset and a reduced variance. The per-neuron targets therefore hold only for neurons whose patch lies inside the map. The extent of this limitation is not evaluated in this work.

\FloatBarrier
\subsection{General initialization of one layer}
\label{sec:App_B_Ext_GeneralInit}

\autoref{alg:App_B_Ext_GeneralInit} assembles the contract of \autoref{sec:App_B_Ext_Overview} and Extensions A--C into one procedure for one LIF layer. It covers per-neuron hyperparameters, any target rate and a set $\mathcal{S}$ of input streams. Its comments name the extension that sets each line (\autoref{tab:App_B_Ext_Composition}). The main stream $s=X$ receives $S^{l-1}_t$, with $D_{\text{in},X} = D_{\text{in}}$ and $p_X = p^{l-1}$. The algorithm places the whole mean on the main stream and splits the variance by fractions $\omega_s \geq 0$ with $\sum_s \omega_s = 1$; both are design choices (\autoref{sec:App_B_Ext_ResidualRecurrent}). The reset values enter as given inputs. The base case of the main text is the special case of a single stream with homogeneous $\{\theta^l, \beta^l, U^l_{\text{reset}}\}$ at $p^l = 50\%$. There the algorithm returns \autoref{eq:meth_IniMeth_Wmoments} and \autoref{eq:meth_IniMeth_COMPLETE}.

\begin{algorithm}[!htbp]
    \caption{Closed-form initialization of one LIF layer $l$ with per-neuron hyperparameters, any target rate $p^l$ and input streams $s \in \mathcal{S}$. The comments name the extension that sets each line (\autoref{tab:App_B_Ext_Composition}).}
    \label{alg:App_B_Ext_GeneralInit}\label{alg:App_B_Ext_HeterogeneousLayer}
    \begin{algorithmic}[1]
        \Require streams $s \in \mathcal{S}$ with fan-in $D_{\text{in},s}$, source rate $p_s$ and variance fraction $\omega_s \geq 0$, $\sum_{s} \omega_s = 1$ (main stream $s=X$: $D_{\text{in},X}=D_{\text{in}}$, $p_X = p^{l-1}$); output dimension $D_{\text{out}}$; per-neuron $\{\theta^l_j, \beta^l_j, U^l_{\text{reset},j}\}$ (realized values if drawn from distributions, so that (A6) holds given the draw) and target variance $\sigma^2_{U^l_j}$ (default $1$); target rate $p^l$; recurrence moments of the neuron model; carrier of the mean correction (weight mean or bias)
        \Ensure weights $\mathbf{W}^l_s$ for $s \in \mathcal{S}$ and bias $\mathbf{b}^l_X$; layer $l+1$ receives the incoming rate $p^l$
        \State $\alpha^l \gets \Phi^{-1}(1-p^l)$ \Comment{target rate, any $p^l$; shared by all neurons}
        \For{$j = 1, \dots, D_{\text{out}}$} \Comment{Extension B: row by row}
            \State $\mu_{U^l_j} \gets \theta^l_j - \sigma_{U^l_j}\,\alpha^l$ \Comment{\autoref{eq:App_B_Ext_GeneralRateTarget}}
            \State $\big(\mu_{\tilde{U}^l_{t-1,j}}, \sigma^2_{\tilde{U}^l_{t-1,j}}\big) \gets$ recurrence moments at $\big(\mu_{U^l_j}, \sigma^2_{U^l_j}; \theta^l_j, \beta^l_j, U^l_{\text{reset},j}\big)$ \Comment{Extension A}
            \If{$\sigma^2_{\tilde{U}^l_{t-1,j}} \geq \sigma^2_{U^l_j}$}
                \State \textbf{stop}: no admissible weight variance for neuron $j$
            \EndIf
            \State $\mu_{I^l_j} \gets \mu_{U^l_j} - \mu_{\tilde{U}^l_{t-1,j}}$; \quad $\sigma^2_{I^l_j} \gets \sigma^2_{U^l_j} - \sigma^2_{\tilde{U}^l_{t-1,j}}$ \Comment{\autoref{eq:App_B_Ext_TargetCurrentMoments}}
        \EndFor
        \State remove the streams without a source, e.g., a residual stream for $l \leq k$, and add their fractions to $\omega_X$ \Comment{Extension C: input current}
        \For{$s \in \mathcal{S}$} \Comment{Extension C: input current}
            \State $\mu_{\mathbf{W}_s,j} \gets \mu_{I^l_j} \big/ \big(p_X D_{\text{in},X}\big)$ for all $j$ if $s = X$ and the weight mean carries the correction; else $\mu_{\mathbf{W}_s,j} \gets 0$
            \State $\sigma^2_{\mathbf{W}_s,j} \gets \omega_s\,\sigma^2_{I^l_j} \big/ \big(D_{\text{in},s}\,p_s(1-p_s)\big) - \mu^2_{\mathbf{W}_s,j}$ for all $j$ \Comment{variance split by fractions}
            \State \textbf{stop} if $\sigma^2_{\mathbf{W}_s,j} < 0$ for some $j$: no admissible weight variance
            \State $\big[\mathbf{W}^l_s\big]_{j,:} \gets$ row $j$ of the orthogonal construction of \autoref{eq:meth_IniMeth_COMPLETE} for a $D_{\text{out}} \times D_{\text{in},s}$ matrix, with $(\mu_{\mathbf{W}_s,j}, \sigma_{\mathbf{W}_s,j})$ in place of $(\mu_{\mathbf{W}_X}, \sigma_{\mathbf{W}_X})$; one orthogonal base per stream and layer, with zero diagonal for $s = \text{rec}$ \Comment{Extension C: rows of the unfolded kernel for convolution}
        \EndFor
        \State $b^l_{X,j} \gets \mu_{I^l_j}$ for all $j$ if the bias carries the correction; else $\mathbf{b}^l_X \gets \mathbf{0}$
    \end{algorithmic}
\end{algorithm}
\FloatBarrier

\endgroup
\flushbottom

\section{Appendix - results}
\label{sec:App_Results}

\subsection{Simulation study: setup and hyperparameters}
\label{subsec:App_Results_Simulation}

The simulation study propagates input through a deep spiking network at initialization, and measures how closely each layer meets the targets of our initialization: the target spike rate $p$ and unit membrane-potential variance. The hyperparameters in \autoref{tab:App_Results_SimSetup} apply to every initialization method and to every study of \autoref{sec:Results_SignalPropagation} and \autoref{subsec:App_C2_SimulationExtended}, except where a subsection states a change. Methods differ only in the initialization procedure itself; all other settings (architecture, input statistics, sample budget, simulation horizon, neuron parameters, seeds) are shared.

\paragraph{Simulation protocol.} Each run propagates a batch of $|\mathcal{B}| = 500$ binary input samples for $T = 40$ time steps through the base network of \autoref{sec:Results_SignalPropagation}: $30$ layers of $100$ LIF neurons (\autoref{eq:meth_model_lifneuron}). All neurons share the threshold $\theta = 1$ ($0.52$ under \cite{lee_training_2016}), the leak $\beta = 0.9$ and the reset value $U^{l}_{\text{reset}}$ ($0$ under the alternative initializations and as stated in \autoref{subsec:App_B_methodology_ResetValue} under ours) of \autoref{tab:App_Results_SimSetup}, except where an extension study changes them (\autoref{subsubsec:App_C2_SimExtLIFModels}, \autoref{subsubsec:App_C2_SimExtHeterogeneous}). Every layer is initialized for the target rate $p$, $50\%$ by default, the maximum-entropy rate of objective~B (\autoref{eq:meth_IniObjec}); \autoref{tab:res_SimAlternatives} and the appendix studies cover the rate grid of \autoref{tab:App_Results_SimSetup}. The statistics use only the time steps $t \in \mathcal{T} = \{20, \dots, 39\}$: the closed form targets the stationary membrane-potential distribution (A2), and the first $20$ steps are assumed to carry the transient from the initial state and are omitted from the analysis. Each configuration is repeated over $10$ random seeds.

\paragraph{Input encoder.} The network input is binary. At every time step, a Heaviside encoder thresholds, for every sample, a vector of $D^{\mathrm{enc}}_{\text{in}}$ independent standard-normal entries,
\begin{equation}
\begin{gathered}
    Z_t \sim \mathcal{N}(\mathbf{0}, \mathbf{I}_{D^{\mathrm{enc}}_{\text{in}} \times 1}), \qquad \theta^{\mathrm{enc}} = \Phi^{-1}(1-p),\\
    S^{\mathrm{enc}}_t = H(Z_t; \theta^{\mathrm{enc}}) \sim \mathrm{Ber}(p)^{\otimes D^{\mathrm{enc}}_{\text{in}}} \;\Rightarrow\; \lVert S^{\mathrm{enc}}_t \rVert_1 \sim \mathrm{Bin}(D^{\mathrm{enc}}_{\text{in}}, p),
\end{gathered}
\label{eq:App_Results_SimEncoder}
\end{equation}
with $\Phi$ the standard-normal CDF. Each entry exceeds the threshold with probability $1 - \Phi(\theta^{\mathrm{enc}}) = p$, independently of the others, so the encoder spikes are i.i.d.\ Bernoulli($p$) and their count is Binomial: the first LIF layer receives $X^{1}_{t} = S^{\mathrm{enc}}_{t}$, exactly the input of assumption (A5) (\autoref{sec:Methodology_InitializationMethodology}), at the rate $p$ for which every layer is initialized. At the default rate $p = 50\%$ the threshold is $\theta^{\mathrm{enc}} = 0$; at $p = 15\%$ it is $\theta^{\mathrm{enc}} \approx 1$, the threshold value common in SNN frameworks~\citep{norse2021,j_eshraghian_training_2021}. The assumption itself is tested in \autoref{subsubsec:App_C2_SimInputAssumption}, where the encoder departs from it in the rate, the identical distribution and the independence of its spikes. Two data-agnostic mechanisms are proposed to satisfy the input assumption. In the simulation, the binarizing encoder satisfies it by construction. In the empirical evaluation, a batch-normalization module is placed before the first LIF layer; its affine parameters are initialized to match the target moments of the input current (Eq.~\eqref{eq:App_Results_PreLIFTarget} in Appendix~\ref{subsec:App_Results_Empirical}). No additional batch normalization is or needs to be used elsewhere in the SNN.

\paragraph{Statistics.} \autoref{eq:meth_EmpStatMethdology} summarizes the statistics. In full, for neuron $m$ of layer $l$ in one seed, the spike rate and the mean and variance of the membrane potential are estimated over its $|\mathcal{B}||\mathcal{T}| = 500 \cdot 20 = 10^4$ observations,
\begin{equation}
\begin{gathered}
    \hat{p}^{l}_{m} = \tfrac{1}{|\mathcal{B}||\mathcal{T}|}\textstyle\sum_{b,t} S^{l}_{t,b,m}, \qquad \hat{\mu}_{U^{l}_{m}} = \tfrac{1}{|\mathcal{B}||\mathcal{T}|}\textstyle\sum_{b,t} U^{l}_{t,b,m},\\
    \hat{\sigma}^{2}_{U^{l}_{m}} = \tfrac{1}{|\mathcal{B}||\mathcal{T}|}\textstyle\sum_{b,t}\big(U^{l}_{t,b,m}-\hat{\mu}_{U^{l}_{m}}\big)^{2},
\end{gathered}
\label{eq:App_Results_SimPerNeuronStats}
\end{equation}
so that $\bar{p}^{l}$ and $\bar{\sigma}^{2}_{U^{l}}$ are the means of $\hat{p}^{l}_{m}$ and $\hat{\sigma}^{2}_{U^{l}_{m}}$ over the $M$ neurons of the layer. \autoref{tab:res_SimAlternatives} and the tables of \autoref{subsec:App_C2_SimulationExtended} report each mean with the standard deviation of the per-neuron values across the $M$ neurons; both are computed per seed and averaged over seeds, so $\pm$ is the neuron-to-neuron spread, not run-to-run error. Averaging per-neuron variances is stricter than pooling the layer: by the law of total variance, the pooled variance of \autoref{sec:Results_SignalPropagation} decomposes as
\begin{equation}
    \tfrac{1}{M|\mathcal{B}||\mathcal{T}|}\textstyle\sum_{m,b,t}\big(U^{l}_{t,b,m}-\hat{\mu}_{U^{l}}\big)^{2} = \bar{\sigma}^{2}_{U^{l}} + \tfrac{1}{M}\textstyle\sum_{m}\big(\hat{\mu}_{U^{l}_{m}}-\hat{\mu}_{U^{l}}\big)^{2},
    \label{eq:App_Results_SimPooledVariance}
\end{equation}
so a layer whose neurons scatter in their means can meet the unit-variance target when pooled while no single neuron does. That scatter moves each neuron's mean relative to the threshold and therefore appears as spread in $\hat{p}^{l}_{m}$. With $10^4$ observations per neuron, the binomial standard error of $\hat{p}^{l}_{m}$ for independent observations is $\sqrt{p(1-p)/10^4} \leq 0.005$, that is $0.5$~percentage points (pp). Since sampling noise adds to the true neuron-to-neuron spread, a spike-rate spread near $0.5$~pp is an upper bound on it.

\begin{table}[!htbp]
    \centering
    \caption{\textbf{Simulation-study hyperparameters.} Settings shared across every initialization method and every study in \autoref{sec:Results_SignalPropagation} and \autoref{subsec:App_C2_SimulationExtended}, except where a subsection states a change. Per-method differences concern the initialization procedure only.}
    \label{tab:App_Results_SimSetup}
    \begin{tabular}{@{}ll@{}}
    \toprule
    \textbf{Hyperparameter} & \textbf{Value} \\
    \midrule
    Network depth (number of LIF layers)                          & $30$ \\
    Layer width (neurons per layer)                                & $100$ \\
    LIF threshold $\theta$                                         & $1$ \\
    LIF leak factor $\beta$                                        & $0.9$ \\
    Reset                                                           & hard (to $U^l_{\text{reset}}$) \\
    Number of input samples                                         & $500$ \\
    Number of simulation time steps $T$                             & $40$ \\
    Time steps pooled for the statistics                            & $t = 20, \dots, 39$ \\
    Reporting layers                                                & $1$, $5$, $10$, $20$, $30$ ($30$ deepest) \\
    Input distribution $Z_t$                                        & $\mathcal{N}(\mathbf{0},\mathbf{I})$ \\
    Encoder type                                                    & Heaviside binariser \\
    Encoder input dimension $D^{\mathrm{enc}}_{\text{in}}$          & $100$ \\
    Encoder threshold $\theta^{\mathrm{enc}}$                       & $\Phi^{-1}(1-p)$ \\
    Target spike rate $p$ (encoder and every layer)                 & $50\%$ \\
    Rate grid                                                       & $15$, $35$, $50$, $65$, $85\%$ \\
    Initialization methods                                          & ours and nine alternatives (\autoref{sec:App_A1_AltInit}) \\
    Number of random seeds                                          & $10$ \\
    \bottomrule
\end{tabular}%

\end{table}

\subsection{Empirical evaluation: setup and hyperparameters}
\label{subsec:App_Results_Empirical}

The empirical evaluation in \autoref{sec:Results_EmpiricalResults} sweeps a $3\!\times\!4$ width--depth grid (width $\in\{32,64,128\}$, depth $\in\{2,3,4,5\}$) with $20$ random seeds per cell, held constant across paradigms. Optimization hyperparameters are likewise held constant: \emph{no per-paradigm tuning} of optimizer, learning rate, or SNN-side hyperparameters is performed. The shared optimization hyperparameters are reported first (\autoref{tab:App_Results_OptimSetup}) and the per-task specifications second (\autoref{tab:App_Results_TaskSpecs}).

\paragraph{Initialization configurations.} The five configurations of \autoref{sec:Results_EmpiricalResults} differ only in how the weights, the batch-normalization affine parameters and the reset value are initialized; every configuration initializes the biases to zero. (1)~The \textit{naive} baseline uses PyTorch's default initialization, \autoref{eq:App_A1_AltInit_PyTorchDefault}. (2)~The \textit{default} configuration uses the closed form of \cite{micheli_deep_2024} in the per-neuron form of \autoref{sec:App_A1_AltInit}. Its zero-mean Gaussian weights have variance $1/(D_{\text{in}}\,p(1-p))$ at the spike probability $p = 15\%$, which approximates the $1 - \Phi(\theta) \approx 15.9\%$ of its standard-normal membrane assumption. (3)~The \textit{enhanced} configuration rescales an orthogonal matrix to the variance of (2). Configurations (1)--(3) keep the standard initialization (i) of the batch-normalization affine parameters below. (4)--(5)~Our initialization targets the membrane-potential distribution $U^{l}_{t} \sim \mathcal{N}(0,1)$ in (4) and $U^{l}_{t} \sim \mathcal{N}(\theta,1)$ in (5): it evaluates \autoref{eq:meth_IniMeth_COMPLETE} at $\mu_{U^{l}} = 0$ and $\sigma^{2}_{U^{l}} = 1$ in (4), so that $\alpha = \theta = 1$ and $p^{l} = 1 - \Phi(1) \approx 15.9\%$ through the general-rate form of \autoref{sec:App_B_Ext_TargetRate}; and at $\mu_{U^{l}} = \theta$ and $\sigma^{2}_{U^{l}} = 1$ in (5), so that $\alpha = 0$ and $p^{l} = 50\%$. Configuration (4) thus operates near the rate $p = 15\%$ of (2)--(3). Both use the initialization (ii) of the batch-normalization affine parameters below. In RL, both also scale the actor's output layer by $\sqrt{q(1-q)/(p^{l}(1-p^{l}))}$, with $p^{l}$ the target rate of the last LIF layer and $q = 0.15$. Every network consists of LIF neurons (\autoref{eq:meth_model_lifneuron}) with the threshold $\theta = 1$, a per-neuron learnable leak initialized at $\beta^{l} = 0.9$ and clipped to $[0, 0.99]$ (\autoref{tab:App_Results_OptimSetup}) and the reset value $U^{l}_{\text{reset}}$, which is $0$ under the \textit{naive}, \textit{default} and \textit{enhanced} configurations and that of \autoref{eq:App_B_ResetSteadyState} under $U^{l}_{t} \sim \mathcal{N}(0,1)$ and $U^{l}_{t} \sim \mathcal{N}(\theta,1)$. Their weights and bias implicitly subsume the factor $1-\beta^{l}$ of the conventional low-pass form.

\paragraph{Pre-LIF normalization.} The encoder block of every empirical network is a linear projection of the observations $X^{\mathrm{enc}}_{t}$ to the hidden dimension followed by a single batch-normalization module, which forms the input current $I^{\mathrm{enc}}_{t}$ of the first LIF layer ($I^{1}_{t}$ in \autoref{eq:meth_model_lifneuron}); no further normalization appears within the SNN proper. This block replaces the Heaviside encoder with which the simulation study (\autoref{subsec:App_Results_Simulation}) isolates signal propagation under controlled input statistics. In its canonical form, the module normalizes each feature of the projection and then scales and shifts it,
\begin{equation}
\begin{split}
    I^{\mathrm{enc}}_{t}
    &= \operatorname{BN}\big(\mathbf{W}^{\mathrm{enc}}_{X}X^{\mathrm{enc}}_{t}+\mathbf{b}^{\mathrm{enc}}_{X}\big) \\
    &= \mathbf{W}_{\mathrm{BN}}\operatorname{diag}(\boldsymbol{\sigma}_{\mathrm{BN}})^{-1}\big(\mathbf{W}^{\mathrm{enc}}_{X}X^{\mathrm{enc}}_{t}+\mathbf{b}^{\mathrm{enc}}_{X}-\boldsymbol{\mu}_{\mathrm{BN}}\big)+\mathbf{b}_{\mathrm{BN}},
\end{split}
\label{eq:App_Results_BNCanonical}
\end{equation}
where the per-feature mean $\boldsymbol{\mu}_{\mathrm{BN}}$ and standard deviation $\boldsymbol{\sigma}_{\mathrm{BN}}$ of the projection are taken over the valid time steps of the batch in each optimization step and fixed to their running estimates at inference and during reinforcement-learning rollouts, and the diagonal scale $\mathbf{W}_{\mathrm{BN}}$ and the shift $\mathbf{b}_{\mathrm{BN}}$ are the module's learnable affine parameters. Across all empirical experiments, these affine parameters are initialized in one of two ways depending on the initialization configuration evaluated: (i)~the standard convention with location parameter $0$ and scale parameter $1$, $\mathbf{W}_{\mathrm{BN}} = \mathbf{I}$ and $\mathbf{b}_{\mathrm{BN}} = \mathbf{0}$, for configurations (1-3), or (ii)~the values prescribed by our initialization method, chosen such that the input current to the first LIF layer matches the target mean and variance for configurations (4-5). Under (ii), $\mathbf{W}_{\mathrm{BN}} = \sigma_{I^{\mathrm{enc}}}\mathbf{I}$ and $\mathbf{b}_{\mathrm{BN}} = \mu_{I^{\mathrm{enc}}}\mathbf{1}$ hold the target standard deviation and mean of the input current, the moments of the target distribution $I^{\mathrm{enc}}_{t} \sim \mathcal{N}(\mu_{I^{\mathrm{enc}}}, \sigma^{2}_{I^{\mathrm{enc}}})$ of the closure (\autoref{eq:App_B_Ext_TargetCurrentMoments}),
\begin{equation}
    \mu_{I^{\mathrm{enc}}} = \mu_{U^{1}} - \mu_{\tilde{U}^{1}_{t-1}}, \qquad \sigma^{2}_{I^{\mathrm{enc}}} = \sigma^{2}_{U^{1}} - \sigma^{2}_{\tilde{U}^{1}_{t-1}},
    \label{eq:App_Results_PreLIFTarget}
\end{equation}
with the target moments $\mu_{U^{1}}$, $\sigma^{2}_{U^{1}}$ of the first LIF layer and its recurrence moments $\mu_{\tilde{U}^{1}_{t-1}}$, $\sigma^{2}_{\tilde{U}^{1}_{t-1}}$ of \autoref{eq:meth_IniMeth_step4_WmomentsMGFandUreset}.

At inference, with $\boldsymbol{\mu}_{\mathrm{BN}}$ and $\boldsymbol{\sigma}_{\mathrm{BN}}$ fixed, \autoref{eq:App_Results_BNCanonical} regroups into a single linear projection of the form of $I^{l}_{t}$ in \autoref{eq:meth_model_lifneuron},
\begin{equation}
\begin{split}
    I^{\mathrm{enc}}_{t}
    &= \big(\mathbf{W}_{\mathrm{BN}}\operatorname{diag}(\boldsymbol{\sigma}_{\mathrm{BN}})^{-1}\mathbf{W}^{\mathrm{enc}}_{X}\big)X^{\mathrm{enc}}_{t} \\
    &\quad +\mathbf{W}_{\mathrm{BN}}\operatorname{diag}(\boldsymbol{\sigma}_{\mathrm{BN}})^{-1}\big(\mathbf{b}^{\mathrm{enc}}_{X}-\boldsymbol{\mu}_{\mathrm{BN}}\big)+\mathbf{b}_{\mathrm{BN}},
\end{split}
\label{eq:App_Results_PreLIFNorm}
\end{equation}
and the deployed network contains no normalization. Without the module, the projection takes this form directly, with $\mu_{I^{\mathrm{enc}}}$ placed in the bias $\mathbf{b}^{\mathrm{enc}}_{X}$ and $\sigma^{2}_{I^{\mathrm{enc}}}$ in the weights $\mathbf{W}^{\mathrm{enc}}_{X}$, as in \autoref{eq:meth_IniMeth_Wmoments} at $\mu_{\mathbf{W}_X} = 0$ and with the variance of the observations in place of $p^{l-1}(1-p^{l-1})$. Since the module only standardizes the mean and variance of the input current, its removal is nested in the sensitivity analysis of \autoref{subsubsec:App_C2_SimInputAssumption}, which violates the input assumption (A5) itself through an offset, a per-neuron dispersion and a correlation of the input spikes, and under which our initialization stays close to the target statistics in depth (\autoref{tab:App_C2_Input_Sweep}). We nevertheless recommend the module: placed once before the first LIF layer, it is non-invasive and handles multiple data modalities, as demonstrated for the continuous, binned-event and level-crossing inputs of \autoref{sec:Results_EmpiricalResults}.

\paragraph{Output prediction across paradigms.} The output stage of the SNN differs between the supervised and reinforcement-learning paradigms. For classification (UEA, neuromorphic), one additional LIF neuron per output class follows the final hidden LIF layer with the same neuron parameters $\{\theta, \beta, U_{\text{reset}}\}$ as the rest of the network; the normalized spike count of each output neuron across the time dimension yields the per-class score, which is optimized under a cross-entropy loss and used to determine the predicted class. SHD and DVS~Gesture use this neuron-per-class readout, while ECG uses a linear readout matrix from the final hidden layer to the class dimension, as it requires a per-time-step prediction with a potentially time-varying target. For reinforcement learning, the action is drawn from a Gaussian distribution whose mean is the projected output of the final hidden LIF layer (via a linear projection to the action dimension) and whose standard deviation is a separately learned vector initialized at one. All reinforcement-learning tasks are continuous-control, and each predicted action is applied in closed loop to determine the environment's next state and the next observation.

\paragraph{Critic architecture (reinforcement learning).} Only the actor is realized as a spiking neural network. The critic uses a conventional (non-recurrent) ANN with three hidden layers, each followed by a ReLU activation, and a final linear projection to a scalar value prediction; the hidden width of the critic matches the SNN width of the current architectural sweep cell. The critic is optimized with a separate Adam optimizer using the same settings as the actor (\autoref{tab:App_Results_OptimSetup}) at a constant learning rate, and consumes the same observations as the actor with no privileged additional state information.

\paragraph{Shared optimization hyperparameters.} The settings in \autoref{tab:App_Results_OptimSetup} are held constant across every paradigm and task in the empirical evaluation. The only per-paradigm distinctions are the optimizer learning rate with its schedule and gradient clipping, for which the supervised paradigms (UEA, neuromorphic) use the standard default and the reinforcement-learning paradigm uses the PPO convention; see footnote~$a$. In reinforcement learning, gradients are clipped at global norm $0.5$. Backpropagation treats the previous spike $S^{l}_{t-1}$ of \autoref{eq:meth_model_lifneuron} as a constant, known as a detached reset. The actor's learning rate decays linearly to $0$ over training to prevent catastrophic forgetting and the associated performance degradation.

\begin{table}[!htbp]
    \centering
    \begin{threeparttable}
    \caption{\textbf{Shared optimization hyperparameters.} SNN-side and Adam-optimizer settings used throughout the empirical evaluation in \autoref{sec:Results_EmpiricalResults}. Values are held constant across all tasks and paradigms; no per-paradigm or per-task tuning is performed. The only exception is the linear learning-rate decay of the RL actor, which prevents catastrophic forgetting.}
    \label{tab:App_Results_OptimSetup}
        \begin{tabular}{@{}ll@{}}
        \toprule
        \textbf{Hyperparameter} & \textbf{Value} \\
        \midrule
        \multicolumn{2}{@{}l}{\emph{SNN-side}} \\
        LIF threshold $\theta$                                             & $1$ \\
        LIF leak factor $\beta^l$ (per-neuron, learnable; init.\ value)    & $0.9$ \\
        Surrogate-gradient family                                          & fast sigmoid \\
        Surrogate-gradient slope $k$                                       & $25$ \\
        \midrule
        \multicolumn{2}{@{}l}{\emph{Adam optimizer}} \\
        Learning rate $\eta$\tnote{a}                                      & $10^{-3}$ \\
        Exponential decay rate, first moment $\beta_1$                     & $0.9$ \\
        Exponential decay rate, second moment $\beta_2$                    & $0.999$ \\
        Numerical-stability term $\epsilon$                                & $10^{-8}$ \\
        Weight decay                                                       & $0$ (off) \\
        \bottomrule
    \end{tabular}%

    \begin{tablenotes}\footnotesize
        \item[a] $\eta=10^{-3}$ for the supervised paradigms (UEA, neuromorphic). For the reinforcement-learning paradigm, $\eta=3\!\times\!10^{-4}$ following the PPO convention of \cite{schulmanProximalPolicyOptimization2017}.
    \end{tablenotes}
    \end{threeparttable}
\end{table}

\paragraph{Per-task specifications.} \autoref{tab:App_Results_TaskSpecs} lists the dataset/environment-level settings per task, organized by paradigm in the order used in \autoref{sec:Results_EmpiricalResults}: UEA multivariate time-series classification, neuromorphic classification, and continuous-control reinforcement learning. For the supervised paradigms, sample counts are reported as $\text{total}\,(\text{train}/\text{test})$; the reinforcement-learning paradigm uses a different convention, noted at the foot of the table. Of the thirteen UEA datasets, eight are reported in the main text; the other five, on which the configurations are indiscriminative or the accuracy stays near chance level, are reported in \autoref{subsubsec:App_C2_UEA}. All datasets are used in their original released form. The required binning and encoding procedures applied to the neuromorphic datasets are described below.

\begin{table}[!htbp]
    \centering
    \begin{threeparttable}
    \caption{\textbf{Per-task specifications.} Datasets/environments, sample budgets, the dimensions, and per-task training schedule for the empirical evaluation. The dimensions, denoted $\{I,T,O\}$ in the table column, comprise the input/observation dimension $I$, the time steps $T$ (sequence length for the supervised paradigms; for the reinforcement-learning paradigm, the training rollout/truncation horizon and the maximum inference-mode episode length, separated by a slash), and the output dimension $O$ (number of classes for classification; action-space dimension for control). The architectural sweep (width $\in\{32,64,128\}$, depth $\in\{2,3,4,5\}$, $20$ seeds) is shared across all tasks. $N_{\text{updates}}$ counts training epochs for the supervised paradigms and PPO update stages for the reinforcement-learning paradigm (each update stage comprising four PPO epochs); performance is evaluated every five $N_{\text{updates}}$ across all paradigms.}
    \label{tab:App_Results_TaskSpecs}
    \footnotesize
        \begin{tabular}{@{}lcccc@{}}
        \toprule
        \textbf{Task / dataset} & \textbf{Samples} & \textbf{$\{I,T,O\}$} & \textbf{$N_{\text{batches}}$} & \textbf{$N_{\text{updates}}$} \\
        & (total\,(train/test)) & & (per epoch) & \\
        \midrule
        \multicolumn{5}{@{}l}{\emph{UEA multivariate time-series classification (13 datasets)}} \\
        \midrule
        ArticularyWordRecognition  & $575$\,($275$/$300$) & \{$9$,\, $144$,\, $25$\}    & $8$ & $250$ \\
        AtrialFibrillation         & $30$\,($15$/$15$) & \{$2$,\, $640$,\, $3$\}   & $1$ & $250$ \\
        BasicMotions               & $80$\,($40$/$40$) & \{$6$,\, $100$,\, $4$\}   & $2$ & $250$ \\
        Cricket                    & $180$\,($108$/$72$) & \{$6$,\, $1197$,\, $12$\}     & $4$ & $250$ \\
        Epilepsy                   & $275$\,($137$/$138$) & \{$3$,\, $206$,\, $4$\}   & $4$ & $250$ \\
        FingerMovements            & $416$\,($316$/$100$) & \{$28$,\, $50$,\, $2$\}   & $8$ & $250$ \\
        Handwriting                & $1000$\,($150$/$850$) & \{$3$,\, $152$,\, $26$\}    & $4$ & $250$ \\
        Heartbeat                  & $409$\,($204$/$205$) & \{$61$,\, $405$,\, $2$\}    & $4$ & $250$ \\
        LSST                       & $4925$\,($2459$/$2466$) & \{$6$,\, $36$,\, $14$\}   & $32$ & $250$ \\
        NATOPS                     & $360$\,($180$/$180$) & \{$24$,\, $51$,\, $6$\}   & $4$ & $250$ \\
        RacketSports               & $303$\,($151$/$152$) & \{$6$,\, $30$,\, $4$\}  & $4$ & $250$ \\
        SelfRegulationSCP1         & $561$\,($268$/$293$) & \{$6$,\, $896$,\, $2$\}   & $8$ & $250$ \\
        UWaveGestureLibrary        & $440$\,($120$/$320$) & \{$3$,\, $315$,\, $8$\}   & $4$ & $250$ \\
        \midrule
        \multicolumn{5}{@{}l}{\emph{Neuromorphic classification}} \\
        \midrule
        SHD                        & $10420$\,($8156$/$2264$) & \{$700$,\, $[46,\,273]$,\, $20$\}              & $16$ & $250$ \\
        DVS Gesture                & $1341$\,($1077$/$264$) & \{$8192$,\, $[34,\,369]$,\, $11$\}              & $9$ & $250$ \\
        ECG                        & $759$\,($618$/$141$) & \{$4$,\, $[182,\,1300]$,\, $6$\}              & $5$ & $250$ \\
        \midrule
        \multicolumn{5}{@{}l}{\emph{Continuous-control reinforcement learning (PPO; see RL conventions note below)}} \\
        \midrule
        Inverted Pendulum          & --\,($512$/$512$) & \{$4$,\, $20/1\mathrm{K}$,\, $1$\}        & $16$ & $300$ \\
        Inverted Double Pendulum   & --\,($512$/$512$) & \{$8$,\, $20/1\mathrm{K}$,\, $1$\}        & $16$ & $800$ \\
        Hopper                     & --\,($512$/$512$) & \{$11$,\, $20/1\mathrm{K}$,\, $3$\}        & $16$ & $1000$ \\
        \bottomrule
    \end{tabular}%

    \begin{tablenotes}\footnotesize
        \item \textbf{Reinforcement-learning column conventions.} PPO~\citep{schulmanProximalPolicyOptimization2017} is run with clip ratio $0.2$, GAE-$\lambda = 0.95$, value-loss coefficient $0.5$ and entropy coefficient $0.01$; the discount factor is $\gamma = 0.99$ for every RL task. The RL rows reinterpret two cell formats relative to the supervised paradigms. \emph{Samples}: the leading dash indicates that there is no bounded total sample count for an on-policy method; the parenthetical reports the number of training environments and test environments stepped in parallel, written as $N_{\mathrm{train\,envs}}/N_{\mathrm{test\,envs}}$. \emph{Middle entry of $\{I,T,O\}$}: the value before the slash is the training rollout/truncation horizon (used for truncated backpropagation through time, $20$ in every RL task); the value after the slash is the maximum inference-mode episode length ($1000$ in every RL task). Episodes may terminate early when the environment's termination condition is hit. The first and third entries of $\{I,T,O\}$ are the observation (state) dimension and the action-space dimension, respectively; all three environments use continuous, real-valued action spaces. All three are Brax environments.
    \end{tablenotes}
    \end{threeparttable}
\end{table}

\paragraph{UEA datasets.} The UEA datasets are sourced from the UEA Multivariate Time Series Classification Archive~\citep{bagnall2018uea} via the Python library aeon~\citep{aeon24jmlrAOENuae}. The archive includes 30 diverse benchmarks; a complete list and specification details of the 13 datasets considered in this research are provided in \autoref{tab:App_Results_TaskSpecs}. No further preprocessing is applied to these datasets.

\paragraph{Neuromorphic datasets.} For each neuromorphic dataset, we provide details on the dataset-specific binning and encoding configurations, which directly determine the structure and dimensionality of each input sample. An overview of dimensionality for these tasks is provided in \autoref{tab:App_Results_TaskSpecs}. Besides the specifics outlined below, no  further preprocessing is applied across any of the three datasets. This ensures that all reported results reflect performance under the native data distributions induced by their respective encoding pipelines.

The Spiking Heidelberg Digits (SHD) dataset~\citep{cramer2020heidelbergSHD} is binned into windows of \(5\)\,ms from the start of each recording, and the incomplete last window is dropped. This procedure converts the event-based cochlear spike streams into binary frames of \(700\) channels per time step, with an entry of \(1\) where a channel spikes within the window. The resulting sequence length remains variable across samples; the empirical range \([T_{\min},\,T_{\max}]\), computed over both training and test splits, is reported in \autoref{tab:App_Results_TaskSpecs}.

The DVS Gesture dataset~\citep{amir2017lowDVS} is first spatially downsampled by a factor of two to reduce input resolution and computational cost, and subsequently discretized into temporal frames using the \texttt{ToFrame} transform~\citep{lenzgregor2021TONIC} with a bin size of \(50\)\,ms. This preprocessing yields a \(64 \times 64 \times 2\) spatiotemporal grid per time step, where both polarity channels are retained. Before downsampling, events are denoised with the \texttt{Denoise} transform of \texttt{tonic} at a filter time of \(10\)\,ms. The resulting frames are flattened into vectors of dimensionality \(8192\), and, as with SHD, sequence lengths vary across samples; the empirical range is reported in \autoref{tab:App_Results_TaskSpecs}.

The electrocardiography (ECG) dataset~\citep{laguna1997databaseECG} is used in its preprocessed form as provided by \cite{yin2021accurateECG}. This preprocessed version comprises a level-crossing encoded representation upstream, consisting of two leads with two polarities each, yielding a total of \(4\) input channels. The data is sampled at a temporal resolution of \(1\)\,ms; each sequence is valid up to its last labeled time step, with the range of valid lengths reported in \autoref{tab:App_Results_TaskSpecs}.

\paragraph{Reinforcement-learning environments.} Reinforcement learning is conducted on three continuous control environments---\textit{inverted pendulum}, \textit{inverted double pendulum}, and \textit{hopper}---optimized with the PPO algorithm~\citep{schulmanProximalPolicyOptimization2017}, with its hyperparameters and an overview of task dimensionalities provided in \autoref{tab:App_Results_TaskSpecs}. All three environments are sourced from the Brax ecosystem~\citep{brax2021githubBRAX}. The first two each feature a single-dimensional continuous action space that controls a cart to stabilize the pendulum(s) based on per-step alive rewards, from which the double pendulum subtracts tip-position and velocity penalties. The hopper environment poses a planar locomotion task for a one-legged robot with a three-dimensional continuous action space. It rewards forward velocity and every step in which the robot stays upright. An episode ends when the robot falls. No further adjustments to reward definitions and/or (pre-)processing of observations, rewards, or action spaces are applied.

\paragraph{Implementation and compute.} The empirical evaluation is implemented in JAX with Flax and Optax and runs on one NVIDIA A100 80GB GPU partitioned into MIG instances, each training one (task, configuration, width, depth) cell at a time in sets of five seeds. Four such sets give the $20$ seeds per cell. The UEA, neuromorphic and RL sweeps take approximately $62$, $74$ and $126$ instance-hours (about $260$ in total), or roughly $19$, $26$ and $35$ hours of wall-clock time on three to five instances in parallel.

\paragraph{Performance metrics.} Each run is evaluated every five $N_{\text{updates}}$ of \autoref{tab:App_Results_TaskSpecs}, and its final performance is the mean over the last $10\%$ of these evaluation points. Classification reports the test accuracy. Reinforcement learning reports the evaluation reward normalized by a per-environment ceiling, $1000$ for Inverted Pendulum, $10\,000$ for Inverted Double Pendulum and $1000$ for Hopper, on the same $0$--$100\%$ scale as the accuracies. Hopper has no maximum return, so its ceiling is the alive reward of $1$ per step over the $1000$-step episode. Let $y^{(i)}_{jca}$ denote the final performance of seed $i \in \{1, \dots, R\}$ for task $j$, configuration $c$ and cell $a$, one (width, depth) pair of the grid. The cell tables of \autoref{subsec:App_C2_EmpiricalExtended} report the mean and the sample standard deviation over the $R = 20$ seeds,
\begin{equation}
    \bar{y}_{jca} = \frac{1}{R}\sum_{i=1}^{R} y^{(i)}_{jca}, \qquad
    s^{2}_{jca} = \frac{1}{R-1}\sum_{i=1}^{R}\big(y^{(i)}_{jca} - \bar{y}_{jca}\big)^{2}.
    \label{eq:App_Results_EmpCellStats}
\end{equation}
We write $\mathcal{A}_j$ for the $12$ cells of task $j$. Within each cell, $\operatorname{rank}(\bar{y}_{jca})$ orders the five configurations by their mean, from $1$ for the highest. Tied means share the best rank. Each task row of \autoref{tab:res_EmpiricalMain} averages over these cells,
\begin{equation}
    \bar{y}_{jc} = \frac{1}{|\mathcal{A}_j|}\sum_{a \in \mathcal{A}_j} \bar{y}_{jca}, \qquad
    \overline{\operatorname{rank}}_{jc} = \frac{1}{|\mathcal{A}_j|}\sum_{a \in \mathcal{A}_j} \operatorname{rank}(\bar{y}_{jca}),
    \label{eq:App_Results_EmpAggregation}
\end{equation}
and reports the mean of $s_{jca}$ over the same cells after the $\pm$. The paradigm mean rank averages $\operatorname{rank}(\bar{y}_{jca})$ over the cells of all tasks in a paradigm. The overall mean rank averages the three paradigm mean ranks. \autoref{fig:res_EmpiricalCombined} averages the cell means $\bar{y}_{jca}$ (top) and their ranks (bottom) over the cells of each paradigm. Per width and per depth it weighs the three paradigms equally.

\paragraph{Significance testing.} We test whether configuration (5) outperforms each alternative $c \in \{1, \dots, 4\}$ on the same tasks and cells. In each cell $a$ of task $j$, the difference is the rank gain $d_{ja} = \operatorname{rank}(\bar{y}_{jca}) - \operatorname{rank}(\bar{y}_{j5a})$. The cells of one task share its data and are not independent. The test therefore uses one value per task, the mean difference $\bar{d}_j$ over $\mathcal{A}_j$. Their weighted mean
\begin{equation}
    \bar{d} = \sum_{j} w_j\,\bar{d}_j, \qquad w_j = \frac{|\mathcal{A}_j|}{3\,n_{g(j)}},
    \label{eq:App_Results_EmpTestStatistic}
\end{equation}
weighs the three paradigms equally, as the overall mean rank does. Here $n_{g(j)}$ counts the cells of the paradigm of task $j$. Without an effect of configuration (5), each $\bar{d}_j$ is equally likely to be positive or negative. A paired permutation test (sign-flip test) therefore takes the one-sided $p$-value as the fraction of the $2^{14}$ sign assignments $\zeta_j \in \{-1, 1\}$ of the $14$ tasks that reach the observed mean,
\begin{equation}
    p = 2^{-14}\,\Big|\Big\{\zeta : \sum_{j} w_j\,\zeta_j\,\bar{d}_j \geq \bar{d}\Big\}\Big|.
    \label{eq:App_Results_EmpSignFlip}
\end{equation}
The test is one-sided because configuration (5) is the pre-specified default. \autoref{tab:res_EmpiricalMain} reports the resulting $p$-values together with those of the same test on the score differences $\bar{y}_{j5a} - \bar{y}_{jca}$. All tests use the cell means. The seed standard deviations enter only the confidence intervals of the next paragraph.

\paragraph{Confidence intervals.} We quantify the uncertainty due to the training seed with $95\%$ confidence intervals from a parametric variant of the stratified bootstrap~\citep{agarwal2021deep}. The cells form a fixed grid, so the seed is the only random element of the experiment. The bootstrap therefore stratifies by cell. Each of $2000$ draws replaces every cell mean $\bar{y}_{jca}$ by
\begin{equation}
    \tilde{y}_{jca} = \bar{y}_{jca} + z_{jca}\,\frac{s_{jca}}{\sqrt{R}}, \qquad z_{jca} \sim \mathcal{N}(0,1),
    \label{eq:App_Results_EmpBootstrap}
\end{equation}
drawn independently for every task, configuration and cell. Here $s_{jca}$ is the seed standard deviation of the cell. This is the normal approximation of resampling the twenty seeds of a cell, which assumes approximately normal cell means. Every draw recomputes the aggregated scores and ranks from $\tilde{y}_{jca}$. The interval spans the $2.5$th to $97.5$th percentile of the draws. Ranks are bounded by $1$ and $5$, so a rank interval is not centered on its estimate. A configuration that ranks first in most cells can only lose ranks under seed noise, and one that ranks last can only gain. The interval of a leading configuration therefore lies mostly above its estimate. These intervals quantify seed noise only. Inference across tasks rests on the sign-flip test above. The intervals are reported for the summary rows of \autoref{tab:res_EmpiricalMain} and for the bars of \autoref{fig:res_EmpiricalCombined}.

\subsection{Simulation study: extended results}
\label{subsec:App_C2_SimulationExtended}

This subsection extends the simulation results of \autoref{sec:Results_SignalPropagation}. \autoref{subsubsec:App_C2_SimReferenceRates} compares all initialization methods on the reference network across target rates and depth, in support of the main-text comparison. The initialization configurations of the empirical evaluation follow in \autoref{subsubsec:App_C2_SimEmpiricalConfigs}, at their own operating points and in the widths of the empirical networks. The remaining subsections report our initialization alone: under violations of its input assumption (\autoref{subsubsec:App_C2_SimInputAssumption}), and for the extensions of \autoref{sec:App_B_Ext_Overview} to other LIF neuron models (\autoref{subsubsec:App_C2_SimExtLIFModels}), heterogeneous populations (\autoref{subsubsec:App_C2_SimExtHeterogeneous}), residual and recurrent connections (\autoref{subsubsec:App_C2_SimExtResidualRecurrent}) and convolutional layers (\autoref{subsubsec:App_C2_SimExtConvolutional}), each pointing to the section that derives its case.

\FloatBarrier
\subsubsection{Comparison of initialization methods for reference LIF model}
\label{subsubsec:App_C2_SimReferenceRates}
\label{subsubsec:App_C2_SimDeviations}

\paragraph{Setup.} Each study feeds binarized Gaussian noise through a deep spiking network at initialization and records every neuron's spike rate and membrane-potential variance (\autoref{subsec:App_Results_Simulation}). We use the configuration of \autoref{tab:App_Results_SimSetup} across its rate grid, with all ten initialization methods. The encoder fires at the same target rate $p$ (\autoref{eq:App_Results_SimEncoder}). Our initialization targets each rate through \autoref{eq:App_B_Ext_GeneralRateTarget} and \autoref{eq:App_B_Ext_GeneralRateWeightMoments} (\autoref{sec:App_B_Ext_TargetRate}); the alternative methods are implemented as described in \autoref{sec:App_Literature}.

\begin{table}[!htbp]
    \centering
    \caption{\textbf{Alternative initializations across target rates and depth.} Layers $1$, $5$, $10$, $20$ and $30$ at initialization, for the target rates $p = 15$--$85\%$; mean over $10$ seeds. Each cell gives the spike rate $\bar{p}^{l}$ in \% (target $p$) followed, in parentheses, by the membrane-potential variance $\bar{\sigma}^{2}_{U^{l}}$ (target $\sigma^{2}_{U^{l}} = 1$), each as mean $\pm$ standard deviation across the neurons of the reported layer~$l$. Our initialization: \autoref{tab:App_C2_Ref_RateGrid}.}
    \label{tab:App_C2_Ref_Alternatives}
    \footnotesize
    \setlength{\tabcolsep}{1.5pt}
    \medmuskip=0mu
    \begin{adjustbox}{max width=\linewidth}
    \begin{tabular}{@{}lccccc@{}}
    \toprule
     & $p = 15\%$ & $p = 35\%$ & $p = 50\%$ & $p = 65\%$ & $p = 85\%$ \\
    \midrule
    \multicolumn{6}{@{}l}{\textit{\cite{micheli_deep_2024}}\textsuperscript{\ref{fn:res_MicheliCorrected}}} \\
    Layer $1$ & $12.7 \pm 12.7$ ($3.07 \pm 1.43$) & $17.9 \pm 20.5$ ($3.13 \pm 1.73$) & $22.0 \pm 26.0$ ($3.15 \pm 1.86$) & $26.7 \pm 31.6$ ($3.19 \pm 1.99$) & $35.1 \pm 39.9$ ($3.32 \pm 2.29$) \\
    Layer $5$ & $16.5 \pm 20.3$ ($3.18 \pm 2.15$) & $11.1 \pm 14.6$ ($1.00 \pm 0.52$) & $11.1 \pm 14.8$ ($0.82 \pm 0.39$) & $13.4 \pm 17.8$ ($0.96 \pm 0.47$) & $21.9 \pm 28.0$ ($2.17 \pm 1.34$) \\
    Layer $10$ & $19.2 \pm 24.2$ ($2.75 \pm 1.83$) & $8.9 \pm 11.7$ ($0.69 \pm 0.30$) & $7.6 \pm 10.1$ ($0.54 \pm 0.21$) & $9.8 \pm 13.0$ ($0.71 \pm 0.30$) & $20.2 \pm 25.7$ ($2.34 \pm 1.45$) \\
    Layer $20$ & $19.8 \pm 24.3$ ($2.60 \pm 1.68$) & $5.4 \pm 6.7$ ($0.53 \pm 0.24$) & $3.1 \pm 3.8$ ($0.33 \pm 0.14$) & $6.0 \pm 7.5$ ($0.55 \pm 0.24$) & $19.9 \pm 24.5$ ($2.55 \pm 1.64$) \\
    Layer $30$ & $20.4 \pm 24.4$ ($2.72 \pm 1.82$) & $2.5 \pm 2.9$ ($0.33 \pm 0.21$) & $0.3 \pm 0.4$ ($0.06 \pm 0.03$) & $3.0 \pm 3.5$ ($0.37 \pm 0.22$) & $20.4 \pm 24.4$ ($2.72 \pm 1.80$) \\
    \midrule
    \multicolumn{6}{@{}l}{\textit{\cite{he_delving_2015}}} \\
    Layer $1$ & $7.2 \pm 7.8$ ($0.86 \pm 0.35$) & $13.9 \pm 16.6$ ($1.47 \pm 0.77$) & $18.1 \pm 22.3$ ($1.62 \pm 0.92$) & $22.2 \pm 27.6$ ($1.49 \pm 0.89$) & $27.8 \pm 34.5$ ($0.89 \pm 0.55$) \\
    Layer $5$ & $0.4 \pm 0.7$ ($0.08 \pm 0.02$) & $2.1 \pm 3.4$ ($0.16 \pm 0.04$) & $3.0 \pm 4.7$ ($0.18 \pm 0.04$) & $3.8 \pm 5.8$ ($0.19 \pm 0.04$) & $4.7 \pm 7.1$ ($0.20 \pm 0.04$) \\
    Layer $10$ & $0.0 \pm 0.0$ ($0.00 \pm 0.00$) & $0.0 \pm 0.0$ ($0.00 \pm 0.00$) & $0.0 \pm 0.0$ ($0.00 \pm 0.00$) & $0.0 \pm 0.0$ ($0.00 \pm 0.00$) & $0.0 \pm 0.0$ ($0.01 \pm 0.00$) \\
    Layer $20$ & $0.0 \pm 0.0$ ($0.00 \pm 0.00$) & $0.0 \pm 0.0$ ($0.00 \pm 0.00$) & $0.0 \pm 0.0$ ($0.00 \pm 0.00$) & $0.0 \pm 0.0$ ($0.00 \pm 0.00$) & $0.0 \pm 0.0$ ($0.00 \pm 0.00$) \\
    Layer $30$ & $0.0 \pm 0.0$ ($0.00 \pm 0.00$) & $0.0 \pm 0.0$ ($0.00 \pm 0.00$) & $0.0 \pm 0.0$ ($0.00 \pm 0.00$) & $0.0 \pm 0.0$ ($0.00 \pm 0.00$) & $0.0 \pm 0.0$ ($0.00 \pm 0.00$) \\
    \midrule
    \multicolumn{6}{@{}l}{\textit{\cite{glorot_understanding_2010}}} \\
    Layer $1$ & $4.8 \pm 6.0$ ($0.47 \pm 0.16$) & $10.2 \pm 13.6$ ($0.79 \pm 0.36$) & $13.7 \pm 18.6$ ($0.86 \pm 0.42$) & $17.0 \pm 23.4$ ($0.80 \pm 0.41$) & $21.4 \pm 29.4$ ($0.48 \pm 0.25$) \\
    Layer $5$ & $0.0 \pm 0.0$ ($0.00 \pm 0.00$) & $0.0 \pm 0.0$ ($0.01 \pm 0.00$) & $0.0 \pm 0.1$ ($0.01 \pm 0.00$) & $0.1 \pm 0.2$ ($0.02 \pm 0.01$) & $0.2 \pm 0.6$ ($0.03 \pm 0.01$) \\
    Layer $10$ & $0.0 \pm 0.0$ ($0.00 \pm 0.00$) & $0.0 \pm 0.0$ ($0.00 \pm 0.00$) & $0.0 \pm 0.0$ ($0.00 \pm 0.00$) & $0.0 \pm 0.0$ ($0.00 \pm 0.00$) & $0.0 \pm 0.0$ ($0.00 \pm 0.00$) \\
    Layer $20$ & $0.0 \pm 0.0$ ($0.00 \pm 0.00$) & $0.0 \pm 0.0$ ($0.00 \pm 0.00$) & $0.0 \pm 0.0$ ($0.00 \pm 0.00$) & $0.0 \pm 0.0$ ($0.00 \pm 0.00$) & $0.0 \pm 0.0$ ($0.00 \pm 0.00$) \\
    Layer $30$ & $0.0 \pm 0.0$ ($0.00 \pm 0.00$) & $0.0 \pm 0.0$ ($0.00 \pm 0.00$) & $0.0 \pm 0.0$ ($0.00 \pm 0.00$) & $0.0 \pm 0.0$ ($0.00 \pm 0.00$) & $0.0 \pm 0.0$ ($0.00 \pm 0.00$) \\
    \midrule
    \multicolumn{6}{@{}l}{\textit{\cite{lee_training_2016}}} \\
    Layer $1$ & $9.4 \pm 10.5$ ($0.42 \pm 0.17$) & $16.5 \pm 20.2$ ($0.73 \pm 0.38$) & $20.7 \pm 25.8$ ($0.81 \pm 0.45$) & $24.6 \pm 30.6$ ($0.75 \pm 0.44$) & $29.8 \pm 36.9$ ($0.44 \pm 0.28$) \\
    Layer $5$ & $6.2 \pm 8.1$ ($0.15 \pm 0.06$) & $9.2 \pm 12.3$ ($0.18 \pm 0.07$) & $10.5 \pm 14.1$ ($0.18 \pm 0.07$) & $11.4 \pm 15.4$ ($0.18 \pm 0.07$) & $12.5 \pm 16.9$ ($0.16 \pm 0.06$) \\
    Layer $10$ & $3.8 \pm 4.8$ ($0.10 \pm 0.03$) & $5.7 \pm 7.4$ ($0.12 \pm 0.04$) & $6.3 \pm 8.2$ ($0.12 \pm 0.04$) & $6.7 \pm 8.8$ ($0.13 \pm 0.04$) & $7.1 \pm 9.3$ ($0.13 \pm 0.04$) \\
    Layer $20$ & $0.2 \pm 0.2$ ($0.01 \pm 0.00$) & $0.9 \pm 1.1$ ($0.04 \pm 0.02$) & $1.2 \pm 1.5$ ($0.05 \pm 0.02$) & $1.5 \pm 1.8$ ($0.05 \pm 0.02$) & $1.7 \pm 2.2$ ($0.06 \pm 0.02$) \\
    Layer $30$ & $0.0 \pm 0.0$ ($0.00 \pm 0.00$) & $0.0 \pm 0.0$ ($0.00 \pm 0.00$) & $0.0 \pm 0.0$ ($0.00 \pm 0.00$) & $0.0 \pm 0.0$ ($0.00 \pm 0.00$) & $0.1 \pm 0.1$ ($0.00 \pm 0.00$) \\
    \midrule
    \multicolumn{6}{@{}l}{\textit{\cite{friedemann_zenke_remarkable_2020}}} \\
    Layer $1$ & $2.0 \pm 3.2$ ($0.19 \pm 0.04$) & $5.7 \pm 8.5$ ($0.30 \pm 0.10$) & $8.2 \pm 12.0$ ($0.32 \pm 0.12$) & $10.5 \pm 15.5$ ($0.30 \pm 0.11$) & $13.7 \pm 20.5$ ($0.19 \pm 0.06$) \\
    Layer $5$ & $0.0 \pm 0.0$ ($0.00 \pm 0.00$) & $0.0 \pm 0.0$ ($0.00 \pm 0.00$) & $0.0 \pm 0.0$ ($0.00 \pm 0.00$) & $0.0 \pm 0.0$ ($0.00 \pm 0.00$) & $0.0 \pm 0.0$ ($0.00 \pm 0.00$) \\
    Layer $10$ & $0.0 \pm 0.0$ ($0.00 \pm 0.00$) & $0.0 \pm 0.0$ ($0.00 \pm 0.00$) & $0.0 \pm 0.0$ ($0.00 \pm 0.00$) & $0.0 \pm 0.0$ ($0.00 \pm 0.00$) & $0.0 \pm 0.0$ ($0.00 \pm 0.00$) \\
    Layer $20$ & $0.0 \pm 0.0$ ($0.00 \pm 0.00$) & $0.0 \pm 0.0$ ($0.00 \pm 0.00$) & $0.0 \pm 0.0$ ($0.00 \pm 0.00$) & $0.0 \pm 0.0$ ($0.00 \pm 0.00$) & $0.0 \pm 0.0$ ($0.00 \pm 0.00$) \\
    Layer $30$ & $0.0 \pm 0.0$ ($0.00 \pm 0.00$) & $0.0 \pm 0.0$ ($0.00 \pm 0.00$) & $0.0 \pm 0.0$ ($0.00 \pm 0.00$) & $0.0 \pm 0.0$ ($0.00 \pm 0.00$) & $0.0 \pm 0.0$ ($0.00 \pm 0.00$) \\
    \midrule
    \multicolumn{6}{@{}l}{\textit{\cite{bellec_long_2018}}} \\
    Layer $1$ & $0.0 \pm 0.0$ ($0.01 \pm 0.00$) & $0.0 \pm 0.1$ ($0.01 \pm 0.00$) & $0.2 \pm 0.7$ ($0.02 \pm 0.01$) & $0.5 \pm 1.5$ ($0.02 \pm 0.02$) & $1.0 \pm 2.6$ ($0.02 \pm 0.02$) \\
    Layer $5$ & $0.0 \pm 0.0$ ($0.00 \pm 0.00$) & $0.0 \pm 0.0$ ($0.00 \pm 0.00$) & $0.0 \pm 0.0$ ($0.00 \pm 0.00$) & $0.0 \pm 0.0$ ($0.00 \pm 0.00$) & $0.0 \pm 0.0$ ($0.00 \pm 0.00$) \\
    Layer $10$ & $0.0 \pm 0.0$ ($0.00 \pm 0.00$) & $0.0 \pm 0.0$ ($0.00 \pm 0.00$) & $0.0 \pm 0.0$ ($0.00 \pm 0.00$) & $0.0 \pm 0.0$ ($0.00 \pm 0.00$) & $0.0 \pm 0.0$ ($0.00 \pm 0.00$) \\
    Layer $20$ & $0.0 \pm 0.0$ ($0.00 \pm 0.00$) & $0.0 \pm 0.0$ ($0.00 \pm 0.00$) & $0.0 \pm 0.0$ ($0.00 \pm 0.00$) & $0.0 \pm 0.0$ ($0.00 \pm 0.00$) & $0.0 \pm 0.0$ ($0.00 \pm 0.00$) \\
    Layer $30$ & $0.0 \pm 0.0$ ($0.00 \pm 0.00$) & $0.0 \pm 0.0$ ($0.00 \pm 0.00$) & $0.0 \pm 0.0$ ($0.00 \pm 0.00$) & $0.0 \pm 0.0$ ($0.00 \pm 0.00$) & $0.0 \pm 0.0$ ($0.00 \pm 0.00$) \\
    \midrule
    \multicolumn{6}{@{}l}{\textit{\cite{che_efficiently_2025}}} \\
    Layer $1$ & $18.4 \pm 17.8$ ($15.5 \pm 7.1$) & $25.1 \pm 27.3$ ($28.3 \pm 15.5$) & $28.9 \pm 32.1$ ($31.6 \pm 18.4$) & $32.5 \pm 36.3$ ($29.1 \pm 17.8$) & $37.5 \pm 41.7$ ($17.2 \pm 11.4$) \\
    Layer $5$ & $31.9 \pm 35.7$ ($32.3 \pm 25.9$) & $33.1 \pm 37.3$ ($26.1 \pm 21.2$) & $33.7 \pm 38.0$ ($22.9 \pm 18.7$) & $34.3 \pm 38.5$ ($20.0 \pm 16.3$) & $35.2 \pm 39.3$ ($16.0 \pm 13.0$) \\
    Layer $10$ & $34.3 \pm 37.3$ ($30.8 \pm 27.5$) & $34.3 \pm 37.6$ ($28.5 \pm 25.3$) & $34.3 \pm 37.8$ ($27.2 \pm 23.9$) & $34.3 \pm 37.9$ ($26.2 \pm 22.9$) & $34.1 \pm 38.0$ ($24.7 \pm 21.1$) \\
    Layer $20$ & $38.0 \pm 38.5$ ($27.6 \pm 25.3$) & $38.0 \pm 38.6$ ($27.6 \pm 25.2$) & $38.1 \pm 38.6$ ($27.6 \pm 25.5$) & $38.1 \pm 38.6$ ($27.5 \pm 25.3$) & $38.1 \pm 38.6$ ($27.3 \pm 25.1$) \\
    Layer $30$ & $35.0 \pm 38.0$ ($25.7 \pm 22.9$) & $35.0 \pm 38.0$ ($25.6 \pm 22.9$) & $35.0 \pm 38.0$ ($25.7 \pm 23.0$) & $35.0 \pm 38.0$ ($25.8 \pm 23.0$) & $35.0 \pm 38.0$ ($25.9 \pm 23.3$) \\
    \midrule
    \multicolumn{6}{@{}l}{\textit{\cite{ding_accelerating_2021}}} \\
    Layer $1$ & $9.0 \pm 8.8$ ($0.79 \pm 0.34$) & $15.5 \pm 17.5$ ($1.41 \pm 0.77$) & $19.6 \pm 23.1$ ($1.57 \pm 0.91$) & $23.6 \pm 28.3$ ($1.45 \pm 0.88$) & $29.0 \pm 35.1$ ($0.87 \pm 0.55$) \\
    Layer $5$ & $4.8 \pm 5.6$ ($0.22 \pm 0.05$) & $6.2 \pm 7.6$ ($0.24 \pm 0.06$) & $6.8 \pm 8.6$ ($0.25 \pm 0.06$) & $7.4 \pm 9.4$ ($0.25 \pm 0.06$) & $8.1 \pm 10.5$ ($0.25 \pm 0.05$) \\
    Layer $10$ & $3.6 \pm 4.0$ ($0.17 \pm 0.03$) & $4.1 \pm 4.7$ ($0.18 \pm 0.03$) & $4.3 \pm 5.0$ ($0.18 \pm 0.03$) & $4.4 \pm 5.2$ ($0.18 \pm 0.03$) & $4.6 \pm 5.4$ ($0.18 \pm 0.03$) \\
    Layer $20$ & $2.4 \pm 2.4$ ($0.13 \pm 0.03$) & $2.6 \pm 2.6$ ($0.14 \pm 0.03$) & $2.7 \pm 2.7$ ($0.14 \pm 0.03$) & $2.7 \pm 2.7$ ($0.14 \pm 0.03$) & $2.8 \pm 2.8$ ($0.14 \pm 0.03$) \\
    Layer $30$ & $1.9 \pm 1.7$ ($0.11 \pm 0.04$) & $1.9 \pm 1.7$ ($0.11 \pm 0.03$) & $2.0 \pm 1.8$ ($0.12 \pm 0.04$) & $2.0 \pm 1.8$ ($0.12 \pm 0.04$) & $2.0 \pm 1.8$ ($0.12 \pm 0.04$) \\
    \midrule
    \multicolumn{6}{@{}l}{\textit{\cite{rossbroich_fluctuation-driven_2022}}} \\
    Layer $1$ & $5.4 \pm 6.3$ ($0.57 \pm 0.22$) & $10.0 \pm 11.4$ ($0.41 \pm 0.18$) & $12.9 \pm 14.4$ ($0.32 \pm 0.14$) & $15.8 \pm 17.2$ ($0.24 \pm 0.09$) & $20.2 \pm 20.8$ ($0.13 \pm 0.02$) \\
    Layer $5$ & $4.1 \pm 5.3$ ($0.48 \pm 0.20$) & $7.6 \pm 8.6$ ($0.32 \pm 0.08$) & $9.8 \pm 10.3$ ($0.28 \pm 0.05$) & $12.0 \pm 11.7$ ($0.25 \pm 0.05$) & $16.0 \pm 13.6$ ($0.24 \pm 0.05$) \\
    Layer $10$ & $4.2 \pm 5.3$ ($0.54 \pm 0.28$) & $8.2 \pm 9.0$ ($0.37 \pm 0.12$) & $10.7 \pm 10.8$ ($0.33 \pm 0.09$) & $13.3 \pm 12.2$ ($0.30 \pm 0.08$) & $17.7 \pm 14.0$ ($0.29 \pm 0.09$) \\
    Layer $20$ & $3.8 \pm 4.3$ ($0.68 \pm 0.50$) & $8.9 \pm 9.1$ ($0.50 \pm 0.31$) & $12.1 \pm 11.3$ ($0.44 \pm 0.24$) & $15.1 \pm 12.8$ ($0.41 \pm 0.20$) & $19.6 \pm 14.1$ ($0.40 \pm 0.21$) \\
    Layer $30$ & $3.6 \pm 4.0$ ($0.80 \pm 0.77$) & $9.6 \pm 9.3$ ($0.68 \pm 0.75$) & $13.3 \pm 11.7$ ($0.61 \pm 0.65$) & $16.6 \pm 13.1$ ($0.55 \pm 0.52$) & $21.3 \pm 14.1$ ($0.53 \pm 0.39$) \\
    \bottomrule
\end{tabular}%

    \end{adjustbox}
\end{table}

\begin{table}[!htbp]
    \centering
    \caption{\textbf{Our initialization across target rates and depth.} Layers $1$, $5$, $10$, $20$ and $30$ at initialization, for the target rates $p = 15$--$85\%$, our initialization only; mean over $10$ seeds. Each cell gives the spike rate $\bar{p}^{l}$ in \% (target $p$) followed, in parentheses, by the membrane-potential variance $\bar{\sigma}^{2}_{U^{l}}$ (target $\sigma^{2}_{U^{l}} = 1$), each as mean $\pm$ standard deviation across the neurons of the reported layer~$l$. Layers $1$, $5$ and $30$ against selected alternatives: \autoref{tab:App_C2_Ref_Alternatives}.}
    \label{tab:App_C2_Ref_RateGrid}
    \footnotesize
    \setlength{\tabcolsep}{3pt}
    \medmuskip=1mu
    \begin{adjustbox}{max width=\linewidth}
    \begin{tabular}{@{}lccccc@{}}
    \toprule
     & $p = 15\%$ & $p = 35\%$ & $p = 50\%$ & $p = 65\%$ & $p = 85\%$ \\
    \midrule
    \multicolumn{6}{@{}l}{\textit{Ours}} \\
    Layer $1$ & $15.3 \pm 0.4$ ($1.06 \pm 0.03$) & $35.4 \pm 0.5$ ($1.02 \pm 0.02$) & $50.2 \pm 0.5$ ($1.01 \pm 0.02$) & $65.1 \pm 0.4$ ($1.00 \pm 0.02$) & $85.1 \pm 0.3$ ($1.00 \pm 0.01$) \\
    Layer $5$ & $15.2 \pm 0.4$ ($0.96 \pm 0.03$) & $36.1 \pm 0.5$ ($0.99 \pm 0.02$) & $50.7 \pm 0.5$ ($0.98 \pm 0.02$) & $65.3 \pm 0.5$ ($0.99 \pm 0.02$) & $85.9 \pm 0.4$ ($0.94 \pm 0.02$) \\
    Layer $10$ & $15.0 \pm 0.4$ ($0.94 \pm 0.03$) & $36.4 \pm 0.5$ ($0.98 \pm 0.02$) & $51.1 \pm 0.5$ ($0.97 \pm 0.02$) & $65.6 \pm 0.4$ ($0.99 \pm 0.02$) & $85.6 \pm 0.4$ ($0.93 \pm 0.02$) \\
    Layer $20$ & $14.7 \pm 0.4$ ($0.92 \pm 0.03$) & $36.5 \pm 0.5$ ($0.98 \pm 0.02$) & $51.3 \pm 0.5$ ($0.97 \pm 0.02$) & $66.1 \pm 0.4$ ($0.98 \pm 0.02$) & $84.5 \pm 0.3$ ($0.99 \pm 0.02$) \\
    Layer $30$ & $14.4 \pm 0.4$ ($0.91 \pm 0.03$) & $36.6 \pm 0.5$ ($0.98 \pm 0.02$) & $51.3 \pm 0.5$ ($0.97 \pm 0.02$) & $66.4 \pm 0.4$ ($0.98 \pm 0.02$) & $83.8 \pm 0.4$ ($1.03 \pm 0.02$) \\
    \bottomrule
\end{tabular}%

    \end{adjustbox}
\end{table}

\paragraph{Results.} Across the rate grid, no alternative holds the target per neuron at any reported layer (\autoref{tab:App_C2_Ref_Alternatives}). Four fall silent by layer~$10$ at every rate, and \cite{lee_training_2016} falls to at most $0.1\%$ by layer~$30$. \cite{ding_accelerating_2021} and \cite{che_efficiently_2025} settle at layer~$30$ on $1.9$--$2.0\%$ and $35.0\%$ regardless of the target. \cite{che_efficiently_2025} retains this activity with a spread of $38.0$~pp across neurons and a membrane variance of $25.7$ at $p = 50\%$. \cite{rossbroich_fluctuation-driven_2022} reaches layer~$30$ at about a quarter of the target ($3.6$--$21.3\%$) with a membrane variance of $0.53$--$0.80$. At the $p = 15\%$ operating point these findings are in line with a similar comparison by \cite{micheli_deep_2024}.
Their own initialization remains active at this rate but drifts above target, to $20.4\%$ at layer~$30$ with a spread of $24.4$~pp across neurons. It falls to $0.3$--$3.0\%$ at $p = 35$--$65\%$ and lies $64.6$~pp below target at $p = 85\%$. At every target rate and reported layer our initialization holds the spike rate within $1.6$~pp of the target, with a spread across neurons of $0.3$--$0.5$~pp, the resolution of the estimator, and a membrane variance of $0.91$--$1.06$ (\autoref{tab:App_C2_Ref_RateGrid}). For our initialization, the offset of a layer's mean spike rate from its target, $\bar{p}^{l} - p$, lies between $+0.1$ and $+0.4$~pp at layer~$1$ for every target rate and reaches $-0.6$, $+1.6$, $+1.3$, $+1.4$ and $-1.2$~pp at layer~$30$ for $p = 15$, $35$, $50$, $65$ and $85\%$, respectively. The deepest layer thus fires above its target at $p = 35$--$65\%$ and below it at $p = 15\%$ and $85\%$. After $30$ layers, the deviation thus stays limited to at most $1.6$~pp, with a spread across neurons of at most $0.5$~pp, a combination that no alternative attains at any target rate.

\FloatBarrier

\paragraph{Pooled-variance and per-neuron forms of \cite{micheli_deep_2024}.} \autoref{tab:App_C2_Ref_MicheliPooled} reports the pooled-variance form $\mathrm{Var}[w] = 1/(D_{\text{in}}\,p)$ and \autoref{tab:App_C2_Ref_Alternatives} the per-neuron form $\mathrm{Var}[w] = 1/(D_{\text{in}}\,p(1-p))$ (\autoref{sec:App_A1_AltInit}). The per-neuron weights are the pooled-variance weights scaled by $1/\sqrt{1-p}$. The two forms differ in their mean spike rate. At $p = 15\%$ layer~$30$ fires at $16.6\%$ under the pooled-variance form and at $20.4\%$ under the per-neuron form. From $p = 35\%$ upward the pooled-variance form falls silent by layer~$20$. The per-neuron form remains active there but far below target, at $0.3$--$20.4\%$ in layer~$30$. Neither form holds the targets across depth, in line with the recurrence and reset that both omit (\autoref{sec:App_A1_AltInit}). In both, the spike rate and the membrane variance drift with depth at every target rate. Wherever a layer is active, the spread of the spike rate across neurons equals or exceeds its mean. Each layer thus mixes dead with highly active or saturated neurons. Neither form attains unit within-neuron variance. At $p = 15\%$ the mean per-neuron variance lies between $1.9$ and $3.2$ in both forms. At $p = 35$--$65\%$ it decays toward zero with depth and crosses one only in passing. At $p = 85\%$ it stays between $2.2$ and $3.3$ under the per-neuron form, whereas the pooled-variance form starts at $0.55$ and decays to zero. The pooled variance adds the between-neuron variance of the conditional means (\autoref{eq:App_Results_SimPooledVariance}) and can therefore only exceed these values. By construction the two forms differ only in whether the pooled or the within-neuron input variance is normalized, so we read the weaker upward drift in the mean spike rate of the pooled-variance form at $p = 15\%$ and its silence from $p = 35\%$ upward as two effects of its smaller weight scale. In both forms this scale leaves the between-neuron share $p$ of the input variance unchanged and remains one parameter for the target rate and unit variance. These targets are jointly attainable only near $1 - \Phi(\theta) \approx 15.9\%$ under a standard-normal membrane, which both forms assume without modeling the recurrence and reset that shape it. In this network neither form sustains its respective variance target alone or jointly with the target spike rate at the $p = 15\%$ operating point nor at the other rates, and we hypothesize that this stems from these omitted dynamics. Because neither form attains the target spike rate and unit variance per neuron jointly and consistently on the rate grid, we do not deem the choice between them to change the qualitative outcome. We therefore carry forward the per-neuron form, which remains active at every target rate and shares the variance definition of our initialization. It defines configuration (2) and (3) of the empirical evaluation in \autoref{sec:Results_EmpiricalResults} (setup in \autoref{subsec:App_Results_Empirical}).

\begin{table}[!htbp]
    \centering
    \caption{\textbf{Pooled-variance form of \cite{micheli_deep_2024} across target rates and depth.} Weight variance $1/(D_{\text{in}}\,p)$, against $1/(D_{\text{in}}\,p(1-p))$ in the per-neuron form of \autoref{tab:App_C2_Ref_Alternatives}. Layers $1$, $5$, $10$, $20$ and $30$ at initialization, for the target rates $p = 15$--$85\%$; mean over $10$ seeds. Each cell gives the spike rate $\bar{p}^{l}$ in \% (target $p$) followed, in parentheses, by the membrane-potential variance $\bar{\sigma}^{2}_{U^{l}}$ (target $\sigma^{2}_{U^{l}} = 1$), each as mean $\pm$ standard deviation across the neurons of the reported layer~$l$.}
    \label{tab:App_C2_Ref_MicheliPooled}
    \footnotesize
    \setlength{\tabcolsep}{1.5pt}
    \medmuskip=0mu
    \begin{adjustbox}{max width=\linewidth}
    \begin{tabular}{@{}lccccc@{}}
    \toprule
     & $p = 15\%$ & $p = 35\%$ & $p = 50\%$ & $p = 65\%$ & $p = 85\%$ \\
    \midrule
    \multicolumn{6}{@{}l}{\textit{\cite{micheli_deep_2024}}, pooled-variance form} \\
    Layer $1$ & $12.0 \pm 12.1$ ($2.63 \pm 1.22$) & $15.7 \pm 18.5$ ($2.07 \pm 1.11$) & $18.1 \pm 22.3$ ($1.62 \pm 0.91$) & $20.5 \pm 25.9$ ($1.16 \pm 0.67$) & $23.8 \pm 30.8$ ($0.55 \pm 0.31$) \\
    Layer $5$ & $14.0 \pm 17.5$ ($2.26 \pm 1.44$) & $5.6 \pm 7.8$ ($0.38 \pm 0.13$) & $3.0 \pm 4.7$ ($0.18 \pm 0.04$) & $1.6 \pm 2.9$ ($0.11 \pm 0.03$) & $0.6 \pm 1.5$ ($0.06 \pm 0.02$) \\
    Layer $10$ & $16.1 \pm 20.3$ ($1.94 \pm 1.20$) & $1.1 \pm 1.8$ ($0.14 \pm 0.04$) & $0.0 \pm 0.0$ ($0.00 \pm 0.00$) & $0.0 \pm 0.0$ ($0.00 \pm 0.00$) & $0.0 \pm 0.0$ ($0.00 \pm 0.00$) \\
    Layer $20$ & $16.3 \pm 20.2$ ($1.86 \pm 1.11$) & $0.0 \pm 0.0$ ($0.00 \pm 0.00$) & $0.0 \pm 0.0$ ($0.00 \pm 0.00$) & $0.0 \pm 0.0$ ($0.00 \pm 0.00$) & $0.0 \pm 0.0$ ($0.00 \pm 0.00$) \\
    Layer $30$ & $16.6 \pm 20.0$ ($1.93 \pm 1.19$) & $0.0 \pm 0.0$ ($0.00 \pm 0.00$) & $0.0 \pm 0.0$ ($0.00 \pm 0.00$) & $0.0 \pm 0.0$ ($0.00 \pm 0.00$) & $0.0 \pm 0.0$ ($0.00 \pm 0.00$) \\
    \bottomrule
\end{tabular}%

    \end{adjustbox}
\end{table}

\FloatBarrier
\subsubsection{Comparison of the empirical initialization configurations}
\label{subsubsec:App_C2_SimEmpiricalConfigs}

\paragraph{Setup.} This study applies the protocol of \autoref{subsubsec:App_C2_SimReferenceRates} to the five initialization configurations of the empirical evaluation (\autoref{fig:res_legendentries}). Each configuration is initialized as in the empirical networks, with further details in \autoref{subsec:App_Results_Empirical}. Two input settings follow. The \textit{assumed input} drives the reference network of $30$ layers of $100$ neurons through the binary encoder of \autoref{eq:App_Results_SimEncoder}. The encoder fires at the input rate each configuration assumes in the empirical networks: $15\%$ for configurations (1)--(4) and $50\%$ for configuration (5), as in the first row of \autoref{tab:App_C2_SimDepth_Assumed}. The \textit{empirical input} follows the $12$ architectural cells (width, depth) of \autoref{sec:Results_EmpiricalResults}. The networks take the widths $32$, $64$ and $128$ of these cells, and their layers $1$--$5$ cover the depths $2$--$5$. Every configuration then receives the same Gaussian input through the encoder of the empirical networks, a dense layer followed by batch normalization with batch statistics. Both settings are controlled cases at initialization, meant to give insight into the signal propagation of each configuration rather than to predict its behavior on the empirical data.

\begin{table}[!htbp]
    \centering
    \caption{\textbf{Initialization configurations of the empirical evaluation, assumed input.} Layers $1$, $5$, $10$, $20$ and $30$ at initialization of the reference network of $30$ layers of $100$ neurons; mean over $10$ seeds. Each configuration receives the encoder rate $p^{\mathrm{enc}}$ of the first row. Each cell gives the spike rate $\bar{p}^{l}$ in \% followed, in parentheses, by the membrane-potential variance $\bar{\sigma}^{2}_{U^{l}}$ (target $\sigma^{2}_{U^{l}} = 1$), each as mean $\pm$ standard deviation across the neurons of the reported layer~$l$.}
    \label{tab:App_C2_SimDepth_Assumed}
    \footnotesize
    \setlength{\tabcolsep}{3pt}
    \medmuskip=1mu
    \begin{adjustbox}{max width=\linewidth}
    \begin{tabular}{@{}l ccccc@{}}
    \toprule
     & naive & $I_t$ default & $I_t^{\perp}$ enhanced & $U_t \!\sim\! \mathcal{N}(0,1)$ & $U_t \!\sim\! \mathcal{N}(\theta,1)$ \\
    \midrule
    $p^{\mathrm{enc}}$ & $15\%$ & $15\%$ & $15\%$ & $15\%$ & $50\%$ \\
    \midrule
    Layer $1$ & $2.0 \pm 3.0$ ($0.19 \pm 0.04$) & $12.2 \pm 12.5$ ($3.12 \pm 1.44$) & $12.8 \pm 13.0$ ($3.06 \pm 1.34$) & $16.1 \pm 0.4$ ($1.06 \pm 0.03$) & $49.9 \pm 0.5$ ($1.01 \pm 0.02$) \\
    Layer $5$ & $0.0 \pm 0.0$ ($0.00 \pm 0.00$) & $16.4 \pm 20.6$ ($3.19 \pm 2.05$) & $16.8 \pm 21.0$ ($3.18 \pm 1.93$) & $16.1 \pm 0.3$ ($0.94 \pm 0.02$) & $50.6 \pm 0.5$ ($1.01 \pm 0.02$) \\
    Layer $10$ & $0.0 \pm 0.0$ ($0.00 \pm 0.00$) & $19.9 \pm 24.1$ ($2.69 \pm 1.88$) & $19.7 \pm 23.4$ ($2.75 \pm 1.78$) & $15.7 \pm 0.3$ ($0.92 \pm 0.02$) & $51.0 \pm 0.6$ ($1.01 \pm 0.02$) \\
    Layer $20$ & $0.0 \pm 0.0$ ($0.00 \pm 0.00$) & $19.1 \pm 23.5$ ($2.75 \pm 1.86$) & $20.3 \pm 24.9$ ($2.61 \pm 1.64$) & $15.4 \pm 0.3$ ($0.90 \pm 0.02$) & $51.1 \pm 0.6$ ($1.01 \pm 0.02$) \\
    Layer $30$ & $0.0 \pm 0.0$ ($0.00 \pm 0.00$) & $18.5 \pm 23.6$ ($2.55 \pm 1.65$) & $19.4 \pm 24.4$ ($2.66 \pm 1.62$) & $15.2 \pm 0.3$ ($0.89 \pm 0.02$) & $51.2 \pm 0.6$ ($1.01 \pm 0.02$) \\
    \bottomrule
\end{tabular}%

    \end{adjustbox}
\end{table}

\begin{table}[!htbp]
    \centering
    \caption{\textbf{Initialization configurations of the empirical evaluation, empirical input.} Layers $1$--$5$ at initialization of networks with the widths $32$, $64$ and $128$ of the $12$ architectural cells (width, depth) of the empirical evaluation; mean over $10$ seeds. Every configuration receives the same Gaussian input through the encoder of the empirical networks. Each cell gives the spike rate $\bar{p}^{l}$ in \% followed, in parentheses, by the membrane-potential variance $\bar{\sigma}^{2}_{U^{l}}$ (target $\sigma^{2}_{U^{l}} = 1$), each as mean $\pm$ standard deviation across the neurons of the reported layer~$l$.}
    \label{tab:App_C2_SimDepth_Empirical}
    \footnotesize
    \setlength{\tabcolsep}{3pt}
    \medmuskip=1mu
    \begin{adjustbox}{max width=\linewidth}
    \begin{tabular}{@{}l ccccc@{}}
    \toprule
     & naive & $I_t$ default & $I_t^{\perp}$ enhanced & $U_t \!\sim\! \mathcal{N}(0,1)$ & $U_t \!\sim\! \mathcal{N}(\theta,1)$ \\
    \midrule
    \multicolumn{6}{@{}l}{\textit{width $32$}} \\
    Layer $1$ & $8.4 \pm 0.2$ ($2.88 \pm 0.09$) & $8.4 \pm 0.2$ ($2.88 \pm 0.09$) & $8.4 \pm 0.2$ ($2.88 \pm 0.09$) & $16.2 \pm 0.2$ ($1.06 \pm 0.03$) & $49.9 \pm 0.4$ ($1.01 \pm 0.02$) \\
    Layer $2$ & $0.9 \pm 1.2$ ($0.17 \pm 0.04$) & $9.0 \pm 7.6$ ($2.66 \pm 1.34$) & $9.2 \pm 7.5$ ($2.63 \pm 1.15$) & $16.2 \pm 0.3$ ($0.98 \pm 0.03$) & $50.1 \pm 0.4$ ($1.01 \pm 0.02$) \\
    Layer $3$ & $0.0 \pm 0.0$ ($0.01 \pm 0.00$) & $9.7 \pm 10.2$ ($2.80 \pm 1.87$) & $10.4 \pm 10.1$ ($2.70 \pm 1.50$) & $15.9 \pm 0.3$ ($0.95 \pm 0.04$) & $50.2 \pm 0.5$ ($1.01 \pm 0.04$) \\
    Layer $4$ & $0.0 \pm 0.0$ ($0.00 \pm 0.00$) & $10.6 \pm 11.9$ ($2.60 \pm 1.89$) & $11.3 \pm 12.1$ ($2.82 \pm 1.84$) & $15.6 \pm 0.3$ ($0.92 \pm 0.04$) & $50.4 \pm 0.6$ ($1.01 \pm 0.04$) \\
    Layer $5$ & $0.0 \pm 0.0$ ($0.00 \pm 0.00$) & $9.7 \pm 11.3$ ($2.57 \pm 1.87$) & $11.3 \pm 13.2$ ($2.90 \pm 1.92$) & $15.3 \pm 0.3$ ($0.90 \pm 0.04$) & $50.5 \pm 0.6$ ($1.01 \pm 0.04$) \\
    \midrule
    \multicolumn{6}{@{}l}{\textit{width $64$}} \\
    Layer $1$ & $8.4 \pm 0.2$ ($2.88 \pm 0.09$) & $8.4 \pm 0.2$ ($2.88 \pm 0.09$) & $8.4 \pm 0.2$ ($2.88 \pm 0.09$) & $16.2 \pm 0.3$ ($1.06 \pm 0.03$) & $49.9 \pm 0.4$ ($1.01 \pm 0.02$) \\
    Layer $2$ & $0.9 \pm 1.3$ ($0.17 \pm 0.03$) & $9.4 \pm 7.5$ ($2.63 \pm 1.23$) & $9.7 \pm 7.9$ ($2.61 \pm 1.09$) & $16.3 \pm 0.3$ ($0.99 \pm 0.03$) & $50.1 \pm 0.4$ ($1.01 \pm 0.02$) \\
    Layer $3$ & $0.0 \pm 0.0$ ($0.01 \pm 0.00$) & $10.7 \pm 10.5$ ($2.86 \pm 1.65$) & $10.9 \pm 11.0$ ($2.89 \pm 1.53$) & $16.2 \pm 0.3$ ($0.96 \pm 0.03$) & $50.3 \pm 0.4$ ($1.01 \pm 0.02$) \\
    Layer $4$ & $0.0 \pm 0.0$ ($0.00 \pm 0.00$) & $11.9 \pm 12.5$ ($2.86 \pm 1.85$) & $12.8 \pm 13.7$ ($2.87 \pm 1.73$) & $16.1 \pm 0.3$ ($0.95 \pm 0.03$) & $50.4 \pm 0.5$ ($1.01 \pm 0.03$) \\
    Layer $5$ & $0.0 \pm 0.0$ ($0.00 \pm 0.00$) & $12.3 \pm 14.2$ ($3.17 \pm 2.19$) & $13.7 \pm 15.7$ ($3.07 \pm 1.92$) & $16.0 \pm 0.3$ ($0.94 \pm 0.03$) & $50.6 \pm 0.5$ ($1.01 \pm 0.03$) \\
    \midrule
    \multicolumn{6}{@{}l}{\textit{width $128$}} \\
    Layer $1$ & $8.4 \pm 0.3$ ($2.88 \pm 0.09$) & $8.4 \pm 0.3$ ($2.88 \pm 0.09$) & $8.4 \pm 0.3$ ($2.88 \pm 0.09$) & $16.2 \pm 0.3$ ($1.06 \pm 0.03$) & $50.0 \pm 0.4$ ($1.01 \pm 0.02$) \\
    Layer $2$ & $0.9 \pm 1.3$ ($0.17 \pm 0.03$) & $9.4 \pm 7.7$ ($2.65 \pm 1.14$) & $9.8 \pm 8.1$ ($2.61 \pm 1.09$) & $16.3 \pm 0.3$ ($1.00 \pm 0.04$) & $50.2 \pm 0.5$ ($1.01 \pm 0.05$) \\
    Layer $3$ & $0.0 \pm 0.0$ ($0.01 \pm 0.00$) & $11.2 \pm 11.3$ ($2.82 \pm 1.51$) & $10.9 \pm 11.0$ ($2.93 \pm 1.51$) & $16.3 \pm 0.3$ ($0.97 \pm 0.03$) & $50.4 \pm 0.6$ ($1.01 \pm 0.03$) \\
    Layer $4$ & $0.0 \pm 0.0$ ($0.00 \pm 0.00$) & $12.7 \pm 13.9$ ($3.01 \pm 1.77$) & $12.8 \pm 13.9$ ($2.99 \pm 1.70$) & $16.3 \pm 0.3$ ($0.96 \pm 0.03$) & $50.6 \pm 0.6$ ($1.01 \pm 0.03$) \\
    Layer $5$ & $0.0 \pm 0.0$ ($0.00 \pm 0.00$) & $14.4 \pm 16.3$ ($3.05 \pm 1.91$) & $14.4 \pm 16.4$ ($3.11 \pm 1.87$) & $16.3 \pm 0.3$ ($0.95 \pm 0.03$) & $50.7 \pm 0.6$ ($1.01 \pm 0.03$) \\
    \bottomrule
\end{tabular}%

    \end{adjustbox}
\end{table}

\paragraph{Results.} Under the assumed input the naive configuration fires at $2.0\%$ in layer~$1$ and falls silent by layer~$5$ (\autoref{tab:App_C2_SimDepth_Assumed}). The default and enhanced configurations hold the assumed rate of $15\%$ only as a layer mean, at $12.2$--$20.3\%$ in every reported layer. Their spread across neurons of $12.5$--$24.9$~pp equals or exceeds this mean. Their membrane variance lies at $2.55$--$3.19$. Our initialization holds $15.2$--$16.1\%$ at $U_t \sim \mathcal{N}(0,1)$ and $49.9$--$51.2\%$ at $U_t \sim \mathcal{N}(\theta,1)$. Its spread across neurons stays at $0.3$--$0.6$~pp and its membrane variance at $0.89$--$1.06$. Under the empirical input the naive, default and enhanced configurations leave the encoder at its defaults (\autoref{tab:App_C2_SimDepth_Empirical}). They therefore share the first layer at $8.4\%$ with a membrane variance of $2.88$ at every width. The naive configuration then falls silent by layer~$3$. In layers $2$--$5$ the default and enhanced configurations fire at $9.0$--$14.4\%$ with a spread of $7.5$--$16.4$~pp and a membrane variance of $2.57$--$3.17$. Our initialization holds $15.3$--$16.3\%$ and $49.9$--$50.7\%$ in layers $1$--$5$ at every width, with a membrane variance of $0.90$--$1.06$. In both settings the membrane variance of the default and enhanced configurations is about three times that of configuration (4).

\FloatBarrier
\subsubsection{Sensitivity analysis to the input assumption}
\label{subsubsec:App_C2_SimInputAssumption}

The closure assumes that every layer receives i.i.d.\ Bernoulli spikes at the assumed rate ((A5), \autoref{sec:Methodology_InitializationMethodology}), as the initialization provides beyond the first layer. In the empirical study, a batch-normalization module before the first LIF layer supports this assumption where data enter, standardizing the projected input and, under our initialization, setting it to the target current moments (\autoref{subsec:App_Results_Empirical}). Removing the batch normalization module from the encoder block on one task would give a single outcome, confounded with that dataset's statistics, showing neither which property fails nor by how much. We therefore test sensitivity to the assumption input systematically by violating its three properties; the spike rate, the identical distribution and the independence property across neurons. This is conducted under controlled conditions with one violated property at a time, at graded magnitudes and on a known input distribution.

\paragraph{Setup.} Each study feeds binarized Gaussian noise through a deep spiking network at initialization and records every neuron's spike rate and membrane-potential variance (\autoref{subsec:App_Results_Simulation}). We use the configuration of \autoref{tab:App_Results_SimSetup} at $p = 50\%$, our initialization only, with the encoder departing from the input assumption (A5) of \autoref{sec:Methodology_InitializationMethodology} one property at a time. Under an \textit{offset}, the encoder delivers i.i.d.\ Bernoulli spikes at a rate other than $50\%$; under \textit{dispersion}, each encoder neuron fires at its own rate, drawn about $50\%$ with a standard deviation of $5$, $15$ or $25$~pp; under \textit{correlation}, each encoder neuron keeps the rate $50\%$ while the spikes are correlated across neurons through a single-factor Gaussian copula with latent correlation $\rho$, which gives a pairwise spike correlation of $(2/\pi)\arcsin\rho$. An offset thus keeps a Binomial spike count at a different rate, while dispersion and correlation keep a multivariate Bernoulli input whose spike count is no longer Binomial. Every layer stays initialized for an encoder rate of $50\%$.

\begin{table}[!htbp]
    \centering
    \caption{\textbf{Our initialization under violations of the input assumption.} Layers $1$, $5$, $10$, $20$ and $30$ at initialization, with every layer initialized for an encoder rate of $50\%$, our initialization only; mean over $10$ seeds. The encoder departs from (A5) one property at a time and delivers the rate in the second column; for correlation, $\rho$ is the latent correlation of the copula, with the pairwise spike correlation in parentheses. Each cell gives the spike rate $\bar{p}^{l}$ in \% (target $p = 50\%$) as mean $\pm$ standard deviation across the neurons of the reported layer~$l$.}
    \label{tab:App_C2_Input_Sweep}
    \footnotesize
    \setlength{\tabcolsep}{3pt}
    \medmuskip=1mu
    \begin{tabular}{@{}lcccccc@{}}
    \toprule
    Condition & Delivered rate (\%) & Layer $1$ & Layer $5$ & Layer $10$ & Layer $20$ & Layer $30$ \\
    \midrule
    Matched input & $50.0$ & $50.2 \pm 0.5$ & $50.7 \pm 0.5$ & $51.0 \pm 0.5$ & $51.3 \pm 0.5$ & $51.3 \pm 0.5$ \\
    \midrule
    \multicolumn{7}{@{}l}{\textit{Offset}} \\
    $-25$~pp & $25.0$ & $29.2 \pm 0.5$ & $40.9 \pm 0.5$ & $47.4 \pm 0.5$ & $50.7 \pm 0.5$ & $51.2 \pm 0.5$ \\
    $-15$~pp & $35.0$ & $37.9 \pm 0.5$ & $45.2 \pm 0.5$ & $49.0 \pm 0.5$ & $50.9 \pm 0.5$ & $51.2 \pm 0.5$ \\
    $-5$~pp & $45.0$ & $46.2 \pm 0.5$ & $48.9 \pm 0.5$ & $50.4 \pm 0.5$ & $51.1 \pm 0.4$ & $51.2 \pm 0.5$ \\
    $+5$~pp & $55.0$ & $54.3 \pm 0.5$ & $52.6 \pm 0.5$ & $51.7 \pm 0.5$ & $51.3 \pm 0.5$ & $51.3 \pm 0.5$ \\
    $+15$~pp & $65.0$ & $62.7 \pm 0.4$ & $56.4 \pm 0.4$ & $53.2 \pm 0.5$ & $51.5 \pm 0.5$ & $51.3 \pm 0.5$ \\
    $+25$~pp & $75.0$ & $71.8 \pm 0.4$ & $61.3 \pm 0.4$ & $55.0 \pm 0.4$ & $51.8 \pm 0.5$ & $51.3 \pm 0.5$ \\
    \midrule
    \multicolumn{7}{@{}l}{\textit{Dispersion}} \\
    $5$~pp & $50.1$ & $50.5 \pm 4.2$ & $50.8 \pm 2.3$ & $51.1 \pm 1.2$ & $51.3 \pm 0.5$ & $51.3 \pm 0.5$ \\
    $15$~pp & $50.1$ & $50.8 \pm 12.7$ & $50.5 \pm 7.0$ & $51.1 \pm 3.3$ & $51.1 \pm 0.8$ & $51.2 \pm 0.5$ \\
    $25$~pp & $50.7$ & $52.1 \pm 20.7$ & $52.0 \pm 10.7$ & $51.5 \pm 4.9$ & $51.3 \pm 1.1$ & $51.3 \pm 0.5$ \\
    \midrule
    \multicolumn{7}{@{}l}{\textit{Correlation}} \\
    $\rho = 0.10$ ($0.06$) & $50.0$ & $50.3 \pm 0.5$ & $50.8 \pm 0.5$ & $51.0 \pm 0.5$ & $51.2 \pm 0.5$ & $51.3 \pm 0.5$ \\
    $\rho = 0.50$ ($0.33$) & $50.1$ & $50.1 \pm 0.4$ & $50.3 \pm 0.4$ & $50.6 \pm 0.5$ & $50.5 \pm 0.5$ & $50.3 \pm 0.5$ \\
    $\rho = 0.71$ ($0.50$) & $50.0$ & $49.8 \pm 0.4$ & $49.0 \pm 0.4$ & $48.5 \pm 0.4$ & $47.2 \pm 0.5$ & $46.6 \pm 0.4$ \\
    \bottomrule
\end{tabular}%

\end{table}

\paragraph{Results.} Offsets of up to $\pm 25$~pp in the delivered rate, still visible at layer~$1$ at $29.2$--$71.8\%$, and a per-neuron rate dispersion of up to $25$~pp, visible at layer~$1$ as a spread across neurons of up to $20.7$~pp, are absorbed with depth: layer~$30$ settles at $51.2$--$51.3\%$ with a spread of $0.5$~pp, as under matched input (\autoref{tab:App_C2_Input_Sweep}). Correlation is the one perturbation that shifts the settled rate, to $50.3\%$ and $46.6\%$ at pairwise spike correlations of $0.33$ and $0.50$, with the spread across neurons unchanged; the larger shift builds up with depth from $49.8\%$ at layer~$1$. Within the tested range, the closure therefore does not rely on an exactly matched input at the first layer: depth absorbs departures in rate and in distribution across neurons, and correlation across neurons moves the settled rate at most $3.4$~pp below the target without loss of per-neuron precision.

\FloatBarrier
\subsubsection{Extension -- LIF neuron models}
\label{subsubsec:App_C2_SimExtLIFModels}

\paragraph{Setup.} Each study feeds binarized Gaussian noise through a deep spiking network at initialization and records every neuron's spike rate and membrane-potential variance (\autoref{subsec:App_Results_Simulation}). We use the configuration of \autoref{tab:App_Results_SimSetup} across its rate grid with our initialization only. Each case makes one change: the leak $\beta = 1$, giving integrate-and-fire (IF) neurons; the leak $\beta = 0$ with zero reset, giving memoryless binary units; or the soft reset of \autoref{eq:App_B_Ext_SoftResetModel} with the reset $U^{*}_{\text{reset}}$ of \autoref{eq:App_B_Ext_SoftResetUreset} in place of the hard reset. Our initialization evaluates the closure at $\beta = 1$ for IF neurons (\autoref{sec:App_B_Ext_LIFModels}), \autoref{eq:App_B_Ext_BinaryLimit} for binary units, and \autoref{eq:App_B_Ext_SoftResetWeights} for the soft reset (\autoref{sec:App_B_Ext_SoftReset}).

\begin{table}[!htbp]
    \centering
    \caption{\textbf{LIF neuron models across target rates and depth.} Layers $1$, $5$, $10$, $20$ and $30$ at initialization, for the target rates $p = 15$--$85\%$, our initialization only; mean over $10$ seeds. Each cell gives the spike rate $\bar{p}^{l}$ in \% (target $p$) followed, in parentheses, by the membrane-potential variance $\bar{\sigma}^{2}_{U^{l}}$ (target $\sigma^{2}_{U^{l}} = 1$), each as mean $\pm$ standard deviation across the neurons of the reported layer~$l$. Integrate-and-fire neurons ($\beta = 1$), memoryless binary units ($\beta = 0$, zero reset) and soft-reset neurons with $U^{*}_{\text{reset}}$ of \autoref{eq:App_B_Ext_SoftResetUreset}; base case: \autoref{tab:App_C2_Ref_RateGrid}.}
    \label{tab:App_C2_LIF_RateGrid}
    \footnotesize
    \setlength{\tabcolsep}{3pt}
    \medmuskip=1mu
    \begin{adjustbox}{max width=\linewidth}
    \begin{tabular}{@{}lccccc@{}}
    \toprule
     & $p = 15\%$ & $p = 35\%$ & $p = 50\%$ & $p = 65\%$ & $p = 85\%$ \\
    \midrule
    \multicolumn{6}{@{}l}{\textit{Integrate-and-fire, $\beta = 1$}} \\
    Layer $1$ & $15.5 \pm 0.4$ ($1.24 \pm 0.07$) & $35.5 \pm 0.5$ ($1.07 \pm 0.03$) & $50.3 \pm 0.5$ ($1.02 \pm 0.02$) & $65.1 \pm 0.4$ ($1.00 \pm 0.02$) & $85.1 \pm 0.3$ ($1.00 \pm 0.01$) \\
    Layer $5$ & $17.1 \pm 0.4$ ($1.06 \pm 0.06$) & $36.6 \pm 0.5$ ($1.02 \pm 0.04$) & $51.0 \pm 0.5$ ($0.98 \pm 0.02$) & $65.4 \pm 0.4$ ($0.99 \pm 0.02$) & $85.8 \pm 0.4$ ($0.95 \pm 0.02$) \\
    Layer $10$ & $18.3 \pm 0.4$ ($1.03 \pm 0.05$) & $37.3 \pm 0.5$ ($1.01 \pm 0.03$) & $51.5 \pm 0.5$ ($0.97 \pm 0.02$) & $65.6 \pm 0.5$ ($0.99 \pm 0.02$) & $85.4 \pm 0.3$ ($0.95 \pm 0.02$) \\
    Layer $20$ & $19.3 \pm 0.4$ ($1.00 \pm 0.04$) & $37.8 \pm 0.5$ ($1.00 \pm 0.03$) & $51.7 \pm 0.5$ ($0.97 \pm 0.02$) & $65.9 \pm 0.4$ ($0.98 \pm 0.02$) & $83.7 \pm 0.4$ ($1.04 \pm 0.02$) \\
    Layer $30$ & $19.7 \pm 0.4$ ($0.98 \pm 0.03$) & $37.9 \pm 0.5$ ($0.99 \pm 0.03$) & $51.8 \pm 0.5$ ($0.96 \pm 0.02$) & $66.1 \pm 0.4$ ($0.98 \pm 0.02$) & $82.3 \pm 0.4$ ($1.12 \pm 0.03$) \\
    \midrule
    \multicolumn{6}{@{}l}{\textit{Binary unit, $\beta = 0$}} \\
    Layer $1$ & $14.7 \pm 0.3$ ($0.99 \pm 0.01$) & $35.0 \pm 0.5$ ($1.00 \pm 0.01$) & $50.0 \pm 0.5$ ($1.00 \pm 0.01$) & $65.0 \pm 0.5$ ($1.00 \pm 0.01$) & $85.2 \pm 0.4$ ($1.00 \pm 0.01$) \\
    Layer $5$ & $14.0 \pm 0.4$ ($0.94 \pm 0.02$) & $34.6 \pm 0.5$ ($0.99 \pm 0.02$) & $50.0 \pm 0.5$ ($1.00 \pm 0.02$) & $65.8 \pm 0.5$ ($0.99 \pm 0.02$) & $87.1 \pm 0.4$ ($0.89 \pm 0.02$) \\
    Layer $10$ & $13.2 \pm 0.4$ ($0.89 \pm 0.02$) & $34.2 \pm 0.5$ ($0.98 \pm 0.02$) & $50.0 \pm 0.5$ ($1.00 \pm 0.02$) & $67.7 \pm 0.5$ ($0.97 \pm 0.02$) & $88.4 \pm 0.3$ ($0.78 \pm 0.02$) \\
    Layer $20$ & $12.0 \pm 0.4$ ($0.80 \pm 0.02$) & $33.9 \pm 0.5$ ($0.98 \pm 0.02$) & $50.0 \pm 0.5$ ($1.00 \pm 0.02$) & $71.9 \pm 0.5$ ($0.90 \pm 0.02$) & $90.0 \pm 0.3$ ($0.67 \pm 0.02$) \\
    Layer $30$ & $10.8 \pm 0.4$ ($0.72 \pm 0.02$) & $33.6 \pm 0.5$ ($0.97 \pm 0.02$) & $49.9 \pm 0.5$ ($1.00 \pm 0.02$) & $75.7 \pm 0.4$ ($0.82 \pm 0.01$) & $91.3 \pm 0.3$ ($0.59 \pm 0.02$) \\
    \midrule
    \multicolumn{6}{@{}l}{\textit{Soft reset, $\beta = 0.9$}} \\
    Layer $1$ & $15.0 \pm 0.3$ ($1.05 \pm 0.03$) & $35.1 \pm 0.5$ ($1.01 \pm 0.02$) & $50.0 \pm 0.5$ ($1.00 \pm 0.02$) & $64.9 \pm 0.5$ ($1.01 \pm 0.02$) & $85.0 \pm 0.3$ ($1.05 \pm 0.03$) \\
    Layer $5$ & $14.4 \pm 0.3$ ($0.91 \pm 0.02$) & $35.1 \pm 0.5$ ($0.96 \pm 0.02$) & $50.0 \pm 0.5$ ($0.97 \pm 0.02$) & $64.9 \pm 0.4$ ($0.97 \pm 0.02$) & $85.7 \pm 0.3$ ($0.91 \pm 0.02$) \\
    Layer $10$ & $13.6 \pm 0.3$ ($0.86 \pm 0.02$) & $34.9 \pm 0.5$ ($0.95 \pm 0.02$) & $50.0 \pm 0.5$ ($0.97 \pm 0.02$) & $65.1 \pm 0.4$ ($0.95 \pm 0.02$) & $87.2 \pm 0.3$ ($0.84 \pm 0.02$) \\
    Layer $20$ & $12.5 \pm 0.3$ ($0.81 \pm 0.02$) & $34.6 \pm 0.4$ ($0.94 \pm 0.02$) & $50.0 \pm 0.5$ ($0.96 \pm 0.02$) & $65.5 \pm 0.4$ ($0.94 \pm 0.02$) & $91.3 \pm 0.2$ ($0.66 \pm 0.02$) \\
    Layer $30$ & $11.9 \pm 0.3$ ($0.77 \pm 0.02$) & $34.3 \pm 0.4$ ($0.93 \pm 0.02$) & $49.9 \pm 0.4$ ($0.96 \pm 0.02$) & $65.7 \pm 0.4$ ($0.94 \pm 0.02$) & $95.8 \pm 0.2$ ($0.39 \pm 0.01$) \\
    \bottomrule
\end{tabular}%

    \end{adjustbox}
\end{table}

\paragraph{Results.} For IF neurons the spread across neurons stays at the resolution of the estimator, at most $0.5$~pp, at every target rate and reported layer, while the layer mean carries a larger offset than in the reference network, which builds up with depth to between $-2.7$ and $+4.7$~pp at layer~$30$ (\autoref{tab:App_C2_LIF_RateGrid}). The binary unit and the soft reset hold the target at $p = 50\%$ at every reported layer, at $49.9$--$50.0\%$ with a spread across neurons of at most $0.5$~pp and a membrane variance of $0.96$--$1.00$; the soft reset stays within $0.7$~pp of the target over $p = 35$--$65\%$. Elsewhere both diverge with depth from a first layer within $0.3$~pp of the target: at layer~$30$ the binary unit reaches $75.7\%$ at $p = 65\%$ and the soft reset $95.8\%$ at $p = 85\%$, and both diverge slightly at $p = 15\%$.

\FloatBarrier
\subsubsection{Extension -- heterogeneous populations}
\label{subsubsec:App_C2_SimExtHeterogeneous}

\paragraph{Setup.} Each study feeds binarized Gaussian noise through a deep spiking network at initialization and records every neuron's spike rate and membrane-potential variance (\autoref{subsec:App_Results_Simulation}). We use the configuration of \autoref{tab:App_Results_SimSetup} across its rate grid with our initialization only. The per-neuron thresholds and leak factors are drawn independently as $\theta^{l}_{j} \sim \mathcal{U}(0.5, 1.5)$ and $\beta^{l}_{j} \sim \mathcal{U}(0, 1)$ for every layer and seed. Our initialization sets every layer by \autoref{alg:App_B_Ext_HeterogeneousLayer} on its realized vectors, with the per-neuron target means of \autoref{eq:App_B_Ext_SharedRate} (\autoref{sec:App_B_Ext_Heterogeneous}). In order to provide a baseline for comparison, we include a homogeneous configuration as the control case with per-neuron $\theta = 1$ and $\beta = 0.5$ (the means of the sampled ranges). This contrasts with the main configuration of this work, the homogeneous $\theta = 1$ and $\beta = 0.9$ of \autoref{subsubsec:App_C2_SimReferenceRates}.

\begin{table}[!htbp]
    \centering
    \caption{\textbf{Heterogeneous populations across target rates and depth.} Layers $1$, $5$, $10$, $20$ and $30$ at initialization, for the target rates $p = 15$--$85\%$, our initialization only; mean over $10$ seeds. Each cell gives the spike rate $\bar{p}^{l}$ in \% (target $p$) followed, in parentheses, by the membrane-potential variance $\bar{\sigma}^{2}_{U^{l}}$ (target $\sigma^{2}_{U^{l}} = 1$), each as mean $\pm$ standard deviation across the neurons of the reported layer~$l$. Heterogeneous per-neuron $\theta^{l}_{j} \sim \mathcal{U}(0.5, 1.5)$ and $\beta^{l}_{j} \sim \mathcal{U}(0, 1)$, and the homogeneous control at the means of these ranges; control $\theta = 1$, $\beta = 0.9$: \autoref{tab:App_C2_Ref_RateGrid}.}
    \label{tab:App_C2_Het_RateGrid}
    \footnotesize
    \setlength{\tabcolsep}{3pt}
    \medmuskip=1mu
    \begin{adjustbox}{max width=\linewidth}
    \begin{tabular}{@{}lccccc@{}}
    \toprule
     & $p = 15\%$ & $p = 35\%$ & $p = 50\%$ & $p = 65\%$ & $p = 85\%$ \\
    \midrule
    \multicolumn{6}{@{}l}{\textit{Heterogeneous $\theta^{l}_{j}$, $\beta^{l}_{j}$}} \\
    Layer $1$ & $14.9 \pm 0.4$ ($1.01 \pm 0.04$) & $35.1 \pm 0.5$ ($1.00 \pm 0.02$) & $50.1 \pm 0.5$ ($1.00 \pm 0.02$) & $65.0 \pm 0.5$ ($1.00 \pm 0.01$) & $85.1 \pm 0.3$ ($1.00 \pm 0.01$) \\
    Layer $5$ & $14.2 \pm 0.5$ ($0.95 \pm 0.05$) & $35.1 \pm 0.6$ ($0.99 \pm 0.03$) & $50.2 \pm 0.6$ ($0.99 \pm 0.02$) & $65.5 \pm 0.5$ ($0.99 \pm 0.02$) & $86.5 \pm 0.5$ ($0.91 \pm 0.02$) \\
    Layer $10$ & $13.5 \pm 0.6$ ($0.91 \pm 0.05$) & $35.0 \pm 0.7$ ($0.99 \pm 0.03$) & $50.3 \pm 0.6$ ($0.99 \pm 0.02$) & $66.2 \pm 0.5$ ($0.98 \pm 0.03$) & $87.2 \pm 0.6$ ($0.85 \pm 0.03$) \\
    Layer $20$ & $12.4 \pm 0.7$ ($0.85 \pm 0.06$) & $34.9 \pm 0.7$ ($0.99 \pm 0.03$) & $50.4 \pm 0.6$ ($0.99 \pm 0.02$) & $67.7 \pm 0.6$ ($0.96 \pm 0.03$) & $87.5 \pm 0.8$ ($0.82 \pm 0.04$) \\
    Layer $30$ & $11.6 \pm 0.7$ ($0.79 \pm 0.05$) & $34.9 \pm 0.6$ ($0.99 \pm 0.03$) & $50.4 \pm 0.6$ ($0.99 \pm 0.02$) & $68.9 \pm 0.6$ ($0.94 \pm 0.03$) & $88.3 \pm 0.8$ ($0.77 \pm 0.04$) \\
    \midrule
    \multicolumn{6}{@{}l}{\textit{Homogeneous control, $\theta = 1$, $\beta = 0.5$}} \\
    Layer $1$ & $14.9 \pm 0.3$ ($0.99 \pm 0.02$) & $35.0 \pm 0.5$ ($1.00 \pm 0.01$) & $50.0 \pm 0.5$ ($1.00 \pm 0.01$) & $65.0 \pm 0.5$ ($1.00 \pm 0.01$) & $85.1 \pm 0.4$ ($1.00 \pm 0.01$) \\
    Layer $5$ & $13.8 \pm 0.4$ ($0.92 \pm 0.02$) & $34.9 \pm 0.5$ ($0.99 \pm 0.02$) & $50.2 \pm 0.5$ ($0.99 \pm 0.02$) & $65.5 \pm 0.5$ ($0.99 \pm 0.02$) & $86.3 \pm 0.4$ ($0.92 \pm 0.02$) \\
    Layer $10$ & $12.7 \pm 0.3$ ($0.84 \pm 0.02$) & $34.7 \pm 0.5$ ($0.98 \pm 0.02$) & $50.2 \pm 0.5$ ($0.99 \pm 0.02$) & $66.2 \pm 0.4$ ($0.98 \pm 0.02$) & $86.9 \pm 0.3$ ($0.86 \pm 0.02$) \\
    Layer $20$ & $11.0 \pm 0.3$ ($0.73 \pm 0.02$) & $34.5 \pm 0.5$ ($0.98 \pm 0.02$) & $50.2 \pm 0.5$ ($0.99 \pm 0.02$) & $67.7 \pm 0.4$ ($0.96 \pm 0.02$) & $87.3 \pm 0.3$ ($0.83 \pm 0.02$) \\
    Layer $30$ & $9.8 \pm 0.3$ ($0.64 \pm 0.01$) & $34.5 \pm 0.5$ ($0.98 \pm 0.02$) & $50.1 \pm 0.5$ ($0.99 \pm 0.02$) & $68.9 \pm 0.4$ ($0.94 \pm 0.02$) & $87.8 \pm 0.3$ ($0.79 \pm 0.02$) \\
    \bottomrule
\end{tabular}%

    \end{adjustbox}
\end{table}

\paragraph{Results.} At $p = 50\%$ the heterogeneous population holds the target per neuron at every reported layer, at $50.1$--$50.4\%$ with a spread across neurons of at most $0.6$~pp and a membrane variance of $0.99$--$1.00$, while thresholds span a three-fold range and leak factors the full interval $[0, 1]$ (\autoref{tab:App_C2_Het_RateGrid}). It stays close to the homogeneous control with matched means, within $0.5$~pp at every reported layer over $p = 35$--$85\%$; at $p = 15\%$ both diverge slightly with depth. The first layer is within $0.1$~pp of the target at every target rate, whereas at layer~$30$ the mean deviates by $+3.9$ and $+3.3$~pp at $p = 65\%$ and $85\%$, with the spread at or below $0.8$~pp.

\FloatBarrier
\subsubsection{Extension -- residual and recurrent connections}
\label{subsubsec:App_C2_SimExtResidualRecurrent}

\paragraph{Setup.} Each study feeds binarized Gaussian noise through a deep spiking network at initialization and records every neuron's spike rate and membrane-potential variance (\autoref{subsec:App_Results_Simulation}). We use the configuration of \autoref{tab:App_Results_SimSetup} across its rate grid with our initialization only. Each case adds one input stream. \textit{Residual}: every layer $l \geq 3$ also receives the spikes $S^{l-2}_{t}$ of layer $l-2$; layers $1$ and $2$ have no residual source. \textit{Recurrent}: every layer also receives its own spikes of the previous time step, $S^{l}_{t-1}$ ($h = 1$, diagonal masked). Our initialization allocates the weights by \autoref{eq:App_B_Ext_Allocation}, with $\omega_X = 0.9$ for the feed-forward stream, $\omega_{\text{res}} = 0.1$ or $\omega_{\text{rec}} = 0.1$ for the additional stream, and the whole mean on the feed-forward stream (\autoref{sec:App_B_Ext_ResidualRecurrent}).

\begin{table}[!htbp]
    \centering
    \caption{\textbf{Residual and recurrent connections across target rates and depth.} Layers $1$, $5$, $10$, $20$ and $30$ at initialization, for the target rates $p = 15$--$85\%$, our initialization only; mean over $10$ seeds. Each cell gives the spike rate $\bar{p}^{l}$ in \% (target $p$) followed, in parentheses, by the membrane-potential variance $\bar{\sigma}^{2}_{U^{l}}$ (target $\sigma^{2}_{U^{l}} = 1$), each as mean $\pm$ standard deviation across the neurons of the reported layer~$l$. A residual stream of the spikes $S^{l-2}_{t}$ or a recurrent stream of the layer's own past spikes $S^{l}_{t-1}$, each with $10\%$ of the variance budget; base case: \autoref{tab:App_C2_Ref_RateGrid}.}
    \label{tab:App_C2_Res_RateGrid}
    \footnotesize
    \setlength{\tabcolsep}{3pt}
    \medmuskip=1mu
    \begin{adjustbox}{max width=\linewidth}
    \begin{tabular}{@{}lccccc@{}}
    \toprule
     & $p = 15\%$ & $p = 35\%$ & $p = 50\%$ & $p = 65\%$ & $p = 85\%$ \\
    \midrule
    \multicolumn{6}{@{}l}{\textit{Residual stream, $S^{l-2}_{t}$}} \\
    Layer $1$ & $15.3 \pm 0.3$ ($1.06 \pm 0.03$) & $35.4 \pm 0.5$ ($1.02 \pm 0.02$) & $50.2 \pm 0.5$ ($1.01 \pm 0.02$) & $65.1 \pm 0.5$ ($1.00 \pm 0.02$) & $85.1 \pm 0.3$ ($1.00 \pm 0.01$) \\
    Layer $5$ & $15.3 \pm 0.4$ ($0.97 \pm 0.06$) & $36.1 \pm 0.6$ ($0.99 \pm 0.06$) & $50.7 \pm 0.8$ ($0.98 \pm 0.06$) & $65.3 \pm 0.9$ ($0.99 \pm 0.05$) & $85.8 \pm 0.6$ ($0.95 \pm 0.04$) \\
    Layer $10$ & $15.0 \pm 0.4$ ($0.95 \pm 0.06$) & $36.4 \pm 0.6$ ($0.98 \pm 0.06$) & $51.1 \pm 0.9$ ($0.97 \pm 0.05$) & $65.6 \pm 1.0$ ($0.99 \pm 0.05$) & $85.6 \pm 0.6$ ($0.93 \pm 0.05$) \\
    Layer $20$ & $14.7 \pm 0.4$ ($0.93 \pm 0.06$) & $36.6 \pm 0.7$ ($0.98 \pm 0.06$) & $51.2 \pm 0.9$ ($0.97 \pm 0.05$) & $66.0 \pm 0.9$ ($0.98 \pm 0.05$) & $84.6 \pm 0.6$ ($0.98 \pm 0.05$) \\
    Layer $30$ & $14.5 \pm 0.4$ ($0.92 \pm 0.06$) & $36.7 \pm 0.7$ ($0.98 \pm 0.06$) & $51.4 \pm 0.9$ ($0.97 \pm 0.05$) & $66.4 \pm 0.9$ ($0.98 \pm 0.05$) & $83.9 \pm 0.6$ ($1.02 \pm 0.05$) \\
    \midrule
    \multicolumn{6}{@{}l}{\textit{Recurrent stream, $S^{l}_{t-1}$}} \\
    Layer $1$ & $15.3 \pm 0.3$ ($1.05 \pm 0.03$) & $35.3 \pm 0.5$ ($1.02 \pm 0.02$) & $50.2 \pm 0.5$ ($1.01 \pm 0.02$) & $65.1 \pm 0.4$ ($1.00 \pm 0.02$) & $85.1 \pm 0.3$ ($1.00 \pm 0.01$) \\
    Layer $5$ & $15.3 \pm 0.4$ ($0.97 \pm 0.05$) & $36.1 \pm 0.5$ ($0.99 \pm 0.03$) & $50.7 \pm 0.5$ ($0.98 \pm 0.02$) & $65.2 \pm 0.5$ ($0.99 \pm 0.02$) & $86.2 \pm 0.4$ ($0.94 \pm 0.02$) \\
    Layer $10$ & $15.2 \pm 0.4$ ($0.96 \pm 0.05$) & $36.4 \pm 0.5$ ($0.99 \pm 0.04$) & $51.0 \pm 0.5$ ($0.97 \pm 0.02$) & $65.5 \pm 0.5$ ($0.99 \pm 0.02$) & $87.1 \pm 0.3$ ($0.86 \pm 0.02$) \\
    Layer $20$ & $15.1 \pm 0.4$ ($0.95 \pm 0.05$) & $36.6 \pm 0.5$ ($0.99 \pm 0.04$) & $51.3 \pm 0.5$ ($0.97 \pm 0.02$) & $65.8 \pm 0.5$ ($0.98 \pm 0.02$) & $87.6 \pm 0.3$ ($0.82 \pm 0.02$) \\
    Layer $30$ & $15.2 \pm 0.4$ ($0.95 \pm 0.05$) & $36.7 \pm 0.5$ ($0.98 \pm 0.04$) & $51.3 \pm 0.5$ ($0.97 \pm 0.02$) & $65.9 \pm 0.5$ ($0.98 \pm 0.02$) & $87.7 \pm 0.3$ ($0.80 \pm 0.02$) \\
    \bottomrule
\end{tabular}%

    \end{adjustbox}
\end{table}

\paragraph{Results.} Both streams leave the layer mean close to where the feed-forward network puts it: the residual stream agrees with the reference network to within $0.2$~pp at every target rate and reported layer, and the recurrent stream to within $0.8$~pp over $p = 15$--$65\%$ (\autoref{tab:App_C2_Res_RateGrid}, \autoref{tab:App_C2_Ref_RateGrid}). The residual stream raises the spread across neurons at $p = 50\%$ from $0.5$ to $0.9$~pp, a level reached by layer~$10$, whereas the recurrent stream keeps it at or below $0.5$~pp at every rate and layer. At $p = 85\%$ the recurrent stream drifts above the target with depth, to $2.7$~pp at layer~$30$.

\FloatBarrier
\subsubsection{Extension -- convolutional layers}
\label{subsubsec:App_C2_SimExtConvolutional}

\paragraph{Setup.} Each study feeds binarized Gaussian noise through a deep spiking network at initialization and records every neuron's spike rate and membrane-potential variance (\autoref{subsec:App_Results_Simulation}). We use the configuration of \autoref{tab:App_Results_SimSetup} across its rate grid with our initialization only. Ten convolutional layers replace the dense layers, each with $C = 32$ filters of size $3 \times 3$ on $28 \times 28$ feature maps, stride one and circular padding; every layer holds $25{,}088$ neurons with fan-in $Ck^2 = 288$. Our initialization treats each kernel as the weight matrix of \autoref{eq:App_B_Ext_ConvCurrent}, one row per output channel, with a bias that carries the mean correction (\autoref{sec:App_B_Ext_Convolution}). The encoder is a dense layer with orthonormal rows whose binarized output spikes at the target rate; statistics are aggregated over all neurons of a layer, from one seed.

\begin{table}[!htbp]
    \centering
    \caption{\textbf{Convolutional layers across target rates and depth.} Layers $1$, $5$ and $10$ at initialization, for the target rates $p = 15$--$85\%$, our initialization only; one seed. Each cell gives the spike rate $\bar{p}^{l}$ in \% (target $p$) followed, in parentheses, by the membrane-potential variance $\bar{\sigma}^{2}_{U^{l}}$ (target $\sigma^{2}_{U^{l}} = 1$), each as mean $\pm$ standard deviation across the neurons of the reported layer~$l$.}
    \label{tab:App_C2_CNN_RateGrid}
    \footnotesize
    \setlength{\tabcolsep}{3pt}
    \medmuskip=1mu
    \begin{adjustbox}{max width=\linewidth}
    \begin{tabular}{@{}lccccc@{}}
    \toprule
     & $p = 15\%$ & $p = 35\%$ & $p = 50\%$ & $p = 65\%$ & $p = 85\%$ \\
    \midrule
    \multicolumn{6}{@{}l}{\textit{CNN}} \\
    Layer $1$ & $15.3 \pm 0.3$ ($1.07 \pm 0.03$) & $35.4 \pm 0.5$ ($1.02 \pm 0.02$) & $50.2 \pm 0.5$ ($1.01 \pm 0.02$) & $65.1 \pm 0.5$ ($1.00 \pm 0.02$) & $85.1 \pm 0.3$ ($1.00 \pm 0.01$) \\
    Layer $5$ & $15.2 \pm 0.4$ ($0.99 \pm 0.05$) & $35.4 \pm 0.5$ ($0.99 \pm 0.05$) & $50.2 \pm 0.6$ ($0.98 \pm 0.04$) & $64.9 \pm 0.6$ ($0.99 \pm 0.04$) & $85.0 \pm 0.5$ ($1.00 \pm 0.03$) \\
    Layer $10$ & $15.2 \pm 0.4$ ($0.99 \pm 0.04$) & $35.4 \pm 0.5$ ($1.00 \pm 0.04$) & $50.2 \pm 0.7$ ($0.98 \pm 0.03$) & $65.0 \pm 0.7$ ($0.99 \pm 0.03$) & $85.0 \pm 0.5$ ($1.00 \pm 0.02$) \\
    \bottomrule
\end{tabular}%

    \end{adjustbox}
\end{table}

\paragraph{Results.} Every reported layer holds the target per neuron at every target rate: the spike rate lies within $0.4$~pp of the target, with a spread across neurons of at most $0.7$~pp and a membrane variance of $0.98$--$1.07$ (\autoref{tab:App_C2_CNN_RateGrid}).

\subsection{Empirical evaluation: extended results}
\label{subsec:App_C2_EmpiricalExtended}

This subsection reports the per-cell results behind \autoref{tab:res_EmpiricalMain}, per paradigm. The signal propagation of the same five configurations at initialization, in the same architectural cells, is reported in \autoref{subsubsec:App_C2_SimEmpiricalConfigs}.

\subsubsection{UEA multivariate time-series classification}
\label{subsubsec:App_C2_UEA}

\autoref{tab:App_C2_UEA_Cells} presents cell-level test-set accuracy across the architectural sweep grid for the eight UEA datasets \citep{bagnall2018uea} included in the main paper, while \autoref{tab:App_C2_UEA_Cells_Excluded} reports the corresponding results for the five UEA datasets omitted from the main analysis, which are excluded due to the initialization schemes yielding negligible differentiation across configurations, rendering comparisons uninformative, and/or because classification performance stays near chance level; each cell reports the mean and standard deviation of the test-set accuracy over twenty random seeds for each of the five initialization configurations introduced in \autoref{sec:Results_EmpiricalResults}.

\begin{table}[!htbp]
    \centering
    \footnotesize
    \caption{\textbf{UEA cell-level results (included datasets, part 1 of 2).} Per-cell test-set accuracy on the eight UEA datasets reported in the main paper, broken out by width, depth, and initialization configuration. The spread column gives the standard deviation across the five configuration means of each cell and its mean over the cells in the dataset rows. Cell values are mean $\pm$ standard deviation across $20$ seeds. Metrics presented are those computed across the last 10\% of evaluation data.}
    \label{tab:App_C2_UEA_Cells}
        \begin{tabular}{@{}cc rrrrr r@{}}
        \toprule
        width & depth & naive & $I_t$ default & $I_t^{\perp}$ enhanced & $U_t \!\sim\! \mathcal{N}(0,1)$ & $U_t \!\sim\! \mathcal{N}(\theta,1)$ & spread \\
        \midrule
        \multicolumn{7}{@{}l}{\textit{BasicMotions} ($4$ classes, chance $25.00\%$)} & 0.069 \\
        \midrule
        $32$  & $2$ & 0.893\,$\pm$\,0.094 & 0.896\,$\pm$\,0.168 & 0.858\,$\pm$\,0.141 & 0.889\,$\pm$\,0.135 & \textbf{0.976}\,$\pm$\,0.071 & 0.039 \\
        $32$  & $3$ & 0.856\,$\pm$\,0.130 & 0.880\,$\pm$\,0.143 & 0.853\,$\pm$\,0.187 & 0.863\,$\pm$\,0.131 & \textbf{0.981}\,$\pm$\,0.060 & 0.048 \\
        $32$  & $4$ & 0.716\,$\pm$\,0.159 & 0.878\,$\pm$\,0.188 & 0.828\,$\pm$\,0.181 & 0.849\,$\pm$\,0.127 & \textbf{0.913}\,$\pm$\,0.180 & 0.067 \\
        $32$  & $5$ & 0.465\,$\pm$\,0.203 & 0.884\,$\pm$\,0.124 & 0.918\,$\pm$\,0.117 & 0.817\,$\pm$\,0.123 & \textbf{0.932}\,$\pm$\,0.108 & 0.174 \\
        $64$  & $2$ & 0.950\,$\pm$\,0.056 & 0.963\,$\pm$\,0.092 & 0.968\,$\pm$\,0.082 & 0.943\,$\pm$\,0.090 & \textbf{0.984}\,$\pm$\,0.058 & 0.014 \\
        $64$  & $3$ & 0.927\,$\pm$\,0.087 & 0.963\,$\pm$\,0.092 & 0.949\,$\pm$\,0.102 & 0.964\,$\pm$\,0.068 & \textbf{0.976}\,$\pm$\,0.074 & 0.017 \\
        $64$  & $4$ & 0.783\,$\pm$\,0.132 & 0.949\,$\pm$\,0.098 & 0.935\,$\pm$\,0.137 & 0.906\,$\pm$\,0.128 & \textbf{0.979}\,$\pm$\,0.066 & 0.068 \\
        $64$  & $5$ & 0.519\,$\pm$\,0.187 & 0.889\,$\pm$\,0.126 & \textbf{0.956}\,$\pm$\,0.092 & 0.858\,$\pm$\,0.150 & 0.927\,$\pm$\,0.105 & 0.159 \\
        $128$  & $2$ & 0.984\,$\pm$\,0.048 & 0.990\,$\pm$\,0.044 & \textbf{1.000}\,$\pm$\,0.000 & \textbf{1.000}\,$\pm$\,0.000 & 0.966\,$\pm$\,0.083 & 0.013 \\
        $128$  & $3$ & 0.945\,$\pm$\,0.052 & \textbf{1.000}\,$\pm$\,0.000 & \textbf{1.000}\,$\pm$\,0.000 & 0.983\,$\pm$\,0.049 & 0.979\,$\pm$\,0.066 & 0.020 \\
        $128$  & $4$ & 0.874\,$\pm$\,0.090 & \textbf{1.000}\,$\pm$\,0.000 & \textbf{1.000}\,$\pm$\,0.000 & 0.960\,$\pm$\,0.081 & 0.955\,$\pm$\,0.092 & 0.046 \\
        $128$  & $5$ & 0.564\,$\pm$\,0.211 & \textbf{1.000}\,$\pm$\,0.000 & \textbf{1.000}\,$\pm$\,0.000 & 0.884\,$\pm$\,0.122 & 0.903\,$\pm$\,0.122 & 0.160 \\
        \midrule
        \multicolumn{7}{@{}l}{\textit{Cricket} ($12$ classes, chance $8.33\%$)} & 0.074 \\
        \midrule
        $32$  & $2$ & 0.807\,$\pm$\,0.072 & 0.800\,$\pm$\,0.089 & 0.799\,$\pm$\,0.072 & 0.815\,$\pm$\,0.080 & \textbf{0.902}\,$\pm$\,0.057 & 0.039 \\
        $32$  & $3$ & 0.812\,$\pm$\,0.053 & 0.838\,$\pm$\,0.072 & 0.845\,$\pm$\,0.049 & 0.839\,$\pm$\,0.059 & \textbf{0.924}\,$\pm$\,0.044 & 0.038 \\
        $32$  & $4$ & 0.612\,$\pm$\,0.088 & 0.806\,$\pm$\,0.082 & 0.850\,$\pm$\,0.081 & 0.870\,$\pm$\,0.044 & \textbf{0.919}\,$\pm$\,0.037 & 0.106 \\
        $32$  & $5$ & 0.389\,$\pm$\,0.130 & 0.832\,$\pm$\,0.054 & 0.863\,$\pm$\,0.077 & 0.868\,$\pm$\,0.057 & \textbf{0.888}\,$\pm$\,0.042 & 0.190 \\
        $64$  & $2$ & 0.915\,$\pm$\,0.059 & 0.908\,$\pm$\,0.049 & 0.907\,$\pm$\,0.068 & 0.886\,$\pm$\,0.056 & \textbf{0.971}\,$\pm$\,0.019 & 0.028 \\
        $64$  & $3$ & 0.872\,$\pm$\,0.036 & 0.951\,$\pm$\,0.037 & 0.931\,$\pm$\,0.077 & 0.941\,$\pm$\,0.040 & \textbf{0.958}\,$\pm$\,0.026 & 0.031 \\
        $64$  & $4$ & 0.743\,$\pm$\,0.083 & 0.915\,$\pm$\,0.049 & 0.958\,$\pm$\,0.031 & 0.943\,$\pm$\,0.029 & \textbf{0.966}\,$\pm$\,0.015 & 0.083 \\
        $64$  & $5$ & 0.454\,$\pm$\,0.109 & 0.941\,$\pm$\,0.046 & 0.945\,$\pm$\,0.049 & 0.938\,$\pm$\,0.024 & \textbf{0.950}\,$\pm$\,0.024 & 0.196 \\
        $128$  & $2$ & 0.945\,$\pm$\,0.046 & 0.965\,$\pm$\,0.035 & 0.960\,$\pm$\,0.033 & 0.945\,$\pm$\,0.041 & \textbf{0.977}\,$\pm$\,0.024 & 0.012 \\
        $128$  & $3$ & 0.920\,$\pm$\,0.020 & 0.979\,$\pm$\,0.020 & \textbf{0.982}\,$\pm$\,0.020 & 0.954\,$\pm$\,0.028 & 0.980\,$\pm$\,0.018 & 0.024 \\
        $128$  & $4$ & 0.892\,$\pm$\,0.034 & \textbf{0.984}\,$\pm$\,0.009 & \textbf{0.984}\,$\pm$\,0.008 & 0.953\,$\pm$\,0.025 & 0.960\,$\pm$\,0.021 & 0.034 \\
        $128$  & $5$ & 0.678\,$\pm$\,0.103 & \textbf{0.974}\,$\pm$\,0.022 & 0.968\,$\pm$\,0.019 & 0.930\,$\pm$\,0.022 & 0.933\,$\pm$\,0.021 & 0.111 \\
        \midrule
        \multicolumn{7}{@{}l}{\textit{Epilepsy} ($4$ classes, chance $25.00\%$)} & 0.024 \\
        \midrule
        $32$  & $2$ & \textbf{0.874}\,$\pm$\,0.056 & 0.853\,$\pm$\,0.076 & 0.810\,$\pm$\,0.133 & 0.793\,$\pm$\,0.076 & 0.864\,$\pm$\,0.074 & 0.032 \\
        $32$  & $3$ & \textbf{0.918}\,$\pm$\,0.020 & 0.852\,$\pm$\,0.101 & 0.873\,$\pm$\,0.058 & 0.830\,$\pm$\,0.053 & 0.900\,$\pm$\,0.050 & 0.032 \\
        $32$  & $4$ & 0.911\,$\pm$\,0.030 & 0.849\,$\pm$\,0.099 & 0.902\,$\pm$\,0.061 & 0.844\,$\pm$\,0.079 & \textbf{0.912}\,$\pm$\,0.031 & 0.031 \\
        $32$  & $5$ & 0.790\,$\pm$\,0.097 & 0.861\,$\pm$\,0.087 & 0.832\,$\pm$\,0.125 & 0.841\,$\pm$\,0.085 & \textbf{0.923}\,$\pm$\,0.012 & 0.043 \\
        $64$  & $2$ & \textbf{0.929}\,$\pm$\,0.038 & 0.881\,$\pm$\,0.089 & 0.883\,$\pm$\,0.083 & 0.855\,$\pm$\,0.070 & 0.920\,$\pm$\,0.042 & 0.027 \\
        $64$  & $3$ & \textbf{0.952}\,$\pm$\,0.008 & 0.912\,$\pm$\,0.052 & 0.901\,$\pm$\,0.079 & 0.890\,$\pm$\,0.048 & 0.938\,$\pm$\,0.045 & 0.023 \\
        $64$  & $4$ & \textbf{0.954}\,$\pm$\,0.006 & 0.933\,$\pm$\,0.022 & 0.921\,$\pm$\,0.045 & 0.898\,$\pm$\,0.031 & 0.948\,$\pm$\,0.025 & 0.020 \\
        $64$  & $5$ & 0.900\,$\pm$\,0.097 & 0.926\,$\pm$\,0.030 & 0.919\,$\pm$\,0.042 & 0.910\,$\pm$\,0.008 & \textbf{0.939}\,$\pm$\,0.038 & 0.013 \\
        $128$  & $2$ & \textbf{0.951}\,$\pm$\,0.007 & 0.903\,$\pm$\,0.077 & 0.892\,$\pm$\,0.070 & 0.869\,$\pm$\,0.080 & 0.938\,$\pm$\,0.054 & 0.030 \\
        $128$  & $3$ & \textbf{0.959}\,$\pm$\,0.004 & 0.933\,$\pm$\,0.059 & 0.926\,$\pm$\,0.045 & 0.925\,$\pm$\,0.007 & 0.957\,$\pm$\,0.023 & 0.015 \\
        $128$  & $4$ & 0.955\,$\pm$\,0.004 & 0.931\,$\pm$\,0.051 & 0.947\,$\pm$\,0.007 & 0.927\,$\pm$\,0.007 & \textbf{0.961}\,$\pm$\,0.004 & 0.013 \\
        $128$  & $5$ & 0.952\,$\pm$\,0.008 & 0.933\,$\pm$\,0.030 & 0.942\,$\pm$\,0.007 & 0.932\,$\pm$\,0.006 & \textbf{0.958}\,$\pm$\,0.005 & 0.010 \\
        \midrule
        \multicolumn{7}{@{}l}{\textit{RacketSports} ($4$ classes, chance $25.00\%$)} & 0.052 \\
        \midrule
        $32$  & $2$ & 0.684\,$\pm$\,0.041 & \textbf{0.735}\,$\pm$\,0.034 & 0.715\,$\pm$\,0.048 & 0.667\,$\pm$\,0.030 & 0.713\,$\pm$\,0.029 & 0.024 \\
        $32$  & $3$ & 0.540\,$\pm$\,0.046 & 0.662\,$\pm$\,0.078 & \textbf{0.687}\,$\pm$\,0.064 & 0.628\,$\pm$\,0.034 & 0.676\,$\pm$\,0.031 & 0.053 \\
        $32$  & $4$ & 0.508\,$\pm$\,0.028 & 0.610\,$\pm$\,0.056 & 0.605\,$\pm$\,0.039 & 0.592\,$\pm$\,0.025 & \textbf{0.642}\,$\pm$\,0.029 & 0.045 \\
        $32$  & $5$ & 0.523\,$\pm$\,0.027 & 0.558\,$\pm$\,0.038 & 0.577\,$\pm$\,0.045 & 0.542\,$\pm$\,0.030 & \textbf{0.588}\,$\pm$\,0.028 & 0.023 \\
        $64$  & $2$ & 0.743\,$\pm$\,0.018 & 0.791\,$\pm$\,0.026 & \textbf{0.798}\,$\pm$\,0.017 & 0.719\,$\pm$\,0.021 & 0.766\,$\pm$\,0.016 & 0.030 \\
        $64$  & $3$ & 0.638\,$\pm$\,0.066 & \textbf{0.780}\,$\pm$\,0.021 & 0.776\,$\pm$\,0.039 & 0.691\,$\pm$\,0.019 & 0.743\,$\pm$\,0.025 & 0.054 \\
        $64$  & $4$ & 0.518\,$\pm$\,0.016 & 0.729\,$\pm$\,0.035 & \textbf{0.745}\,$\pm$\,0.029 & 0.652\,$\pm$\,0.020 & 0.702\,$\pm$\,0.030 & 0.082 \\
        $64$  & $5$ & 0.533\,$\pm$\,0.021 & 0.646\,$\pm$\,0.068 & \textbf{0.657}\,$\pm$\,0.054 & 0.600\,$\pm$\,0.029 & 0.626\,$\pm$\,0.030 & 0.044 \\
        $128$  & $2$ & 0.774\,$\pm$\,0.015 & 0.818\,$\pm$\,0.050 & \textbf{0.824}\,$\pm$\,0.010 & 0.761\,$\pm$\,0.020 & 0.800\,$\pm$\,0.013 & 0.024 \\
        $128$  & $3$ & 0.724\,$\pm$\,0.013 & \textbf{0.828}\,$\pm$\,0.033 & 0.826\,$\pm$\,0.015 & 0.748\,$\pm$\,0.016 & 0.779\,$\pm$\,0.020 & 0.041 \\
        $128$  & $4$ & 0.515\,$\pm$\,0.019 & 0.804\,$\pm$\,0.017 & \textbf{0.812}\,$\pm$\,0.021 & 0.716\,$\pm$\,0.025 & 0.715\,$\pm$\,0.017 & 0.107 \\
        $128$  & $5$ & 0.519\,$\pm$\,0.026 & 0.759\,$\pm$\,0.022 & \textbf{0.769}\,$\pm$\,0.050 & 0.681\,$\pm$\,0.021 & 0.630\,$\pm$\,0.089 & 0.092 \\
        \bottomrule
    \end{tabular}%

\end{table}

\begin{table}[!htbp]
    \centering
    \footnotesize
    \caption{\textbf{UEA cell-level results (included datasets, part 2 of 2).} Continuation of \autoref{tab:App_C2_UEA_Cells}.}
    \label{tab:App_C2_UEA_Cells_Part2}
        \begin{tabular}{@{}cc rrrrr r@{}}
        \toprule
        width & depth & naive & $I_t$ default & $I_t^{\perp}$ enhanced & $U_t \!\sim\! \mathcal{N}(0,1)$ & $U_t \!\sim\! \mathcal{N}(\theta,1)$ & spread \\
        \midrule
        \multicolumn{7}{@{}l}{\textit{NATOPS} ($6$ classes, chance $16.67\%$)} & 0.044 \\
        \midrule
        $32$  & $2$ & 0.716\,$\pm$\,0.024 & 0.746\,$\pm$\,0.049 & 0.735\,$\pm$\,0.055 & 0.724\,$\pm$\,0.044 & \textbf{0.752}\,$\pm$\,0.031 & 0.013 \\
        $32$  & $3$ & 0.670\,$\pm$\,0.048 & 0.661\,$\pm$\,0.106 & 0.705\,$\pm$\,0.079 & 0.696\,$\pm$\,0.037 & \textbf{0.731}\,$\pm$\,0.039 & 0.025 \\
        $32$  & $4$ & 0.566\,$\pm$\,0.090 & 0.658\,$\pm$\,0.060 & 0.650\,$\pm$\,0.057 & 0.663\,$\pm$\,0.048 & \textbf{0.708}\,$\pm$\,0.031 & 0.046 \\
        $32$  & $5$ & 0.476\,$\pm$\,0.098 & 0.626\,$\pm$\,0.047 & 0.618\,$\pm$\,0.072 & 0.631\,$\pm$\,0.047 & \textbf{0.678}\,$\pm$\,0.030 & 0.068 \\
        $64$  & $2$ & 0.730\,$\pm$\,0.036 & 0.796\,$\pm$\,0.019 & 0.774\,$\pm$\,0.053 & 0.774\,$\pm$\,0.039 & \textbf{0.826}\,$\pm$\,0.022 & 0.031 \\
        $64$  & $3$ & 0.677\,$\pm$\,0.016 & 0.749\,$\pm$\,0.067 & 0.765\,$\pm$\,0.049 & 0.744\,$\pm$\,0.036 & \textbf{0.793}\,$\pm$\,0.026 & 0.038 \\
        $64$  & $4$ & 0.634\,$\pm$\,0.061 & \textbf{0.728}\,$\pm$\,0.031 & 0.707\,$\pm$\,0.049 & 0.704\,$\pm$\,0.015 & 0.724\,$\pm$\,0.022 & 0.034 \\
        $64$  & $5$ & 0.469\,$\pm$\,0.055 & 0.678\,$\pm$\,0.054 & 0.680\,$\pm$\,0.046 & 0.690\,$\pm$\,0.025 & \textbf{0.699}\,$\pm$\,0.021 & 0.087 \\
        $128$  & $2$ & 0.819\,$\pm$\,0.024 & 0.831\,$\pm$\,0.019 & 0.823\,$\pm$\,0.047 & 0.828\,$\pm$\,0.021 & \textbf{0.857}\,$\pm$\,0.035 & 0.013 \\
        $128$  & $3$ & 0.698\,$\pm$\,0.027 & 0.796\,$\pm$\,0.035 & 0.789\,$\pm$\,0.035 & 0.795\,$\pm$\,0.021 & \textbf{0.824}\,$\pm$\,0.022 & 0.043 \\
        $128$  & $4$ & 0.685\,$\pm$\,0.053 & 0.748\,$\pm$\,0.054 & 0.763\,$\pm$\,0.043 & 0.735\,$\pm$\,0.039 & \textbf{0.765}\,$\pm$\,0.029 & 0.029 \\
        $128$  & $5$ & 0.465\,$\pm$\,0.059 & 0.703\,$\pm$\,0.042 & \textbf{0.719}\,$\pm$\,0.029 & 0.691\,$\pm$\,0.019 & 0.707\,$\pm$\,0.024 & 0.096 \\
        \midrule
        \multicolumn{7}{@{}l}{\textit{UWaveGestureLibrary} ($8$ classes, chance $12.50\%$)} & 0.052 \\
        \midrule
        $32$  & $2$ & \textbf{0.720}\,$\pm$\,0.042 & 0.641\,$\pm$\,0.056 & 0.640\,$\pm$\,0.051 & 0.535\,$\pm$\,0.070 & 0.530\,$\pm$\,0.048 & 0.072 \\
        $32$  & $3$ & \textbf{0.758}\,$\pm$\,0.033 & 0.643\,$\pm$\,0.066 & 0.658\,$\pm$\,0.061 & 0.590\,$\pm$\,0.059 & 0.580\,$\pm$\,0.030 & 0.064 \\
        $32$  & $4$ & 0.627\,$\pm$\,0.076 & 0.628\,$\pm$\,0.066 & \textbf{0.633}\,$\pm$\,0.052 & 0.561\,$\pm$\,0.060 & 0.580\,$\pm$\,0.038 & 0.030 \\
        $32$  & $5$ & 0.340\,$\pm$\,0.102 & 0.580\,$\pm$\,0.060 & \textbf{0.592}\,$\pm$\,0.061 & 0.566\,$\pm$\,0.046 & 0.572\,$\pm$\,0.047 & 0.095 \\
        $64$  & $2$ & \textbf{0.796}\,$\pm$\,0.031 & 0.736\,$\pm$\,0.030 & 0.732\,$\pm$\,0.037 & 0.647\,$\pm$\,0.045 & 0.657\,$\pm$\,0.042 & 0.055 \\
        $64$  & $3$ & \textbf{0.822}\,$\pm$\,0.016 & 0.743\,$\pm$\,0.047 & 0.777\,$\pm$\,0.034 & 0.692\,$\pm$\,0.033 & 0.693\,$\pm$\,0.027 & 0.050 \\
        $64$  & $4$ & 0.735\,$\pm$\,0.053 & \textbf{0.738}\,$\pm$\,0.030 & \textbf{0.738}\,$\pm$\,0.035 & 0.701\,$\pm$\,0.035 & 0.708\,$\pm$\,0.043 & 0.016 \\
        $64$  & $5$ & 0.452\,$\pm$\,0.125 & 0.695\,$\pm$\,0.043 & \textbf{0.725}\,$\pm$\,0.025 & 0.697\,$\pm$\,0.027 & 0.697\,$\pm$\,0.023 & 0.101 \\
        $128$  & $2$ & \textbf{0.843}\,$\pm$\,0.023 & 0.795\,$\pm$\,0.038 & 0.804\,$\pm$\,0.025 & 0.703\,$\pm$\,0.025 & 0.734\,$\pm$\,0.029 & 0.050 \\
        $128$  & $3$ & \textbf{0.864}\,$\pm$\,0.010 & 0.809\,$\pm$\,0.027 & 0.812\,$\pm$\,0.016 & 0.762\,$\pm$\,0.022 & 0.789\,$\pm$\,0.018 & 0.034 \\
        $128$  & $4$ & \textbf{0.844}\,$\pm$\,0.013 & 0.796\,$\pm$\,0.021 & 0.793\,$\pm$\,0.027 & 0.775\,$\pm$\,0.024 & 0.787\,$\pm$\,0.011 & 0.024 \\
        $128$  & $5$ & 0.671\,$\pm$\,0.109 & 0.765\,$\pm$\,0.027 & \textbf{0.772}\,$\pm$\,0.015 & 0.767\,$\pm$\,0.018 & 0.758\,$\pm$\,0.027 & 0.038 \\
        \midrule
        \multicolumn{7}{@{}l}{\textit{ArticularyWordRecognition} ($25$ classes, chance $4.00\%$)} & 0.070 \\
        \midrule
        $32$  & $2$ & \textbf{0.874}\,$\pm$\,0.033 & 0.778\,$\pm$\,0.053 & 0.804\,$\pm$\,0.035 & 0.828\,$\pm$\,0.035 & 0.866\,$\pm$\,0.026 & 0.036 \\
        $32$  & $3$ & 0.842\,$\pm$\,0.022 & 0.780\,$\pm$\,0.045 & 0.805\,$\pm$\,0.050 & 0.838\,$\pm$\,0.036 & \textbf{0.870}\,$\pm$\,0.024 & 0.031 \\
        $32$  & $4$ & 0.656\,$\pm$\,0.062 & 0.754\,$\pm$\,0.051 & 0.773\,$\pm$\,0.034 & 0.831\,$\pm$\,0.026 & \textbf{0.841}\,$\pm$\,0.024 & 0.066 \\
        $32$  & $5$ & 0.242\,$\pm$\,0.068 & 0.690\,$\pm$\,0.038 & 0.734\,$\pm$\,0.036 & \textbf{0.801}\,$\pm$\,0.041 & 0.781\,$\pm$\,0.044 & 0.207 \\
        $64$  & $2$ & \textbf{0.940}\,$\pm$\,0.016 & 0.903\,$\pm$\,0.030 & 0.901\,$\pm$\,0.035 & 0.914\,$\pm$\,0.020 & 0.939\,$\pm$\,0.018 & 0.017 \\
        $64$  & $3$ & 0.909\,$\pm$\,0.015 & 0.911\,$\pm$\,0.033 & 0.911\,$\pm$\,0.034 & 0.920\,$\pm$\,0.017 & \textbf{0.945}\,$\pm$\,0.015 & 0.013 \\
        $64$  & $4$ & 0.798\,$\pm$\,0.049 & 0.889\,$\pm$\,0.029 & 0.914\,$\pm$\,0.017 & 0.921\,$\pm$\,0.013 & \textbf{0.928}\,$\pm$\,0.014 & 0.048 \\
        $64$  & $5$ & 0.370\,$\pm$\,0.140 & 0.857\,$\pm$\,0.027 & 0.871\,$\pm$\,0.033 & \textbf{0.900}\,$\pm$\,0.012 & 0.891\,$\pm$\,0.016 & 0.204 \\
        $128$  & $2$ & 0.969\,$\pm$\,0.005 & 0.955\,$\pm$\,0.017 & 0.963\,$\pm$\,0.010 & 0.954\,$\pm$\,0.012 & \textbf{0.972}\,$\pm$\,0.006 & 0.007 \\
        $128$  & $3$ & 0.939\,$\pm$\,0.011 & 0.959\,$\pm$\,0.011 & 0.963\,$\pm$\,0.007 & 0.958\,$\pm$\,0.007 & \textbf{0.967}\,$\pm$\,0.007 & 0.010 \\
        $128$  & $4$ & 0.888\,$\pm$\,0.017 & 0.939\,$\pm$\,0.019 & \textbf{0.947}\,$\pm$\,0.010 & 0.941\,$\pm$\,0.012 & \textbf{0.947}\,$\pm$\,0.012 & 0.022 \\
        $128$  & $5$ & 0.485\,$\pm$\,0.135 & 0.922\,$\pm$\,0.020 & \textbf{0.929}\,$\pm$\,0.013 & 0.925\,$\pm$\,0.015 & 0.922\,$\pm$\,0.012 & 0.176 \\
        \midrule
        \multicolumn{7}{@{}l}{\textit{LSST} ($14$ classes, chance $7.14\%$)} & 0.041 \\
        \midrule
        $32$  & $2$ & 0.222\,$\pm$\,0.015 & 0.231\,$\pm$\,0.047 & 0.236\,$\pm$\,0.049 & \textbf{0.242}\,$\pm$\,0.042 & 0.214\,$\pm$\,0.021 & 0.010 \\
        $32$  & $3$ & 0.200\,$\pm$\,0.012 & 0.209\,$\pm$\,0.023 & 0.225\,$\pm$\,0.046 & 0.169\,$\pm$\,0.023 & \textbf{0.289}\,$\pm$\,0.052 & 0.040 \\
        $32$  & $4$ & 0.195\,$\pm$\,0.010 & 0.189\,$\pm$\,0.027 & 0.184\,$\pm$\,0.016 & 0.158\,$\pm$\,0.002 & \textbf{0.340}\,$\pm$\,0.003 & 0.065 \\
        $32$  & $5$ & 0.188\,$\pm$\,0.009 & 0.175\,$\pm$\,0.025 & 0.173\,$\pm$\,0.016 & 0.158\,$\pm$\,0.005 & \textbf{0.336}\,$\pm$\,0.011 & 0.066 \\
        $64$  & $2$ & 0.233\,$\pm$\,0.012 & 0.236\,$\pm$\,0.038 & 0.242\,$\pm$\,0.036 & \textbf{0.258}\,$\pm$\,0.059 & 0.214\,$\pm$\,0.012 & 0.014 \\
        $64$  & $3$ & 0.201\,$\pm$\,0.013 & 0.207\,$\pm$\,0.024 & 0.203\,$\pm$\,0.024 & 0.187\,$\pm$\,0.020 & \textbf{0.258}\,$\pm$\,0.050 & 0.024 \\
        $64$  & $4$ & 0.193\,$\pm$\,0.007 & 0.174\,$\pm$\,0.013 & 0.177\,$\pm$\,0.013 & 0.180\,$\pm$\,0.026 & \textbf{0.340}\,$\pm$\,0.014 & 0.064 \\
        $64$  & $5$ & 0.199\,$\pm$\,0.022 & 0.168\,$\pm$\,0.012 & 0.168\,$\pm$\,0.013 & 0.165\,$\pm$\,0.012 & \textbf{0.343}\,$\pm$\,0.003 & 0.068 \\
        $128$  & $2$ & 0.239\,$\pm$\,0.019 & 0.237\,$\pm$\,0.022 & \textbf{0.253}\,$\pm$\,0.044 & 0.242\,$\pm$\,0.044 & 0.209\,$\pm$\,0.011 & 0.015 \\
        $128$  & $3$ & 0.212\,$\pm$\,0.032 & 0.188\,$\pm$\,0.020 & 0.196\,$\pm$\,0.040 & 0.189\,$\pm$\,0.036 & \textbf{0.219}\,$\pm$\,0.027 & 0.013 \\
        $128$  & $4$ & 0.203\,$\pm$\,0.036 & 0.182\,$\pm$\,0.010 & 0.182\,$\pm$\,0.014 & 0.181\,$\pm$\,0.018 & \textbf{0.339}\,$\pm$\,0.022 & 0.061 \\
        $128$  & $5$ & 0.204\,$\pm$\,0.024 & 0.168\,$\pm$\,0.006 & 0.170\,$\pm$\,0.022 & 0.186\,$\pm$\,0.040 & \textbf{0.318}\,$\pm$\,0.054 & 0.056 \\
        \bottomrule
    \end{tabular}%

\end{table}

\begin{table}[!htbp]
    \centering
    \footnotesize
    \caption{\textbf{UEA cell-level results (excluded datasets, part 1 of 2).} Per-cell test-set accuracy on the five UEA datasets excluded from the main paper, on which the configurations are indiscriminative. A dataset is excluded when every configuration's mean over its cells lies within $0.10$ of the chance baseline or when the spread of its dataset row stays below $0.02$. The spread column gives the standard deviation across the five configuration means of each cell and its mean over the cells in the dataset rows. Cell values are mean $\pm$ standard deviation across $20$ seeds. Metrics presented are those computed across the last 10\% of evaluation data. A centered star ($\ast$) in the width column marks a cell in which no configuration exceeds the chance baseline.}
    \label{tab:App_C2_UEA_Cells_Excluded}
        \begin{tabular}{@{}cc rrrrr r@{}}
        \toprule
        width & depth & naive & $I_t$ default & $I_t^{\perp}$ enhanced & $U_t \!\sim\! \mathcal{N}(0,1)$ & $U_t \!\sim\! \mathcal{N}(\theta,1)$ & spread \\
        \midrule
        \multicolumn{7}{@{}l}{\textit{AtrialFibrillation} ($3$ classes, chance $33.33\%$)} & 0.013 \\
        \midrule
        $\ast$\,$32$  & $2$ & 0.311\,$\pm$\,0.043 & 0.325\,$\pm$\,0.022 & 0.328\,$\pm$\,0.021 & 0.326\,$\pm$\,0.016 & 0.286\,$\pm$\,0.044 & 0.016 \\
        $\ast$\,$32$  & $3$ & 0.331\,$\pm$\,0.008 & 0.330\,$\pm$\,0.015 & 0.327\,$\pm$\,0.021 & 0.329\,$\pm$\,0.011 & 0.288\,$\pm$\,0.038 & 0.017 \\
        $\ast$\,$32$  & $4$ & 0.329\,$\pm$\,0.013 & 0.313\,$\pm$\,0.042 & 0.318\,$\pm$\,0.035 & 0.323\,$\pm$\,0.020 & 0.276\,$\pm$\,0.026 & 0.019 \\
        $\ast$\,$32$  & $5$ & 0.323\,$\pm$\,0.024 & 0.327\,$\pm$\,0.012 & 0.325\,$\pm$\,0.021 & 0.309\,$\pm$\,0.030 & 0.305\,$\pm$\,0.040 & 0.009 \\
        $64$  & $2$ & 0.329\,$\pm$\,0.013 & 0.333\,$\pm$\,0.000 & 0.333\,$\pm$\,0.000 & 0.333\,$\pm$\,0.000 & 0.316\,$\pm$\,0.021 & 0.007 \\
        $64$  & $3$ & 0.333\,$\pm$\,0.000 & 0.333\,$\pm$\,0.000 & 0.327\,$\pm$\,0.030 & 0.333\,$\pm$\,0.000 & 0.309\,$\pm$\,0.025 & 0.009 \\
        $64$  & $4$ & 0.333\,$\pm$\,0.000 & 0.317\,$\pm$\,0.036 & 0.313\,$\pm$\,0.038 & 0.333\,$\pm$\,0.000 & 0.295\,$\pm$\,0.034 & 0.014 \\
        $64$  & $5$ & 0.327\,$\pm$\,0.021 & 0.301\,$\pm$\,0.048 & 0.322\,$\pm$\,0.032 & 0.333\,$\pm$\,0.000 & 0.286\,$\pm$\,0.026 & 0.018 \\
        $128$  & $2$ & 0.333\,$\pm$\,0.000 & 0.333\,$\pm$\,0.000 & 0.333\,$\pm$\,0.000 & 0.333\,$\pm$\,0.000 & 0.331\,$\pm$\,0.007 & 0.001 \\
        $128$  & $3$ & 0.333\,$\pm$\,0.000 & 0.317\,$\pm$\,0.029 & 0.334\,$\pm$\,0.018 & 0.333\,$\pm$\,0.000 & 0.325\,$\pm$\,0.014 & 0.007 \\
        $128$  & $4$ & 0.332\,$\pm$\,0.004 & 0.297\,$\pm$\,0.046 & 0.293\,$\pm$\,0.049 & 0.333\,$\pm$\,0.000 & 0.319\,$\pm$\,0.017 & 0.017 \\
        $128$  & $5$ & 0.330\,$\pm$\,0.007 & 0.279\,$\pm$\,0.045 & 0.288\,$\pm$\,0.041 & 0.333\,$\pm$\,0.000 & 0.316\,$\pm$\,0.019 & 0.022 \\
        \midrule
        \multicolumn{7}{@{}l}{\textit{FingerMovements} ($2$ classes, chance $50.00\%$)} & 0.007 \\
        \midrule
        $32$  & $2$ & 0.525\,$\pm$\,0.018 & 0.490\,$\pm$\,0.027 & 0.496\,$\pm$\,0.020 & 0.495\,$\pm$\,0.020 & 0.504\,$\pm$\,0.026 & 0.012 \\
        $32$  & $3$ & 0.517\,$\pm$\,0.020 & 0.501\,$\pm$\,0.027 & 0.495\,$\pm$\,0.026 & 0.498\,$\pm$\,0.018 & 0.489\,$\pm$\,0.020 & 0.009 \\
        $32$  & $4$ & 0.503\,$\pm$\,0.014 & 0.490\,$\pm$\,0.021 & 0.500\,$\pm$\,0.023 & 0.485\,$\pm$\,0.019 & 0.495\,$\pm$\,0.023 & 0.007 \\
        $32$  & $5$ & 0.498\,$\pm$\,0.018 & 0.501\,$\pm$\,0.026 & 0.494\,$\pm$\,0.025 & 0.489\,$\pm$\,0.018 & 0.497\,$\pm$\,0.023 & 0.004 \\
        $64$  & $2$ & 0.518\,$\pm$\,0.015 & 0.508\,$\pm$\,0.022 & 0.512\,$\pm$\,0.018 & 0.523\,$\pm$\,0.015 & 0.530\,$\pm$\,0.026 & 0.008 \\
        $64$  & $3$ & 0.515\,$\pm$\,0.018 & 0.509\,$\pm$\,0.016 & 0.513\,$\pm$\,0.023 & 0.517\,$\pm$\,0.015 & 0.518\,$\pm$\,0.017 & 0.003 \\
        $64$  & $4$ & 0.521\,$\pm$\,0.019 & 0.506\,$\pm$\,0.025 & 0.507\,$\pm$\,0.022 & 0.513\,$\pm$\,0.022 & 0.510\,$\pm$\,0.018 & 0.005 \\
        $64$  & $5$ & 0.502\,$\pm$\,0.019 & 0.504\,$\pm$\,0.021 & 0.498\,$\pm$\,0.025 & 0.500\,$\pm$\,0.017 & 0.492\,$\pm$\,0.016 & 0.004 \\
        $128$  & $2$ & 0.511\,$\pm$\,0.017 & 0.520\,$\pm$\,0.021 & 0.527\,$\pm$\,0.016 & 0.528\,$\pm$\,0.013 & 0.539\,$\pm$\,0.014 & 0.009 \\
        $128$  & $3$ & 0.517\,$\pm$\,0.021 & 0.519\,$\pm$\,0.018 & 0.522\,$\pm$\,0.018 & 0.521\,$\pm$\,0.015 & 0.528\,$\pm$\,0.015 & 0.004 \\
        $128$  & $4$ & 0.514\,$\pm$\,0.013 & 0.516\,$\pm$\,0.022 & 0.518\,$\pm$\,0.020 & 0.520\,$\pm$\,0.019 & 0.503\,$\pm$\,0.017 & 0.006 \\
        $128$  & $5$ & 0.498\,$\pm$\,0.020 & 0.506\,$\pm$\,0.025 & 0.505\,$\pm$\,0.022 & 0.513\,$\pm$\,0.018 & 0.492\,$\pm$\,0.010 & 0.007 \\
        \midrule
        \multicolumn{7}{@{}l}{\textit{Handwriting} ($26$ classes, chance $3.85\%$)} & 0.022 \\
        \midrule
        $32$  & $2$ & 0.047\,$\pm$\,0.010 & 0.054\,$\pm$\,0.013 & 0.066\,$\pm$\,0.012 & 0.042\,$\pm$\,0.006 & 0.048\,$\pm$\,0.008 & 0.008 \\
        $32$  & $3$ & 0.040\,$\pm$\,0.005 & 0.063\,$\pm$\,0.014 & 0.066\,$\pm$\,0.025 & 0.041\,$\pm$\,0.004 & 0.046\,$\pm$\,0.007 & 0.011 \\
        $32$  & $4$ & 0.040\,$\pm$\,0.010 & 0.058\,$\pm$\,0.021 & 0.051\,$\pm$\,0.015 & 0.042\,$\pm$\,0.005 & 0.042\,$\pm$\,0.006 & 0.007 \\
        $32$  & $5$ & 0.040\,$\pm$\,0.004 & 0.048\,$\pm$\,0.017 & 0.045\,$\pm$\,0.011 & 0.041\,$\pm$\,0.004 & 0.042\,$\pm$\,0.004 & 0.003 \\
        $64$  & $2$ & 0.079\,$\pm$\,0.017 & 0.104\,$\pm$\,0.017 & 0.096\,$\pm$\,0.013 & 0.041\,$\pm$\,0.008 & 0.064\,$\pm$\,0.012 & 0.023 \\
        $64$  & $3$ & 0.071\,$\pm$\,0.018 & 0.103\,$\pm$\,0.026 & 0.110\,$\pm$\,0.016 & 0.039\,$\pm$\,0.003 & 0.069\,$\pm$\,0.014 & 0.026 \\
        $64$  & $4$ & 0.047\,$\pm$\,0.009 & 0.089\,$\pm$\,0.029 & 0.093\,$\pm$\,0.027 & 0.038\,$\pm$\,0.001 & 0.053\,$\pm$\,0.011 & 0.023 \\
        $64$  & $5$ & 0.038\,$\pm$\,0.004 & 0.055\,$\pm$\,0.022 & 0.067\,$\pm$\,0.026 & 0.039\,$\pm$\,0.002 & 0.040\,$\pm$\,0.006 & 0.011 \\
        $128$  & $2$ & 0.117\,$\pm$\,0.011 & 0.147\,$\pm$\,0.015 & 0.150\,$\pm$\,0.014 & 0.056\,$\pm$\,0.013 & 0.106\,$\pm$\,0.013 & 0.034 \\
        $128$  & $3$ & 0.096\,$\pm$\,0.014 & 0.174\,$\pm$\,0.017 & 0.180\,$\pm$\,0.011 & 0.050\,$\pm$\,0.009 & 0.109\,$\pm$\,0.013 & 0.049 \\
        $128$  & $4$ & 0.074\,$\pm$\,0.013 & 0.144\,$\pm$\,0.014 & 0.147\,$\pm$\,0.010 & 0.040\,$\pm$\,0.004 & 0.077\,$\pm$\,0.020 & 0.042 \\
        $128$  & $5$ & 0.051\,$\pm$\,0.011 & 0.097\,$\pm$\,0.019 & 0.093\,$\pm$\,0.023 & 0.038\,$\pm$\,0.000 & 0.040\,$\pm$\,0.004 & 0.026 \\
        \bottomrule
    \end{tabular}%

\end{table}

\begin{table}[!htbp]
    \centering
    \footnotesize
    \caption{\textbf{UEA cell-level results (excluded datasets, part 2 of 2).} Continuation of \autoref{tab:App_C2_UEA_Cells_Excluded}.}
    \label{tab:App_C2_UEA_Cells_Excluded_Part2}
        \begin{tabular}{@{}cc rrrrr r@{}}
        \toprule
        width & depth & naive & $I_t$ default & $I_t^{\perp}$ enhanced & $U_t \!\sim\! \mathcal{N}(0,1)$ & $U_t \!\sim\! \mathcal{N}(\theta,1)$ & spread \\
        \midrule
        \multicolumn{7}{@{}l}{\textit{Heartbeat} ($2$ classes, chance $50.00\%$)} & 0.007 \\
        \midrule
        $32$  & $2$ & 0.756\,$\pm$\,0.009 & 0.763\,$\pm$\,0.016 & 0.761\,$\pm$\,0.015 & 0.762\,$\pm$\,0.018 & 0.767\,$\pm$\,0.021 & 0.004 \\
        $32$  & $3$ & 0.740\,$\pm$\,0.017 & 0.748\,$\pm$\,0.016 & 0.763\,$\pm$\,0.016 & 0.763\,$\pm$\,0.012 & 0.758\,$\pm$\,0.025 & 0.009 \\
        $32$  & $4$ & 0.734\,$\pm$\,0.014 & 0.743\,$\pm$\,0.025 & 0.752\,$\pm$\,0.023 & 0.762\,$\pm$\,0.014 & 0.749\,$\pm$\,0.019 & 0.009 \\
        $32$  & $5$ & 0.736\,$\pm$\,0.014 & 0.744\,$\pm$\,0.017 & 0.739\,$\pm$\,0.017 & 0.748\,$\pm$\,0.018 & 0.735\,$\pm$\,0.016 & 0.005 \\
        $64$  & $2$ & 0.732\,$\pm$\,0.013 & 0.749\,$\pm$\,0.014 & 0.754\,$\pm$\,0.014 & 0.762\,$\pm$\,0.011 & 0.751\,$\pm$\,0.025 & 0.010 \\
        $64$  & $3$ & 0.727\,$\pm$\,0.014 & 0.737\,$\pm$\,0.016 & 0.742\,$\pm$\,0.017 & 0.736\,$\pm$\,0.018 & 0.743\,$\pm$\,0.025 & 0.006 \\
        $64$  & $4$ & 0.730\,$\pm$\,0.017 & 0.738\,$\pm$\,0.019 & 0.742\,$\pm$\,0.016 & 0.736\,$\pm$\,0.016 & 0.733\,$\pm$\,0.020 & 0.004 \\
        $64$  & $5$ & 0.725\,$\pm$\,0.014 & 0.735\,$\pm$\,0.017 & 0.743\,$\pm$\,0.024 & 0.728\,$\pm$\,0.012 & 0.733\,$\pm$\,0.017 & 0.006 \\
        $128$  & $2$ & 0.733\,$\pm$\,0.011 & 0.742\,$\pm$\,0.014 & 0.738\,$\pm$\,0.012 & 0.726\,$\pm$\,0.010 & 0.726\,$\pm$\,0.013 & 0.006 \\
        $128$  & $3$ & 0.735\,$\pm$\,0.015 & 0.737\,$\pm$\,0.012 & 0.736\,$\pm$\,0.012 & 0.724\,$\pm$\,0.011 & 0.727\,$\pm$\,0.016 & 0.005 \\
        $128$  & $4$ & 0.729\,$\pm$\,0.017 & 0.739\,$\pm$\,0.014 & 0.739\,$\pm$\,0.019 & 0.722\,$\pm$\,0.010 & 0.726\,$\pm$\,0.013 & 0.007 \\
        $128$  & $5$ & 0.713\,$\pm$\,0.019 & 0.736\,$\pm$\,0.020 & 0.734\,$\pm$\,0.016 & 0.724\,$\pm$\,0.007 & 0.722\,$\pm$\,0.000 & 0.008 \\
        \midrule
        \multicolumn{7}{@{}l}{\textit{SelfRegulationSCP1} ($2$ classes, chance $50.00\%$)} & 0.004 \\
        \midrule
        $32$  & $2$ & 0.771\,$\pm$\,0.007 & 0.774\,$\pm$\,0.007 & 0.776\,$\pm$\,0.006 & 0.776\,$\pm$\,0.006 & 0.775\,$\pm$\,0.007 & 0.002 \\
        $32$  & $3$ & 0.774\,$\pm$\,0.011 & 0.777\,$\pm$\,0.012 & 0.778\,$\pm$\,0.011 & 0.774\,$\pm$\,0.007 & 0.775\,$\pm$\,0.009 & 0.002 \\
        $32$  & $4$ & 0.771\,$\pm$\,0.015 & 0.770\,$\pm$\,0.020 & 0.776\,$\pm$\,0.010 & 0.770\,$\pm$\,0.006 & 0.774\,$\pm$\,0.007 & 0.002 \\
        $32$  & $5$ & 0.784\,$\pm$\,0.014 & 0.770\,$\pm$\,0.023 & 0.776\,$\pm$\,0.016 & 0.774\,$\pm$\,0.010 & 0.772\,$\pm$\,0.010 & 0.005 \\
        $64$  & $2$ & 0.773\,$\pm$\,0.010 & 0.773\,$\pm$\,0.011 & 0.778\,$\pm$\,0.009 & 0.780\,$\pm$\,0.005 & 0.777\,$\pm$\,0.008 & 0.003 \\
        $64$  & $3$ & 0.774\,$\pm$\,0.010 & 0.769\,$\pm$\,0.021 & 0.773\,$\pm$\,0.018 & 0.779\,$\pm$\,0.009 & 0.777\,$\pm$\,0.007 & 0.003 \\
        $64$  & $4$ & 0.772\,$\pm$\,0.018 & 0.758\,$\pm$\,0.034 & 0.774\,$\pm$\,0.017 & 0.776\,$\pm$\,0.014 & 0.777\,$\pm$\,0.008 & 0.007 \\
        $64$  & $5$ & 0.770\,$\pm$\,0.025 & 0.765\,$\pm$\,0.031 & 0.770\,$\pm$\,0.027 & 0.773\,$\pm$\,0.015 & 0.774\,$\pm$\,0.012 & 0.003 \\
        $128$  & $2$ & 0.767\,$\pm$\,0.015 & 0.771\,$\pm$\,0.016 & 0.769\,$\pm$\,0.012 & 0.780\,$\pm$\,0.007 & 0.775\,$\pm$\,0.013 & 0.005 \\
        $128$  & $3$ & 0.763\,$\pm$\,0.021 & 0.766\,$\pm$\,0.014 & 0.774\,$\pm$\,0.013 & 0.781\,$\pm$\,0.009 & 0.774\,$\pm$\,0.010 & 0.006 \\
        $128$  & $4$ & 0.764\,$\pm$\,0.020 & 0.769\,$\pm$\,0.018 & 0.778\,$\pm$\,0.013 & 0.781\,$\pm$\,0.007 & 0.775\,$\pm$\,0.006 & 0.006 \\
        $128$  & $5$ & 0.777\,$\pm$\,0.020 & 0.775\,$\pm$\,0.017 & 0.778\,$\pm$\,0.011 & 0.779\,$\pm$\,0.010 & 0.767\,$\pm$\,0.013 & 0.004 \\
        \bottomrule
    \end{tabular}%

\end{table}

\subsubsection{Neuromorphic classification}
\label{subsubsec:App_C2_Neuromorphic}

\autoref{tab:App_C2_Neuromorphic_Cells} reports cell-level test-set accuracy across the architectural sweep grid for the three neuromorphic (SHD, DVS Gesture and ECG) datasets. Each cell value is the mean and standard deviation of the test-set accuracy across the twenty random seeds, for each of the five initialization configurations.

\begin{table}[!htbp]
    \centering
    \footnotesize
    \caption{\textbf{Neuromorphic cell-level results.} Per-cell test-set accuracy on SHD, DVS Gesture, and ECG, broken out by width, depth, and initialization configuration. Cell values are mean $\pm$ standard deviation across $20$ seeds. Metrics presented are those computed across the last 10\% of evaluation data.}
    \label{tab:App_C2_Neuromorphic_Cells}
    \resizebox{\linewidth}{!}{%
        \begin{tabular}{@{}cc rrrrr@{}}
        \toprule
        width & depth & naive & $I_t$ default & $I_t^{\perp}$ enhanced & $U_t \!\sim\! \mathcal{N}(0,1)$ & $U_t \!\sim\! \mathcal{N}(\theta,1)$ \\
        \midrule
        \multicolumn{7}{@{}l}{\textit{SHD} ($20$ classes, chance $5.00\%$)} \\
        \midrule
        $32$  & $2$ & 65.19\,$\pm$\,1.85 & 66.62\,$\pm$\,2.19 & \textbf{66.81}\,$\pm$\,2.51 & 60.57\,$\pm$\,2.43 & 65.85\,$\pm$\,1.75 \\
        $32$  & $3$ & 54.83\,$\pm$\,3.90 & 62.62\,$\pm$\,2.83 & 63.78\,$\pm$\,2.40 & 59.57\,$\pm$\,1.99 & \textbf{68.84}\,$\pm$\,1.23 \\
        $32$  & $4$ & 40.38\,$\pm$\,3.99 & 55.09\,$\pm$\,3.47 & 57.34\,$\pm$\,2.05 & 53.66\,$\pm$\,2.99 & \textbf{63.99}\,$\pm$\,2.32 \\
        $32$  & $5$ & 32.49\,$\pm$\,7.71 & 49.35\,$\pm$\,3.19 & 49.03\,$\pm$\,3.22 & 48.42\,$\pm$\,2.87 & \textbf{54.84}\,$\pm$\,3.13 \\
        $64$  & $2$ & 71.96\,$\pm$\,1.40 & 72.45\,$\pm$\,1.48 & 72.27\,$\pm$\,0.97 & 67.91\,$\pm$\,1.64 & \textbf{73.20}\,$\pm$\,1.70 \\
        $64$  & $3$ & 68.05\,$\pm$\,1.89 & 72.30\,$\pm$\,2.04 & 72.36\,$\pm$\,1.31 & 71.12\,$\pm$\,1.91 & \textbf{75.93}\,$\pm$\,1.48 \\
        $64$  & $4$ & 58.29\,$\pm$\,2.81 & 67.37\,$\pm$\,1.97 & 67.56\,$\pm$\,1.62 & 66.43\,$\pm$\,2.47 & \textbf{74.17}\,$\pm$\,1.71 \\
        $64$  & $5$ & 53.23\,$\pm$\,2.80 & 60.60\,$\pm$\,1.78 & 60.39\,$\pm$\,2.36 & 58.37\,$\pm$\,2.24 & \textbf{65.69}\,$\pm$\,2.64 \\
        $128$  & $2$ & 76.21\,$\pm$\,1.16 & 76.73\,$\pm$\,1.14 & 76.33\,$\pm$\,1.12 & 73.39\,$\pm$\,0.97 & \textbf{77.96}\,$\pm$\,1.06 \\
        $128$  & $3$ & 76.33\,$\pm$\,1.33 & 78.13\,$\pm$\,0.99 & 78.36\,$\pm$\,1.00 & 77.83\,$\pm$\,1.30 & \textbf{80.60}\,$\pm$\,1.06 \\
        $128$  & $4$ & 70.24\,$\pm$\,2.25 & 75.17\,$\pm$\,1.94 & 74.74\,$\pm$\,2.08 & 74.82\,$\pm$\,1.36 & \textbf{79.35}\,$\pm$\,1.67 \\
        $128$  & $5$ & 66.12\,$\pm$\,2.42 & 70.06\,$\pm$\,1.87 & 68.39\,$\pm$\,2.32 & 69.12\,$\pm$\,1.30 & \textbf{75.46}\,$\pm$\,2.08 \\
        \midrule
        \multicolumn{7}{@{}l}{\textit{DVS Gesture} ($11$ classes, chance $9.09\%$)} \\
        \midrule
        $32$  & $2$ & 62.55\,$\pm$\,1.23 & 65.34\,$\pm$\,2.05 & 66.96\,$\pm$\,1.33 & 64.22\,$\pm$\,1.36 & \textbf{75.77}\,$\pm$\,2.14 \\
        $32$  & $3$ & 58.90\,$\pm$\,4.33 & 65.28\,$\pm$\,1.99 & 65.35\,$\pm$\,1.33 & 63.20\,$\pm$\,1.15 & \textbf{67.00}\,$\pm$\,2.08 \\
        $32$  & $4$ & 48.91\,$\pm$\,4.84 & 61.81\,$\pm$\,2.26 & 63.98\,$\pm$\,2.64 & 62.24\,$\pm$\,1.37 & \textbf{65.06}\,$\pm$\,1.33 \\
        $32$  & $5$ & 41.19\,$\pm$\,3.32 & 60.14\,$\pm$\,3.36 & 59.47\,$\pm$\,2.86 & 60.52\,$\pm$\,1.52 & \textbf{64.00}\,$\pm$\,1.75 \\
        $64$  & $2$ & 64.31\,$\pm$\,1.23 & 69.53\,$\pm$\,1.89 & 69.92\,$\pm$\,1.53 & 66.08\,$\pm$\,1.20 & \textbf{81.90}\,$\pm$\,1.58 \\
        $64$  & $3$ & 62.14\,$\pm$\,2.38 & 66.58\,$\pm$\,2.72 & 67.10\,$\pm$\,1.05 & 63.98\,$\pm$\,1.12 & \textbf{68.93}\,$\pm$\,1.72 \\
        $64$  & $4$ & 56.54\,$\pm$\,4.41 & 65.33\,$\pm$\,1.89 & 65.89\,$\pm$\,1.78 & 63.75\,$\pm$\,1.17 & \textbf{67.76}\,$\pm$\,1.39 \\
        $64$  & $5$ & 50.11\,$\pm$\,6.26 & 63.88\,$\pm$\,1.76 & 64.63\,$\pm$\,1.97 & 63.10\,$\pm$\,1.37 & \textbf{65.75}\,$\pm$\,2.03 \\
        $128$  & $2$ & 66.18\,$\pm$\,1.47 & 75.99\,$\pm$\,2.16 & 75.33\,$\pm$\,2.09 & 67.97\,$\pm$\,1.48 & \textbf{84.25}\,$\pm$\,0.63 \\
        $128$  & $3$ & 65.48\,$\pm$\,1.24 & 69.01\,$\pm$\,1.27 & 69.25\,$\pm$\,1.61 & 66.02\,$\pm$\,0.97 & \textbf{71.89}\,$\pm$\,1.72 \\
        $128$  & $4$ & 60.01\,$\pm$\,4.08 & 67.89\,$\pm$\,1.07 & 68.39\,$\pm$\,1.55 & 64.78\,$\pm$\,1.09 & \textbf{68.58}\,$\pm$\,1.38 \\
        $128$  & $5$ & 56.39\,$\pm$\,4.03 & 66.54\,$\pm$\,1.72 & 66.86\,$\pm$\,1.35 & 65.52\,$\pm$\,1.02 & \textbf{66.94}\,$\pm$\,1.47 \\
        \midrule
        \multicolumn{7}{@{}l}{\textit{ECG} ($6$ classes, chance $16.67\%$)} \\
        \midrule
        $32$  & $2$ & 69.36\,$\pm$\,1.02 & 68.88\,$\pm$\,0.91 & 69.04\,$\pm$\,0.83 & 67.20\,$\pm$\,0.79 & \textbf{69.69}\,$\pm$\,0.97 \\
        $32$  & $3$ & 72.78\,$\pm$\,0.86 & 73.70\,$\pm$\,0.75 & \textbf{73.74}\,$\pm$\,0.93 & 70.68\,$\pm$\,0.97 & 73.59\,$\pm$\,0.94 \\
        $32$  & $4$ & 72.78\,$\pm$\,1.67 & 75.57\,$\pm$\,0.96 & 75.47\,$\pm$\,0.84 & 71.86\,$\pm$\,0.64 & \textbf{75.90}\,$\pm$\,0.60 \\
        $32$  & $5$ & 70.27\,$\pm$\,1.83 & 76.01\,$\pm$\,0.69 & 75.62\,$\pm$\,0.79 & 72.62\,$\pm$\,0.76 & \textbf{76.67}\,$\pm$\,0.64 \\
        $64$  & $2$ & 73.91\,$\pm$\,0.61 & \textbf{74.26}\,$\pm$\,0.39 & 74.21\,$\pm$\,0.50 & 71.76\,$\pm$\,0.32 & 73.73\,$\pm$\,0.40 \\
        $64$  & $3$ & 77.63\,$\pm$\,0.46 & \textbf{78.07}\,$\pm$\,0.42 & 78.01\,$\pm$\,0.37 & 75.84\,$\pm$\,0.30 & 77.48\,$\pm$\,0.41 \\
        $64$  & $4$ & 79.22\,$\pm$\,0.51 & \textbf{79.89}\,$\pm$\,0.46 & 79.67\,$\pm$\,0.36 & 77.77\,$\pm$\,0.39 & 79.62\,$\pm$\,0.37 \\
        $64$  & $5$ & 78.70\,$\pm$\,0.85 & 80.40\,$\pm$\,0.30 & 80.14\,$\pm$\,0.41 & 78.70\,$\pm$\,0.41 & \textbf{80.60}\,$\pm$\,0.37 \\
        $128$  & $2$ & 77.09\,$\pm$\,0.20 & \textbf{77.57}\,$\pm$\,0.19 & 77.53\,$\pm$\,0.29 & 75.05\,$\pm$\,0.27 & 75.97\,$\pm$\,0.27 \\
        $128$  & $3$ & 80.72\,$\pm$\,0.26 & \textbf{80.98}\,$\pm$\,0.31 & 80.82\,$\pm$\,0.27 & 79.31\,$\pm$\,0.22 & 80.33\,$\pm$\,0.29 \\
        $128$  & $4$ & 82.35\,$\pm$\,0.36 & \textbf{82.53}\,$\pm$\,0.27 & 82.47\,$\pm$\,0.39 & 81.43\,$\pm$\,0.35 & 82.12\,$\pm$\,0.33 \\
        $128$  & $5$ & 82.20\,$\pm$\,0.69 & 82.89\,$\pm$\,0.40 & 82.87\,$\pm$\,0.33 & 82.49\,$\pm$\,0.26 & \textbf{82.91}\,$\pm$\,0.34 \\
        \bottomrule
    \end{tabular}%
}
\end{table}

\subsubsection{Continuous-control reinforcement learning}
\label{subsubsec:App_C2_RL}

\autoref{tab:App_C2_RL_Cells} reports cell-level raw episode reward across the architectural sweep grid for the three reinforcement-learning environments. Each cell value is the mean and standard deviation of the raw episode reward across the twenty random seeds, for each of the five initialization configurations.

\begin{table}[!htbp]
    \centering
    \footnotesize
    \caption{\textbf{Reinforcement-learning cell-level results.} Per-cell raw episode reward (not normalized by the per-environment ceiling) on Inverted Pendulum, Inverted Double Pendulum, and Hopper, broken out by width, depth, and initialization configuration. Cell values are mean $\pm$ standard deviation across $20$ seeds. Metrics presented are those computed across the last 10\% of evaluation data.}
    \label{tab:App_C2_RL_Cells}
    \resizebox{\linewidth}{!}{%
        \begin{tabular}{@{}cc rrrrr@{}}
        \toprule
        width & depth & naive & $I_t$ default & $I_t^{\perp}$ enhanced & $U_t \!\sim\! \mathcal{N}(0,1)$ & $U_t \!\sim\! \mathcal{N}(\theta,1)$ \\
        \midrule
        \multicolumn{7}{@{}l}{\textit{Inverted Pendulum} (maximum episode reward $1000$)} \\
        \midrule
        $32$  & $2$ & 999.60\,$\pm$\,1.19 & 992.48\,$\pm$\,31.47 & 999.37\,$\pm$\,2.02 & \textbf{999.97}\,$\pm$\,0.09 & 999.10\,$\pm$\,4.03 \\
        $32$  & $3$ & 895.30\,$\pm$\,239.52 & 781.36\,$\pm$\,234.59 & 736.19\,$\pm$\,283.22 & \textbf{997.63}\,$\pm$\,3.80 & 991.51\,$\pm$\,17.53 \\
        $32$  & $4$ & 42.54\,$\pm$\,98.94 & 91.99\,$\pm$\,35.94 & 140.98\,$\pm$\,130.23 & 135.08\,$\pm$\,96.19 & \textbf{732.33}\,$\pm$\,259.47 \\
        $32$  & $5$ & 24.75\,$\pm$\,10.36 & 60.26\,$\pm$\,24.92 & 64.41\,$\pm$\,20.79 & 40.12\,$\pm$\,20.92 & \textbf{189.70}\,$\pm$\,158.93 \\
        $64$  & $2$ & 986.04\,$\pm$\,36.78 & 987.08\,$\pm$\,38.33 & 985.05\,$\pm$\,66.02 & \textbf{999.69}\,$\pm$\,1.19 & 996.23\,$\pm$\,15.97 \\
        $64$  & $3$ & 866.90\,$\pm$\,248.83 & 988.83\,$\pm$\,31.23 & 979.40\,$\pm$\,46.08 & \textbf{1000.00}\,$\pm$\,0.00 & 980.22\,$\pm$\,80.56 \\
        $64$  & $4$ & 98.02\,$\pm$\,144.67 & 775.04\,$\pm$\,218.12 & 802.98\,$\pm$\,169.37 & 855.31\,$\pm$\,153.04 & \textbf{971.97}\,$\pm$\,53.94 \\
        $64$  & $5$ & 33.68\,$\pm$\,32.09 & 125.81\,$\pm$\,22.59 & 132.64\,$\pm$\,22.15 & 85.48\,$\pm$\,41.92 & \textbf{674.77}\,$\pm$\,150.17 \\
        $128$  & $2$ & 982.70\,$\pm$\,76.92 & 999.98\,$\pm$\,0.07 & \textbf{1000.00}\,$\pm$\,0.00 & 999.99\,$\pm$\,0.06 & 997.83\,$\pm$\,7.57 \\
        $128$  & $3$ & 977.08\,$\pm$\,43.84 & 983.90\,$\pm$\,64.52 & 995.09\,$\pm$\,16.91 & \textbf{1000.00}\,$\pm$\,0.00 & 995.18\,$\pm$\,9.81 \\
        $128$  & $4$ & 891.64\,$\pm$\,215.09 & 958.43\,$\pm$\,75.98 & 992.28\,$\pm$\,29.27 & \textbf{994.23}\,$\pm$\,15.73 & 970.69\,$\pm$\,101.91 \\
        $128$  & $5$ & 37.96\,$\pm$\,24.10 & 553.70\,$\pm$\,198.17 & 545.31\,$\pm$\,200.80 & 220.67\,$\pm$\,114.22 & \textbf{871.07}\,$\pm$\,77.83 \\
        \midrule
        \multicolumn{7}{@{}l}{\textit{Inverted Double Pendulum} (maximum episode reward $10000$)} \\
        \midrule
        $32$  & $2$ & 2229.96\,$\pm$\,2992.28 & 810.91\,$\pm$\,739.31 & 630.79\,$\pm$\,65.99 & 592.82\,$\pm$\,57.01 & \textbf{9080.15}\,$\pm$\,1030.30 \\
        $32$  & $3$ & 594.79\,$\pm$\,56.18 & 538.69\,$\pm$\,58.79 & 535.34\,$\pm$\,45.50 & 555.07\,$\pm$\,46.91 & \textbf{2781.75}\,$\pm$\,3398.95 \\
        $32$  & $4$ & 260.87\,$\pm$\,113.65 & \textbf{540.24}\,$\pm$\,117.40 & 535.18\,$\pm$\,95.94 & 446.16\,$\pm$\,71.92 & 445.17\,$\pm$\,50.80 \\
        $32$  & $5$ & 261.11\,$\pm$\,29.14 & 278.06\,$\pm$\,137.84 & 350.86\,$\pm$\,203.05 & 200.52\,$\pm$\,18.71 & \textbf{415.34}\,$\pm$\,59.27 \\
        $64$  & $2$ & 9347.25\,$\pm$\,13.97 & 9353.78\,$\pm$\,1.39 & 9338.73\,$\pm$\,45.64 & \textbf{9354.75}\,$\pm$\,1.15 & 9299.70\,$\pm$\,234.72 \\
        $64$  & $3$ & 4127.22\,$\pm$\,4327.05 & 7713.46\,$\pm$\,3110.34 & 7649.45\,$\pm$\,3096.68 & 8336.29\,$\pm$\,1796.79 & \textbf{9189.98}\,$\pm$\,722.80 \\
        $64$  & $4$ & 528.05\,$\pm$\,33.83 & 523.31\,$\pm$\,34.71 & 512.56\,$\pm$\,56.26 & 562.91\,$\pm$\,56.29 & \textbf{9314.66}\,$\pm$\,76.48 \\
        $64$  & $5$ & 285.37\,$\pm$\,25.26 & 447.94\,$\pm$\,57.06 & 457.53\,$\pm$\,46.35 & 469.78\,$\pm$\,47.80 & \textbf{3788.65}\,$\pm$\,3282.19 \\
        $128$  & $2$ & 9248.16\,$\pm$\,217.75 & 9315.28\,$\pm$\,103.88 & \textbf{9349.28}\,$\pm$\,19.84 & 9265.91\,$\pm$\,208.64 & 9283.03\,$\pm$\,228.71 \\
        $128$  & $3$ & 9350.75\,$\pm$\,14.51 & \textbf{9356.78}\,$\pm$\,3.10 & 9353.82\,$\pm$\,11.45 & 9346.42\,$\pm$\,37.51 & 9339.46\,$\pm$\,58.53 \\
        $128$  & $4$ & 2967.09\,$\pm$\,3810.20 & 7937.19\,$\pm$\,2399.75 & 7767.91\,$\pm$\,1761.03 & 9119.17\,$\pm$\,719.72 & \textbf{9189.37}\,$\pm$\,294.76 \\
        $128$  & $5$ & 405.02\,$\pm$\,173.03 & 548.39\,$\pm$\,45.60 & 546.71\,$\pm$\,34.68 & 1331.24\,$\pm$\,225.57 & \textbf{8176.07}\,$\pm$\,1457.27 \\
        \midrule
        \multicolumn{7}{@{}l}{\textit{Hopper} (reference episode reward $1000$)} \\
        \midrule
        $32$  & $2$ & 604.40\,$\pm$\,267.39 & 537.64\,$\pm$\,183.92 & 620.93\,$\pm$\,282.81 & 593.93\,$\pm$\,173.12 & \textbf{722.20}\,$\pm$\,318.80 \\
        $32$  & $3$ & 559.13\,$\pm$\,208.72 & 585.53\,$\pm$\,170.11 & 581.46\,$\pm$\,183.93 & 540.26\,$\pm$\,139.57 & \textbf{638.91}\,$\pm$\,132.67 \\
        $32$  & $4$ & 569.41\,$\pm$\,355.11 & 412.69\,$\pm$\,169.62 & 451.74\,$\pm$\,108.19 & 443.74\,$\pm$\,161.74 & \textbf{581.74}\,$\pm$\,279.94 \\
        $32$  & $5$ & 187.46\,$\pm$\,5.22 & 307.04\,$\pm$\,91.10 & 288.65\,$\pm$\,88.61 & \textbf{329.95}\,$\pm$\,167.95 & 277.06\,$\pm$\,82.67 \\
        $64$  & $2$ & 542.85\,$\pm$\,153.32 & 580.64\,$\pm$\,131.47 & 512.22\,$\pm$\,148.30 & 510.00\,$\pm$\,162.12 & \textbf{685.25}\,$\pm$\,101.92 \\
        $64$  & $3$ & 550.51\,$\pm$\,138.15 & 521.49\,$\pm$\,122.87 & 498.11\,$\pm$\,118.57 & 460.49\,$\pm$\,130.80 & \textbf{551.72}\,$\pm$\,64.30 \\
        $64$  & $4$ & 472.94\,$\pm$\,111.93 & 522.02\,$\pm$\,104.01 & 485.36\,$\pm$\,85.50 & 463.57\,$\pm$\,98.90 & \textbf{568.81}\,$\pm$\,89.23 \\
        $64$  & $5$ & 399.17\,$\pm$\,310.67 & 460.01\,$\pm$\,99.40 & 483.39\,$\pm$\,94.55 & 436.66\,$\pm$\,102.96 & \textbf{571.81}\,$\pm$\,86.65 \\
        $128$  & $2$ & \textbf{751.61}\,$\pm$\,136.21 & 699.01\,$\pm$\,108.09 & 717.53\,$\pm$\,93.86 & 705.04\,$\pm$\,169.29 & 707.74\,$\pm$\,182.78 \\
        $128$  & $3$ & \textbf{714.50}\,$\pm$\,171.91 & 661.35\,$\pm$\,167.08 & 660.04\,$\pm$\,155.08 & 627.38\,$\pm$\,96.90 & 654.19\,$\pm$\,134.06 \\
        $128$  & $4$ & \textbf{826.50}\,$\pm$\,155.90 & 538.16\,$\pm$\,76.01 & 621.25\,$\pm$\,106.03 & 619.36\,$\pm$\,129.88 & 710.16\,$\pm$\,128.16 \\
        $128$  & $5$ & 470.77\,$\pm$\,84.82 & 543.48\,$\pm$\,66.81 & 603.29\,$\pm$\,99.48 & 569.80\,$\pm$\,98.88 & \textbf{717.94}\,$\pm$\,114.57 \\
        \bottomrule
    \end{tabular}%
}
\end{table}

\FloatBarrier
\subsubsection{Empirical evaluation: convolutional SNN on DVS Gesture}
\label{subsubsec:App_C2_EmpConvDVSGesture}

The dense SNNs of \autoref{sec:Results_EmpiricalResults} receive each input as a flattened vector. To extend the evaluation to computer vision, we train a convolutional SNN on DVS Gesture~\citep{amir2017lowDVS}, the event-camera dataset among the neuromorphic tasks, whose frames retain the spatial structure of image data.

\paragraph{Setup.} The protocol of \autoref{subsec:App_Results_Empirical} for DVS Gesture (\autoref{tab:App_Results_TaskSpecs}) and the five configurations of \autoref{sec:Results_EmpiricalResults} (\autoref{fig:res_legendentries}), with the dense layers replaced by four convolutional LIF layers of $32$ kernels of size $3 \times 3$, stride one and size-preserving zero padding, initialized through the tensor view of \autoref{sec:App_B_Ext_Convolution}. The first convolution takes the place of the linear projection before the batch-normalization module, the leak $\beta^l$ is learnable per channel, and a dense layer maps the flattened $32 \times 32 \times 32$ output onto the $11$ output neurons; neuron, readout and optimization settings otherwise follow \autoref{subsec:App_Results_Empirical} (\autoref{tab:App_Results_OptimSetup}). Frames are binned as in \autoref{subsec:App_Results_Empirical}, after denoising ($10$\,ms) and downsampling by four to $32 \times 32 \times 2$, and post-padded to $T = 369$ steps, with the padded steps masked from the readout. Each configuration is trained for $75$ epochs of $24$ minibatches. This setup is intended to explore the applicability of the proposed methodology to convolutional SNNs in empirical scenarios, not as a comprehensive study in its own right.

\begin{table}[!htbp]
    \centering
    \caption{\textbf{Convolutional SNN on DVS Gesture.} Test-set accuracy of the convolutional SNN on DVS Gesture, broken out by initialization configuration. Cell values are mean $\pm$ standard deviation across seeds. Metrics presented are those computed across the last four evaluation points (last $20$ of $75$ epochs).}
    \label{tab:App_C2_DVS_Accuracy}
    \footnotesize
    \begin{adjustbox}{max width=\linewidth}
    \begin{tabular}{@{}lccccc@{}}
    \toprule
     & (1) naive & (2) $I_t$ default & (3) $I_t^{\perp}$ enhanced & (4) $U_t \!\sim\! \mathcal{N}(0,1)$ & (5) $U_t \!\sim\! \mathcal{N}(\theta,1)$ \\
    \midrule
    Accuracy (\%) & $83.36 \pm 6.18$ & $89.55 \pm 0.97$ & $89.08 \pm 1.29$ & $89.27 \pm 1.47$ & $89.55 \pm 0.72$ \\
    \bottomrule
\end{tabular}%

    \end{adjustbox}
\end{table}

\paragraph{Results.} The analytically motivated configurations (2)--(5) exceed the naive configuration (1) by $5.72$--$6.19$~pp, with a standard deviation across seeds of $0.72$--$1.47$~pp against $6.18$~pp (\autoref{tab:App_C2_DVS_Accuracy}); their means lie within $0.47$~pp of one another, inside that spread, and we do not rank them. At initialization, our closed form also holds the target spike rate per neuron in convolutional layers (\autoref{subsubsec:App_C2_SimExtConvolutional}), and configurations (4) and (5) reach a comparable accuracy on this task.

\paragraph{Scope.} While this experiment demonstrates that the proposed initialization extends to convolutional SNNs on event-based vision data, its suitability for this modality remains an open question. The closed form sets the spike rate of each neuron independently and at neuron-level precision, under the premise that neurons and their inputs are approximately uncorrelated (\autoref{eq:meth_IniDIStributionAssumptions}). This premise transfers naturally across channels, which act as distinct feature detectors, but is questionable along the spatial dimensions within a channel: through local receptive fields and weight sharing, neighboring positions observe overlapping and correlated input patches, a spatial correlation structure that the inductive bias of convolutions is designed to exploit and that the present formulation does not prioritize. Identifying the structural priors that an initialization should encode along these spatial dimensions for convolutional architectures is active research \citep{pedersen2025covariant} and therefore a natural next step beyond this work.

\FloatBarrier

\newpage
\section*{NeurIPS Paper Checklist}

\begin{enumerate}

\item {\bf Claims}
    \item[] Question: Do the main claims made in the abstract and introduction accurately reflect the paper's contributions and scope?
    \item[] Answer: \answerYes{}
    \item[] Justification: The claims of the abstract and \autoref{ch:Introduction} are supported by the derivation in \autoref{ch:Methdology}, with its complete form and extensions in \autoref{sec:App_Methodology}; by the simulations in \autoref{sec:Results_SignalPropagation} (\autoref{tab:res_SimAlternatives}), extended in \autoref{subsec:App_C2_SimulationExtended}; and by the empirical evaluation in \autoref{sec:Results_EmpiricalResults} (\autoref{tab:res_EmpiricalMain}), extended in \autoref{subsec:App_C2_EmpiricalExtended}. Their scope is stated in \autoref{sec:Results_Discussion}.
    \item[] Guidelines:
    \begin{itemize}
        \item The answer \answerNA{} means that the abstract and introduction do not include the claims made in the paper.
        \item The abstract and/or introduction should clearly state the claims made, including the contributions made in the paper and important assumptions and limitations. A \answerNo{} or \answerNA{} answer to this question will not be perceived well by the reviewers.
        \item The claims made should match theoretical and experimental results, and reflect how much the results can be expected to generalize to other settings.
        \item It is fine to include aspirational goals as motivation as long as it is clear that these goals are not attained by the paper.
    \end{itemize}

\item {\bf Limitations}
    \item[] Question: Does the paper discuss the limitations of the work performed by the authors?
    \item[] Answer: \answerYes{}
    \item[] Justification: The \emph{Limitations} paragraph of \autoref{sec:Results_Discussion} states the scope of the evaluation and what the closed form does not cover, and the same section identifies the depth-related performance drop as an open question. Robustness to violations of the input assumption is tested in \autoref{subsubsec:App_C2_SimInputAssumption}, and the Gaussian approximation is validated in \autoref{subsec:App_B_methodology_GaussianDistributionNote}.
    \item[] Guidelines:
    \begin{itemize}
        \item The answer \answerNA{} means that the paper has no limitation while the answer \answerNo{} means that the paper has limitations, but those are not discussed in the paper.
        \item The authors are encouraged to create a separate ``Limitations'' section in their paper.
        \item The paper should point out any strong assumptions and how robust the results are to violations of these assumptions (e.g., independence assumptions, noiseless settings, model well-specification, asymptotic approximations only holding locally). The authors should reflect on how these assumptions might be violated in practice and what the implications would be.
        \item The authors should reflect on the scope of the claims made, e.g., if the approach was only tested on a few datasets or with a few runs. In general, empirical results often depend on implicit assumptions, which should be articulated.
        \item The authors should reflect on the factors that influence the performance of the approach. For example, a facial recognition algorithm may perform poorly when image resolution is low or images are taken in low lighting. Or a speech-to-text system might not be used reliably to provide closed captions for online lectures because it fails to handle technical jargon.
        \item The authors should discuss the computational efficiency of the proposed algorithms and how they scale with dataset size.
        \item If applicable, the authors should discuss possible limitations of their approach to address problems of privacy and fairness.
        \item While the authors might fear that complete honesty about limitations might be used by reviewers as grounds for rejection, a worse outcome might be that reviewers discover limitations that aren't acknowledged in the paper. The authors should use their best judgment and recognize that individual actions in favor of transparency play an important role in developing norms that preserve the integrity of the community. Reviewers will be specifically instructed to not penalize honesty concerning limitations.
    \end{itemize}

\item {\bf Theory assumptions and proofs}
    \item[] Question: For each theoretical result, does the paper provide the full set of assumptions and a complete (and correct) proof?
    \item[] Answer: \answerYes{}
    \item[] Justification: Assumptions (A1)--(A6) and the closed form are stated in \autoref{sec:Methodology_InitializationMethodology} (\autoref{eq:meth_IniDIStributionAssumptions}, \autoref{eq:meth_IniMeth_COMPLETE}). The fixed-point closure and its consistency proposition are in \autoref{sec:App_B_Methodology_FixedPointClosure}, the complete derivation in \autoref{sec:App_B_Methodology_Derivation}, and the validation of the Gaussian approximation in \autoref{subsec:App_B_FixedPoint_CLTGaussianization}.
    \item[] Guidelines:
    \begin{itemize}
        \item The answer \answerNA{} means that the paper does not include theoretical results.
        \item All the theorems, formulas, and proofs in the paper should be numbered and cross-referenced.
        \item All assumptions should be clearly stated or referenced in the statement of any theorems.
        \item The proofs can either appear in the main paper or the supplemental material, but if they appear in the supplemental material, the authors are encouraged to provide a short proof sketch to provide intuition.
        \item Inversely, any informal proof provided in the core of the paper should be complemented by formal proofs provided in appendix or supplemental material.
        \item Theorems and Lemmas that the proof relies upon should be properly referenced.
    \end{itemize}

    \item {\bf Experimental result reproducibility}
    \item[] Question: Does the paper fully disclose all the information needed to reproduce the main experimental results of the paper to the extent that it affects the main claims and/or conclusions of the paper (regardless of whether the code and data are provided or not)?
    \item[] Answer: \answerYes{}
    \item[] Justification: The initialization is fully specified by \autoref{eq:meth_IniMeth_COMPLETE} with \autoref{eq:meth_IniMeth_Wmoments} and \autoref{eq:meth_IniMeth_step4_WmomentsMGFandUreset}. The simulation setup is given in \autoref{subsec:App_Results_Simulation} and the empirical setup in \autoref{subsec:App_Results_Empirical}, the alternative initializations in \autoref{sec:App_A1_AltInit}. All datasets and environments are public and cited in \autoref{subsec:App_Results_Empirical}.
    \item[] Guidelines:
    \begin{itemize}
        \item The answer \answerNA{} means that the paper does not include experiments.
        \item If the paper includes experiments, a \answerNo{} answer to this question will not be perceived well by the reviewers: Making the paper reproducible is important, regardless of whether the code and data are provided or not.
        \item If the contribution is a dataset and\slash or model, the authors should describe the steps taken to make their results reproducible or verifiable.
        \item Depending on the contribution, reproducibility can be accomplished in various ways. For example, if the contribution is a novel architecture, describing the architecture fully might suffice, or if the contribution is a specific model and empirical evaluation, it may be necessary to either make it possible for others to replicate the model with the same dataset, or provide access to the model. In general. releasing code and data is often one good way to accomplish this, but reproducibility can also be provided via detailed instructions for how to replicate the results, access to a hosted model (e.g., in the case of a large language model), releasing of a model checkpoint, or other means that are appropriate to the research performed.
        \item While NeurIPS does not require releasing code, the conference does require all submissions to provide some reasonable avenue for reproducibility, which may depend on the nature of the contribution. For example
        \begin{enumerate}
            \item If the contribution is primarily a new algorithm, the paper should make it clear how to reproduce that algorithm.
            \item If the contribution is primarily a new model architecture, the paper should describe the architecture clearly and fully.
            \item If the contribution is a new model (e.g., a large language model), then there should either be a way to access this model for reproducing the results or a way to reproduce the model (e.g., with an open-source dataset or instructions for how to construct the dataset).
            \item We recognize that reproducibility may be tricky in some cases, in which case authors are welcome to describe the particular way they provide for reproducibility. In the case of closed-source models, it may be that access to the model is limited in some way (e.g., to registered users), but it should be possible for other researchers to have some path to reproducing or verifying the results.
        \end{enumerate}
    \end{itemize}

\item {\bf Open access to data and code}
    \item[] Question: Does the paper provide open access to the data and code, with sufficient instructions to faithfully reproduce the main experimental results, as described in supplemental material?
    \item[] Answer: \answerYes{}
    \item[] Justification: Code to reproduce the empirical results of \autoref{sec:Results_EmpiricalResults} and their simulation is released at \url{https://github.com/tudelft/snn-init-lib}. All datasets and environments are public and cited in \autoref{subsec:App_Results_Empirical}.
    \item[] Guidelines:
    \begin{itemize}
        \item The answer \answerNA{} means that paper does not include experiments requiring code.
        \item Please see the NeurIPS code and data submission guidelines (\url{https://neurips.cc/public/guides/CodeSubmissionPolicy}) for more details.
        \item While we encourage the release of code and data, we understand that this might not be possible, so \answerNo{} is an acceptable answer. Papers cannot be rejected simply for not including code, unless this is central to the contribution (e.g., for a new open-source benchmark).
        \item The instructions should contain the exact command and environment needed to run to reproduce the results. See the NeurIPS code and data submission guidelines (\url{https://neurips.cc/public/guides/CodeSubmissionPolicy}) for more details.
        \item The authors should provide instructions on data access and preparation, including how to access the raw data, preprocessed data, intermediate data, and generated data, etc.
        \item The authors should provide scripts to reproduce all experimental results for the new proposed method and baselines. If only a subset of experiments are reproducible, they should state which ones are omitted from the script and why.
        \item At submission time, to preserve anonymity, the authors should release anonymized versions (if applicable).
        \item Providing as much information as possible in supplemental material (appended to the paper) is recommended, but including URLs to data and code is permitted.
    \end{itemize}

\item {\bf Experimental setting/details}
    \item[] Question: Does the paper specify all the training and test details (e.g., data splits, hyperparameters, how they were chosen, type of optimizer) necessary to understand the results?
    \item[] Answer: \answerYes{}
    \item[] Justification: The experimental setting of the simulation study is described in \autoref{sec:Results_SignalPropagation}, with full details in \autoref{subsec:App_Results_Simulation}. The experimental setting of the empirical evaluation is described in \autoref{sec:Results_EmpiricalResults}, with full details, including the optimizer, its hyperparameters and the data splits, in \autoref{subsec:App_Results_Empirical}.
    \item[] Guidelines:
    \begin{itemize}
        \item The answer \answerNA{} means that the paper does not include experiments.
        \item The experimental setting should be presented in the core of the paper to a level of detail that is necessary to appreciate the results and make sense of them.
        \item The full details can be provided either with the code, in appendix, or as supplemental material.
    \end{itemize}

\item {\bf Experiment statistical significance}
    \item[] Question: Does the paper report error bars suitably and correctly defined or other appropriate information about the statistical significance of the experiments?
    \item[] Answer: \answerYes{}
    \item[] Justification: The simulation results are reported in \autoref{sec:Results_SignalPropagation} and \autoref{subsec:App_C2_SimulationExtended}: their tables report means over $10$ seeds with $\pm$ one standard deviation across the neurons of a layer, and \autoref{fig:res_NeuronLevel_SpikeRate&UVarATt1} shows the individual neurons of one seed, as defined in the captions and in \autoref{subsec:App_Results_Simulation}. The empirical results are reported in \autoref{sec:Results_EmpiricalResults} and \autoref{subsec:App_C2_EmpiricalExtended}: \autoref{tab:res_EmpiricalMain} and the per-cell tables report means over $20$ seeds with standard deviations across seeds, as defined in their captions. The summary rows of \autoref{tab:res_EmpiricalMain} and the bars of \autoref{fig:res_EmpiricalCombined} add $95\%$ bootstrap confidence intervals over the $20$ seeds. \autoref{tab:res_EmpiricalMain} also gives paired permutation tests on score and rank. \autoref{subsec:App_Results_Empirical} states their method and assumptions.
    \item[] Guidelines:
    \begin{itemize}
        \item The answer \answerNA{} means that the paper does not include experiments.
        \item The authors should answer \answerYes{} if the results are accompanied by error bars, confidence intervals, or statistical significance tests, at least for the experiments that support the main claims of the paper.
        \item The factors of variability that the error bars are capturing should be clearly stated (for example, train/test split, initialization, random drawing of some parameter, or overall run with given experimental conditions).
        \item The method for calculating the error bars should be explained (closed form formula, call to a library function, bootstrap, etc.)
        \item The assumptions made should be given (e.g., Normally distributed errors).
        \item It should be clear whether the error bar is the standard deviation or the standard error of the mean.
        \item It is OK to report 1-sigma error bars, but one should state it. The authors should preferably report a 2-sigma error bar than state that they have a 96\% CI, if the hypothesis of Normality of errors is not verified.
        \item For asymmetric distributions, the authors should be careful not to show in tables or figures symmetric error bars that would yield results that are out of range (e.g., negative error rates).
        \item If error bars are reported in tables or plots, the authors should explain in the text how they were calculated and reference the corresponding figures or tables in the text.
    \end{itemize}

\item {\bf Experiments compute resources}
    \item[] Question: For each experiment, does the paper provide sufficient information on the computer resources (type of compute workers, memory, time of execution) needed to reproduce the experiments?
    \item[] Answer: \answerYes{}
    \item[] Justification: The computational effort of the empirical evaluation comprises its $1{,}140$ cells, the combinations of task, configuration, width and depth defined in \autoref{sec:Results_EmpiricalResults} and \autoref{subsec:App_C2_EmpiricalExtended}, each trained with $20$ seeds; the hardware, frameworks and wall-clock time per paradigm are stated in \autoref{subsec:App_Results_Empirical}.
    \item[] Guidelines:
    \begin{itemize}
        \item The answer \answerNA{} means that the paper does not include experiments.
        \item The paper should indicate the type of compute workers CPU or GPU, internal cluster, or cloud provider, including relevant memory and storage.
        \item The paper should provide the amount of compute required for each of the individual experimental runs as well as estimate the total compute.
        \item The paper should disclose whether the full research project required more compute than the experiments reported in the paper (e.g., preliminary or failed experiments that didn't make it into the paper).
    \end{itemize}

\item {\bf Code of ethics}
    \item[] Question: Does the research conducted in the paper conform, in every respect, with the NeurIPS Code of Ethics \url{https://neurips.cc/public/EthicsGuidelines}?
    \item[] Answer: \answerYes{}
    \item[] Justification: The work develops a method for initializing spiking neural networks, uses only public benchmark datasets and environments (\autoref{subsec:App_Results_Empirical}), and involves no human subjects, crowdsourcing, or scraped or sensitive data.
    \item[] Guidelines:
    \begin{itemize}
        \item The answer \answerNA{} means that the authors have not reviewed the NeurIPS Code of Ethics.
        \item If the authors answer \answerNo, they should explain the special circumstances that require a deviation from the Code of Ethics.
        \item The authors should make sure to preserve anonymity (e.g., if there is a special consideration due to laws or regulations in their jurisdiction).
    \end{itemize}

\item {\bf Broader impacts}
    \item[] Question: Does the paper discuss both potential positive societal impacts and negative societal impacts of the work performed?
    \item[] Answer: \answerNA{}
    \item[] Justification: The work develops a method for initializing spiking neural networks and is not tied to an application; we identify no direct path to negative societal impact. Its intended positive impact is more reliable training of energy-efficient neuromorphic models (\autoref{ch:Introduction}).
    \item[] Guidelines:
    \begin{itemize}
        \item The answer \answerNA{} means that there is no societal impact of the work performed.
        \item If the authors answer \answerNA{} or \answerNo, they should explain why their work has no societal impact or why the paper does not address societal impact.
        \item Examples of negative societal impacts include potential malicious or unintended uses (e.g., disinformation, generating fake profiles, surveillance), fairness considerations (e.g., deployment of technologies that could make decisions that unfairly impact specific groups), privacy considerations, and security considerations.
        \item The conference expects that many papers will be foundational research and not tied to particular applications, let alone deployments. However, if there is a direct path to any negative applications, the authors should point it out. For example, it is legitimate to point out that an improvement in the quality of generative models could be used to generate Deepfakes for disinformation. On the other hand, it is not needed to point out that a generic algorithm for optimizing neural networks could enable people to train models that generate Deepfakes faster.
        \item The authors should consider possible harms that could arise when the technology is being used as intended and functioning correctly, harms that could arise when the technology is being used as intended but gives incorrect results, and harms following from (intentional or unintentional) misuse of the technology.
        \item If there are negative societal impacts, the authors could also discuss possible mitigation strategies (e.g., gated release of models, providing defenses in addition to attacks, mechanisms for monitoring misuse, mechanisms to monitor how a system learns from feedback over time, improving the efficiency and accessibility of ML).
    \end{itemize}

\item {\bf Safeguards}
    \item[] Question: Does the paper describe safeguards that have been put in place for responsible release of data or models that have a high risk for misuse (e.g., pre-trained language models, image generators, or scraped datasets)?
    \item[] Answer: \answerNA{}
    \item[] Justification: The paper concerns an initialization routine for spiking neural networks. It is not a pre-trained generative model, includes no scraped data, and the associated misuse risk is negligible.
    \item[] Guidelines:
    \begin{itemize}
        \item The answer \answerNA{} means that the paper poses no such risks.
        \item Released models that have a high risk for misuse or dual-use should be released with necessary safeguards to allow for controlled use of the model, for example by requiring that users adhere to usage guidelines or restrictions to access the model or implementing safety filters.
        \item Datasets that have been scraped from the Internet could pose safety risks. The authors should describe how they avoided releasing unsafe images.
        \item We recognize that providing effective safeguards is challenging, and many papers do not require this, but we encourage authors to take this into account and make a best faith effort.
    \end{itemize}

\item {\bf Licenses for existing assets}
    \item[] Question: Are the creators or original owners of assets (e.g., code, data, models), used in the paper, properly credited and are the license and terms of use explicitly mentioned and properly respected?
    \item[] Answer: \answerYes{}
    \item[] Justification: The datasets and environments are credited with their original publications in \autoref{subsec:App_Results_Empirical}; all are publicly released for research use and used under their terms.
    \item[] Guidelines:
    \begin{itemize}
        \item The answer \answerNA{} means that the paper does not use existing assets.
        \item The authors should cite the original paper that produced the code package or dataset.
        \item The authors should state which version of the asset is used and, if possible, include a URL.
        \item The name of the license (e.g., CC-BY 4.0) should be included for each asset.
        \item For scraped data from a particular source (e.g., website), the copyright and terms of service of that source should be provided.
        \item If assets are released, the license, copyright information, and terms of use in the package should be provided. For popular datasets, \url{paperswithcode.com/datasets} has curated licenses for some datasets. Their licensing guide can help determine the license of a dataset.
        \item For existing datasets that are re-packaged, both the original license and the license of the derived asset (if it has changed) should be provided.
        \item If this information is not available online, the authors are encouraged to reach out to the asset's creators.
    \end{itemize}

\item {\bf New assets}
    \item[] Question: Are new assets introduced in the paper well documented and is the documentation provided alongside the assets?
    \item[] Answer: \answerYes{}
    \item[] Justification: The new asset of this work is the code that implements the proposed initialization and reproduces the empirical experiments of \autoref{sec:Results_EmpiricalResults} and their simulation, released at \url{https://github.com/tudelft/snn-init-lib} with documentation for its installation and use.
    \item[] Guidelines:
    \begin{itemize}
        \item The answer \answerNA{} means that the paper does not release new assets.
        \item Researchers should communicate the details of the dataset\slash code\slash model as part of their submissions via structured templates. This includes details about training, license, limitations, etc.
        \item The paper should discuss whether and how consent was obtained from people whose asset is used.
        \item At submission time, remember to anonymize your assets (if applicable). You can either create an anonymized URL or include an anonymized zip file.
    \end{itemize}

\item {\bf Crowdsourcing and research with human subjects}
    \item[] Question: For crowdsourcing experiments and research with human subjects, does the paper include the full text of instructions given to participants and screenshots, if applicable, as well as details about compensation (if any)?
    \item[] Answer: \answerNA{}
    \item[] Justification: No crowdsourcing or human-subjects research was conducted.
    \item[] Guidelines:
    \begin{itemize}
        \item The answer \answerNA{} means that the paper does not involve crowdsourcing nor research with human subjects.
        \item Including this information in the supplemental material is fine, but if the main contribution of the paper involves human subjects, then as much detail as possible should be included in the main paper.
        \item According to the NeurIPS Code of Ethics, workers involved in data collection, curation, or other labor should be paid at least the minimum wage in the country of the data collector.
    \end{itemize}

\item {\bf Institutional review board (IRB) approvals or equivalent for research with human subjects}
    \item[] Question: Does the paper describe potential risks incurred by study participants, whether such risks were disclosed to the subjects, and whether Institutional Review Board (IRB) approvals (or an equivalent approval/review based on the requirements of your country or institution) were obtained?
    \item[] Answer: \answerNA{}
    \item[] Justification: The paper involves no human-subjects research and therefore requires no IRB or equivalent approval.
    \item[] Guidelines:
    \begin{itemize}
        \item The answer \answerNA{} means that the paper does not involve crowdsourcing nor research with human subjects.
        \item Depending on the country in which research is conducted, IRB approval (or equivalent) may be required for any human subjects research. If you obtained IRB approval, you should clearly state this in the paper.
        \item We recognize that the procedures for this may vary significantly between institutions and locations, and we expect authors to adhere to the NeurIPS Code of Ethics and the guidelines for their institution.
        \item For initial submissions, do not include any information that would break anonymity (if applicable), such as the institution conducting the review.
    \end{itemize}

\item {\bf Declaration of LLM usage}
    \item[] Question: Does the paper describe the usage of LLMs if it is an important, original, or non-standard component of the core methods in this research? Note that if the LLM is used only for writing, editing, or formatting purposes and does \emph{not} impact the core methodology, scientific rigor, or originality of the research, declaration is not required.
    \item[] Answer: \answerNA{}
    \item[] Justification: LLMs are not a component of the core methodology of this research.
    \item[] Guidelines:
    \begin{itemize}
        \item The answer \answerNA{} means that the core method development in this research does not involve LLMs as any important, original, or non-standard components.
        \item Please refer to our LLM policy in the NeurIPS handbook for what should or should not be described.
    \end{itemize}

\end{enumerate}

\end{document}